\documentclass{article}
\usepackage{microtype}
\usepackage{graphicx}
\usepackage{booktabs}
\usepackage{hyperref}

\usepackage[preprint]{icml2027}
\usepackage{amsmath,amssymb,mathtools,amsthm}
\usepackage{array}
\hypersetup{hidelinks,pdftitle={TURF: Outcome-Grounded Uncertainty Quantification for Tool-Interacting LLM Agents},pdfsubject={Research preprint}}
\newtheorem{turfprop}{Proposition}[section]

\newcommand{\feng}[1]{#1}
\DeclareRobustCommand{\wsrevision}[1]{#1}
\DeclareRobustCommand{\dbrevision}[1]{#1}
\DeclareRobustCommand{\sharedrev}[1]{#1}
\colorlet{blue}{black}
\colorlet{violet}{black}
\newcommand{\TURFTableFont}[1]{\footnotesize\def\TURFActiveTable{#1}}
\newcommand{\TURFTableFontAudit}{\ifdefined\TURFActiveTable\typeout{TURF table \TURFActiveTable: size \csname f@size\endcsname pt}\fi}
\AddToHook{env/tabular/begin}{\TURFTableFontAudit}
\AddToHook{env/tabular*/begin}{\TURFTableFontAudit}

\newcommand{\TURFAuthorBlock}{%
  \icmlsetsymbol{equal}{*}
  \begin{icmlauthorlist}
    \icmlauthor{Tianhao Wang}{equal,utd}
    \icmlauthor{Yuzhe Ou}{equal,utd}
    \icmlauthor{Feng Chen}{utd}
  \end{icmlauthorlist}
  \icmlaffiliation{utd}{The University of Texas at Dallas, Richardson, Texas, USA}
  \icmlcorrespondingauthor{\mbox{Tianhao Wang}}{\mbox{\href{mailto:tianhao.wang@utdallas.edu}{\nolinkurl{tianhao.wang@utdallas.edu}}}}
  \icmlcorrespondingauthor{\mbox{Yuzhe Ou}}{\mbox{\href{mailto:yuzhe.ou@utdallas.edu}{\nolinkurl{yuzhe.ou@utdallas.edu}}}}
  \icmlcorrespondingauthor{\mbox{Feng Chen}}{\mbox{\href{mailto:feng.chen@utdallas.edu}{\nolinkurl{feng.chen@utdallas.edu}}}}
}

\newcommand{\TURFCodeURL}{https://github.com/Mtigeroffsay/TURF}

\newcommand{\TURFCodeAvailability}{%
  The code repo is available at: \expandafter\url\expandafter{\TURFCodeURL}.}
\icmltitlerunning{TURF: Outcome-Grounded Uncertainty for Tool-Interacting Agents}

\begin{document}
\twocolumn[
\icmltitle{TURF: Outcome-Grounded Uncertainty Quantification for Tool-Interacting LLM Agents}
\TURFAuthorBlock
\icmlkeywords{Uncertainty quantification, language model agents, tool use, adaptive sampling}
\vskip 0.3in
]
\printAffiliationsAndNotice{\icmlEqualContribution}


\begin{abstract}
An LLM agent can report success even when a database update, shell command, or online purchase falls short of the user's request. We introduce \textbf{TURF} (\emph{Trajectory Uncertainty via Risk Fusion}), \sharedrev{a training-free method for ranking the failure risk of aggregated task results.} \feng{TURF combines two complementary signals from repeated tool-use rollouts of the same task: dispersion across observable execution outcomes and semantic disagreement among final responses or execution summaries.} To accommodate different compute budgets, TURF supports two sampling policies: TURF-Fixed scores a prescribed number of executions, whereas TURF-Adaptive uses a Bayesian stopping rule to halt early when subsequent executions consistently agree with the first. \feng{We evaluate TURF on 6,854 matched task--setting records across four tool-use environments, three LLM backbones, and three seeds.} \sharedrev{Averaged over the six rollout budgets shared by all 15 baselines ($B\in\{2,3,4,6,8,12\}$), TURF-Fixed exceeds SGD by 5.14 percentage points in AUROC and 2.94 percentage points in AUPR. SGD has the highest mean AUROC and AUPR among the baselines over these budgets. In replay at a cap of 16 trajectories, TURF-Adaptive inspects 24.00\% fewer rollouts than TURF-Fixed at the same cap; its AUROC and AUPR point estimates are lower by 0.56 and 0.28 percentage points, respectively.} Together, these results highlight the complementary value of observable execution outcomes and semantic disagreement for uncertainty quantification in tool-interacting LLM agents. \TURFCodeAvailability
\end{abstract}

\section{Introduction}
\label{sec:introduction}

LLM agents increasingly automate multi-step workflows across software engineering, database administration, operating-system management, and e-commerce \citep{liu2023agentbench,yang2024swe,yao2024tau}. Because these agents plan, invoke tools, and interact with external environments before issuing a final message \citep{yao2023react}, their actions can alter system state in ways that their terminal response does not reveal. An agent may report successful completion while modifying the wrong database row, leaving a shell task unfinished, or purchasing an item that violates user constraints. When auditing every execution is prohibitively expensive, uncertainty quantification (UQ) helps practitioners prioritize which completed tasks warrant verification, human review, or additional computation \citep{zhao2025saup,duan2025uprop}.

Existing UQ methods approach this problem primarily through response text or step-level trajectories. For single-turn LLMs, semantic entropy and graph- or kernel-based estimators measure semantic disagreement beyond surface wording \citep{farquhar2024semantic,lin2024blackbox,nikitin2024kernel}, while confidence--consistency methods combine semantic agreement with token probabilities \citep{vashurin2025cocoa}. For multi-step agents, prior work aggregates or propagates step-level uncertainty across decisions \citep{zhao2025saup,duan2025uprop}, or compares actions and judged outcomes across sampled trajectories \citep{bouchard2026trajectory}.

However, step-level and text-only summaries face two complementary blind spots within the broader agent-UQ framework \citep{oh2026uncertainty}. First, \emph{local step-level ambiguity does not necessarily imply outcome uncertainty}: distinct sequences of tool calls can converge to the same task-relevant state, and later observations often resolve earlier \feng{uncertainty}. Second, \emph{terminal-response agreement \feng{does not reveal} divergent environment states}: multiple runs can all conclude with \emph{``Done''} after leaving a database or shopping session in materially different states. Conversely, semantic comparisons can distinguish meaningfully different answers that fall into the same coarse outcome category, or recognize paraphrases across categories.

We therefore ask whether two complementary signals from repeated executions are jointly useful for ranking task-level failure risk: \emph{Did repeated runs produce the same observable outcome, and how closely did their reports or execution summaries agree in meaning?} We introduce \textbf{TURF} (\emph{Trajectory Uncertainty via Risk Fusion}), a passive, task-training-free framework that fuses both views. 
A smoothed Dirichlet count-posterior statistic estimates outcome dispersion while discounting small-sample variance. 
\feng{In parallel, to capture graded agreement that discrete outcome categories miss, a frozen natural language inference (NLI) model estimates semantic dispersion via normalized spectral entropy.}
By default, \textbf{TURF-Rank} averages the two scores' percentile ranks within a comparable unlabeled reference cohort; when no reference cohort is available, \textbf{TURF-Raw} averages the raw scores directly. Neither variant trains on task correctness labels or alters how the agent acts.

Because generating additional agent executions incurs token and tool-call costs, TURF supports both fixed-budget and adaptive sampling. Prior adaptive methods stop sampling to select a final answer \citep{aggarwal2023adaptive,li2024esc} or estimate semantic entropy \citep{ciosek2025bse}. TURF addresses a different decision: whether to collect another execution solely to \emph{score} a task's failure risk. \textbf{TURF-Fixed} inspects the full budget, whereas \textbf{TURF-Adaptive} uses a Bayesian two-view stopping rule that halts early once there is sufficient posterior evidence that subsequent executions tend to repeat the first rollout's outcome and, when available, its terminal meaning. Throughout, our goal is to prioritize tasks for verification rather than to select a new answer or certify correctness, since an agent can repeat the same mistake across runs.


Our contributions are threefold:
\begin{enumerate}
    \item \textbf{Outcome-grounded risk fusion:} We introduce TURF, a training-free framework that combines observable execution-outcome dispersion with \feng{semantic disagreement across repeated agent executions} to rank task-level failure risk across tool-interacting agents.
    \item \textbf{Bayesian adaptive stopping and analysis:} \feng{We develop a Bayesian stopping strategy based on outcome and semantic consistency, and theoretically analyze the properties of the uncertainty scores, rank-based fusion, stopping criterion, and sampling efficiency.}
    \item \textbf{Comprehensive empirical evaluation:} \feng{Across four tool-use environments, three LLM backbones, and three seeds, we evaluate TURF's failure-ranking performance against 15 uncertainty baselines, isolate the contributions of execution evidence and semantic fusion through ablations and \sharedrev{rollout-count-matched allocation controls}, and quantify live token and tool-call savings.}
\end{enumerate}

\section{Related Work}
\label{sec:related-work}

\textbf{Language-model uncertainty and semantic disagreement.}
Response-level UQ methods estimate uncertainty from token likelihoods (PPL, PE) \citep{malinin2021uncertainty}, relevance-weighted likelihoods (SentSAR) \citep{duan2024sar}, or lexical overlap (LS) \citep{fomicheva2020unsupervised}. Semantic entropy (SE) instead groups semantically equivalent responses before computing entropy over cluster probabilities \citep{farquhar2024semantic}. To preserve graded relationships rather than hard clusters, subsequent methods score response neighborhoods (SNNE) \citep{nguyen2025snne}, kernel spectra (KLE) \citep{nikitin2024kernel}, similarity-graph degree and eigenvalues (Degree, EigV) \citep{lin2024blackbox}, or probability-weighted semantic density (SD, SGD) \citep{qiu2024semanticdensity,pmlr-v286-li25b}. More recently, CoCoA-MaxProb and CoCoA-PPL bridge semantic consistency with token-level confidence \citep{vashurin2025cocoa}. While these methods effectively capture disagreement among textual responses, they cannot detect state-level discrepancies that agents omit from their final messages.

\feng{\textbf{Agent uncertainty and adaptive sampling.}
Recent work formalizes uncertainty quantification for interactive LLM agents across both process and outcome levels \citep{oh2026uncertainty}. Step-propagation methods such as SAUP \citep{zhao2025saup} and UProp \citep{duan2025uprop} aggregate or separate intrinsic and inherited uncertainty across decisions, while TRACER combines surprisal, repetition, and action--observation coherence into a tail-focused score \citep{tayebati2026tracer}. However, step-level aggregation can overstate risk when distinct tool-call sequences converge to the same final state. \textit{Supervised calibration approaches} learn from labeled trajectory features (Holistic Trajectory Calibration) \citep{zhang2026confidence} or reward signals (ProbeCal) \citep{liu2024uncertainty}, whereas Agentic Uncertainty Quantification uses verbalized uncertainty to steer memory and reflection at runtime \citep{zhang-etal-2026-agentic-uncertainty}. In contrast, TURF is \textit{passive and task-training-free}: it neither trains on correctness labels nor intervenes in the agent's policy.}

\feng{Across repeated executions, related multi-trajectory methods measure action-set consistency or judged outcome equivalence \citep{bouchard2026trajectory}, which we evaluate as passive adaptations in Appendix~\ref{app:four-recent}. Separately, in multi-step reasoning, self-consistency \citep{wang2023selfconsistency} and its adaptive extensions \citep{aggarwal2023adaptive,li2024esc} address a different objective: voting over sampled paths to \emph{select a final answer} and stopping once a majority emerges. TURF instead uses repeated rollouts to \emph{rank tasks for review}--it can flag \sharedrev{a task result} as high risk without replacing it, and stop collecting scoring rollouts without certifying that the recurring outcome is correct (we also include voting-based risk controls in Appendix~\ref{app:four-votes}).}

\section{TURF: Trajectory Uncertainty via Risk Fusion}
\label{sec:turf}

\begin{figure*}[!t]
\centering
\includegraphics[width=\linewidth]{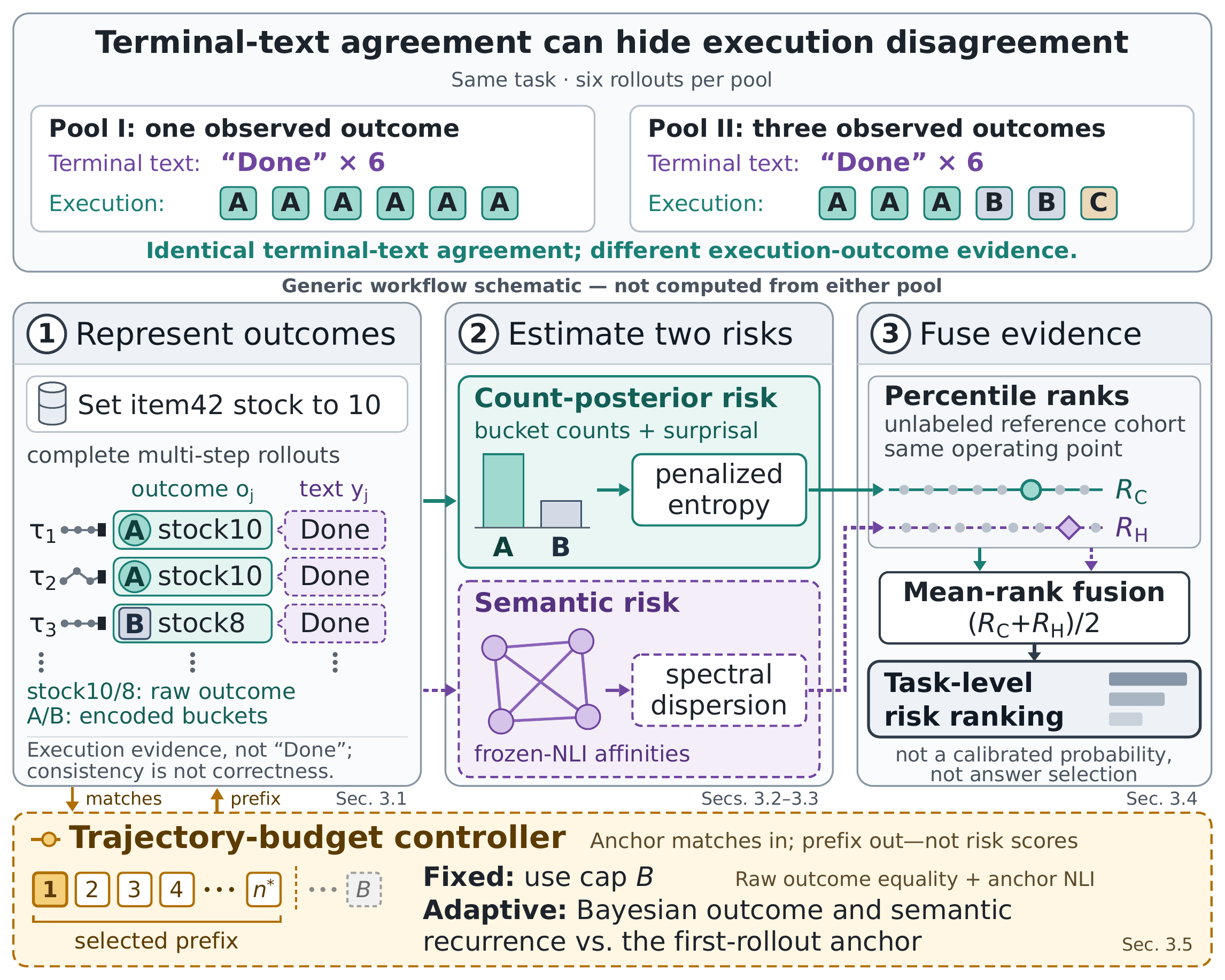}
\caption{\textbf{Identical final messages can hide different outcomes; TURF uses both.}
Top: two hypothetical pools of six rollouts for one task. Every rollout replies \texttt{Done}, but Pool~I reaches one observed state and Pool~II reaches three. Letters label states, not correctness.
Bottom: a schematic of the TURF-Rank scorer and the sampling policy. Stage~1 maps each rollout's observable outcome to a bucket (Sec.~\ref{sec:turf-outcome-representations}). Stage~2 computes count risk from the bucket counts and semantic risk from NLI affinities among the rollouts' scoring texts (Secs.~\ref{sec:turf-outcomes}--\ref{sec:turf-semantic}). Stage~3 averages the two percentile ranks within an unlabeled reference cohort, or uses the count rank alone when semantic evidence is missing (Sec.~\ref{sec:turf-fusion}). The policy decides how many rollouts are scored: Fixed uses the whole budget~$B$; Adaptive stops once later rollouts keep matching the first (Sec.~\ref{sec:turf-bayesian-two-view}).}
\label{fig:turf-workflow}
\end{figure*}

Similar final messages do not imply similar execution consequences:
two database agents can both report ``done'' after making different updates
(Figure~\ref{fig:turf-workflow}). TURF combines two complementary views of
repeated executions: \emph{observable outcome dispersion} and
\emph{terminal-text semantic dispersion}. It represents outcomes
(Section~\ref{sec:turf-outcome-representations}), scores both views
(Sections~\ref{sec:turf-outcomes}--\ref{sec:turf-semantic}), and fuses
their unlabeled ranks (Section~\ref{sec:turf-fusion}). A separate policy
selects how many rollouts to inspect (Section~\ref{sec:turf-bayesian-two-view}).

\paragraph{Setting and notation.}
Fix a task $x$ and a budget $B\geq2$, the largest number of executions we are willing to spend on $x$. A \emph{rollout} $\tau_j$ is one complete execution of the agent on $x$, from the request to termination; the index $j$ counts rollouts, not the steps inside one. We use \emph{rollout} and \emph{trajectory} interchangeably, and figure labels write \emph{cap} for the budget. The rollouts are sampled with stochastic decoding and kept in the order generated, $\tau_{1:B}=(\tau_1,\ldots,\tau_B)$. A policy selects a prefix length $n^\star\leq B$, and the scorer returns a score $S_{n^\star}$ computed from the first $n^\star$ rollouts only. Larger scores indicate greater estimated risk of failure, $Y_x=1$, where $Y_x\in\{0,1\}$ is the failure label of the task (Section~\ref{sec:experimental-setup}). TURF-Fixed sets $n^\star=B$; TURF-Adaptive chooses $n^\star$ with the stopping rule of Section~\ref{sec:turf-bayesian-two-view}. The policy and the fusion rule are separate choices. Unless noted, both policies use TURF-Rank, and the stopping parameters are the same at every budget (Appendix~\ref{app:turf-stopping}).

\subsection{Observable Outcome Representations}
\label{sec:turf-outcome-representations}

TURF first reduces each rollout to an \emph{observable outcome}: what the rollout returned or did to its environment, as far as the execution trace shows. An environment-specific adapter $g_d$ computes this outcome from the task request and the execution trace. The adapter sees neither correctness labels nor benchmark rewards. For counting, a second map $T_d$ assigns each outcome to a bucket:
\begin{equation}
o_j=g_d(x,\tau_j),\qquad b_j=T_d(o_{1:j}).
\label{eq:turf-outcome-encoding}
\end{equation}
In the first stage of Figure~\ref{fig:turf-workflow}, every rollout replies ``Done'', but the recorded stock is 10 in some rollouts and 8 in others; these outcomes fall into buckets A and B. For most rollouts the bucket is simply the outcome. \sharedrev{Outside WebShop, $T_d$ alternates unknown outcomes between two buckets, so they do not all count as agreement on one result. It uses only the observed prefix} (Appendix~\ref{app:turf-outcomes}). Table~\ref{tab:turf-outcome-examples} lists the outcome used in each environment. 

\begin{table*}[t]\TURFTableFont{tab:turf-outcome-examples}
\centering
\setlength{\tabcolsep}{4pt}
\renewcommand{\arraystretch}{1.12}
\caption{\textbf{Observable outcomes by environment.} Appendix~\ref{app:turf-outcomes} provides details on outcome construction.}
\label{tab:turf-outcome-examples}
\begin{tabular}{@{}
>{\raggedright\arraybackslash}p{0.22\linewidth}
>{\raggedright\arraybackslash}p{0.49\linewidth}
>{\raggedright\arraybackslash}p{0.24\linewidth}@{}}
\toprule
\textbf{Environment} & \textbf{Observable outcome} & \textbf{Dataset}\\
\midrule
Web-assisted questions & Normalized final answer; explicit missing-output handling. & GAIA\\
Database interaction & Read answer; resulting-state signature for writes
when available; operation/status fallbacks. & AgentBench-DB\\
Operating-system interaction & Schema-normalized answer; invalid and
missing-output outcomes. & AgentBench-OS\\
Interactive shopping & Purchase status, request coverage, selected options,
and price status. & WebShop\\
\bottomrule
\end{tabular}
\end{table*}

\subsection{Count Risk: Dispersion of Execution Outcomes}
\label{sec:turf-outcomes}
\label{sec:turf-count-theory}

The first signal is the dispersion of the buckets. Empirical entropy is the obvious measure, but it ignores how many rollouts support it: bucket counts $(3,1)$ and $(300,100)$ have the same entropy, although the second estimate is far more reliable. With at most 16 rollouts per task this matters. We therefore place a Dirichlet pseudo-posterior on the bucket probabilities and summarize the entropy by its mean and its variance under that distribution.

After $n$ rollouts, let $N_{nk}$ count the rollouts in bucket $k$ among the $K_n^{\mathrm{out}}$ buckets observed so far. We add a pseudo-count $\beta=\tfrac12$ to each observed bucket and one extra coordinate for outcomes not yet seen:
\begin{equation}
q_n\sim\operatorname{Dirichlet}
\left(N_{n1}+\tfrac12,\ldots,N_{n,K_n^{\mathrm{out}}}+\tfrac12,\tfrac12\right).
\label{eq:turf-dirichlet}
\end{equation}
The number of coordinates grows as new buckets appear, so this is a \emph{pseudo-posterior} on the observed support and not a generative model over a fixed alphabet. Let $h_d$ be the dispersion functional of environment $d$, and write $\mu_n=\mathbb E[h_d(q_n)]$ and $v_n=\operatorname{Var}[h_d(q_n)]$. On DBBench, AgentBench-OS, and GAIA, $h_d$ is Shannon entropy and $q_n$ follows Eq.~\eqref{eq:turf-dirichlet}. On WebShop, $h_d$ is a hierarchical entropy that separates purchase from no-purchase outcomes, with a pseudo-posterior of the same kind on its leaves (Appendices~\ref{app:turf-outcomes} and~\ref{app:turf-count}). The count risk is
\begin{equation}
\begin{aligned}
\widetilde C_n&=\mu_n-\kappa\sqrt{\max(v_n,10^{-12})}+\zeta_n,
\\
\kappa&=\Phi^{-1}(0.975)\simeq1.96,\\
\zeta_n&=\epsilon_{d,B,n}\bigl(1-e^{-\max(\bar r_n,0)}\bigr),
\end{aligned}
\label{eq:turf-count}
\end{equation}
where $\Phi$ is the standard normal CDF. The mean $\mu_n$ estimates outcome diversity, and $\sqrt{v_n}$ measures how uncertain that estimate is. Subtracting $\kappa\sqrt{v_n}$ lowers the risk when the diversity estimate rests on little evidence, so a task ranks high only when its outcomes are reliably dispersed. Section~\ref{sec:turf-four-component-theory} gives this penalty a lower-bound interpretation \citep{duchi2019variance}.

The last term breaks ties. Many tasks share the same count pattern (four rollouts in buckets $A,A,A,B$ have pattern $(3,1)$) and would otherwise receive identical count risks. Here $\bar r_n$ is the mean per-token surprisal of the agent's chosen outputs, averaged over valid decisions and then over rollouts; it is zero when no log-probabilities are available.
\sharedrev{We scale $\zeta_n$ using gaps between variance-penalized ordinary entropy scores, not the gaps between WebShop’s Monte Carlo estimates.} 
Appendix~\ref{app:turf-count} specifies the patterns, rounding, and numerical fallbacks.

\subsection{Semantic Risk: Disagreement Among Reports}
\label{sec:turf-semantic}
\label{sec:turf-semantic-theory}

Buckets are all-or-nothing: two rollouts either share one or they do not. The second signal is graded. Two rollouts in different buckets can still give answers that mean nearly the same thing, and two rollouts in one bucket can describe it differently. For each rollout $j$, let $y_j$ be its \emph{scoring text}: the terminal response or, where that response is uninformative, a deterministic summary of the recorded steps (Section~\ref{sec:experimental-setup}). Following work on semantic uncertainty and kernel language entropy \citep{kuhn2023semantic,nikitin2024kernel}, we use a frozen NLI model
to estimate how strongly each text entails each other text given the task $x$. Affinity is the smaller of the two directions, so that a high value requires entailment both ways:
\begin{equation}
\begin{aligned}
A_{jk}=\min\bigl\{&p_{\mathrm{NLI}}(y_j\Rightarrow y_k\mid x),\\
                 &p_{\mathrm{NLI}}(y_k\Rightarrow y_j\mid x)\bigr\},\\
&j\ne k,\qquad A_{jj}=1.
\end{aligned}
\label{eq:turf-affinity}
\end{equation}
The matrix $\mathbf A_n=(A_{jk})_{j,k=1}^n$ need not be positive semidefinite. We repair it to a positive-semidefinite kernel $\mathbf K_n$ with unit diagonal (Appendix~\ref{app:turf-semantic}) and set $\rho_n=\mathbf K_n/n$, whose eigenvalues $\lambda_1,\ldots,\lambda_n$ are nonnegative and sum to one. For $n\geq2$, the semantic risk is the normalized spectral entropy
\begin{equation}
H_n=-\frac{1}{\log n}
\sum_{\ell=1}^{n}\lambda_\ell\log\lambda_\ell,
\qquad 0\log0=0.
\label{eq:turf-vn}
\end{equation}
$H_n=0$ when all texts are mutually equivalent (a rank-one kernel) and $H_n=1$ when no two are related (the identity kernel). Section~\ref{sec:turf-four-component-theory} relates $H_n$ to cluster-based semantic entropy. Dividing by $\log n$ bounds the score but does not make values at different prefix lengths comparable.

\sharedrev{For $n\geq2$, semantic evidence is available ($G_n=1$) exactly when all terminal records in the observed prefix pass the label-free validity check (Appendix~\ref{app:turf-semantic}); otherwise $G_n=0$.}

\subsection{Fusion with and without a Reference Cohort}
\label{sec:turf-fusion}
\label{sec:turf-fusion-theory}

The two risks have different units and ranges, so averaging them directly can let one dominate the other.

\paragraph{TURF-Rank (default).}
We convert each risk to its percentile rank within a \emph{reference cohort} of unlabeled tasks from the same environment, backbone, seed, policy, and budget, giving ties their average rank, and average the two ranks:
\begin{equation}
S_n^{\mathrm{core}}=\tfrac12 R_C(\widetilde C_n)+\tfrac12 R_H(H_n).
\label{eq:turf-fusion}
\end{equation}
\sharedrev{For TURF-Adaptive, reference values come from each reference task's policy-selected prefix under the same budget cap $B$. Those prefixes may differ in length; ranking within the cohort does not remove prefix-length effects.}
The count rank is taken over all reference tasks. The semantic rank is taken over the reference tasks that have semantic evidence at their selected prefix. When $G_n=0$, the score is the count rank alone. In our main experiments the cohort consists of all tasks of the same setting, including the task being scored. This is transductive, but it uses no labels. 

\paragraph{TURF-Raw (no reference cohort).}
When no comparable tasks are available, TURF-Raw scores a task from its own rollouts: $U_n=(\widetilde C_n+H_n)/2$ when $G_n=1$ and $U_n=\widetilde C_n$ otherwise. \sharedrev{Appendix~\ref{app:shared-rank-raw} compares the two scores on identical prefixes.}

Both variants rank tasks; neither yields a calibrated failure probability. 
For WebShop we also study an optional variant that adds an observable severity term, the fraction of rollouts with no purchase, request coverage below the highest bin, or a price check that did not pass (Appendix~\ref{app:webshop-severity}). \sharedrev{The primary benchmark omits this term. Supplementary comparisons that use it are labeled separately.}

\subsection{Bayesian Two-View Stopping}
\label{sec:turf-bayesian-two-view}

Scoring asks which tasks warrant review; stopping asks whether another rollout is likely to repeat what we have already seen. TURF-Adaptive treats the first rollout as an \emph{anchor} and stops when there is sufficient evidence that later rollouts tend to reproduce the anchor's outcome and, when semantic evidence is available, its meaning. A low risk score alone does not trigger a stop, and the risk scores are computed only once, at the selected prefix.

\paragraph{Compare each rollout with the anchor.}
For each later rollout $j\geq2$, record whether its outcome matches the anchor's and whether their terminal texts have high semantic affinity:
\begin{equation}
\begin{aligned}
M_j^{\mathrm{out}}&=\mathbf1\{o_j=o_1\},\\
M_j^{\mathrm{sem}}&=\mathbf1\{A^{\rm stop}_{1j}\geq\eta\},
\qquad \eta=0.75.
\end{aligned}
\label{eq:turf-two-view-matches}
\end{equation}
Outcome matches compare the raw outcomes $o_j$ before bucketing, so two rollouts that both return no answer can count as a match even when scoring keeps them in separate buckets. $A^{\rm stop}$ is the affinity of Eq.~\eqref{eq:turf-affinity} computed on the original terminal texts, before any repair. 

\paragraph{Estimate how often the anchor recurs.}
After $n$ rollouts we have $n-1$ comparisons with the anchor. Let $\mathcal D_n$ contain these paired indicators, let $m_v(n)=\sum_{j=2}^{n}M_j^v$ count the matches in view $v\in\{\mathrm{out},\mathrm{sem}\}$, and let $\vartheta_v$ be the probability that a new rollout matches the anchor in view $v$. Given the task and the anchor, we model the pairs as independent draws from one distribution; the two indicators within a pair may depend on each other. The joint model in Appendix~\ref{app:turf-bayesian-proofs} gives each match rate a uniform $\operatorname{Beta}(1,1)$ prior and the posterior
\begin{equation}
\begin{aligned}
\vartheta_v\mid\mathcal D_n
&\sim\operatorname{Beta}\bigl(1+m_v(n),\,n-m_v(n)\bigr),\\
\pi_v(n)&:=\Pr\!\left(\vartheta_v>\tfrac12\mid\mathcal D_n\right).
\end{aligned}
\label{eq:turf-two-view-tail}
\end{equation}
Thus $\pi_v(n)$ is the posterior probability that the match rate in view $v$ exceeds one half. With semantic evidence we require this in both views. For the event $\mathcal R=\{\vartheta_{\mathrm{out}}>1/2,\,\vartheta_{\mathrm{sem}}>1/2\}$, the union bound gives
\begin{equation}
\begin{aligned}
\Pr(\mathcal R\mid\mathcal D_n)&\geq L_n\\
&:=\bigl[\pi_{\mathrm{out}}(n)+\pi_{\mathrm{sem}}(n)-1\bigr]_+,\\
[z]_+&=\max(z,0),
\end{aligned}
\label{eq:turf-two-view-certificate}
\end{equation}
which holds without assuming that the two views are independent.

\paragraph{Stop when the evidence is sufficient.}
Stopping is considered at $n=5,\ldots,B-1$. With semantic evidence ($G_n=1$) the decision statistic is the two-view bound, $\Psi_n=L_n$; without it ($G_n=0$) it is the outcome-only probability, $\Psi_n=\pi_{\mathrm{out}}(n)$. TURF-Adaptive stops at the first prefix where $\Psi_n$ reaches $1-\delta_{\mathrm{stop}}$, with $\delta_{\mathrm{stop}}=0.2$, and otherwise uses the whole budget:
\begin{multline}
n^\star=\min\!\Bigl(
\bigl\{n\in\mathbb N:\\
5\leq n<B,\ \Psi_n\geq1-\delta_{\mathrm{stop}}\bigr\}
\cup\{B\}\Bigr).
\label{eq:turf-two-view-stop}
\end{multline}
For example, with $G_5=1$ and $B=8$, four matches out of four in both views at $n=5$ give $L_5=15/16>0.8$, so sampling stops. If one view has only three matches, then $L_5=25/32<0.8$ and sampling continues. For $B\leq5$ the two policies coincide.

\section{Theoretical Analysis of TURF}
\label{sec:turf-four-component-theory}

What do the two risks measure, when can averaging their ranks improve failure ranking, and what does an early stop certify? This section summarizes the answers; Appendix~\ref{app:turf-four-component-proofs} gives formal statements and proofs. None of these results alone guarantees higher AUROC or AUPR. They explain the design choices and motivate the ablations of Section~\ref{sec:experiments}, which remove one signal at a time, change the fusion rule or its reference cohort, and give competing sampling policies the same number of rollouts.

\textbf{The variance penalty guards against overstating diversity.}
The pseudo-posterior is a modelling choice, so we ask how low the expected
entropy could be if it were somewhat wrong. For any reweighting of the
pseudo-posterior within a $\chi^2$-divergence of $\kappa^2$, the expected
entropy is at least $\mu_n-\kappa\sqrt{v_n}$
(Proposition~\ref{prop:turf-count-robust}). \sharedrev{The penalized term lower-bounds
the worst-case expected diversity over this family; $\kappa$ sets its size.} A task receives a high count risk only if its
outcomes remain dispersed under every such reweighting. The bound applies to
$\mu_n-\kappa\sqrt{v_n}$ with exact moments; it does not cover the
tie-breaker $\zeta_n$.


\textbf{Semantic risk counts how many different things the reports say.}
Suppose the $n$ scoring texts split cleanly into groups: texts in the same
group mean the same thing, and texts in different groups are unrelated. Then
$H_n$ is the Shannon entropy of the group sizes, scaled to lie between 0 and
1. It is 0 when all texts say the same thing and 1 when every text says
something different; four texts that split three to one give $H_4=0.41$.
Real reports rarely split this cleanly, since two of them can partly agree.
\sharedrev{We compute $H_n$ from the repaired, trace-normalized NLI kernel without assigning texts to groups. At fixed prefix length, if this kernel is close in trace distance to the trace-normalized kernel of a clean split, their entropies are close} (Proposition~\ref{prop:turf-semantic-structure}).

\textbf{Mean ranks can order tasks better than raw averages.}
Raw averaging gives equal weight to equal changes in the two risks' native units. If the semantic risk varies over a narrow range, even its 90th percentile can have little influence on the average. Mean ranks instead give equal weight to equal percentile changes. Suppose the two risks are conditionally independent given the label, and a percentile change in either carries the same increase in log evidence for failure. Then the population mean rank has AUROC at least as large as the raw average (Appendix~\ref{app:turf-rank-proof}). This guarantee can fail if one risk carries little information about
failure or if the reference cohort is mismatched to the target environment (when no matched cohort is available, TURF-Raw avoids cohort dependence). For a fixed cohort, the fused score is unchanged by any transformation of a risk that preserves order and ties (Proposition~\ref{prop:turf-fusion-stability}).

\textbf{An early stop says the first rollout tends to recur, not that it
is correct.}
TURF-Adaptive treats each later rollout's match with the first as an
independent draw with an unknown match rate
(Section~\ref{sec:turf-bayesian-two-view}). It stops when, under this
assumption, the posterior probability that both the outcome and the meaning
match rates exceed one half is at least $1-\delta_{\mathrm{stop}}$ ($80\%$
by default). This
holds at every early stop by construction when semantic evidence is
available; without it, the same holds for outcomes alone
(Proposition~\ref{prop:turf-stopping-properties}). The statement is about
repetition, so an agent that repeats one mistake satisfies it. It also holds
only within the model: $\delta_{\mathrm{stop}}$ is not the share of
non-recurring tasks that stop early. In an example with $B=16$ where the
outcome matches the first rollout exactly half the time and the meaning
always matches, a task stops early with probability $0.39$
(Appendix~\ref{app:turf-bayesian-proofs}). The proposition also gives a lower
bound on the expected number of rollouts saved, which can be zero when
matches are rare.

\textbf{Empirical implications.}
The analysis motivates tests of the method's individual design choices.
Sweeps of the penalty $\kappa$ and component ablations assess whether
variance discounting and the two information sources improve failure
ranking. Reference-cohort sensitivity and comparisons of mean ranks with raw
averaging and Stouffer fusion test the fusion design. Comparisons at the
same budget, at matched rollout use, and with shuffled stopping lengths
assess whether adaptive sampling allocates rollouts effectively
(Section~\ref{sec:experimental-results};
Appendices~\ref{app:turf-ablation} and~\ref{app:turf-sensitivity}).

\section{Experiments}\label{sec:experiments}
\begin{figure*}[!t]\centering
\includegraphics[width=\linewidth]{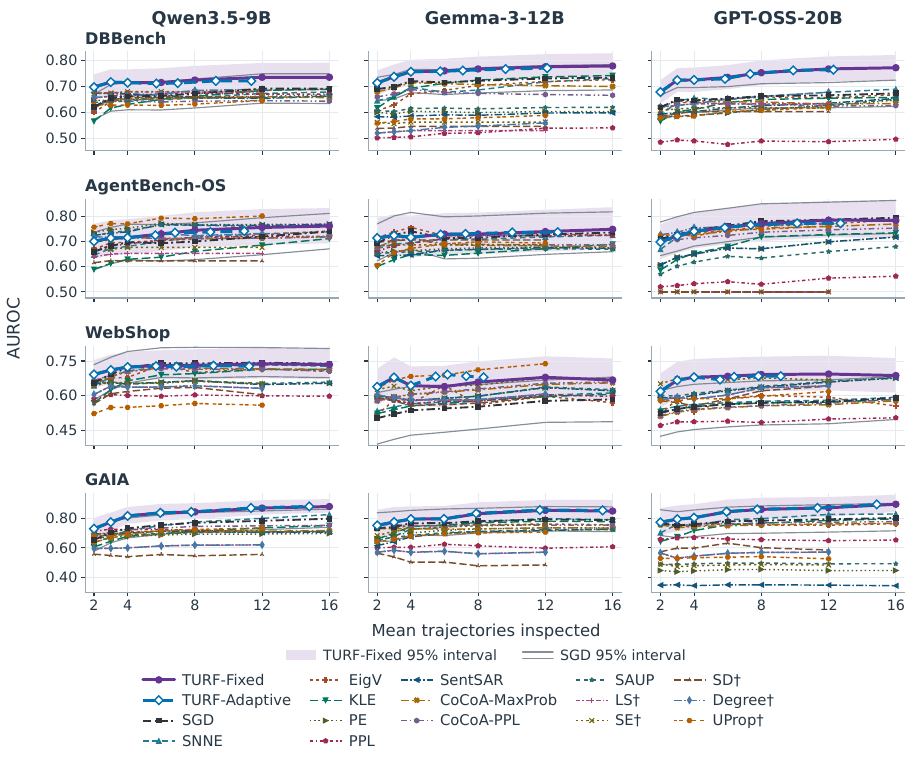}
\caption{\sharedrev{\textbf{Failure AUROC on 6,854 shared task--setting records.} Curves average three seeds. Only TURF-Fixed (purple fill) and SGD (gray bounds) show pointwise 95\% task-ID bootstrap intervals. Daggered baselines are reported through $B=12$; the other ten are also
reported at $B=16$ on the same records. The x-axis shows mean rollouts inspected, not total compute. Figure~\ref{fig:fourmatchedap} shows failure AUPR.}}
\label{fig:four-main}\label{fig:four-main-auroc}
\end{figure*}

\begin{table*}[t]\TURFTableFont{tab:main-macro}
\centering
\caption{\sharedrev{\textbf{Failure ranking on 6,854 shared records using the reported method configurations.} AUROC/AUPR (AUPR computed as average precision), equally averaged over 36 settings. Bold marks the best unrounded scores per metric and budget, including ties. Baselines are ordered by mean AUROC across $B\leq12$. Dashes at $B=16$ indicate that no four-environment result is reported
for that baseline; the matched records are unchanged. See Tables~\ref{tab:shared-auroc-small}--\ref{tab:shared-ap-large} for paired 95\% intervals and Tables~\ref{tab:webshop-sgd-macro} and~\ref{tab:webshop-snne-macro} for the matched-text WebShop checks.}}\label{tab:main-macro}
{\color{black}\setlength{\tabcolsep}{2.3pt}
\begin{tabular*}{\linewidth}{@{\extracolsep{\fill}}lccccccc@{}}\toprule
Method & $B=2$ & $B=3$ & $B=4$ & $B=6$ & $B=8$ & $B=12$ & $B=16$ \\
\midrule
TURF-Fixed & \textbf{.700}/\textbf{.804} & \textbf{.728}/\textbf{.824} & \textbf{.735}/\textbf{.832} & .746/\textbf{.840} & \textbf{.758}/\textbf{.848} & \textbf{.771}/\textbf{.857} & \textbf{.774}/\textbf{.859} \\
TURF-Adaptive & \textbf{.700}/\textbf{.804} & \textbf{.728}/\textbf{.824} & \textbf{.735}/\textbf{.832} & \textbf{.747}/.840 & .757/.848 & .765/.855 & .768/.856 \\
\midrule
SGD & .652/.773 & .674/.795 & .690/.809 & .696/.810 & .704/.816 & .715/.825 & .722/.830 \\
EigV & .644/.762 & .672/.786 & .678/.794 & .696/.801 & .693/.805 & .701/.812 & .700/.815 \\
CoCoA-PPL & .662/.784 & .675/.792 & .683/.798 & .684/.797 & .687/.799 & .691/.799 & .694/.801 \\
SNNE & .627/.727 & .661/.757 & .678/.772 & .690/.786 & .703/.796 & .720/.809 & .727/.815 \\
CoCoA-MaxProb & .656/.777 & .671/.787 & .681/.795 & .683/.795 & .686/.797 & .690/.799 & .693/.800 \\
KLE & .588/.714 & .623/.736 & .648/.757 & .666/.774 & .680/.785 & .695/.800 & .704/.807 \\
UProp & .620/.755 & .633/.762 & .640/.767 & .651/.775 & .658/.779 & .666/.786 & --- \\
SAUP & .620/.747 & .626/.751 & .631/.757 & .642/.769 & .647/.770 & .656/.776 & .661/.780 \\
PE & .620/.748 & .626/.752 & .630/.756 & .642/.768 & .646/.768 & .654/.774 & .659/.776 \\
Degree & .624/.761 & .627/.765 & .628/.765 & .638/.773 & .643/.778 & .650/.785 & --- \\
SE & .623/.744 & .629/.749 & .632/.752 & .636/.755 & .638/.756 & .640/.756 & --- \\
SentSAR & .610/.748 & .616/.752 & .620/.755 & .634/.766 & .637/.765 & .645/.770 & .650/.774 \\
LS & .600/.742 & .603/.746 & .603/.744 & .608/.748 & .610/.749 & .613/.750 & --- \\
PPL & .592/.736 & .602/.743 & .602/.742 & .608/.748 & .609/.750 & .612/.750 & .616/.753 \\
SD & .582/.717 & .588/.720 & .584/.719 & .592/.721 & .591/.722 & .592/.722 & --- \\
\bottomrule
\end{tabular*}}
\end{table*}

\subsection{Experimental Setup}\label{sec:experimental-setup}

\textbf{Environments, backbones, and rollouts.}
We evaluate on four tool-use benchmarks: AgentBench-DB (DBBench; 300 tasks) and AgentBench-OS (144 tasks) \citep{liu2023agentbench}, WebShop (200 tasks) \citep{yao2022webshop}, and GAIA (139 validation tasks from Levels~1 and~2) \citep{mialon2024gaia}. Every task is executed 16 times with each of three backbones (Qwen3.5-9B, Gemma-3-12B, GPT-OSS-20B) and three seeds (101, 202, 303). A \emph{setting} is one environment--backbone--seed combination, and a \emph{record} is one task in one setting together with its 16 ordered rollouts. This gives 36 settings and 7,047 records. We evaluate budgets $B\in\{2,3,4,6,8,12,16\}$; a budget $B<16$ uses the first $B$ rollouts of each record. 

\textbf{Prediction target and metrics.}
Each record has one failure label. 
\feng{We aggregate all 16 rollouts: GAIA checks the most frequent normalized answer; DBBench counts the most frequent nonempty committed answer as correct if any matching rollout succeeded; AgentBench-OS and WebShop use the most frequent available official correctness flag (Table~\ref{tab:turf-targets}).}
\sharedrev{With the label fixed across budgets and policies, a method that
observes a short prefix ranks the risk that the aggregated full-16 result
is incorrect, not that the first rollout is incorrect.}
Mean failure prevalence ranges from 47\% on DBBench to 83\% on WebShop (Table~\ref{tab:turf-settings-population}). We report AUROC and the area under the precision--recall curve (AUPR),
\sharedrev{computed as non-interpolated average precision, with failure as the positive class.} Both metrics are computed within each setting and averaged with equal weight over the 36 settings. Differences between methods are in percentage points. \sharedrev{Unless otherwise noted, paired 95\% bootstrap intervals use 5,000 resamples of task IDs within each environment.} 

\textbf{Baselines.}
We compare TURF with 15 training-free baselines on matched task--setting
records at the same nominal rollout budget $B$
(Appendix~\ref{app:turf-baseline-methods}). Each baseline uses the first $B$
rollouts from its own input pool. Thirteen baselines score terminal responses
(\emph{Final}) or eligible decisions within each rollout (\emph{StepAgg});
SAUP and UProp retain their trajectory-level aggregation
(Table~\ref{tab:turf-baseline-implementations}).
\sharedrev{We use the same 6,854 of 7,047 task--setting records and hold
their full-16 labels fixed at every budget.}
\feng{We exclude the remaining 193 task--setting records from the matched
comparison because at least one baseline lacks a usable score. Baselines
differ in their input requirements: missing likelihoods, incomplete
candidate records, or unusable outputs can prevent one baseline from
scoring a record that another can evaluate.
All 15 baselines are evaluated through $B=12$; ten are also evaluated
at $B=16$ on the same records. On fixed-request WebShop, the five
baselines reported only through $B=12$ (LS, SE, SD, Degree, and UProp)
use four candidates from the same decision context. Their inputs in the
other environments are described in Appendix~\ref{app:turf-settings-rollouts}.}

\feng{Separately, we compare TURF-Fixed with three recent agent-UQ estimators
adapted to score recorded rollouts without modifying the agent.
AgentUQ--Obs-NLL~\citep{oh2026uncertainty} reuses the authors' prompt builder
to score logged observations under the generating backbone.
TRACER--Local~\citep{tayebati2026tracer} retains the released scoring
routine but replaces the original embedding service with frozen local
MPNet embeddings. TER--NativeJudge~\citep{bouchard2026trajectory}
reimplements trajectory equivalence, using the first recorded rollout
as the reference and the generating backbone as the judge. 
The results apply to these adaptations, not the original
end-to-end pipelines, because we adapt their inputs or scoring procedures to the recorded rollouts (Appendix~\ref{app:four-recent}).}

\textbf{Semantic inputs.}
DBBench, AgentBench-OS, and GAIA use the terminal response as the scoring
text. In WebShop, different purchases can all end with
\texttt{click[buy now]}. For these generic endings, TURF builds a summary
from fixed sentences recording only observed milestones: search results
were returned, a product listing was inspected, another distinct listing
was inspected, a product detail page was inspected, or an option click was
acknowledged. 
Constructing the
summary requires no LLM call and does not judge whether the purchase
satisfied the request. We also evaluate SGD and SNNE on the same summaries (Appendix~\ref{app:webshop-sgd-same-input}). 



\begin{figure*}[!t]\centering
\includegraphics[width=\linewidth]{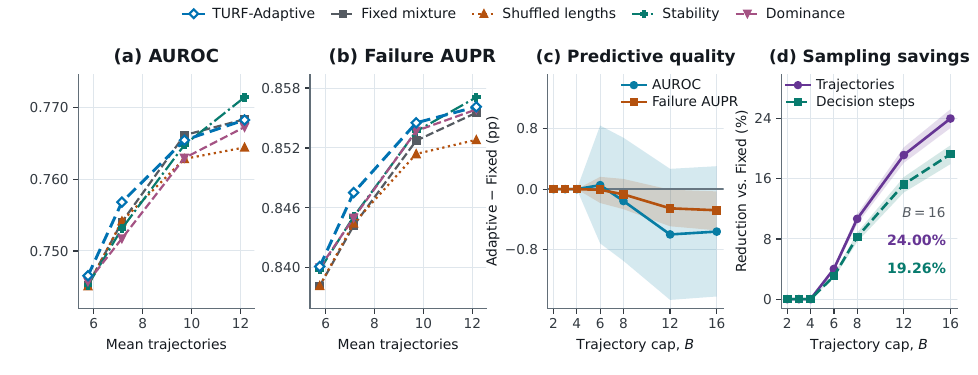}
\caption{\sharedrev{\textbf{Sampling policies and the quality--sampling tradeoff.} 
\textbf{(a,b)}~AUROC and AUPR against mean rollouts inspected at $B=6,8,12,16$, holding the TURF-Rank scorer fixed. The fixed mixture, stability, and dominance controls match Adaptive's rollout use in expectation within each setting; shuffling preserves its distribution of stopping lengths exactly.
\textbf{(c)}~Adaptive minus Fixed at the same cap (percentage points).
\textbf{(d)}~Reductions in rollouts and recorded decision steps, excluding forced terminal steps. Bands in (c,d) are paired, pointwise 95\% task-ID bootstrap intervals. 
These are replayed counts, not measured NLI cost.}}\label{fig:main-allocation}
\end{figure*}

\begin{table*}[t]\TURFTableFont{tab:live-tradeoff-summary}\centering
\caption{\textbf{Live runs: measured savings and failure ranking} ($B=16$, seed 101). \dbrevision{Savings compare Adaptive-16 with Fixed-16 on completed live pairs. Ranking differences come from replaying both policies on each pair's Fixed pool against its full-16 label. Only the Qwen DBBench AUROC difference has a paired 95\% interval excluding zero (Table~\ref{tab:four-live-aligned});} all eight intervals for token and tool-call savings lie above zero (Table~\ref{tab:four-live-all}).}\label{tab:live-tradeoff-summary}
\setlength{\tabcolsep}{4pt}
\begin{tabular*}{\linewidth}{@{\extracolsep{\fill}}lrrrrr@{}}
\toprule
& & \multicolumn{2}{c}{Measured savings (\%)} & \multicolumn{2}{c}{Adaptive $-$ Fixed (pp)}\\
\cmidrule(lr){3-4}\cmidrule(l){5-6}
Environment / backbone & Tasks & Tokens & Tool calls & $\Delta$AUROC & $\Delta$AUPR\\
\midrule
DBBench / Qwen & 300 & 18.78 & 23.23 & \dbrevision{$-2.44$} & \dbrevision{$-1.43$} \\
DBBench / Gemma & 300 & 19.83 & 22.19 & \dbrevision{$-0.39$} & \dbrevision{$+0.12$} \\
\addlinespace[2pt]
\wsrevision{WebShop / Qwen} & \wsrevision{199} & \wsrevision{18.69} & \wsrevision{19.92} & \wsrevision{$+0.58$} & \wsrevision{$0.00$} \\
\wsrevision{WebShop / Gemma} & \wsrevision{200} & \wsrevision{38.27} & \wsrevision{40.47} & \wsrevision{$+6.07$} & \wsrevision{$+1.47$} \\
\bottomrule
\end{tabular*}

\end{table*}

\begin{figure*}[!t]\centering
\includegraphics[width=\linewidth,trim=9bp 0bp 7bp 0bp,clip]{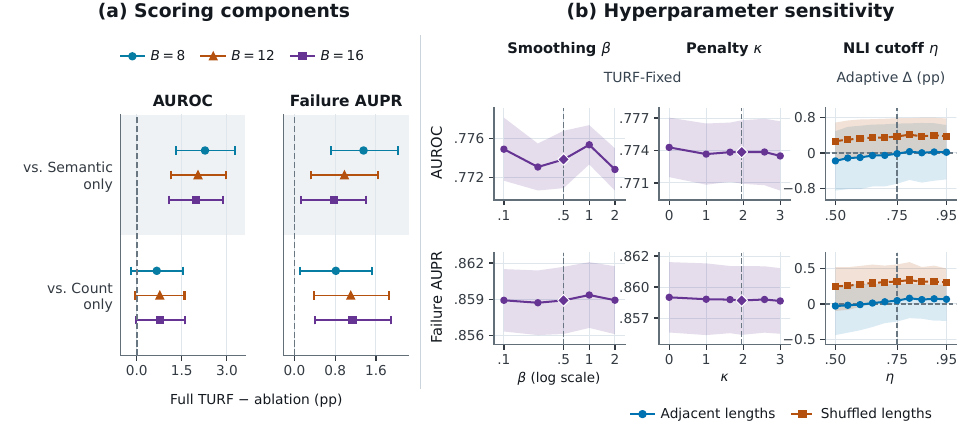}
\caption{\sharedrev{\textbf{Scoring components and hyperparameter sensitivity.} All panels use the same 6,854 records and fixed full-16 labels as Table~\ref{tab:main-macro}, weighting the 36 settings equally.
\textbf{(a)}~TURF-Fixed minus each single-signal scorer on identical rollouts at $B=8,12,16$ (percentage points). The semantic-only scorer falls back to count risk if semantic evidence is unavailable. Whiskers are paired, pointwise 95\% task-ID bootstrap intervals.
\textbf{(b)}~One-factor sweeps at $B=16$: TURF-Fixed as $\beta$ or $\kappa$ varies (bands: one SD over three seed-level macro means); Adaptive minus adjacent fixed lengths and shuffled lengths as the NLI cutoff $\eta$ varies (bands: descriptive pointwise 95\% intervals from resampling the four environments). The controls match rollout totals within each setting and cutoff. Dashed vertical lines mark defaults.}}\label{fig:main-components}
\end{figure*}

\subsection{Results}\label{sec:experimental-results}

\newcommand{\SameBucketEntropyMacroRows}{%
2 & \sharedrev{$+1.16$ [$+0.11$, $+2.18$]} & \sharedrev{$+0.80$ [$+0.19$, $+1.45$]} & \sharedrev{$+1.09$ [$+0.04$, $+2.11$]} & \sharedrev{$+0.75$ [$+0.14$, $+1.39$]} \\
3 & \sharedrev{$+1.36$ [$+0.44$, $+2.27$]} & \sharedrev{$+0.94$ [$+0.46$, $+1.50$]} & \sharedrev{$+1.34$ [$+0.43$, $+2.24$]} & \sharedrev{$+0.92$ [$+0.44$, $+1.47$]} \\
4 & \sharedrev{$+0.52$ [$-0.28$, $+1.29$]} & \sharedrev{$+0.57$ [$+0.19$, $+1.01$]} & \sharedrev{$+0.49$ [$-0.30$, $+1.27$]} & \sharedrev{$+0.55$ [$+0.17$, $+0.98$]} \\
6 & \sharedrev{$+0.28$ [$-0.37$, $+0.90$]} & \sharedrev{$+0.56$ [$+0.26$, $+0.93$]} & \sharedrev{$+0.20$ [$-0.41$, $+0.80$]} & \sharedrev{$+0.53$ [$+0.23$, $+0.90$]} \\
8 & \sharedrev{$+0.32$ [$-0.19$, $+0.80$]} & \sharedrev{$+0.38$ [$+0.12$, $+0.69$]} & \sharedrev{$+0.32$ [$-0.18$, $+0.79$]} & \sharedrev{$+0.37$ [$+0.12$, $+0.68$]} \\
12 & \sharedrev{$+0.19$ [$-0.24$, $+0.60$]} & \sharedrev{$+0.17$ [$-0.02$, $+0.39$]} & \sharedrev{$+0.15$ [$-0.23$, $+0.51$]} & \sharedrev{$+0.17$ [$-0.01$, $+0.37$]} \\
16 & \sharedrev{$+0.02$ [$-0.36$, $+0.39$]} & \sharedrev{$+0.08$ [$-0.07$, $+0.24$]} & \sharedrev{$-0.04$ [$-0.37$, $+0.29$]} & \sharedrev{$+0.07$ [$-0.06$, $+0.21$]} \\%
}
\newcommand{\SharedEntropyMain}{The full count score improves macro AUPR at every evaluated cap through $B=8$; the largest gains are 0.80 and 0.94 points at $B=2$ and $B=3$. The AUPR intervals include zero at $B=12,16$.}
\newcommand{\SharedEntropyHierarchy}{Macro AUROC intervals exclude zero only at $B=2,3$. Retaining the WebShop hierarchy in the entropy comparator does not change these conclusions.}
\newcommand{\SharedEntropyDomains}{AgentBench-OS has positive AUPR estimates at every cap, with intervals excluding zero except at $B=2$. GAIA's largest AUPR gains are at $B=2,3$. DBBench and WebShop AUPR intervals all include zero.}

\newcommand{\WebShopSameInputRows}{%
2 & \sharedrev{$+8.25$ [$+2.40$, $+14.13$]} & \sharedrev{$+3.54$ [$+1.29$, $+5.77$]} & \sharedrev{$+0.64$ [$-2.84$, $+4.08$]} & \sharedrev{$+0.48$ [$-0.47$, $+1.44$]} \\
3 & \sharedrev{$+7.62$ [$+1.89$, $+13.58$]} & \sharedrev{$+2.72$ [$+0.62$, $+4.79$]} & \sharedrev{$+2.44$ [$-1.26$, $+6.13$]} & \sharedrev{$+0.75$ [$-0.25$, $+1.71$]} \\
4 & \sharedrev{$+7.76$ [$+2.30$, $+13.50$]} & \sharedrev{$+2.76$ [$+0.76$, $+4.74$]} & \sharedrev{$+0.22$ [$-3.46$, $+4.06$]} & \sharedrev{$+0.28$ [$-0.59$, $+1.17$]} \\
6 & \sharedrev{$+7.13$ [$+1.75$, $+12.84$]} & \sharedrev{$+2.24$ [$+0.36$, $+4.08$]} & \sharedrev{$-0.22$ [$-3.42$, $+3.02$]} & \sharedrev{$+0.18$ [$-0.61$, $+0.97$]} \\
8 & \sharedrev{$+7.09$ [$+1.77$, $+12.67$]} & \sharedrev{$+2.19$ [$+0.37$, $+3.99$]} & \sharedrev{$+0.28$ [$-2.80$, $+3.49$]} & \sharedrev{$+0.31$ [$-0.48$, $+1.11$]} \\%
\sharedrev{12} & \sharedrev{$+7.21$ [$+1.84$, $+12.93$]} & \sharedrev{$+2.18$ [$+0.41$, $+3.88$]} & \sharedrev{$+0.05$ [$-2.73$, $+2.90$]} & \sharedrev{$+0.19$ [$-0.51$, $+0.86$]} \\
\sharedrev{16} & \sharedrev{$+5.91$ [$+0.57$, $+11.64$]} & \sharedrev{$+1.89$ [$+0.27$, $+3.52$]} & \sharedrev{$+0.02$ [$-2.50$, $+2.55$]} & \sharedrev{$+0.14$ [$-0.49$, $+0.77$]} \\%
}
\newcommand{\WebShopNativeEight}{$+7.31$/$+2.49$}
\newcommand{\WebShopMatchedEight}{$+0.28$/$+0.31$}
\newcommand{\WebShopMatchedEightCaveat}{Both intervals for the same-input gap include zero.}
\newcommand{\SharedSGDSmallBudgets}{Through $B=6$, shopping summaries improve SGD on both metrics. Against SGD on summaries, TURF-Fixed has higher AUPR point estimates at all four caps, but both WebShop-wide intervals include zero at each cap. Its AUROC point estimate is slightly lower at $B=6$. In the Qwen subgroup at $B=2,3$, both TURF differences favor TURF with pointwise intervals excluding zero; this does not hold WebShop-wide.}

\newcommand{\SharedExecutionRows}{%
\textbf{Four-environment mean} & 6,854 & \sharedrev{$+1.35$ [$+0.47$, $+2.28$]} & \sharedrev{$+1.40$ [$+0.51$, $+2.30$]} \\
\midrule
DBBench & 2,698 & \sharedrev{$+6.22$ [$+3.99$, $+8.37$]} & \sharedrev{$+6.69$ [$+4.09$, $+9.44$]} \\
AgentBench-OS & 1,245 & \sharedrev{$-0.79$ [$-1.68$, $+0.25$]} & \sharedrev{$-1.14$ [$-3.37$, $+1.03$]} \\
WebShop & 1,663 & \sharedrev{$-0.03$ [$-2.73$, $+2.80$]} & \sharedrev{$+0.07$ [$-0.65$, $+0.79$]} \\
GAIA & 1,248 & \sharedrev{$0.00$ [$0.00$, $0.00$]} & \sharedrev{$0.00$ [$0.00$, $0.00$]} \\%
}
\newcommand{\SharedExecutionMain}{Averaged over $B=4,6,8,12,16$, the macro differences are $+1.35$ [$+0.47$, $+2.28$] AUROC and $+1.40$ [$+0.51$, $+2.30$] AUPR points. DBBench has the largest gains ($+6.22$ [$+3.99$, $+8.37$] AUROC and $+6.69$ [$+4.09$, $+9.44$] AUPR points). The effects on AgentBench-OS and WebShop are inconclusive, and GAIA ties.}
\newcommand{\SharedExecutionWebShop}{}

\textbf{TURF ranks failures better than the baselines.}
\sharedrev{Across the six budgets shared by all 15 baselines, SGD has the highest mean AUROC and AUPR among the baselines (Table~\ref{tab:main-macro}). TURF-Fixed leads it by 5.14 AUROC points [3.42, 7.01] and 2.94 AUPR points [2.04, 3.97]. Its six-budget mean exceeds every baseline in 8 of 12 environment--backbone groups for AUROC and in 8 of 12 for AUPR (Figures~\ref{fig:four-main} and~\ref{fig:fourmatchedap}). At $B=8$, TURF-Fixed leads SGD by 5.47 AUROC points [3.57, 7.51] and 3.19 AUPR points [2.06, 4.47]. At $B=16$, the margins are 5.18 [3.29, 7.23] and 2.86 [1.70, 4.08]. The intervals condition on the selected environments and method design; they do not account for retrospective selection. They favor TURF-Fixed on both metrics against all 15 baselines at $B=8,12$ and all ten supported at $B=16$ (Appendix~\ref{app:shared-results}).}

\sharedrev{The primary comparison uses each method's evaluated configuration. Replacing only SGD's WebShop scores with its matched-text scores on the same 6,854 records narrows the six-budget macro lead to +3.28 AUROC points [2.14, 4.41] and +2.30 AUPR points [1.48, 3.17]. For this four-environment comparison, both pointwise paired 95\% intervals exclude zero at every budget (Table~\ref{tab:webshop-sgd-macro}). On WebShop alone, when SGD uses TURF’s summaries (instead of final responses), TURF-Fixed has higher AUROC point estimates at six of seven budgets and higher AUPR point estimates at all seven (Table~\ref{tab:webshop-sgd-same-input}). Averaged equally across budgets, the lead over SGD narrows to 0.49 AUROC and 0.33 AUPR percentage points. Across the other three environments, where SGD retains its reported
configuration, TURF-Fixed leads by 4.30 AUROC and 2.97 AUPR percentage
points on average over the same seven budgets.}

\feng{TURF-Fixed also achieves higher macro AUROC and AUPR than all nine
evaluated agent-UQ adaptations at $B=4,8,16$. Across these comparisons,
gains range from 11.82 to 23.76 AUROC points and from 7.53 to 16.54 AUPR
points, with each comparison paired on the records supported by that
adaptation (Appendix~\ref{app:four-recent}).}

\begingroup\clubpenalty=10000
\textbf{Adaptive stopping saves rollouts at a small cost in AUPR.}
\sharedrev{Fixed and Adaptive coincide at $B=2,3,4$, before early stopping is possible. At $B=16$, Adaptive inspects 12.16 rollouts on average, reducing rollouts by 24.00\% [22.74, 25.23] and recorded decision steps by 19.26\% [17.94, 20.44] relative to Fixed at the same cap (Figure~\ref{fig:main-allocation}d). Adaptive minus Fixed is $-0.56$ AUROC points [$-1.42$, $+0.30$] and $-0.28$ AUPR points [$-0.54$, $-0.03$]. At $B=8$, rollout use falls by 10.67\% and both quality intervals include zero. These savings concern scoring, not the full-16 label. Fixed at $B=12$ uses slightly fewer rollouts than Adaptive at cap 16 and has slightly higher point estimates on both metrics (Table~\ref{tab:main-macro}).
At matched rollout use (Figure~\ref{fig:main-allocation}a,b), the AUPR point estimates favor Adaptive by 0.24--0.33 points across the four controls at $B=8$. At $B=16$, the differences are 0.33 points [0.06, 0.59] versus shuffled lengths and 0.06 points [$-0.22$, 0.29] versus the fixed mixture. Brackets show descriptive 95\% intervals from resampling the four environments.}
\par\endgroup

\dbrevision{In live runs at cap 16 (seed 101), Adaptive used 18.7--38.3\% fewer generation tokens and 19.9--40.5\% fewer tool calls than Fixed-16 (Table~\ref{tab:live-tradeoff-summary}). Costs were measured; quality was replayed on each pair's Fixed pool against its full-16 label (600 DBBench, 399 WebShop). Adaptive's DBBench AUROC on Qwen was 2.44 percentage points lower than Fixed's (paired 95\% interval [$-5.05$, $-0.08$]). The other seven quality intervals include zero and do not establish equivalence.} 

\textbf{Both signals contribute, unevenly across environments.}
\sharedrev{Against count risk alone, fusion improves macro AUPR by 0.81 points [0.11, 1.52], 1.11 [0.38, 1.85], and 1.14 [0.40, 1.89] at $B=8,12,16$ (Figure~\ref{fig:main-components}a); all three AUROC intervals include zero. Against the semantic-only scorer with count fallback, both metrics improve at all three caps. The AUPR gain over count-only is clearest on AgentBench-OS (all three caps), and is also positive with intervals excluding zero on WebShop at $B=12,16$ and DBBench at $B=16$. GAIA shows no clear AUPR gain from adding semantics. On AgentBench-OS, semantic-only scoring exceeds fusion in AUPR at $B=16$ (fusion minus semantic-only: $-1.68$ [$-3.03$, $-0.29$]).}

\sharedrev{On the same 6,854 records, replacing the full count risk with empirical entropy on the same buckets isolates the count score. \SharedEntropyMain{} At $B\leq4$ outside WebShop, the two count scores order distinct count patterns identically before the surprisal tie-breaker; the small-budget gain there comes from breaking ties rather than smoothing reordering those patterns (Appendix~\ref{app:same-bucket-entropy}).}

\sharedrev{Hyperparameter effects are small on the shared records. At $B=16$, varying $\beta$ spans 0.25 AUROC and 0.06 AUPR points; varying $\kappa$ spans 0.08 and 0.03 points, respectively. As the NLI cutoff $\eta$ varies from 0.50 to 0.95, Adaptive's AUPR advantage over shuffled lengths stays small, and all intervals against adjacent fixed lengths include zero (Figure~\ref{fig:main-components}b). The broader-cohort figures show the same qualitative pattern (Appendix~\ref{app:broad-diagnostics}).}

\textbf{Execution traces add information beyond final responses.}
\sharedrev{On the shared 6,854 records, we vary only whether buckets come from execution traces or normalized final responses. Both arms use the same prefixes, semantic inputs, and flat count score, with no hierarchy, severity adjustment, or surprisal tie-breaker. \SharedExecutionMain{} The contrast isolates the information used to form buckets; it does not compare two full scorers (Figure~\ref{fig:shared-execution-buckets}, Table~\ref{tab:shared-execution-buckets}).}
\sharedrev{Under an alternative majority-correctness label, the DBBench gain persists on writes, while read differences remain inconclusive (Appendix~\ref{app:db-majority-sensitivity}).}

\feng{\textbf{\sharedrev{Final and StepAgg on the candidate-enriched pool.}}
Averaging over $B\in\{6,8,12\}$,
TURF-Fixed exceeds the strongest baseline for each metric by 5.82 AUROC
points (over SNNE-Final) and 3.45 AUPR points (over SGD-Final).
TURF-Adaptive gains 5.58 and 3.33 points over the same baselines,
respectively, while inspecting 7.56 rollouts on average versus 8.67
for the baselines (Table~\ref{tab:restore-secondary-leaders}).
These rollout counts exclude StepAgg's four candidate responses per
eligible decision and therefore do not measure total compute.}

\begin{table}[!htbp]\TURFTableFont{tab:restore-secondary-leaders}\centering
\caption{\textbf{Final and StepAgg adaptations on the candidate-enriched pool}
(6,828 matched records). We compute each metric separately for each
environment--backbone--seed setting and rollout budget, then average
equally across the 36 settings and three budgets ($B\in\{6,8,12\}$).
For each adaptation (Final or StepAgg), we show the baselines with the
highest mean AUROC or AUPR. Mean rollout counts exclude candidate
responses sampled within a decision step.}
\label{tab:restore-secondary-leaders}
\setlength{\tabcolsep}{4pt}
\begin{tabular}{@{}lrrr@{}}
\toprule
Method & AUROC & AUPR & Mean rollouts \\
\midrule
TURF-Fixed        & \textbf{0.7614} & \textbf{0.8551} & 8.667 \\
TURF-Adaptive     & 0.7590 & 0.8539 & \textbf{7.559} \\
\midrule
SNNE-Final        & 0.7032 & 0.8045 & 8.667 \\
SGD-Final         & 0.7007 & 0.8206 & 8.667 \\
CoCoA-PPL-StepAgg & 0.6868 & 0.8104 & 8.667 \\
SGD-StepAgg       & 0.6842 & 0.8158 & 8.667 \\
\bottomrule
\end{tabular}
\end{table}

\newcommand{\SharedRankRawRows}{%
\multicolumn{5}{l}{\textbf{Fixed prefixes}} \\
2 & 0.7000 / 0.8042 & 0.6910 / 0.8010 & $+0.91$ [$-0.07$, $+1.88$] & $+0.32$ [$-0.21$, $+0.78$] \\
3 & 0.7278 / 0.8236 & 0.7183 / 0.8181 & $+0.95$ [$+0.08$, $+1.80$] & $+0.55$ [$+0.12$, $+0.99$] \\
4 & 0.7354 / 0.8317 & 0.7290 / 0.8275 & $+0.65$ [$-0.16$, $+1.37$] & $+0.41$ [$+0.01$, $+0.85$] \\
6 & 0.7460 / 0.8402 & 0.7430 / 0.8355 & $+0.30$ [$-0.38$, $+0.94$] & $+0.47$ [$+0.07$, $+0.91$] \\
8 & 0.7584 / 0.8482 & 0.7552 / 0.8438 & $+0.32$ [$-0.31$, $+0.92$] & $+0.44$ [$+0.07$, $+0.89$] \\
12 & 0.7714 / 0.8571 & 0.7694 / 0.8515 & $+0.20$ [$-0.33$, $+0.71$] & $+0.56$ [$+0.15$, $+1.01$] \\
16 & 0.7739 / 0.8589 & 0.7709 / 0.8533 & $+0.30$ [$-0.19$, $+0.76$] & $+0.56$ [$+0.14$, $+1.00$] \\
\emph{Mean} & 0.7447 / 0.8377 & 0.7395 / 0.8330 & $+0.52$ [$-0.08$, $+1.08$] & $+0.47$ [$+0.17$, $+0.80$] \\
\midrule
\multicolumn{5}{l}{\textbf{Adaptive prefixes}} \\
2 & 0.7000 / 0.8042 & 0.6910 / 0.8010 & $+0.91$ [$-0.07$, $+1.88$] & $+0.32$ [$-0.21$, $+0.78$] \\
3 & 0.7278 / 0.8236 & 0.7183 / 0.8181 & $+0.95$ [$+0.08$, $+1.80$] & $+0.55$ [$+0.12$, $+0.99$] \\
4 & 0.7354 / 0.8317 & 0.7290 / 0.8275 & $+0.65$ [$-0.16$, $+1.37$] & $+0.41$ [$+0.01$, $+0.85$] \\
6 & 0.7465 / 0.8401 & 0.7436 / 0.8355 & $+0.29$ [$-0.38$, $+0.91$] & $+0.46$ [$+0.08$, $+0.91$] \\
8 & 0.7568 / 0.8475 & 0.7538 / 0.8433 & $+0.30$ [$-0.30$, $+0.88$] & $+0.42$ [$+0.06$, $+0.86$] \\
12 & 0.7654 / 0.8545 & 0.7626 / 0.8499 & $+0.29$ [$-0.27$, $+0.84$] & $+0.47$ [$+0.09$, $+0.90$] \\
16 & 0.7683 / 0.8561 & 0.7653 / 0.8520 & $+0.29$ [$-0.24$, $+0.81$] & $+0.41$ [$+0.02$, $+0.82$] \\
\emph{Mean} & 0.7429 / 0.8368 & 0.7376 / 0.8325 & $+0.53$ [$-0.08$, $+1.11$] & $+0.44$ [$+0.15$, $+0.76$] \\%
}
\newcommand{\SharedRankRawMain}{Averaged across the seven budgets, Rank minus Raw is $+0.47$ [$+0.17$, $+0.80$] AUPR points for Fixed and $+0.44$ [$+0.15$, $+0.76$] for Adaptive. The corresponding AUROC differences are $+0.52$ [$-0.08$, $+1.08$] and $+0.53$ [$-0.08$, $+1.11$] points.}
\newcommand{\SharedRankRawDomains}{The budget-averaged AUPR intervals favor Rank on AgentBench-OS and include zero in the other three environments for both policies. For Adaptive on DBBench, Raw has higher AUROC (Rank minus Raw: $-0.74$ [$-1.42$, $-0.11$] points). All budget-averaged intervals on WebShop include zero.}

\textbf{\sharedrev{Scoring without a reference cohort.}}
\sharedrev{We compare TURF-Rank with cohort-free TURF-Raw on the same 6,854 records, with no explicit severity term and identical scored prefixes under each policy (Table~\ref{tab:shared-rank-raw}). \SharedRankRawMain{} This comparison changes the score only, not Adaptive's stopping decisions. On the same 6,854 records, with SGD using TURF’s summaries on WebShop and its original inputs elsewhere, cohort-free TURF-Raw with fixed prefixes leads by 2.73 AUROC points [1.48, 3.98] and 1.84 AUPR points [0.93, 2.75], averaged equally across the six common budgets (paired 95\% intervals).}
\par

\textbf{Further checks.}
\sharedrev{On the shared records, TURF-Fixed leads outcome entropy and final-answer voting at every budget (Table~\ref{tab:shared-voting-controls}). Additional fixed-request WebShop checks cover fusion scaling and Stouffer fusion (Appendix~\ref{app:restored-components}), same-domain references (Appendix~\ref{app:turf-sensitivity}), and voting (Appendix~\ref{app:four-votes})}. 

\section{Conclusion}
For a tool-using agent, the execution trace can be more informative than a message saying the task is done. TURF ranks tasks for verification by combining the dispersion of observable outcomes with semantic disagreement among reports, without training on correctness labels, and on average over four environments it ranks failures better than the baselines we tested. \feng{On average, combining the two signals improves AUPR over either signal alone at the three budgets tested in Figure~\ref{fig:main-components}a. In replay at a cap of 16, adaptive stopping inspects about a
quarter fewer rollouts than Fixed at the same cap, with a small decrease
in AUPR.  }

\section*{Impact Statement} 
A failure ranking can help prioritize tasks that warrant closer inspection, making more efficient use of limited review time. It can also give false reassurance when an agent repeats the same mistake in every execution. For consequential actions, the score should be used to prioritize verification, not to waive safety checks or to authorize execution.

\section*{AI Disclosure Statement}

In this work, we used generative AI tools to refine the wording and improve the readability of the original manuscript, and to create the conceptual illustration in Figure 1 based on a detailed design provided by the authors. We also used AI tools to edit software code; two authors subsequently reviewed and tested the resulting code for correctness.

\section*{Acknowledgements}
This material is based upon work supported by the National Science Foundation
under Grant Nos.\ 2417747, 2220574, and 2107449. Any opinions, findings, and
conclusions or recommendations expressed in this material are those of the
authors and do not necessarily reflect the views of the National Science
Foundation.


\bibliography{references}

@inproceedings{liu2024uncertainty,
  title={Uncertainty Calibration for Tool-Using Language Agents},
  author={Liu, Hao and Dou, Zi-Yi and Wang, Yixin and Peng, Nanyun and Yue, Yisong},
  booktitle={Findings of EMNLP},
  pages={16781--16805},
  year={2024}
}

@inproceedings{tayebati2026tracer,
  title={{TRACER}: Trajectory Risk Aggregation for Critical Episodes in Agentic Reasoning},
  author={Tayebati, Sina and Kumar, Divake and Darabi, Nastaran and Ettori, Davide and Krishnan, Ranganath and Trivedi, Amit Ranjan},
  booktitle={ICML},
  pages={119867--119880},
  year={2026}
}

@inproceedings{kuhn2023semantic,
  title={Semantic Uncertainty: Linguistic Invariances for Uncertainty Estimation in Natural Language Generation},
  author={Kuhn, Lorenz and Gal, Yarin and Farquhar, Sebastian},
  booktitle={International Conference on Learning Representations},
  year={2023},
  url={https://openreview.net/forum?id=VD-AYtP0dve}
}

@article{farquhar2024semantic,
  title={Detecting hallucinations in large language models using semantic entropy},
  author={Farquhar, Sebastian and Kossen, Jannik and Kuhn, Lorenz and Gal, Yarin},
  journal={Nature},
  volume={630},
  number={8017},
  pages={625--630},
  year={2024}
}

@book{hastie2009elements,
  title={The elements of statistical learning: data mining, inference, and prediction},
  author={Hastie, Trevor and Tibshirani, Robert and Friedman, Jerome H},
  edition={2},
  year={2009},
  publisher={Springer}
}

@inproceedings{duan2024sar,
  title={Shifting attention to relevance: Towards the predictive uncertainty quantification of free-form large language models},
  author={Duan, Jinhao and Cheng, Hao and Wang, Shiqi and Zavalny, Alex and Wang, Chenan and Xu, Renjing and Kailkhura, Bhavya and Xu, Kaidi},
  booktitle={ACL},
  pages={5050--5063},
  year={2024}
}

@article{nikitin2024kernel,
  title={Kernel language entropy: Fine-grained uncertainty quantification for {LLM}s from semantic similarities},
  author={Nikitin, Alexander and Kossen, Jannik and Gal, Yarin and Marttinen, Pekka},
  journal={NeurIPS},
  volume={37},
  pages={8901--8929},
  year={2024}
}

@article{duchi2019variance,
  title={Variance-based regularization with convex objectives},
  author={Duchi, John and Namkoong, Hongseok},
  journal={Journal of Machine Learning Research},
  volume={20},
  number={68},
  pages={1--55},
  year={2019}
}

@article{qiu2024semanticdensity,
  title={Semantic density: Uncertainty quantification for large language models through confidence measurement in semantic space},
  author={Qiu, Xin and Miikkulainen, Risto},
  journal={NeurIPS},
  volume={37},
  pages={134507--134533},
  year={2024}
}

@article{audenaert2007continuity,
  title={A sharp continuity estimate for the von {Neumann} entropy},
  author={Audenaert, Koenraad M. R.},
  journal={Journal of Physics A: Mathematical and Theoretical},
  volume={40},
  number={28},
  pages={8127--8136},
  year={2007}
}

@InProceedings{pmlr-v286-li25b,
  title = 	 {Enhancing Uncertainty Quantification in Large Language Models through Semantic Graph Density},
  author =       {Li, Zhaoye and Shen, Siyuan and Yang, Wenjing and Jin, Ruochun and Chen, Huan and Cao, Ligong and Ren, Jing},
  booktitle = 	 {Proceedings of the Forty-first Conference on Uncertainty in Artificial Intelligence},
  pages = 	 {2537--2551},
  year = 	 {2025},
  editor = 	 {Chiappa, Silvia and Magliacane, Sara},
  volume = 	 {286},
  series = 	 {Proceedings of Machine Learning Research},
  month = 	 {21--25 Jul},
  publisher =    {PMLR},
  url = 	 {https://proceedings.mlr.press/v286/li25b.html}
}

@article{lin2024blackbox,
  title={Generating with Confidence: Uncertainty Quantification for Black-box Large Language Models},
  author={Zhen Lin and Shubhendu Trivedi and Jimeng Sun},
  journal={TMLR},
  year={2024}
}

@article{duan2025uprop,
  title={{UProp}: Investigating the uncertainty propagation of {LLM}s in multi-step agentic decision-making},
  author={Duan, Jinhao and Diffenderfer, James and Madireddy, Sandeep and Chen, Tianlong and Kailkhura, Bhavya and Xu, Kaidi},
  journal={arXiv preprint arXiv:2506.17419},
  year={2025}
}

@inproceedings{wang2023selfconsistency,
  title={Self-Consistency Improves Chain of Thought Reasoning in Language Models},
  author={Xuezhi Wang and Jason Wei and Dale Schuurmans and Quoc V Le and Ed H. Chi and Sharan Narang and Aakanksha Chowdhery and Denny Zhou},
  booktitle={International Conference on Learning Representations},
  year={2023}
}

@inproceedings{aggarwal2023adaptive,
    title = "Let{'}s Sample Step by Step: Adaptive-Consistency for Efficient Reasoning and Coding with {LLM}s",
    author = "Aggarwal, Pranjal  and
      Madaan, Aman  and
      Yang, Yiming  and
      Mausam",
    booktitle = "Proceedings of the 2023 Conference on Empirical Methods in Natural Language Processing",
    year = "2023",
    publisher = "Association for Computational Linguistics",
    url = "https://aclanthology.org/2023.emnlp-main.761/",
    doi = "10.18653/v1/2023.emnlp-main.761",
    pages = "12375--12396"
}

@inproceedings{li2024esc,
  title={Escape sky-high cost: Early-stopping self-consistency for multi-step reasoning},
  author={Li, Yiwei and Yuan, Peiwen and Feng, Shaoxiong and Pan, Boyuan and Wang, Xinglin and Sun, Bin and Wang, Heda and Li, Kan},
  booktitle={International Conference on Learning Representations},
  year={2024}
}

@inproceedings{malinin2021uncertainty,
  title={Uncertainty Estimation in Autoregressive Structured Prediction},
  author={Andrey Malinin and Mark Gales},
  booktitle={International Conference on Learning Representations},
  year={2021}
}

@article{fomicheva2020unsupervised,
  title={Unsupervised quality estimation for neural machine translation},
  author={Fomicheva, Marina and Sun, Shuo and Yankovskaya, Lisa and Blain, Fr{\'e}d{\'e}ric and Guzm{\'a}n, Francisco and Fishel, Mark and Aletras, Nikolaos and Chaudhary, Vishrav and Specia, Lucia},
  journal={TACL},
  volume={8},
  pages={539--555},
  year={2020}
}

@article{ciosek2025bse,
  title={Hallucination Detection on a Budget: Efficient {Bayesian} Estimation of Semantic Entropy},
  author={Kamil Ciosek and Nicol{\`o} Felicioni and Sina Ghiassian},
  journal={TMLR},
  year={2025}
}

@inproceedings{nguyen2025snne,
  title={Beyond semantic entropy: Boosting {LLM} uncertainty quantification with pairwise semantic similarity},
  author={Nguyen, Dang and Payani, Ali and Mirzasoleiman, Baharan},
  booktitle={Findings of ACL},
  pages={4530--4540},
  year={2025}
}

@inproceedings{vashurin2025cocoa,
  title={{CoCoA}: A Minimum {Bayes} Risk Framework Bridging Confidence and Consistency for Uncertainty Quantification in {LLMs}},
  author={Vashurin, Roman and Goloburda, Maiya and Ilina, Albina and Rubashevskii, Aleksandr and Nakov, Preslav and Shelmanov, Artem and Panov, Maxim},
  booktitle={NeurIPS},
  volume={38},
  pages={106236--106281},
  year={2025}
}

@inproceedings{zhao2025saup,
  title={Uncertainty propagation on {LLM} agent},
  author={Zhao, Qiwei and Li, Dong and Liu, Yanchi and Cheng, Wei and Sun, Yiyou and Oishi, Mika and Osaki, Takao and Matsuda, Katsushi and Yao, Huaxiu and Zhao, Chen and others},
  booktitle={ACL},
  pages={6064--6073},
  year={2025}
}

@article{bouchard2026trajectory,
  title={Beyond Single-Turn Confidence: Trajectory-Adapted Uncertainty Quantification for {LLM} Agents},
  author={Bouchard, Dylan and Chauhan, Mohit Singh},
  journal={arXiv preprint arXiv:2608.11552},
  year={2026}
}

@inproceedings{liu2023agentbench,
  title={{AgentBench}: Evaluating {LLM}s as agents},
  author={Liu, Xiao and Yu, Hao and Zhang, Hanchen and Xu, Yifan and Lei, Xuanyu and Lai, Hanyu and Gu, Yu and Ding, Hangliang and Men, Kaiwen and Yang, Kejuan and others},
  booktitle={International Conference on Learning Representations},
  year={2024}
}

@inproceedings{mialon2024gaia,
  title={{GAIA}: a benchmark for general {AI} assistants},
  author={Mialon, Gr{\'e}goire and Fourrier, Cl{\'e}mentine and Swift, Craig  and Wolf, Thomas and LeCun, Yann and Scialom, Thomas},
  booktitle={International Conference on Learning Representations},
  year={2024}
}

@inproceedings{yang2024swe,
  title={{SWE-agent}: Agent-Computer Interfaces Enable Automated Software Engineering},
  author={Yang, John and Jimenez, Carlos E. and Wettig, Alexander and Lieret, Kilian and Yao, Shunyu and Narasimhan, Karthik and Press, Ofir},
  booktitle={NeurIPS},
  volume={37},
  pages={50528--50652},
  year={2024}
}

@inproceedings{yao2024tau,
  title={$\tau$-bench: A Benchmark for Tool-Agent-User Interaction in Real-World Domains},
  author={Yao, Shunyu and Shinn, Noah and Razavi, Pedram and Narasimhan, Karthik},
  booktitle={The Thirteenth International Conference on Learning Representations},
  year={2025},
  url={https://openreview.net/forum?id=roNSXZpUDN}
}

@inproceedings{yao2023react,
  title     = {{ReAct: Synergizing Reasoning and Acting in Language Models}},
  author    = {Yao, Shunyu and Zhao, Jeffrey and Yu, Dian and Du, Nan and Shafran, Izhak and Narasimhan, Karthik R and Cao, Yuan},
  booktitle = {International Conference on Learning Representations},
  year      = {2023},
  url       = {https://mlanthology.org/iclr/2023/yao2023iclr-react/}
}

@article{yao2022webshop,
  title={{WebShop}: Towards scalable real-world web interaction with grounded language agents},
  author={Yao, Shunyu and Chen, Howard and Yang, John and Narasimhan, Karthik},
  journal={NeurIPS},
  volume={35},
  pages={20744--20757},
  year={2022}
}

@inproceedings{oh2026uncertainty,
  title = {Uncertainty Quantification in {LLM} Agents: Foundations, Emerging Challenges, and Opportunities},
  author = {Oh, Changdae and Park, Seongheon and Kim, To Eun and Li, Jiatong and Li, Wendi and Yeh, Samuel and Du, Sean and Hassani, Hamed and Bogdan, Paul and Song, Dawn and Li, Sharon},
  booktitle = {Proceedings of the 64th Annual Meeting of the Association for Computational Linguistics (Volume 1: Long Papers)},
  pages = {16219--16250},
  year = {2026},
  month = jul,
  address = {San Diego, California, United States},
  publisher = {Association for Computational Linguistics},
  doi = {10.18653/v1/2026.acl-long.738},
  url = {https://aclanthology.org/2026.acl-long.738/}
}

@inproceedings{zhang2026confidence,
  title = {Agentic Confidence Calibration},
  author = {Zhang, Jiaxin and Xiong, Caiming and Wu, Chien-Sheng},
  booktitle = {Proceedings of the 43rd International Conference on Machine Learning},
  pages = {159488--159525},
  year = {2026},
  volume = {306},
  series = {Proceedings of Machine Learning Research},
  publisher = {PMLR},
  url = {https://proceedings.mlr.press/v306/zhang26gy.html}
}

@inproceedings{zhang-etal-2026-agentic-uncertainty,
  title = {Agentic Uncertainty Quantification},
  author = {Zhang, Jiaxin and Choubey, Prafulla Kumar and Huang, Kung-Hsiang and Xiong, Caiming and Wu, Chien-Sheng},
  booktitle = {Findings of the Association for Computational Linguistics: EMNLP 2026},
  year = {2026},
  month = oct,
  address = {Budapest, Hungary},
  publisher = {Association for Computational Linguistics},
  pages = {30179--30209},
  doi = {10.18653/2026.findings-emnlp.1416},
  url = {https://aclanthology.org/2026.findings-emnlp.1416/}
}

@inproceedings{oh2026progress,
  title={Neglected Free Lunch from Post-training: Progress Advantage for {LLM} Agents},
  author={Oh, Changdae and Li, Wendi and Park, Seongheon and Yeh, Samuel and Mallick, Tanwi and Li, Sharon},
  booktitle={NeurIPS},
  year={2026}
}

@article{ma2026rupa,
  title={From Sequence to Structure: Relational Uncertainty Propagation for {LLM} Agents},
  author={Ma, Zhengzhao and Cao, Boxi and Lu, Yaojie and Lin, Hongyu and Han, Xianpei and Sun, Le},
  journal={arXiv preprint arXiv:2608.16002}, year={2026},
  url={https://arxiv.org/abs/2608.16002}
}
\bibliographystyle{icml2027}
\clearpage

\appendix
\onecolumn
\begingroup\section*{Appendix Contents}
\setlength{\parindent}{0pt}\setlength{\parskip}{0pt}\small
\smallskip
\noindent\begingroup\leftskip=0pt\relax\hangindent=2.8em\hangafter=1 \hyperref[app:turf-empirical-settings]{{\bfseries \makebox[2.7em][l]{\ref*{app:turf-empirical-settings}}Experimental Settings and Reading Guide}}\nobreak\hskip.35em\dotfill\hskip.35em\hyperref[app:turf-empirical-settings]{\pageref*{app:turf-empirical-settings}}\par\endgroup
\noindent\begingroup\leftskip=1em\relax\hangindent=2.8em\hangafter=1 \hyperref[app:turf-baseline-methods]{{\makebox[2.7em][l]{\ref*{app:turf-baseline-methods}}Baseline Methods and Their Adaptation to Agent Trajectories}}\nobreak\hskip.35em\dotfill\hskip.35em\hyperref[app:turf-baseline-methods]{\pageref*{app:turf-baseline-methods}}\par\endgroup
\noindent\begingroup\leftskip=1em\relax\hangindent=2.8em\hangafter=1 \hyperref[app:turf-settings-rollouts]{{\makebox[2.7em][l]{\ref*{app:turf-settings-rollouts}}Rollout Generation, Budgets, and Data Provenance}}\nobreak\hskip.35em\dotfill\hskip.35em\hyperref[app:turf-settings-rollouts]{\pageref*{app:turf-settings-rollouts}}\par\endgroup
\smallskip
\noindent\begingroup\leftskip=0pt\relax\hangindent=2.8em\hangafter=1 \hyperref[app:turf-implementation]{{\bfseries \makebox[2.7em][l]{\ref*{app:turf-implementation}}Implementation Details}}\nobreak\hskip.35em\dotfill\hskip.35em\hyperref[app:turf-implementation]{\pageref*{app:turf-implementation}}\par\endgroup
\noindent\begingroup\leftskip=1em\relax\hangindent=2.8em\hangafter=1 \hyperref[app:turf-outcomes]{{\makebox[2.7em][l]{\ref*{app:turf-outcomes}}Outcome Construction}}\nobreak\hskip.35em\dotfill\hskip.35em\hyperref[app:turf-outcomes]{\pageref*{app:turf-outcomes}}\par\endgroup
\noindent\begingroup\leftskip=1em\relax\hangindent=2.8em\hangafter=1 \hyperref[app:turf-count]{{\makebox[2.7em][l]{\ref*{app:turf-count}}Count Posterior and Likelihood Stabilization}}\nobreak\hskip.35em\dotfill\hskip.35em\hyperref[app:turf-count]{\pageref*{app:turf-count}}\par\endgroup
\noindent\begingroup\leftskip=1em\relax\hangindent=2.8em\hangafter=1 \hyperref[app:turf-semantic]{{\makebox[2.7em][l]{\ref*{app:turf-semantic}}Semantic Inputs and Numerical Kernel Construction}}\nobreak\hskip.35em\dotfill\hskip.35em\hyperref[app:turf-semantic]{\pageref*{app:turf-semantic}}\par\endgroup
\noindent\begingroup\leftskip=1em\relax\hangindent=2.8em\hangafter=1 \hyperref[app:turf-ranks]{{\makebox[2.7em][l]{\ref*{app:turf-ranks}}Rank References and Missing Semantic Coverage}}\nobreak\hskip.35em\dotfill\hskip.35em\hyperref[app:turf-ranks]{\pageref*{app:turf-ranks}}\par\endgroup
\noindent\begingroup\leftskip=1em\relax\hangindent=2.8em\hangafter=1 \hyperref[app:turf-stopping]{{\makebox[2.7em][l]{\ref*{app:turf-stopping}}Bayesian Stopping and Execution Contract}}\nobreak\hskip.35em\dotfill\hskip.35em\hyperref[app:turf-stopping]{\pageref*{app:turf-stopping}}\par\endgroup
\noindent\begingroup\leftskip=1em\relax\hangindent=2.8em\hangafter=1 \hyperref[app:turf-evaluation]{{\makebox[2.7em][l]{\ref*{app:turf-evaluation}}Evaluation Target and Aggregation}}\nobreak\hskip.35em\dotfill\hskip.35em\hyperref[app:turf-evaluation]{\pageref*{app:turf-evaluation}}\par\endgroup
\smallskip
\noindent\begingroup\leftskip=0pt\relax\hangindent=2.8em\hangafter=1 \hyperref[app:turf-four-component-proofs]{{\bfseries \makebox[2.7em][l]{\ref*{app:turf-four-component-proofs}}Supporting Theory: Statements, Proofs, and Scope}}\nobreak\hskip.35em\dotfill\hskip.35em\hyperref[app:turf-four-component-proofs]{\pageref*{app:turf-four-component-proofs}}\par\endgroup
\noindent\begingroup\leftskip=1em\relax\hangindent=2.8em\hangafter=1 \hyperref[app:turf-count-robust-proof]{{\makebox[2.7em][l]{\ref*{app:turf-count-robust-proof}}Count Risk: Reweighting Robustness and Numerical Effects}}\nobreak\hskip.35em\dotfill\hskip.35em\hyperref[app:turf-count-robust-proof]{\pageref*{app:turf-count-robust-proof}}\par\endgroup
\noindent\begingroup\leftskip=1em\relax\hangindent=2.8em\hangafter=1 \hyperref[app:turf-spectral-proof]{{\makebox[2.7em][l]{\ref*{app:turf-spectral-proof}}Spectral Semantic Risk}}\nobreak\hskip.35em\dotfill\hskip.35em\hyperref[app:turf-spectral-proof]{\pageref*{app:turf-spectral-proof}}\par\endgroup
\noindent\begingroup\leftskip=1em\relax\hangindent=2.8em\hangafter=1 \hyperref[app:turf-rank-proof]{{\makebox[2.7em][l]{\ref*{app:turf-rank-proof}}Rank Fusion and Its Reference Cohort}}\nobreak\hskip.35em\dotfill\hskip.35em\hyperref[app:turf-rank-proof]{\pageref*{app:turf-rank-proof}}\par\endgroup
\noindent\begingroup\leftskip=1em\relax\hangindent=2.8em\hangafter=1 \hyperref[app:turf-fusion-working-model]{{\makebox[2.7em][l]{\ref*{app:turf-fusion-working-model}}Stouffer Fusion: a Conditional Gaussian Rationale}}\nobreak\hskip.35em\dotfill\hskip.35em\hyperref[app:turf-fusion-working-model]{\pageref*{app:turf-fusion-working-model}}\par\endgroup
\noindent\begingroup\leftskip=1em\relax\hangindent=2.8em\hangafter=1 \hyperref[app:turf-four-component-stopping-proof]{{\makebox[2.7em][l]{\ref*{app:turf-four-component-stopping-proof}}Bayesian Two-View Stopping}}\nobreak\hskip.35em\dotfill\hskip.35em\hyperref[app:turf-four-component-stopping-proof]{\pageref*{app:turf-four-component-stopping-proof}}\par\endgroup
\noindent\begingroup\leftskip=1em\relax\hangindent=2.8em\hangafter=1 \hyperref[app:turf-ranking-certificate]{{\makebox[2.7em][l]{\ref*{app:turf-ranking-certificate}}Connecting Score Perturbations to Ranking Changes}}\nobreak\hskip.35em\dotfill\hskip.35em\hyperref[app:turf-ranking-certificate]{\pageref*{app:turf-ranking-certificate}}\par\endgroup
\smallskip
\noindent\begingroup\leftskip=0pt\relax\hangindent=2.8em\hangafter=1 \hyperref[app:turf-matched-comparisons]{{\bfseries \makebox[2.7em][l]{\ref*{app:turf-matched-comparisons}}\sharedrev{Matched Records and the Broader-Coverage Check}}}\nobreak\hskip.35em\dotfill\hskip.35em\hyperref[app:turf-matched-comparisons]{\pageref*{app:turf-matched-comparisons}}\par\endgroup
\smallskip
\noindent\begingroup\leftskip=0pt\relax\hangindent=2.8em\hangafter=1 \hyperref[app:webshop-severity]{{\bfseries \makebox[2.7em][l]{\ref*{app:webshop-severity}}The Optional WebShop Severity Term}}\nobreak\hskip.35em\dotfill\hskip.35em\hyperref[app:webshop-severity]{\pageref*{app:webshop-severity}}\par\endgroup
\smallskip
\noindent\begingroup\leftskip=0pt\relax\hangindent=2.8em\hangafter=1 \hyperref[app:turf-additional-comparisons]{{\bfseries \makebox[2.7em][l]{\ref*{app:turf-additional-comparisons}}Each Method on Its Own Supported Records}}\nobreak\hskip.35em\dotfill\hskip.35em\hyperref[app:turf-additional-comparisons]{\pageref*{app:turf-additional-comparisons}}\par\endgroup
\smallskip
\noindent\begingroup\leftskip=0pt\relax\hangindent=2.8em\hangafter=1 \hyperref[app:turf-ablation]{{\bfseries \makebox[2.7em][l]{\ref*{app:turf-ablation}}Components, Stopping, and Additional Controls}}\nobreak\hskip.35em\dotfill\hskip.35em\hyperref[app:turf-ablation]{\pageref*{app:turf-ablation}}\par\endgroup
\noindent\begingroup\leftskip=1em\relax\hangindent=2.8em\hangafter=1 \hyperref[app:repaired-components]{{\makebox[2.7em][l]{\ref*{app:repaired-components}}\sharedrev{Broader 6,991-record cohort: sampling, components, and sensitivity}}}\nobreak\hskip.35em\dotfill\hskip.35em\hyperref[app:repaired-components]{\pageref*{app:repaired-components}}\par\endgroup
\noindent\begingroup\leftskip=1em\relax\hangindent=2.8em\hangafter=1 \hyperref[app:turf-matched-controls]{{\makebox[2.7em][l]{\ref*{app:turf-matched-controls}}\sharedrev{Fixed-Request WebShop: Separating Scoring from Stopping}}}\nobreak\hskip.35em\dotfill\hskip.35em\hyperref[app:turf-matched-controls]{\pageref*{app:turf-matched-controls}}\par\endgroup
\noindent\begingroup\leftskip=1em\relax\hangindent=2.8em\hangafter=1 \hyperref[app:four-dataset-components]{{\makebox[2.7em][l]{\ref*{app:four-dataset-components}}\sharedrev{Fixed-Request WebShop: Where Semantic Scoring and Stopping Help}}}\nobreak\hskip.35em\dotfill\hskip.35em\hyperref[app:four-dataset-components]{\pageref*{app:four-dataset-components}}\par\endgroup
\noindent\begingroup\leftskip=1em\relax\hangindent=2.8em\hangafter=1 \hyperref[app:four-votes]{{\makebox[2.7em][l]{\ref*{app:four-votes}}\sharedrev{Fixed-Request WebShop: Voting and Outcome-Based Controls}}}\nobreak\hskip.35em\dotfill\hskip.35em\hyperref[app:four-votes]{\pageref*{app:four-votes}}\par\endgroup
\noindent\begingroup\leftskip=1em\relax\hangindent=2.8em\hangafter=1 \hyperref[app:restored-components]{{\makebox[2.7em][l]{\ref*{app:restored-components}}\sharedrev{Fixed-Request WebShop: Scoring Ablations and Fusion Rules}}}\nobreak\hskip.35em\dotfill\hskip.35em\hyperref[app:restored-components]{\pageref*{app:restored-components}}\par\endgroup
\noindent\begingroup\leftskip=1em\relax\hangindent=2.8em\hangafter=1 \hyperref[app:res-allocation]{{\makebox[2.7em][l]{\ref*{app:res-allocation}}\sharedrev{Fixed-Request WebShop: Allocation, Recorded Work, and Stopping Behavior}}}\nobreak\hskip.35em\dotfill\hskip.35em\hyperref[app:res-allocation]{\pageref*{app:res-allocation}}\par\endgroup
\smallskip
\noindent\begingroup\leftskip=0pt\relax\hangindent=2.8em\hangafter=1 \hyperref[app:turf-sensitivity]{{\bfseries \makebox[2.7em][l]{\ref*{app:turf-sensitivity}}Sensitivity to Hyperparameters and the Reference Cohort}}\nobreak\hskip.35em\dotfill\hskip.35em\hyperref[app:turf-sensitivity]{\pageref*{app:turf-sensitivity}}\par\endgroup
\noindent\begingroup\leftskip=1em\relax\hangindent=2.8em\hangafter=1 \hyperref[app:turf-reference-sensitivity]{{\makebox[2.7em][l]{\ref*{app:turf-reference-sensitivity}}Disjoint Reference Cohorts from the Same Environment}}\nobreak\hskip.35em\dotfill\hskip.35em\hyperref[app:turf-reference-sensitivity]{\pageref*{app:turf-reference-sensitivity}}\par\endgroup
\noindent\begingroup\leftskip=1em\relax\hangindent=2.8em\hangafter=1 \hyperref[app:turf-webshop-sensitivity]{{\makebox[2.7em][l]{\ref*{app:turf-webshop-sensitivity}}Stopping Parameters, Outcome Representation, and Scoring Hyperparameters}}\nobreak\hskip.35em\dotfill\hskip.35em\hyperref[app:turf-webshop-sensitivity]{\pageref*{app:turf-webshop-sensitivity}}\par\endgroup
\noindent\begingroup\leftskip=1em\relax\hangindent=2.8em\hangafter=1 \hyperref[app:restored-stop-grid]{{\makebox[2.7em][l]{\ref*{app:restored-stop-grid}}Stopping-Rule Sensitivity at $B=16$}}\nobreak\hskip.35em\dotfill\hskip.35em\hyperref[app:restored-stop-grid]{\pageref*{app:restored-stop-grid}}\par\endgroup
\noindent\begingroup\leftskip=1em\relax\hangindent=2.8em\hangafter=1 \hyperref[app:restored-ref-grid]{{\makebox[2.7em][l]{\ref*{app:restored-ref-grid}}Rotating and Fixed-Query Reference-Bank Checks}}\nobreak\hskip.35em\dotfill\hskip.35em\hyperref[app:restored-ref-grid]{\pageref*{app:restored-ref-grid}}\par\endgroup
\smallskip
\noindent\begingroup\leftskip=0pt\relax\hangindent=2.8em\hangafter=1 \hyperref[app:four-secondary]{{\bfseries \makebox[2.7em][l]{\ref*{app:four-secondary}}Final and StepAgg Baseline Adaptations on the Candidate-Enriched Pool}}\nobreak\hskip.35em\dotfill\hskip.35em\hyperref[app:four-secondary]{\pageref*{app:four-secondary}}\par\endgroup
\noindent\begingroup\leftskip=1em\relax\hangindent=2.8em\hangafter=1 \hyperref[app:restore-secondary]{{\makebox[2.7em][l]{\ref*{app:restore-secondary}}Budget Averages, Selection of Eligible Records, and per-Setting Curves}}\nobreak\hskip.35em\dotfill\hskip.35em\hyperref[app:restore-secondary]{\pageref*{app:restore-secondary}}\par\endgroup
\smallskip
\noindent\begingroup\leftskip=0pt\relax\hangindent=2.8em\hangafter=1 \hyperref[app:four-historical-live]{{\bfseries \makebox[2.7em][l]{\ref*{app:four-historical-live}}Live Runs: Measured Costs and Failure Ranking}}\nobreak\hskip.35em\dotfill\hskip.35em\hyperref[app:four-historical-live]{\pageref*{app:four-historical-live}}\par\endgroup
\smallskip
\noindent\begingroup\leftskip=0pt\relax\hangindent=2.8em\hangafter=1 \hyperref[app:four-recent]{{\bfseries \makebox[2.7em][l]{\ref*{app:four-recent}}Comparisons with Recent Agent-UQ Methods}}\nobreak\hskip.35em\dotfill\hskip.35em\hyperref[app:four-recent]{\pageref*{app:four-recent}}\par\endgroup
\smallskip
\noindent\begingroup\leftskip=0pt\relax\hangindent=2.8em\hangafter=1 \hyperref[app:same-bucket-entropy]{{\bfseries \makebox[2.7em][l]{\ref*{app:same-bucket-entropy}}Count Risk Against Empirical Entropy on the Same Buckets}}\nobreak\hskip.35em\dotfill\hskip.35em\hyperref[app:same-bucket-entropy]{\pageref*{app:same-bucket-entropy}}\par\endgroup
\smallskip
\noindent\begingroup\leftskip=0pt\relax\hangindent=2.8em\hangafter=1 \hyperref[app:webshop-sgd-same-input]{{\bfseries \makebox[2.7em][l]{\ref*{app:webshop-sgd-same-input}}\sharedrev{Matching WebShop Scoring Text for SGD and SNNE}}}\nobreak\hskip.35em\dotfill\hskip.35em\hyperref[app:webshop-sgd-same-input]{\pageref*{app:webshop-sgd-same-input}}\par\endgroup
\smallskip
\noindent\begingroup\leftskip=0pt\relax\hangindent=2.8em\hangafter=1 \hyperref[app:shared-results]{{\bfseries \makebox[2.7em][l]{\ref*{app:shared-results}}\sharedrev{Paired Baseline Comparisons on the Shared Records}}}\nobreak\hskip.35em\dotfill\hskip.35em\hyperref[app:shared-results]{\pageref*{app:shared-results}}\par\endgroup
\noindent\begingroup\leftskip=1em\relax\hangindent=2.8em\hangafter=1 \hyperref[app:broad-original]{{\makebox[2.7em][l]{\ref*{app:broad-original}}\sharedrev{Broader-coverage comparison on 6,991 records}}}\nobreak\hskip.35em\dotfill\hskip.35em\hyperref[app:broad-original]{\pageref*{app:broad-original}}\par\endgroup
\noindent\begingroup\leftskip=1em\relax\hangindent=2.8em\hangafter=1 \hyperref[app:broad-diagnostics]{{\makebox[2.7em][l]{\ref*{app:broad-diagnostics}}\sharedrev{Broader-coverage stopping and scoring on 6,991 records}}}\nobreak\hskip.35em\dotfill\hskip.35em\hyperref[app:broad-diagnostics]{\pageref*{app:broad-diagnostics}}\par\endgroup
\smallskip
\noindent\begingroup\leftskip=0pt\relax\hangindent=2.8em\hangafter=1 \hyperref[app:shared-execution-buckets]{{\bfseries\makebox[2.7em][l]{\ref*{app:shared-execution-buckets}}\sharedrev{Execution-Derived Buckets on the Shared Records}}}\nobreak\hskip.35em\dotfill\hskip.35em\hyperref[app:shared-execution-buckets]{\pageref*{app:shared-execution-buckets}}\par\endgroup
\smallskip
\noindent\begingroup\leftskip=0pt\relax\hangindent=2.8em\hangafter=1 \hyperref[app:shared-rank-raw]{{\bfseries\makebox[2.7em][l]{\ref*{app:shared-rank-raw}}\sharedrev{TURF-Rank and TURF-Raw on the Shared Records}}}\nobreak\hskip.35em\dotfill\hskip.35em\hyperref[app:shared-rank-raw]{\pageref*{app:shared-rank-raw}}\par\endgroup
\smallskip
\noindent\begingroup\leftskip=0pt\relax\hangindent=2.8em\hangafter=1 \hyperref[app:shared-voting-controls]{\sharedrev{\bfseries\makebox[2.7em][l]{\ref*{app:shared-voting-controls}}Outcome Entropy and Final-Answer Voting on the Shared Records}}\nobreak\hskip.35em\dotfill\hskip.35em\hyperref[app:shared-voting-controls]{\sharedrev{\pageref*{app:shared-voting-controls}}}\par\endgroup
\smallskip
\noindent\begingroup\leftskip=0pt\relax\hangindent=2.8em\hangafter=1 \hyperref[app:db-majority-sensitivity]{\sharedrev{\bfseries\makebox[2.7em][l]{\ref*{app:db-majority-sensitivity}}DBBench Sensitivity to Majority Correctness}}\nobreak\hskip.35em\dotfill\hskip.35em\hyperref[app:db-majority-sensitivity]{\sharedrev{\pageref*{app:db-majority-sensitivity}}}\par\endgroup
\endgroup
\clearpage

\section{Experimental Settings and Reading Guide}\label{app:turf-empirical-settings}
This appendix describes the data, labels, baselines, and rollout generation. Appendix~\ref{app:turf-implementation} specifies the implementation of TURF, and Appendix~\ref{app:turf-four-component-proofs} gives formal statements and proofs. The remaining appendices report results: \sharedrev{matched records and a broader-coverage check} (\ref{app:turf-matched-comparisons}), the optional WebShop severity term (\ref{app:webshop-severity}), each baseline on its own supported records (\ref{app:turf-additional-comparisons}), ablations of the scoring components and the sampling policy (\ref{app:turf-ablation}), sensitivity to hyperparameters and to the reference cohort (\ref{app:turf-sensitivity}), Final and StepAgg baseline adaptations (\ref{app:four-secondary}), live runs (\ref{app:four-historical-live}), recent agent-UQ methods (\ref{app:four-recent}), the count risk against empirical entropy (\ref{app:same-bucket-entropy}), \sharedrev{matched WebShop scoring text for SGD and SNNE} (\ref{app:webshop-sgd-same-input}), \sharedrev{paired baseline comparisons
(\ref{app:shared-results}), execution-derived buckets
(\ref{app:shared-execution-buckets}), Rank versus Raw
(\ref{app:shared-rank-raw}), outcome entropy and
final-answer voting (\ref{app:shared-voting-controls}),
and DBBench sensitivity to majority correctness
(\ref{app:db-majority-sensitivity}).}

\paragraph{Terminology.}
A \emph{rollout} (or trajectory) is one complete execution of a task. The \emph{budget} (or cap) $B$ is the largest number of rollouts used per task, and a \emph{prefix} is the first $n$ rollouts of a record. A \emph{setting} (or cell) is one environment--backbone--seed combination, and a \emph{record} is one task in one setting. \emph{Matched records} are those on which every compared method has a valid score. A score or decision is \emph{prefix-local} when it uses only the rollouts inspected so far. \emph{Replay} means offline evaluation on recorded rollouts.

\paragraph{Which data each analysis uses.}
\sharedrev{Table~\ref{tab:turf-data-sources} distinguishes the primary benchmark, the separate candidate-enriched comparison, and the live runs. Unless otherwise noted, WebShop benchmark results use the fixed-request archive. The candidate-enriched study and live runs retain their own rollouts and targets.}

\begin{table}[h!]\TURFTableFont{tab:turf-data-sources}
\centering
\setlength{\tabcolsep}{4pt}
\caption{\sharedrev{\textbf{Data used by each analysis.} The fixed-request WebShop
benchmark uses no explicit severity term by default; designated sensitivity
analyses vary it. The candidate-enriched comparison and live runs use separate
rollouts.}}
\label{tab:turf-data-sources}
\begin{tabular}{@{}>{\raggedright\arraybackslash}p{0.2\linewidth}
                   >{\raggedright\arraybackslash}p{0.47\linewidth}
                   >{\raggedright\arraybackslash}p{0.27\linewidth}@{}}
\toprule
Collection & Description & Used in \\
\midrule
Primary records &
7,047 records in four environments. WebShop comes from the rebuilt
\emph{fixed-request} pool, in which all 16 rollouts of a task share one
shopper request and price ceiling. The default score omits the explicit
WebShop severity term. &
\sharedrev{Section~\ref{sec:experiments} (primary results);
Appendices~\ref{app:turf-matched-comparisons}--\ref{app:turf-sensitivity},
\ref{app:four-recent}--\ref{app:db-majority-sensitivity}
(coverage varies by comparison)} \\
\addlinespace[3pt]
Candidate-enriched pool &
Rollouts that store four candidate responses per decision, collected
separately for DBBench, AgentBench-OS, and WebShop; 6,828 matched records
up to $B=12$. &
Appendix~\ref{app:four-secondary} \\
\addlinespace[3pt]
Live runs &
Paired live executions of Fixed and Adaptive on DBBench and WebShop
(Qwen and Gemma, seed 101). &
Appendix~\ref{app:four-historical-live} \\
\bottomrule
\end{tabular}
\end{table}

\paragraph{Scope.}
The study concerns environments in which an agent can query the web or interact with a database, a shell, or a shopping system. We exclude question-answering harnesses that only retrieve facts from supplied material. Within the included environments we keep every rollout, whatever its length and whether or not its tool calls succeeded.

\paragraph{Records and sampling units.}
The 783 task IDs recur in nine backbone--seed combinations, giving 7,047 records and 112,752 rollouts. Records of the same task are not independent, which is why our intervals resample task IDs. \sharedrev{The broader ten-baseline check retains 6,991 records: 1,800 from WebShop and 5,191 from the other three environments (Table~\ref{tab:primary_coverage}). The main comparison retains those same 5,191 and 1,663 WebShop records with usable four-candidate scores through $B=12$. Of the 137 additional exclusions, 133 are GPT-OSS and four are Qwen records. Each had four raw candidate entries, but at least one alternative had empty response text; none was removed for its label.}

\begin{table}[h!]\TURFTableFont{tab:turf-settings-population}
\centering
\setlength{\tabcolsep}{4pt}
\caption{\textbf{Primary evaluation population.} Task counts are per backbone--seed combination. Failure prevalence is the mean over the nine combinations of each dataset, with the minimum and maximum in brackets (a range, not a confidence interval).}
\label{tab:turf-settings-population}
\begin{tabular}{lrll}
\toprule
Dataset & Tasks & Evaluated scope & Failure prevalence (\%) \\
\midrule
AgentBench-DB & 300 & Frozen DBBench task set & 46.85 [36.33, 64.00] \\
WebShop & 200 & Fixed-request pool & 83.44 [80.50, 87.00] \\
AgentBench-OS & 144 & Frozen OS task set & 62.42 [49.31, 70.83] \\
GAIA & 139 & Validation, Levels 1 and 2 & 76.10 [61.87, 86.33] \\
\bottomrule
\end{tabular}
\end{table}

The GAIA subset consists of validation Levels~1 and~2; we exclude Level~3 and the tasks of a separate suitability pilot. Each record's label is computed once and held fixed across budgets (Appendix~\ref{app:turf-evaluation}). \dbrevision{Both live studies apply their dataset's full-16 rule to the saved Fixed pool.}

\subsection{Baseline Methods and Their Adaptation to Agent Trajectories}
\label{app:turf-baseline-methods}

We compare TURF-Fixed and TURF-Adaptive with 15 baselines that cover likelihood, output agreement, semantic structure, and uncertainty propagation within a trajectory. None fits a correctness or reward predictor on the evaluation tasks. We call a method \emph{training-free} in this sense; it may still use a pretrained semantic encoder whose weights stay frozen. Every score is oriented so that larger values indicate greater uncertainty, and we evaluate how well it ranks task failures. We first describe the signal behind each family and then state which implementation we ran.

\paragraph{Likelihood and relevance-based methods.}
\textbf{Perplexity (PPL)} summarizes token-level predictive surprise,
while \textbf{predictive entropy (PE)} uses sampled sequence
surprisals to estimate uncertainty in the predictive distribution
\citep{malinin2021uncertainty}.
These baselines measure how well the agent's own generation probabilities rank failures.
\textbf{SentSAR} is the sentence-level relevance variant of SAR
\citep{duan2024sar}; it combines response likelihoods with relevance
between sampled responses. This likelihood--similarity hybrid is less sensitive to surface variation that preserves meaning.

\paragraph{Output agreement and semantic structure.}
\textbf{Lexical similarity (LS)} measures variation among sampled
outputs using lexical agreement \citep{fomicheva2020unsupervised}.
\textbf{Semantic entropy (SE)} aggregates probability mass within
groups of equivalent responses before measuring uncertainty
\citep{kuhn2023semantic,farquhar2024semantic}.
Several baselines instead retain graded pairwise relationships:
\textbf{semantic nearest-neighbor entropy (SNNE)} summarizes
similarity-based response neighborhoods \citep{nguyen2025snne};
\textbf{kernel language entropy (KLE)} measures spectral dispersion
through the von Neumann entropy of a semantic kernel
\citep{nikitin2024kernel}; and \textbf{Degree} and \textbf{EigV}
use degree-based and eigenvalue-based summaries of a response-similarity
graph, respectively \citep{lin2024blackbox}.
\textbf{Semantic density (SD)} measures probability-weighted support
around a response in semantic space \citep{qiu2024semanticdensity}.
\textbf{Semantic graph density (SGD)} combines fine-grained semantic
relationships with response probabilities when weighting graph edges
\citep{pmlr-v286-li25b}.
Finally, \textbf{CoCoA-MaxProb} and \textbf{CoCoA-PPL} combine semantic
consistency with confidence derived from maximum probability and
perplexity, respectively \citep{vashurin2025cocoa}.
Together, these output-agreement and semantic baselines test alternatives to discrete outcome dispersion, including hard grouping, local density, graph structure,
and confidence--consistency combinations.

\paragraph{Trajectory-oriented methods.}
\textbf{SAUP} aggregates step uncertainty using situation-aware
weights, allowing the execution context to affect the contribution
of an uncertain step \citep{zhao2025saup}.
We use its distance-based implementation rather than the learned hidden-Markov-model surrogate.
\textbf{UProp} distinguishes uncertainty intrinsic to a decision
from uncertainty propagated from earlier decisions
\citep{duan2025uprop}.
Both are process-oriented counterparts to TURF's outcome-level and response-level signals. We aggregate their trajectory-level scores over the inspected prefix.

\paragraph{Which version appears in each comparison?}
A response-level estimator can be applied to an agent in more than one way, so each comparison must say which. \emph{Final} scores the set of terminal responses of the sampled rollouts, using terminal likelihoods where the method requires them. \emph{StepAgg} computes the score at each eligible decision step, averages within a rollout, and then averages across rollouts, following each method's own eligibility and missing-value rules; it never compares step positions across rollouts. SAUP and UProp keep their own within-trajectory aggregation. Table~\ref{tab:turf-baseline-implementations} lists the version used in the main comparison and separates the ten baselines available at every budget from the five that depend on candidates. Plot legends omit the Final/StepAgg suffix.

\begin{table}[t]\TURFTableFont{tab:turf-baseline-implementations}
\centering
\setlength{\tabcolsep}{5pt}
\caption{\textbf{Baseline versions in the main comparison.}
All 15 baselines use the same matched records through $B=12$; ten are
also reported at $B=16$. On fixed-request WebShop, LS, SE, SD, Degree,
and UProp use the executed response and three alternatives sampled in the
same decision context. With one candidate per decision, WebShop SentSAR
reduces to its likelihood term and ties with PE.}
\label{tab:turf-baseline-implementations}
\begin{tabular}{@{}p{0.25\linewidth}p{0.69\linewidth}@{}}
\toprule
Availability and version & Baselines\\
\midrule
Every budget: Final & SNNE, KLE, EigV, SGD, CoCoA-MaxProb, CoCoA-PPL\\
Every budget: other & \emph{StepAgg}: PPL, PE, SentSAR; \emph{trajectory}: SAUP\\
Candidate-dependent & \emph{StepAgg}: LS, SE, SD, Degree; \emph{trajectory}: UProp\\
\bottomrule
\end{tabular}
\end{table}

\paragraph{Implementation fidelity and frozen similarity models.}
Some implementations differ from the configurations in the original papers.
The local implementations of LS, SE, SD, SentSAR, and Degree measure decision similarity by fuzzy string matching and do not share TURF's NLI model.
SNNE uses the authors' \texttt{only\_denom} variant with ROUGE-L F1,
self-similarity included, and temperature one.
The NLI-based Final implementations reuse cached outputs of the frozen NLI model.
SGD is our own reimplementation; it uses the same
DeBERTa-v2-xlarge-MNLI model as TURF because the
DeBERTa-large checkpoint specified for it was unavailable offline.
SAUP uses its own frozen encoder,
\texttt{deepset/roberta-base-squad2}, with attention-mask mean
pooling and maximum length 512, and we recompute its prefix scores from
the trajectory text.
Our SAUP variant follows the generic-distance weighting of the pinned Agent-Tracer code,
with unit coefficients and an additive-one
term; it may differ from other SAUP surrogates.
The evaluation artifacts record the likelihood spans, fallback rules, and score orientations used in each run.

\paragraph{Comparison populations.}
The main comparison uses the same matched records at every budget. The per-method results in Appendix~\ref{app:turf-additional-comparisons} instead keep each method's own supported records and labels, and plot the nominal budget where realized rollout counts are unavailable. The Final/StepAgg comparison has 6,828 matched records with its own rollouts and labels (Appendix~\ref{app:four-secondary}); every score there is computed from that pool's rollouts. Each additional method in Appendix~\ref{app:four-recent} is paired with TURF on that method's supported records.

\subsection{Rollout Generation, Budgets, and Data Provenance}
\label{app:turf-settings-rollouts}

\paragraph{Agent backbones and generation settings.}
The checkpoints are
\path{Qwen/Qwen3.5-9B}, \path{google/gemma-3-12b-it}, and
\path{openai/gpt-oss-20b}, served with vLLM and sampled at temperature $1.0$ with the limits in
Table~\ref{tab:turf-settings-generation}. Each benchmark's runner keeps its own task prompts, tools, response parsers, termination rules,
and environment interface. A rollout can end before
its step limit. The table gives launcher defaults. To reproduce a record, use the decoding overrides and provenance stored with it; rollouts reused from earlier runs keep their recorded settings. The label-free
answer-normalization call for AgentBench-DB uses temperature zero.

\begin{table}[t]\TURFTableFont{tab:turf-settings-generation}
\centering
\caption{\textbf{Generation limits.} Token limits apply to each decision. The fixed-request WebShop pool uses the 2,048-token limit for every backbone; the other environments keep their recorded settings and overrides.}
\label{tab:turf-settings-generation}
\begin{tabular}{lrr}
\toprule
Dataset & Maximum decision steps & Maximum output tokens/decision \\
\midrule
AgentBench-DB & 64 & 2,048 \\
WebShop & 20 & 2,048 \\
AgentBench-OS & 8 & 2,048 \\
GAIA & 15 & 768 \\
\bottomrule
\end{tabular}
\end{table}

\paragraph{Budgets are nested prefixes.}
The budget grid is
$\mathcal B=\{2,3,4,6,8,12,16\}$. A budget counts complete
rollouts. Each smaller budget uses the first $B$ rollouts of the same ordered pool, so results at different budgets are not independent samples. Fixed uses
$n^\star=B$, and Adaptive selects $n^\star\leq B$ within the same
prefix. Task order and rollout order are preserved throughout. The three seeds
label separately generated pools; TURF fits no predictor within or across them.

\paragraph{Rollouts versus within-step candidates.}
The budget $B$ counts complete rollouts, not candidate responses at an
individual decision. On fixed-request WebShop, LS, SE, SD, Degree, and
UProp use the executed response plus three alternatives sampled in the
same context. The environment follows only the executed response.
This comparison includes 1,663 matched WebShop records through $B=12$.
On DBBench and AgentBench-OS, LS, SE, and SD use the originally recorded
candidates, whose number can vary by decision. Degree and UProp instead
use separate four-candidate rollouts, whose paths can differ from the
primary rollouts. GAIA uses prefixes through $B=12$ of its existing
candidate-bearing 16-rollout pool. We reuse candidates only when the
executed path, decision context, parser, ordering, and sampling position
match. We keep the primary and candidate-enriched pools and their
terminal and step-level NLI caches separate.

A parser can return an empty decision even though the model generated text. In GAIA, all 153,714 recorded steps have four nonempty raw responses with valid likelihoods, but at 294 GPT-OSS steps a parsed candidate is empty. We treat these as parsing failures, not as missing generations. The Final/StepAgg comparison specifies its fallback text for such cases (Appendix~\ref{app:four-secondary}); the baselines in the main comparison keep their own input rules.

\paragraph{Two DBBench limits.} Our wrapper allows up to 64 decision steps, and the DBBench environment itself allows 15 rounds of interaction. The live runs of Appendix~\ref{app:four-historical-live} have their own runtime settings, reported there.

\paragraph{Metrics and intervals.} We compute AUROC and failure-positive AUPR in each setting and then average, giving equal weight to each environment, backbone, and seed. Paired intervals for differences between methods, for Adaptive against Fixed at the same budget, and for the component ablations use 5,000 bootstrap draws of task IDs. A draw assigns each task one multiplicity, shared by all methods and all nine settings of its environment; environments are resampled independently. Scores and reference ranks are held fixed during resampling. The matched-use allocation controls and the entailment-cutoff sweep instead resample the four environments, and we call those intervals descriptive. All intervals are pointwise. \sharedrev{The appendix captions distinguish task-bootstrap intervals, descriptive environment-resampling intervals, and seed variability for the supplementary analyses.} Baselines keep their own input requirements, and in the candidate-enriched study all methods use that pool's rollouts and labels. No interval accounts for the choice of methods and settings or for variation across unseen environments.
\section{Implementation Details}
\label{app:turf-implementation}

This appendix specifies the TURF scorer and sampling policy used in every environment. Two components are environment-specific: the encoding of missing outcomes on DBBench, AgentBench-OS, and GAIA (UnknownCap2), and the hierarchical count functional on WebShop. The default score has no severity term. All logarithms are natural. Appendix~\ref{app:turf-empirical-settings} describes the experimental protocol.

\subsection{Outcome Construction}
\label{app:turf-outcomes}

The adapter reads the task specification and the generated execution. It does not read the correctness label or the benchmark reward. On DBBench the adapter is given the task's read/write type, which our data derives from the reference SQL; the adapter does not infer it. Buckets are assigned in the stored rollout order.
Table~\ref{tab:turf-outcome-adapters} summarizes the outcomes.

\begin{table}[htbp]\TURFTableFont{tab:turf-outcome-adapters}
\centering
\caption{Observable outcomes. The WebShop row gives the hierarchical mapping used in the experiments.}
\label{tab:turf-outcome-adapters}
\begin{tabular}{>{\raggedright\arraybackslash}p{0.19\linewidth}>{\raggedright\arraybackslash}p{0.73\linewidth}}
\toprule
Dataset & Label-free outcome\\
\midrule
AgentBench-DB & Cached normalized answer for read tasks; replayed database
state for writes, falling back to write SQL/status signatures.\\
AgentBench-OS & Answer normalized using the task-provided answer schema
(integer, binary-unit size, or text), with explicit invalid/no-answer outcomes.\\
GAIA & Stripped, case-folded, whitespace-collapsed final answer, or
\texttt{<no-answer>}.\\
WebShop & Purchase with request-coverage, selected-option, and price
signature; otherwise the detailed no-purchase outcome.\\
\bottomrule
\end{tabular}
\end{table}

\paragraph{DBBench preprocessing.}
For tasks that return an answer, the runner can call the backbone at temperature
zero to reformat the candidate answer into the requested answer type.
The call receives the question and the candidate answer, and never the reference.
When this normalized answer (\texttt{semantic\_answer}) is cached, it is the outcome.
Write tasks use a signature of the database state obtained by replaying the rollout's writes, when available;
otherwise the outcome records whether a write was executed, failed, or was absent.
\sharedrev{Each raw outcome $o_j$ is extracted independently, without joint canonicalization across rollouts. Its scoring bucket $b_j$ can depend on earlier censored outcomes, as described below.}
Given the enriched record, the outcome is deterministic. Starting from a raw rollout can require the normalization call, which counts toward the cost of reproducing the pipeline.

\paragraph{UnknownCap2.}
The map $b_j=T_d(o_{1:j})$ assigns missing and censored outcomes to buckets for count scoring, \sharedrev{so that repeated missing answers do not all count as agreement on one result.} It uses only rollouts $1,\ldots,j$.
Strings are case-folded and whitespace-collapsed before the check. An outcome is \emph{censored} if it is \texttt{<no-answer>} or begins
with \texttt{no-answer:} or \texttt{no-purchase:}.
Its reason key is the family and the first colon-delimited reason;
\texttt{<no-answer>} has reason \texttt{no-answer:generic}.

Let $u_j$ be the number of earlier censored events with reason
\texttt{no-answer:unknown}.
Such an event receives a bucket indexed by $u_j\bmod2$.
Every other censored event receives its own bucket, formed from its rollout index
and normalized outcome, and noncensored outcomes keep their bucket.
Generic missing answers therefore receive rollout-specific buckets.
We use this encoding for count scoring on DBBench, AgentBench-OS, and GAIA. A bucket never changes once assigned.
The stopping rule compares the outcomes $o_j$ before this encoding, \sharedrev{so repeated no-answer events can match the anchor even when their count buckets differ.}

Why two buckets? A single bucket would treat every repeated unknown event as agreement, and a fresh bucket per event
would make the apparent number of outcomes grow with every occurrence.
Two is the smallest cap that separates repetitions
while bounding the number of buckets used by this event
type. Observed answers and other censored events add further buckets.
The dispersion among unknown events is produced by the
encoding; it is not evidence of two distinct underlying answers, and we do not claim that two is optimal.

\paragraph{WebShop outcome mapping.}
The base adapter follows the executed shopping actions to identify the purchased
product and selected options or, when nothing was bought, the most informative no-purchase state.
For bucketing we replace product identity by a
\emph{request-constraint signature}. Using a fixed tokenizer
and stopword list, we match request tokens against the
observed product title and selected options. Coverage is the number of distinct matched request
tokens divided by $\max(1,\lvert\text{request tokens}\rvert)$,
discretized into zero, low $(0,0.25)$, mid $[0.25,0.5)$,
and high $[0.5,1]$.
The signature also records whether the selected-option tokens overlap the
request and whether the observed price satisfies an upper limit extracted from the request.
If the limit cannot be extracted or the price is missing, the price check is
\emph{unknown}, not \emph{pass}. No-purchase details are kept.
All of these features come from the execution trace and the request;
none uses the benchmark reward or a correctness judgment.

\paragraph{Hierarchical count risk.}
On DBBench, AgentBench-OS, and GAIA, the functional
$h_d(q)$ of Section~\ref{sec:turf-outcomes} is Shannon entropy $H(q)$.
WebShop uses the hierarchical functional below, which separates
variation between purchase and no purchase from variation within each branch:
\begin{equation}
\begin{aligned}
h_{\mathrm{WS}}(q)
&=H_q(\chi)
  +\gamma q(\chi=p)H_q(\phi\mid\chi=p)\\
&\quad+q(\chi=f)H_q(F\mid\chi=f),
\qquad \gamma=\tfrac18.
\end{aligned}
\label{eq:turf-webshop-hierarchy}
\end{equation}
Here $\chi$ denotes purchase ($p$) or no purchase ($f$),
$\phi$ is the purchased item's request-constraint signature, and
$F$ records no-purchase detail.
The weight $\gamma$ discounts differences among purchased configurations
relative to the purchase/no-purchase split.
The smoother adds half a count to each observed leaf and reserves a quarter count for an
unseen leaf in each branch. We estimate the moments of $h_{\mathrm{WS}}$
by Monte Carlo (Appendix~\ref{app:turf-count}).
The functional is separate from the bucket encoding above and from the optional severity term below.

\paragraph{Optional WebShop severity term.}
The default score does not use this term; Appendix~\ref{app:webshop-severity} studies it. With purchase status $\chi_j$, coverage bin $\operatorname{covbin}_j$, and price-check status $\operatorname{priceflag}_j$, define
\begin{equation}
V_n=\frac1n\sum_{j=1}^n\mathbf1\{\chi_j=f\ \lor\ \operatorname{covbin}_j\ne\mathrm{high}\
\lor\ \operatorname{priceflag}_j\ne\mathrm{pass}\}.
\label{eq:turf-severity-app}
\end{equation}
A rollout counts once however many of the three conditions it meets. The severity variant of the score is
\begin{equation}
S_n^{\mathrm{sev}}=\tfrac12 R_S(S_n^{\mathrm{core}})+\tfrac12 R_V(V_n).
\label{eq:turf-final}
\end{equation}
Both midrank maps use the same reference cohort as the core score. To give a baseline the same signal, we replace $S_n^{\mathrm{core}}$ by the baseline's score and keep $V_n$ and the equal rank weights. The term needs no model call and leaves the stopping rule unchanged. \sharedrev{An unranked severity variant averages the core and $V_n$ directly; the default TURF-Raw score does not add this term.}

\subsection{Count Posterior and Likelihood Stabilization}
\label{app:turf-count}

\paragraph{Ordinary entropy moments.}
At a fixed prefix, write $K=K_n^{\mathrm{out}}+1$,
including the unseen coordinate. In Eq.~\eqref{eq:turf-dirichlet},
$\alpha_k=N_{nk}+1/2$ for observed buckets and $\alpha_K=1/2$.
Let $\alpha_\Sigma=\sum_k\alpha_k$ and let $\psi,\psi_1$ denote digamma
and trigamma. For $H(q)=-\sum_kq_k\log q_k$, the analytic moments are

\begin{align}
 \mu&=\psi(\alpha_\Sigma+1)-\sum_k\frac{\alpha_k}{\alpha_\Sigma}\psi(\alpha_k+1),\notag\\
 \mathbb E[H(q)^2]
 &=\sum_k\frac{\alpha_k(\alpha_k+1)}{\alpha_\Sigma(\alpha_\Sigma+1)}
 \left\{[\psi(\alpha_k+2)-\psi(\alpha_\Sigma+2)]^2
           +\psi_1(\alpha_k+2)-\psi_1(\alpha_\Sigma+2)\right\}\notag\\
 &\quad+\sum_{k\ne j}\frac{\alpha_k\alpha_j}{\alpha_\Sigma(\alpha_\Sigma+1)}\notag\\
 &\qquad\times\Bigl\{
       [\psi(\alpha_k+1)-\psi(\alpha_\Sigma+2)]
       [\psi(\alpha_j+1)-\psi(\alpha_\Sigma+2)]\notag\\
 &\hspace{5em}-\psi_1(\alpha_\Sigma+2)\Bigr\}.
 \label{eq:turf-entropy-moments-app}
\end{align}

The cross sum is over ordered pairs. We use
$v=\max(0,\mathbb E[H^2]-\mu^2)$ and the variance floor in
Eq.~\eqref{eq:turf-count}; the stored penalty constant is
$\kappa=\Phi^{-1}(0.975)\simeq1.959964$.
These are moments of the smoothing distribution at a fixed prefix; they say nothing about correctness.

\paragraph{WebShop moments.}
Sort the observed leaf labels and add $0.5$ to the count of each leaf.
Append two unseen leaves, purchase and no-purchase, with parameters
$0.25$ each.
Evaluate Eq.~\eqref{eq:turf-webshop-hierarchy} on 2,048 Dirichlet draws;
use their sample mean and population variance (\texttt{ddof=0}).
For exact reproducibility, the NumPy default generator seed is the first
eight SHA-256 digest bytes, interpreted little-endian and reduced modulo
$2^{32}$, of
\begin{center}\small
\texttt{webshop-hierarchical|<sample\_id>|<n>|}\\
\texttt{hierarchical-gamma=0.25|0.5}.
\end{center}
The seed string contains \texttt{gamma=0.25} for historical reasons; the scored functional uses $\gamma=0.125$. Because the seed includes the task identifier, two tasks with identical counts can have slightly different Monte Carlo estimates.

\paragraph{Two-level surprisal.}

For rollout $j$, let $\mathcal S_j$ contain decisions with finite
chosen-output log-probability sum $\ell_{js}$ and positive chosen-output
token count $m_{js}$. Set
\begin{equation}
 r_j=\frac1{|\mathcal S_j|}\sum_{s\in\mathcal S_j}
               \frac{-\ell_{js}}{m_{js}},\qquad
 \bar r_n=\frac1{|\mathcal T_n|}\sum_{j\in\mathcal T_n}r_j ,
 \label{eq:turf-rate-app}
\end{equation}
$\mathcal T_n$ contains prefix rollouts with finite $r_j$;
an empty $\mathcal S_j$ makes $r_j$ missing.

If $\mathcal T_n$ is empty, use $\bar r_n=0$.
Each valid step has equal weight within its rollout, and each rollout with a finite estimate has equal weight in the average. The average uses the chosen outputs throughout the rollout and discards their order.

\paragraph{Numerical scale.}
For each integer partition of each total $m\in\{2,\ldots,M\}$, compute the
ordinary entropy statistic $\mu-\kappa\sqrt{\max(v,10^{-12})}$.
Round these values to 14 decimals, keep distinct values, and let
$\Delta_M$ be the smallest adjacent gap strictly greater than $10^{-12}$.
Set $\epsilon(M)=\Delta_M/4$, or $10^{-12}$ if no such gap exists.
DBBench, AgentBench-OS, and GAIA use $\epsilon_{d,B,n}=\epsilon(B)$;
WebShop uses $\epsilon_{\mathrm{WS},B,n}=\epsilon(n)$.
The added term lies in $[0,\epsilon_{d,B,n})$.
The term is meant to break ties between discrete count scores at a small scale. The rounded grid ignores gaps below $10^{-12}$ and does not describe WebShop's Monte Carlo scores, so we do not claim that the term always preserves the order of count patterns.

\subsection{Semantic Inputs and Numerical Kernel Construction}
\label{app:turf-semantic}

\paragraph{Frozen encoder and terminal text.}
We use the frozen DeBERTa-v2-xlarge MNLI model, identified by
\path{microsoft/deberta-v2-xlarge-mnli}.
The extractor first looks for a committed final answer. If the answer is missing or marked as hard-finalized, the extractor uses the last decision the agent actually took, which can be a terminal action.
A terminal record passes the validity check if extraction yields a usable terminal response with a finite decision log-probability, a positive integer token count, and a mean log-probability of at least $-100$. At each prefix $n\geq2$ we set $G_n=1$ exactly when the first $n$ records all pass. The first invalid record sets $G_n$ to zero for that prefix and every longer one; shorter prefixes keep their values. The check uses neither a task label nor membership in an NLI cache. In WebShop it is applied to the original terminal records; the shopping-progress summaries change only the scoring texts.

We could not independently verify the checkpoint revision for every cached NLI call. For the candidate-enriched pool, we scored 204 directed text pairs that were missing from the cache with the same frozen model; no new rollouts were generated.
\paragraph{WebShop scoring text.} In the fixed-request WebShop pool, 25,186 of 28,800 rollouts end with a verified generic Buy Now action and are scored on a progress summary; the other 3,614 terminal texts are unchanged. The summary records only observed milestones: search results returned, one or more distinct listings inspected, a detail page inspected, and an acknowledged option click. It mentions no missing milestone and uses neither correctness nor reward. The summary is deterministic, but comparing summaries still requires NLI calls. Stopping uses the original terminal text.
For example, a rollout that received search results, inspected a listing and a detail page, and then completed checkout is summarized as: \emph{The search returned product results. A product listing was inspected. A product detail page was inspected. Ended on a completed Buy Now action.} The summary describes the path taken; it does not say whether the purchase satisfied the request.
Each NLI input concatenates the original task prompt and the corresponding scoring or stopping text.
Both pair directions are evaluated with joint tokenization, truncation, and
maximum length 512.
The score uses only the entailment probability. The cached class order is contradiction, neutral, entailment. The NLI weights are never adapted on the experimental tasks.

\paragraph{PSD repair.}
Starting from the symmetric affinity in Eq.~\eqref{eq:turf-affinity}, clip
entries to $[0,1]$ and set the diagonal to one.
If $\mathbf A_n=U\Lambda U^\top$, reconstruct
$\mathbf K_n^{(0)}=U\max(\Lambda,0)U^\top$.
Let $d_j=\sqrt{\max((\mathbf K_n^{(0)})_{jj},10^{-12})}$ and set
$(\mathbf K_n)_{jk}=(\mathbf K_n^{(0)})_{jk}/(d_jd_k)$.
The implementation symmetrizes, clips numerical entries to $[-1,1]$, and
restores the unit diagonal.
The repair clips eigenvalues; it does not solve a nearest-correlation-matrix problem.
For entropy evaluation, density eigenvalues are clipped below at zero and
renormalized to sum to one; eigenvalues no greater than $10^{-12}$ are
omitted from the log sum.
In exact arithmetic the repaired correlation matrix is PSD with trace $n$.

\subsection{Rank References and Missing Semantic Coverage}
\label{app:turf-ranks}

For TURF-Rank, each combination of setting, policy, and budget is an \emph{operating point} with its own reference cohort. Each task's statistics are computed at its selected prefix.

After rounding a component to 12 decimal places, its reference rank is
\begin{equation}
 R_v(\xi_i)=
 \frac{\operatorname{midrank}(\operatorname{round}_{12}(\xi_i))-1/2}{M_v},
 \qquad v\in\{C,H\}.
 \label{eq:turf-midrank-app}
\end{equation}
Here $\xi_i$ denotes task $i$'s statistic for the indicated view.
Midranks are one-indexed and ties receive their average rank.
The count reference contains all scored tasks ($M_C$); the semantic reference contains only the tasks with semantic evidence ($M_H$). A task with semantic evidence still takes its count rank from the full count cohort.
Only the Stouffer alternative needs inverse-normal quantiles: ranks supplied to $\Phi^{-1}$ are clipped to $[10^{-6},1-10^{-6}]$.
\sharedrev{For the fixed-request WebShop pool, we store the midrank of $S_n^{\mathrm{core}}$, with ties determined at \texttt{float32} precision. This preserves the order of the core at the recorded precision.} The severity variant averages that midrank with the severity midrank.

In the main results each task belongs to its own unlabeled reference cohort. The ranks are therefore transductive, and no labels are involved. The ranked score needs a reference cohort; the stopping decision does not. The stopping rule checks semantic availability ($G_n$) using only the records in the current prefix.
Exact midranks are invariant to strictly increasing transformations; the
implemented version has this invariance only when the transformation
preserves rounded ordering and tie groups.

\paragraph{Missing semantic evidence.}
For a task without semantic evidence, TURF-Rank falls back to the count reference rank:
\[
 S_n^{\mathrm{core}}=R_C(\widetilde C_n).
\]
The semantic statistic is left missing, and the count score is ranked against all scored tasks. Any environment-specific adjustment, such as the optional severity term, is applied afterward.
TURF-Fixed and TURF-Adaptive use the same scoring and fallback rules;
their reference values can nevertheless differ because each task
contributes statistics at its policy-selected prefix.

\paragraph{Score interpretation.}
Mean-rank and Stouffer fusion align component scales without correctness labels. TURF-Raw instead retains native units. None yields a failure probability, and rank-based scores should be interpreted within their own reference cohort. The rank-sensitivity bound of Appendix~\ref{app:turf-rank-proof} applies to the core score; the Gaussian working model of Appendix~\ref{app:turf-fusion-working-model} concerns the Stouffer alternative only.
\paragraph{Sensitivity to the reference cohort.} By default, ranks are transductive within each operating point, and each task contributes its statistics at its own selected prefix. Appendix~\ref{app:turf-reference-sensitivity} instead fixes a disjoint reference cohort from the same environment and ranks each query against it. We report no result for a cohort from a different domain.
\subsection{Bayesian Stopping and Execution Contract}
\label{app:turf-stopping}

The two-view stopping rule uses the first rollout as its anchor throughout. On DBBench, AgentBench-OS, and GAIA, its outcome signal compares adapter outcomes before the UnknownCap2 encoding; on WebShop it compares the mapped structured outcomes.
Its semantic signal uses the minimum of the two raw anchor entailment
probabilities, thresholded at $\eta=0.75$, before any PSD repair.
For each view $v$, the prefix has $n-1$ post-anchor observations and
$m_v(n)$ matches. The evaluated four-category prior has half-counts
per category, giving marginal posterior
$\operatorname{Beta}(1+m_v(n),n-m_v(n))$.

Scan $n=5,\ldots,B-1$ in trajectory order. Compute $G_n$ from records $1{:}n$. If $G_n=1$, require $\pi_{\mathrm{out}}(n)+\pi_{\mathrm{sem}}(n)\geq1.8$; if $G_n=0$, require only $\pi_{\mathrm{out}}(n)\geq0.8$. Select the first prefix passing its applicable threshold, or $B$ if none passes. For $B\le5$ both policies therefore score the full budget. Scoring uses $G_{n^\star}$ at the selected prefix. The outcome-only branch certifies outcome recurrence under its marginal model; it certifies neither joint recurrence nor correctness. Appendix~\ref{app:turf-bayesian-proofs} derives the posterior certificate and states its assumptions.

\paragraph{Replay procedure.}
For each task, retain its ordered outcomes, rollout surprisals, and semantic
cache identity. For each budget and policy:

(i) extract outcomes $o_j$ and raw anchor affinities, and scan

prefixes to select $n^\star$;
(ii) use encoded scoring buckets $b_j$ to compute the count input, and
compute the available spectral input on that same prefix;
(iii) use native values for TURF-Raw or form operating-point reference ranks for TURF-Rank;
\sharedrev{(iv) average the two values on the selected scale
or use the count value alone when semantic evidence is
missing; for TURF-Rank on the fixed-request WebShop pool,
rerank the core score as described in
Appendix~\ref{app:turf-ranks}; apply the optional severity
adjustment only in the designated analyses
(Appendix~\ref{app:turf-outcomes});} (v) evaluate the resulting score against the fixed label. Labels first enter in step (v). Some source files store labels next to scores, so this separation is enforced by the code path, not by physically separate files.

\paragraph{Cost interpretation.}
Counting outcomes requires one pass after outcome construction; analytic
moment evaluation adds a quadratic sum in the number of represented categories.
WebShop uses a fixed 2,048-draw calculation.
Evaluating both directions of anchor affinity for the stopping rule
requires $O(n)$ directed NLI pairs through prefix $n$. Given those
indicators and a precomputed binomial-CDF table, the stopping calculation
maintains two counts and performs two lookups per prefix. Computing the
spectral score at the selected prefix requires $O(n^2)$ directed NLI
pairs for scoring and an $O(n^3)$ eigendecomposition. Anchor pairs can be reused where their texts agree with those used for scoring; WebShop can require distinct comparisons for the original terminal texts used for stopping and the summaries used for scoring. Reference sorting costs $O(M\log M)$ per component.
In the offline evaluation, $n^\star$ counts the rollouts scored from a pool that has already been generated; a shorter prefix is not a measurement of generation work or wall-clock time saved. Table~\ref{tab:four-live-all} reports the rollouts, generation tokens, and tool calls measured during paired live runs. A deployment needs a prefix-local rule for semantic availability, as used here, and TURF-Rank also needs a reference cohort. If the task-level answer itself requires rollouts beyond $n^\star$, that cost must be counted separately.

\subsection{Evaluation Target and Aggregation}
\label{app:turf-evaluation}

Each record has one failure label, computed from its full 16-rollout pool and held fixed across budgets and policies. Table~\ref{tab:turf-targets} gives the aggregation rule for each dataset. \sharedrev{For the fixed-request WebShop pool, the label is
derived from the modal official correctness flag among
available execution results, with ties broken by first
occurrence;} the other three datasets keep the labels
stored with their pools. \dbrevision{The live quality replays apply these rules to their own Fixed pools; neither uses first-execution correctness as the target (Appendix~\ref{app:four-historical-live}).}

\begin{table}[htbp]\TURFTableFont{tab:turf-targets}
\centering
\caption{Task-level target for each dataset. The aggregation is used for evaluation only and is never an input to TURF's score.}
\label{tab:turf-targets}
\begin{tabular}{>{\raggedright\arraybackslash}p{0.19\linewidth}>{\raggedright\arraybackslash}p{0.73\linewidth}}
\toprule
Dataset & How the task-level label is computed\\
\midrule
AgentBench-DB & Select the modal nonempty committed raw answer.
Correct if any matching-answer execution has an official true flag;
false if matching flags exist but none is true; otherwise missing.
This differs from the separate postprocessed-answer correctness field.\\
WebShop & Modal Boolean official correctness among available execution
results; first-occurrence tie breaking.\\
AgentBench-OS & Modal Boolean official correctness among available execution
results; first-occurrence tie breaking.\\
GAIA & Evaluate the modal nonempty normalized final answer with the
GAIA answer checker; first-occurrence tie breaking.\\
\bottomrule
\end{tabular}
\end{table}

\section{Supporting Theory: Statements, Proofs, and Scope}
\label{app:turf-four-component-proofs}

This appendix gives formal statements and proofs for the results summarized in Section~\ref{sec:turf-four-component-theory}. We separate exact properties of the scoring construction from the Gaussian working model for Stouffer fusion and from the Bayesian recurrence certificate. For the stopping rule we derive the posterior, give a fixed recurrence law under which the tolerance does not control the frequentist false-stop rate, and bound the number of rollouts saved. None of these results alone guarantees higher AUROC or AUPR on the evaluated tasks.

\subsection{Count Risk: Reweighting Robustness and Numerical Effects}
\label{app:turf-count-robust-proof}

At a fixed prefix, let $\mathsf P_n$ denote the smoothing distribution over outcome probabilities $q_n$ (Eq.~\eqref{eq:turf-dirichlet}), and let $X_n=h_d(q_n)$.
Write $\mu_n=\mathbb E_{\mathsf P_n}X_n$ and
$v_n=\operatorname{Var}_{\mathsf P_n}(X_n)$.
$\mathsf P_n$ is used for scoring only; it is not a posterior over task correctness.
The idealized count statistic is $C_n^\circ=\mu_n-\kappa\sqrt{v_n}$,
with $\kappa\geq0$ and finite $v_n$.

\begin{turfprop}[A lower bound under reweightings of the smoother]
\label{prop:turf-count-robust}
For every probability law $\mathsf Q\ll\mathsf P_n$ satisfying
$\chi^2(\mathsf Q\Vert\mathsf P_n)\leq\kappa^2$,
\begin{equation}
 \mathbb E_{\mathsf Q}X_n\geq C_n^\circ,
 \qquad
 \chi^2(\mathsf Q\Vert\mathsf P_n)
 =\mathbb E_{\mathsf P_n}
 \left[\left(\frac{d\mathsf Q}{d\mathsf P_n}-1\right)^2\right].
 \label{eq:turf-count-robust}
\end{equation}
If $v_n>0$ and
$1-\kappa(X_n-\mu_n)/\sqrt{v_n}\geq0$
$\mathsf P_n$-almost surely, the bound is attained by this density.
\end{turfprop}

\paragraph{Proof of Proposition~\ref{prop:turf-count-robust}.}
Let $w=d\mathsf Q/d\mathsf P_n$, so
$\mathbb E_{\mathsf P_n}w=1$.
By Cauchy--Schwarz,
\begin{align*}
 \mathbb E_{\mathsf Q}X_n-\mu_n
 &=\mathbb E_{\mathsf P_n}[(w-1)(X_n-\mu_n)]\\
 &\geq-\sqrt{\mathbb E_{\mathsf P_n}(w-1)^2}
          \sqrt{\mathbb E_{\mathsf P_n}(X_n-\mu_n)^2}\\
 &\geq-\kappa\sqrt{v_n}.
\end{align*}
When $v_n>0$ and $w_\star=1-\kappa(X_n-\mu_n)/\sqrt{v_n}$
is nonnegative, it is an admissible probability density with
$\chi^2(\mathsf Q_\star\Vert\mathsf P_n)=\kappa^2$ and attains
the lower bound. If $v_n=0$, $X_n$ is constant almost surely and
every absolutely continuous reweighting has that same expectation.
In other cases, the nonnegativity requirement can prevent the candidate density from attaining the bound, and the distributionally robust optimum can then exceed the stated lower bound. \hfill$\square$

The argument is an elementary moment inequality, consistent with
the broader connection between variance penalties and
distributional robustness \citep{duchi2019variance}.
The inequality holds for any scoring distribution $\mathsf P_n$ with finite variance, including the observed-support pseudo-posterior used here. It makes no statement about the true distribution of task outcomes.

\paragraph{Variance floor, tie-breaking, and estimated moments.}
Let $v_0=10^{-12}$ and
$\zeta_n=\epsilon_{d,B,n}(1-e^{-\max(\bar r_n,0)})$.
For exact moments, the implemented statistic satisfies
\[
 \widetilde C_n-\zeta_n
 =\mu_n-\kappa\sqrt{\max(v_n,v_0)}
 \leq C_n^\circ.
\]
The lower-bound interpretation therefore applies to $\widetilde C_n-\zeta_n$, the count risk without its tie-breaker.
If approximate moments obey
$|\widehat\mu_n-\mu_n|\leq d_\mu$ and
$|\widehat v_n-v_n|\leq d_v$, then
\[
 \left|
 \widehat\mu_n-\kappa\sqrt{\max(\widehat v_n,v_0)}
 -\mu_n+\kappa\sqrt{\max(v_n,v_0)}
 \right|
 \leq d_\mu+\kappa\sqrt{d_v}.
\]
This follows because $v\mapsto\max(v,v_0)$ is 1-Lipschitz and
$|\sqrt{x}-\sqrt{y}|\leq\sqrt{|x-y|}$ for nonnegative $x,y$.
\sharedrev{With certified moment error bounds, subtracting
$d_\mu+\kappa\sqrt{d_v}$ from the estimated count statistic
without its tie-breaker yields a valid lower bound on
$\mathbb E_{\mathsf Q}X_n$ for every admissible $\mathsf Q$.}

For ordinary Shannon-entropy buckets, identical count multisets at
the same prefix give the same exact smoother entropy moments, regardless
of bucket names or execution paths. The tie-breaker can still distinguish
such prefixes through their surprisal summaries. The entropy moments therefore do not depend on the order of the rollouts, although reordering can change the buckets assigned by a prefix-dependent encoding such as UnknownCap2.

\subsection{Spectral Semantic Risk}
\label{app:turf-spectral-proof}

The repaired semantic kernel defines a positive-semidefinite,
trace-one matrix $\rho_n=\mathbf K_n/n$.
Its entropy represents graded semantic agreement, with ordinary
cluster entropy as a special case.

\begin{turfprop}[Hard-partition limit and entropy continuity]
\label{prop:turf-semantic-structure}
Suppose $n\geq2$. If $\mathbf K_n$ has entries one within semantic
groups and zero between groups, with group sizes $c_1,\ldots,c_J$,
then
\begin{equation}
 H_n=-\frac{1}{\log n}
       \sum_{g=1}^{J}\frac{c_g}{n}\log\frac{c_g}{n}.
 \label{eq:turf-semantic-partition}
\end{equation}
More generally, for two repaired trace-one matrices $\rho_n,\rho'_n$,
let $d=\tfrac12\|\rho_n-\rho'_n\|_1$, where $\|\cdot\|_1$ is the
trace norm. Their normalized entropies satisfy
\begin{equation}
 |H_n-H'_n|
 \leq\frac{d\log(n-1)+h_2(d)}{\log n},
 \qquad h_2(d)=-d\log d-(1-d)\log(1-d).
 \label{eq:turf-semantic-continuity}
\end{equation}
Here $0\log0=0$, including at $d=0,1$.
\end{turfprop}

\paragraph{Proof of Proposition~\ref{prop:turf-semantic-structure}.}
After a permutation, the hard-partition kernel is block diagonal
with blocks $\mathbf1_{c_g}\mathbf1_{c_g}^{\top}$.
Each block has one nonzero eigenvalue $c_g$.
The nonzero eigenvalues of $\rho_n=\mathbf K_n/n$ are consequently
$c_g/n$, which gives Eq.~\eqref{eq:turf-semantic-partition}.
The result is the entropy of the empirical semantic-group frequencies divided by $\log n$ (not by $\log J$). It is a different quantity from the smoothed count risk.

For the second statement, apply the Fannes--Audenaert continuity
inequality to the two $n$-dimensional density matrices
\citep{audenaert2007continuity} and divide by $\log n$.
The inequality uses the actual trace distance $d\in[0,1]$ and
natural logarithms; changing the logarithm base rescales numerator
and denominator equally. \hfill$\square$

In particular, $0\leq H_n\leq1$, with rank-one and identity
correlation kernels attaining the extremes. Permuting the sampled
terminal responses conjugates the kernel by a permutation matrix
and leaves its eigenvalues unchanged.
These are structural properties; they do not show that semantic groups correspond to correctness or to execution outcomes.

The continuity result compares the \emph{repaired} density matrices
at the same prefix length. A bound on raw NLI probabilities must
also control the repair map before it can be substituted into this
result. The normalization $\log n$ also changes with the prefix length, which the inequality does not cover. Because eigenvalues below a numerical threshold are omitted from the sum, the computed entropy has a truncation error, and transferring the exact matrix result to floating-point computation requires accounting for rounding and eigensolver error.

\subsection{Rank Fusion and Its Reference Cohort}
\label{app:turf-rank-proof}

For a task with both views, write its component ranks as $u_{Ci}$ and $u_{Hi}$ and its default core score as $T_i=(u_{Ci}+u_{Hi})/2$.
\begin{turfprop}[Rank invariance and reference sensitivity]
\label{prop:turf-fusion-stability}
For fixed reference membership and exact midranks, a strictly increasing transformation of a component and its references leaves the fused score unchanged. The score is nondecreasing in each rank. If $|u_{vi}-u'_{vi}|\le e_{vi}$ for $v\in\{C,H\}$, then
\begin{equation}
|T_i-T'_i|\leq (e_{Ci}+e_{Hi})/2.
\label{eq:turf-fusion-perturbation}
\end{equation}
\end{turfprop}
\paragraph{Proof of Proposition~\ref{prop:turf-fusion-stability}.}
A strictly increasing transformation preserves order and ties, hence both midranks. Their arithmetic mean is nondecreasing in each argument; applying the triangle inequality gives Eq.~\eqref{eq:turf-fusion-perturbation}.\hfill$\square$

With count-only fallback the bound is $e_{Ci}$. The bound assumes fixed semantic coverage and reference membership. It does not cover the optional WebShop severity term or a shifted reference population. For rounded scores, the invariance statement requires preservation of rounded order and ties.

\paragraph{A deterministic bound for changing component values.}
For one component, let $x_1,\ldots,x_M$ and $x'_1,\ldots,x'_M$
be aligned reference values with $|x_j-x'_j|\leq d_j$.
Let $u_i,u'_i$ be their inclusive midrank plotting positions.
Then
\begin{equation}
 |u_i-u'_i|
 \leq\frac1M\sum_{j\ne i}
 \mathbf1\{|x_i-x_j|\leq d_i+d_j\}.
 \label{eq:turf-local-rank-perturbation}
\end{equation}
Indeed, the comparison with reference task $j$ cannot change unless
the original gap is at most $d_i+d_j$; each comparison contributes
at most $1/M$ to the rank change, and self-comparison is unchanged.
Clipping cannot enlarge this difference. The bound applies directly
to rounded values if their perturbation bounds are defined after
rounding. When many reference tasks have nearly tied values, a small change in a component can therefore move a task past several others in rank.

\paragraph{When does averaging percentiles improve the ordering?}
Consider one population of tasks, restricted to those with both views and scored without the severity term. Write $Y=1$ for failure, $0<\Pr(Y=1)<1$, and $(X_C,X_H)=(\widetilde C_n,H_n)$ for the two raw scores. Let $u_v(x)=\Pr(X_v<x)+\tfrac12\Pr(X_v=x)$ be view $v$'s percentile in this same population (using the midpoint at a tie). Suppose the views are independent conditional on $Y$, and their class-conditional densities or masses $f_{v,y}$ have common support. A sufficient condition is that, on this support,
\[
\log\frac{f_{v,1}(x)}{f_{v,0}(x)}
       = a_v+\sharedrev{s_{\mathrm{LR}}}u_v(x),\qquad v\in\{C,H\},\quad \sharedrev{s_{\mathrm{LR}}}>0.
\]
The intercepts may differ. The shared slope means that a ten-percentile rise gives the same increase in log evidence for failure in either view; it says nothing about a ten-unit rise on the raw scales. Under these assumptions, the population mean rank $T=(u_C(X_C)+u_H(X_H))/2$ has AUROC at least as large as the raw average $A=(X_C+X_H)/2$. The inequality is strict if and only if $A$ reverses or ties unequal-risk tasks with positive probability for two independent population draws.

\textit{Proof.} Conditional independence makes the joint likelihood ratio the product of the marginal ratios. Thus the posterior log odds of failure equal a constant plus \sharedrev{$2s_{\mathrm{LR}}T$}. For two independent tasks with raw score vectors $x,x'$ and failure probabilities \sharedrev{$p_{\mathrm{fail}}(x)>p_{\mathrm{fail}}(x')$}, placing $x$ first rather than second increases the expected number of correctly ordered failure--success pairs by
\sharedrev{$p_{\mathrm{fail}}(x)[1-p_{\mathrm{fail}}(x')]-p_{\mathrm{fail}}(x')[1-p_{\mathrm{fail}}(x)]=p_{\mathrm{fail}}(x)-p_{\mathrm{fail}}(x')>0$}.
A tie receives half credit. Mean rank orders every unequal-risk pair in this preferred direction. Averaging over pairs and dividing by their common probability of having opposite labels gives the AUROC comparison and the strictness condition.\hfill$\square$

These conditions are sufficient, not necessary, and TURF does not need them in order to run. If the raw average induces the same ordering there is no gain, and if one view is noisier or largely duplicates the other, equal percentile weights need not help. The result does not cover estimated or shifted reference percentiles, the count-only fallback, or the optional WebShop severity term. Table~\ref{tab:fusion-scaling-paired} tests the fusion rule empirically \sharedrev{without an explicit WebShop severity term in any arm}; the AUPR gains reported there are an empirical finding and do not follow from this AUROC result.

\subsection{Stouffer Fusion: a Conditional Gaussian Rationale}
\label{app:turf-fusion-working-model}
\label{app:turf-theory}

As an alternative to Eq.~\eqref{eq:turf-fusion}, clip each rank to $[a,1-a]$, $a=10^{-6}$, and use the Gaussianized-rank Stouffer core
\[
 S_i^{\mathrm{St}}=\Phi\!\left(\frac{\Phi^{-1}(u_{Ci})+\Phi^{-1}(u_{Hi})}{\sqrt{2}}\right).
\]
Clipping prevents infinite quantiles. The outer normal CDF preserves the ordering whether or not the views are independent. The same count-only fallback applies. \sharedrev{In the fixed-request WebShop fusion comparison, neither rule includes the optional severity term.}

Consider a Gaussian \emph{working-model proxy}
$G=(G_C,G_H)^\top$ for the transformed coordinates, with failure
indicator $Y\in\{0,1\}$ and
\[
 G\mid Y=y\sim\mathcal N(\boldsymbol\nu_y,\Sigma),\qquad
 \boldsymbol\nu_1-\boldsymbol\nu_0=\Delta\mathbf1,\quad\Delta>0,
 \qquad
 \Sigma=s^2\begin{pmatrix}1&r\\r&1\end{pmatrix},
 \quad s>0,\quad |r|<1.
\]
The log likelihood ratio is, up to a constant,
\[
 (\boldsymbol\nu_1-\boldsymbol\nu_0)^\top\Sigma^{-1}G
 =\frac{\Delta}{s^2(1+r)}(G_C+G_H).
\]
Thus the equal-weight sum has the likelihood-ratio ranking under
this model, by the standard common-covariance Gaussian
discrimination argument \citep{hastie2009elements}.
For independent draws from the failure and success classes,
the difference of their summed scores is Gaussian with mean
$2\Delta$ and variance $4s^2(1+r)$, giving
\[
 \operatorname{AUROC}(G_C+G_H)
 =\Phi\!\left(\frac{\Delta}{s\sqrt{1+r}}\right),
 \qquad
 \operatorname{AUROC}(G_v)
 =\Phi\!\left(\frac{\Delta}{\sqrt2\,s}\right).
\]
The symmetric model therefore predicts a benefit from complementary,
equally informative views, with diminishing benefit as $r\to1$.

The calculation assumes Gaussian class-conditional distributions with equal signal strengths and a shared covariance. Gaussianizing each view's marginal distribution does not make these assumptions hold for finite, clipped empirical ranks, and unequal signals or covariances change the likelihood-ratio weights. The model motivates Stouffer fusion; it does not show that Stouffer fusion outperforms mean ranks.

\subsection{Bayesian Two-View Stopping}
\label{app:turf-four-component-stopping-proof}
\label{app:turf-bayesian-proofs}

\paragraph{Conditional recurrence model.}
We use Section~\ref{sec:turf-bayesian-two-view}'s notation and condition
on the task and fixed first-rollout anchor. For $j\geq2$, the recurrence
pair $(M_j^{\mathrm{out}},M_j^{\mathrm{sem}})$ takes values in
$\{0,1\}^2$. The Bayesian model assigns
$\boldsymbol\omega=(\omega_{00},\omega_{01},\omega_{10},\omega_{11})$
the prior $\operatorname{Dirichlet}(1/2,1/2,1/2,1/2)$ and treats the
pairs as iid conditional on $\boldsymbol\omega$.
Dependence between views within a rollout is unrestricted.
Write $\mathcal D_n$ for the $n-1$ post-anchor pairs and
$m_v(n)=\sum_{j=2}^n M_j^v$ for $v\in\{\mathrm{out},\mathrm{sem}\}$.
The marginal recurrence probabilities are
$\vartheta_{\mathrm{out}}=\omega_{10}+\omega_{11}$ and
$\vartheta_{\mathrm{sem}}=\omega_{01}+\omega_{11}$.
The event
$\mathcal R=\{\vartheta_{\mathrm{out}}>1/2,
\vartheta_{\mathrm{sem}}>1/2\}$ concerns the two marginal match rates; it does not require $\omega_{11}>1/2$. All Bayesian probabilities below are computed under this model, which the benchmark executions need not satisfy.

\paragraph{Marginal posterior calculation.}
Let $J_{ab}(n)$ count pairs equal to $(a,b)$ among the $n-1$
post-anchor observations. Dirichlet conjugacy gives
\[
 \boldsymbol\omega\mid\mathcal D_n\sim
 \operatorname{Dirichlet}
 \bigl((\tfrac12+J_{ab}(n))_{a,b\in\{0,1\}}\bigr).
\]
Aggregating the two matching and two nonmatching categories for
either view yields a uniform beta prior and posterior
\[
 \vartheta_v\mid\mathcal D_n
 \sim\operatorname{Beta}(1+m_v(n),\,n-m_v(n)).
\]
For positive integers $\alpha,\beta$ and $z\in[0,1]$, the
beta--binomial identity is
\[
 \Pr\{\operatorname{Beta}(\alpha,\beta)>z\}
 =\sum_{k=0}^{\alpha-1}\binom{\alpha+\beta-1}{k}
    z^k(1-z)^{\alpha+\beta-1-k}.
\]
Substituting $\alpha=1+m_v(n)$, $\beta=n-m_v(n)$, and $z=1/2$
gives the following computable form of the posterior
probability in Eq.~\eqref{eq:turf-two-view-tail}:
\[
 \pi_v(n):=\Pr(\vartheta_v>1/2\mid\mathcal D_n)
 =2^{-n}\sum_{k=0}^{m_v(n)}\binom nk.
\]
Both beta marginals come from the same joint Dirichlet model and can be dependent.

\paragraph{Policy and savings-bound notation.}
For $\delta_{\mathrm{stop}}\in(0,1)$, the two-view rule selects the
first prefix $5\leq n<B$ satisfying
$\pi_{\mathrm{out}}(n)+\pi_{\mathrm{sem}}(n)
\geq2-\delta_{\mathrm{stop}}$, and selects $B$ if none qualifies,
as in Eq.~\eqref{eq:turf-two-view-stop}.
Let $F_{N,p}(r)=\Pr\{\operatorname{Binomial}(N,p)\leq r\}$.
For $5\leq n<B$, define the sufficient marginal threshold
\begin{equation}
 c_n=\min\left(
 \left\{s\in\{0,\ldots,n-1\}:
 F_{n,1/2}(s)\geq1-\frac{\delta_{\mathrm{stop}}}{2}\right\}
 \cup\{n\}\right).
 \label{eq:turf-two-view-threshold}
\end{equation}
The value $c_n=n$ marks an unattainable threshold. Define
\begin{equation}
 J_n=\Bigl[1-F_{n-1,\vartheta_{\mathrm{out}}}(c_n-1)
            -F_{n-1,\vartheta_{\mathrm{sem}}}(c_n-1)\Bigr]_+,
 \qquad [z]_+=\max(z,0).
 \label{eq:turf-two-view-savings-lower}
\end{equation}

\begin{turfprop}[Posterior reliability and finite-horizon savings]
\label{prop:turf-stopping-properties}
The proposition concerns the two-view rule with $G_n=1$ throughout. \emph{Posterior reliability.} Under the stated Bayesian model,
every early-stopped history satisfies
\begin{equation}
 n^\star<B\quad\Longrightarrow\quad
 \Pr(\mathcal R^c\mid\mathcal D_{n^\star})
 \leq\delta_{\mathrm{stop}}.
 \label{eq:turf-two-view-selective}
\end{equation}
Under the prior-predictive law, if $\Pr(n^\star<B)>0$, then also
$\Pr(\mathcal R^c\mid n^\star<B)\leq\delta_{\mathrm{stop}}$.

\emph{Sampling efficiency.} For any fixed iid paired-indicator law
$\boldsymbol\omega$, retain the same policy and let $J_n$ be as in
Eq.~\eqref{eq:turf-two-view-savings-lower}. Then
\begin{align}
 \Pr_{\boldsymbol\omega}(n^\star\leq n)&\geq J_n
 \qquad(5\leq n<B),
 \label{eq:turf-two-view-stop-bound}\\
 \mathbb E_{\boldsymbol\omega}[B-n^\star]
 &\geq\sum_{n=5}^{B-1}J_n.
 \label{eq:turf-four-component-savings}
\end{align}
For $B\leq5$, both the savings and the empty sum are zero.
Dependence within a pair is permitted in both statements.
\end{turfprop}

\paragraph{Proof of Proposition~\ref{prop:turf-stopping-properties}: reliability.}
Since
$\mathcal R^c=\{\vartheta_{\mathrm{out}}\leq1/2\}
\cup\{\vartheta_{\mathrm{sem}}\leq1/2\}$,
the posterior union bound gives
\begin{align*}
 \Pr(\mathcal R^c\mid\mathcal D_n)
 &\leq\Pr(\vartheta_{\mathrm{out}}\leq1/2\mid\mathcal D_n)
      +\Pr(\vartheta_{\mathrm{sem}}\leq1/2\mid\mathcal D_n)\\
 &=2-\pi_{\mathrm{out}}(n)-\pi_{\mathrm{sem}}(n).
\end{align*}
At an early stop, the rule makes this upper bound at most
$\delta_{\mathrm{stop}}$, proving
Eq.~\eqref{eq:turf-two-view-selective}.

The stopped history records both the indicator pairs and their length.
The history determines whether the rule stopped, so conditioning on that decision adds nothing to the posterior.
Writing $E=\{n^\star<B\}$ and averaging under the joint Bayesian
model, the tower property yields
\[
 \Pr(\mathcal R^c,E)
 =\mathbb E\!\left[
 \mathbf1_E\Pr(\mathcal R^c\mid\mathcal D_{n^\star})\right]
 \leq\delta_{\mathrm{stop}}\Pr(E).
\]
Division by $\Pr(E)>0$ proves the prior-predictive assertion.
No frequentist optional-stopping claim is used. \hfill$\square$

\paragraph{Proof of Proposition~\ref{prop:turf-stopping-properties}: efficiency.}
Consider a complete potential sequence of recurrence pairs through the
cap, including uninspected pairs after an early stop.
If both counts at prefix $n$ are at least $c_n$, monotonicity of
the binomial CDF gives
\[
 \pi_{\mathrm{out}}(n)\geq1-\delta_{\mathrm{stop}}/2,
 \qquad
 \pi_{\mathrm{sem}}(n)\geq1-\delta_{\mathrm{stop}}/2.
\]
The stopping criterion holds at $n$, so the first qualifying prefix
is no later than $n$. Hence
\[
 \{n^\star>n\}
 \subseteq\{m_{\mathrm{out}}(n)<c_n\}
             \cup\{m_{\mathrm{sem}}(n)<c_n\}.
\]
Under any fixed iid paired-indicator law, each marginal count
is $\operatorname{Binomial}(n-1,\vartheta_v)$.
The union bound and nonnegativity give
$\Pr_{\boldsymbol\omega}(n^\star\leq n)\geq J_n$ without
independence between views.
Finally,
\[
 B-n^\star=\sum_{n=5}^{B-1}\mathbf1\{n^\star\leq n\},
\]
because the selected prefix is either at least five or the cap
$B\leq5$. Taking expectations proves the savings bound, including
the empty-sum case.
\hfill$\square$

\paragraph{Why the tolerance is not a frequentist false-stop rate.}
The setting $\delta_{\mathrm{stop}}=0.2$ bounds the posterior probability
of $\mathcal R^c$ under the specified Bayesian model at a certified
stop; it does \emph{not} guarantee that at most 20\% of nonpersistent
tasks will stop early under every fixed recurrence law.
Take $\delta_{\mathrm{stop}}=0.2$, $B=16$, and the fixed iid pair law
$\omega_{01}=\omega_{11}=1/2$, $\omega_{00}=\omega_{10}=0$.
Then $\vartheta_{\mathrm{out}}=1/2$ and
$\vartheta_{\mathrm{sem}}=1$, so $\mathcal R$ is false. Nevertheless,
exact enumeration gives
\begin{equation}
 \Pr_{\boldsymbol\omega}(n^\star<B)
 =\frac{6383}{16384}=0.38958740234375>0.2.
 \label{eq:turf-two-view-frequentist-counterexample}
\end{equation}
Semantic matches are certain, so $\pi_{\mathrm{sem}}(n)=1-2^{-n}$.
The minimum outcome-match counts permitting stopping at
$n=5,\ldots,15$ are, respectively,
\[
 (4,4,5,5,6,6,7,7,8,9,9).
\]
These thresholds come from the implemented rule, which constrains the sum of the two tails; the $c_n$ instead split the tolerance equally.
Among the $2^{14}$ equally likely outcome sequences through prefix 15,
the first-stop counts at prefixes $5,6,8,10,12,15$ are
$1024,2048,1280,960,760,311$; the other eligible prefixes have zero
first stops. Their sum is $6383$. The reliability statement of Proposition~\ref{prop:turf-stopping-properties} is therefore relative to the Bayesian model. It does not hold uniformly over fixed pair laws, and it does not show that the model fits the evaluated tasks.

\paragraph{Interpretation of the savings bound.}
The equal split of posterior tolerance in
Eq.~\eqref{eq:turf-two-view-threshold} is a \emph{sufficient}
condition; the implemented rule constrains only the sum of the two
tails. The proof also lower-bounds stopping by $n$ using a
single-prefix event. Both relaxations can be conservative, and
$J_n$ may be zero for weak recurrence or short horizons.
For a fixed policy, $J_n$ is nondecreasing in each marginal recurrence
rate, because the corresponding lower-tail binomial CDF is
nonincreasing in that rate. The lower bound is therefore monotone in the marginal rates; actual savings also depend on how the two indicators vary together within a pair. Unlike the reliability statement, the savings bound holds under any fixed iid pair law. It counts rollouts left unscored and says nothing about total compute or elapsed time. Neither part guarantees correctness, stable scores, or unchanged AUROC or AUPR.

\paragraph{Recurrence signals, fallback, and selection.}
On DBBench, AgentBench-OS, and GAIA, outcome matching uses outcomes before the UnknownCap2 encoding, so repeated no-answer events can count as recurrence while scoring separates them. WebShop uses its mapped structured
outcomes. Semantic matching thresholds the anchor's unrepaired symmetric NLI affinities; spectral entropy plays no part in stopping. When semantic evidence is missing, the fallback uses the Beta--Bernoulli posterior for outcome recurrence with threshold $1-\delta_{\mathrm{stop}}$, and the two-view conclusion of Proposition~\ref{prop:turf-stopping-properties} does not apply.

The availability indicator $G_n$ depends only on the observed prefix. In comparisons that instead use $G_{16}$, eligibility at $n<16$ can depend on later records. If missingness is informative about recurrence, conditioning on validity can change the distribution of matches. No result here certifies correctness or validates the recurrence model on the benchmark data.

\subsection{Connecting Score Perturbations to Ranking Changes}
\label{app:turf-ranking-certificate}

Consider one setting containing $N_+>0$ failure tasks
and $N_->0$ success tasks. Suppose two core-score vectors
satisfy $|T_i-T'_i|\leq b_i$. Then, with half credit for ties,
\begin{equation}
\begin{aligned}
 &|\operatorname{AUROC}(T')-\operatorname{AUROC}(T)|\\
 &\quad\leq\frac{1}{N_+N_-}
 \sum_{i:Y_i=1}\sum_{j:Y_j=0}
 \mathbf1\{|T_i-T_j|\leq b_i+b_j\}.
\end{aligned}
\label{eq:turf-ranking-stability-certificate}
\end{equation}
Outside the indicated set, perturbations cannot change the sign
of any failure--success score difference. Each remaining pair can
change its AUROC contribution by at most one. Summing proves the
inequality. Averaging these bounds with equal weight across settings bounds the corresponding macro-averaged effect.

Equation~\eqref{eq:turf-fusion-perturbation} can supply $b_i$ when
valid rank-error bounds are available; Eq.~\eqref{eq:turf-local-rank-perturbation}
can in turn translate component-error bounds into rank-error bounds.
The count and spectral results could supply such bounds at a fixed prefix. Comparing prefixes would also require bounding the effect of a change in prefix length or in the availability of semantic evidence, and anchor recurrence alone does not bound $b_i$. The right-hand side uses the evaluation labels and, when comparing full and stopped prefixes, the full-budget scores. It is therefore an offline diagnostic: it cannot serve as a label-free stopping rule, and it bounds AUROC only.

\section{\texorpdfstring{\sharedrev{Matched Records and the Broader-Coverage Check}}{Matched Records and the Broader-Coverage Check}}\label{app:turf-matched-comparisons}
\begin{figure}[!htbp]\centering
\includegraphics[width=\linewidth]{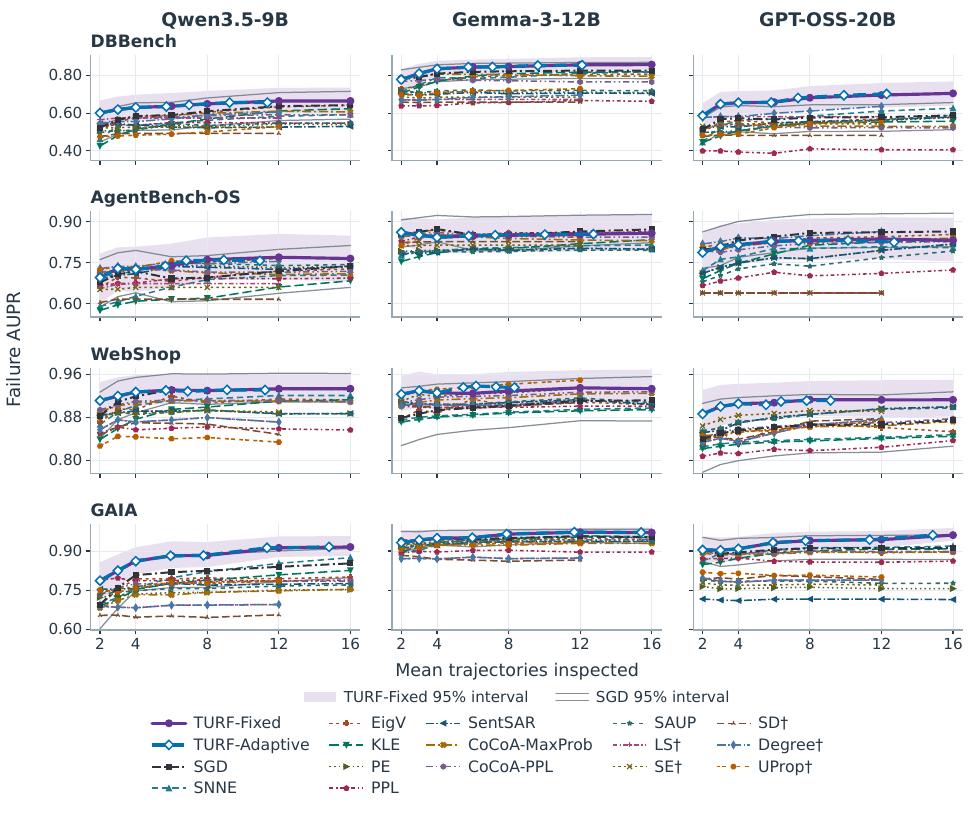}
\caption{\sharedrev{\textbf{Failure AUPR on 6,854 shared records.} Failure is the positive class; curves average three seeds on shared labels. Only TURF-Fixed (purple fill) and SGD (gray bounds) show pointwise 95\% task-ID bootstrap intervals. Daggered baselines are reported through $B=12$; the other ten are also reported at $B=16$ on the same records. The x-axis shows mean rollouts inspected (nominal budget if unrecorded), not total compute. Compare within environments because failure prevalence differs. Figure~\ref{fig:four-main} shows AUROC.}}
\label{fig:fourmatchedap}
\end{figure}

\begin{figure}[!htbp]\centering
\includegraphics[width=\linewidth,trim=22bp 0bp 4bp 0bp,clip]{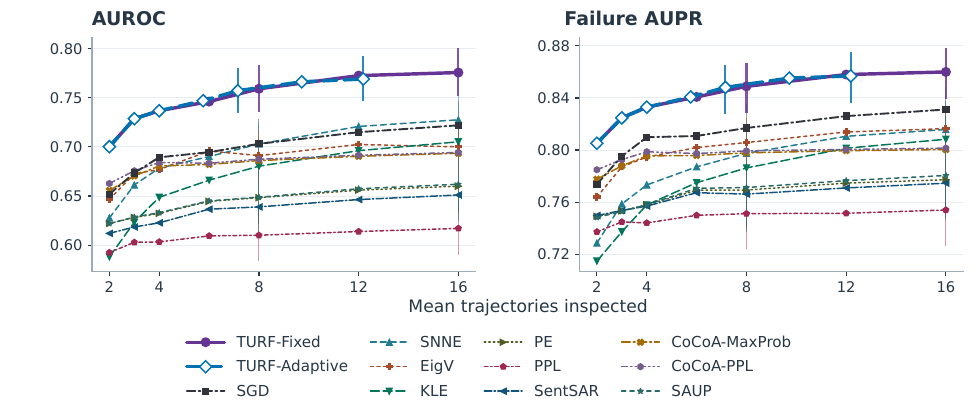}
\caption{\sharedrev{\textbf{Broader-coverage check (6,991 records).}} Macro-averaged AUROC and AUPR on matched records against the mean number of rollouts scored. Bars at $B=8,16$ are pointwise 95\% task-bootstrap intervals. Where realized counts are unavailable, the horizontal axis shows the nominal budget. The axis does not measure total compute.}\label{fig:fourcost}\end{figure}

\begin{figure}[!htbp]\centering
\includegraphics[width=\linewidth,trim=27bp 0bp 4bp 0bp,clip]{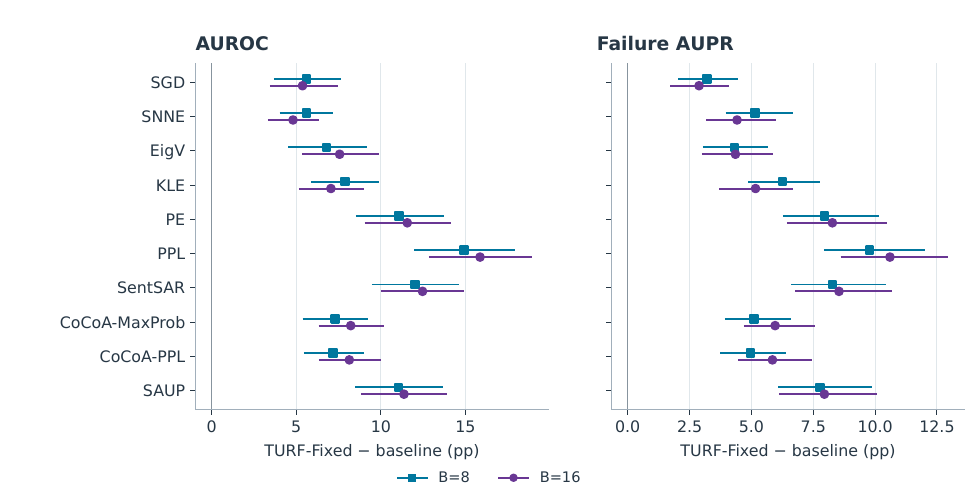}
\caption{\sharedrev{\textbf{Broader-coverage check (6,991 records).}} Paired differences in ranking quality on matched records at $B=8,16$. Intervals are conditional on the observed environments and on fixed scores.}\label{fig:fourpaired}\end{figure}

\begin{figure}[!htbp]\centering
\includegraphics[width=\linewidth,trim=17bp 0bp 1bp 0bp,clip]{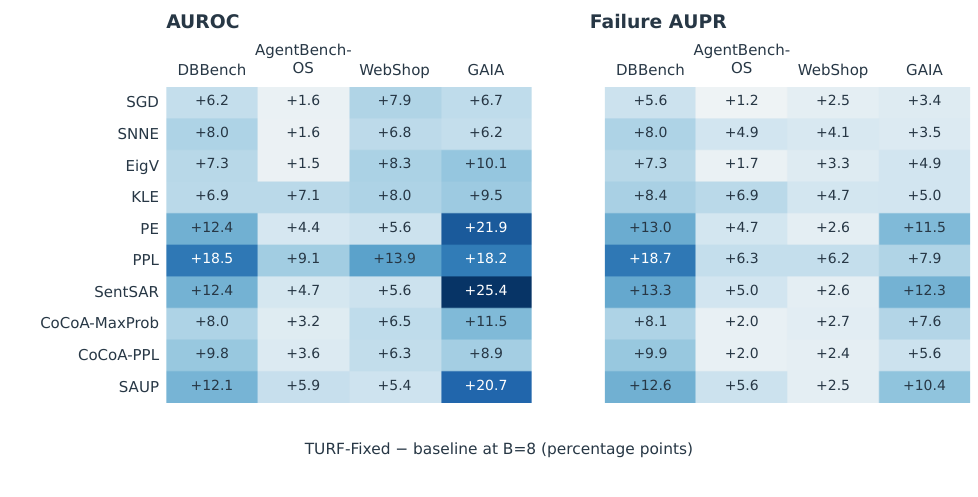}
\caption{\sharedrev{\textbf{Broader-coverage check (6,991 records).}} TURF-Fixed minus each baseline at $B=8$ on matched records, averaged over the nine settings of each environment. Color encodes the size of the difference, not its significance.}\label{fig:fourde}\end{figure}

\sharedrev{Figure~\ref{fig:fourmatchedap} and Table~\ref{tab:primary_repaired_n4} use the main 6,854-record cohort, including 1,663 WebShop records. Appendix~\ref{app:shared-results} gives the paired differences for all baselines. Tables~\ref{tab:primary_headline}--\ref{tab:primary_settings} and Figures~\ref{fig:fourcost}--\ref{fig:fourde} retain the \emph{broader-coverage check}: TURF and ten full-budget baselines on 6,991 records, including all 1,800 WebShop records. The archived curves and compact table for that check are also reproduced in Appendix~\ref{app:broad-original}. Only the evaluation records change; the published task scores, reference percentiles, stopping decisions and full-16 labels are held fixed. For candidate-dependent methods outside WebShop, matching a task ID does not guarantee identical executed paths or equal cost.}

\begin{table}[!htbp]\TURFTableFont{tab:primary_headline}
\centering

\setlength{\tabcolsep}{4pt}
\caption{\sharedrev{Broader-coverage check (6,991 records).} \textbf{Ranking quality and rollout use on matched records.} Scores use no severity term. \emph{Saved} is the reduction in rollouts scored relative to Fixed at the same budget; it is not a saving in total compute.}
\label{tab:primary_headline}
\begin{tabular}{lrrrrrr}
\toprule
Budget $B$ & Fixed AUROC & Fixed AUPR & Adaptive AUROC & Adaptive AUPR & \sharedrev{Mean rollouts inspected} & Saved (\%) \\
\midrule
2 & 0.700 & 0.805 & 0.700 & 0.805 & 2.00 & 0.0 \\
3 & 0.729 & 0.825 & 0.729 & 0.825 & 3.00 & 0.0 \\
4 & 0.737 & 0.833 & 0.737 & 0.833 & 4.00 & 0.0 \\
6 & 0.746 & 0.841 & 0.747 & 0.841 & 5.76 & 4.0 \\
8 & 0.759 & 0.849 & 0.757 & 0.848 & 7.15 & 10.6 \\
12 & 0.773 & 0.858 & 0.766 & 0.855 & 9.72 & 19.0 \\
16 & 0.776 & 0.860 & 0.769 & 0.857 & 12.19 & 23.8 \\
\bottomrule
\end{tabular}
\end{table}

\begin{table}[!htbp]\TURFTableFont{tab:primary_coverage}
\centering

\setlength{\tabcolsep}{4pt}
\caption{\sharedrev{Broader-coverage check (6,991 records).} \textbf{Coverage of the matched records.} Each task appears under three backbones and three seeds. Failure counts use the fixed full-pool labels. The 51 AgentBench-OS exclusions arise because six Final baselines lack scores for those records; no label is missing. AgentBench-OS failure prevalence is 62.4\% overall and 61.1\% on the matched records.}
\label{tab:primary_coverage}
\begin{tabular}{lrrrrr}
\toprule
Environment & Task IDs & All & Matched & Excluded & Failures \\
\midrule
AgentBench-DB & 300 & 2700 & 2698 & 2 & 1264 \\
AgentBench-OS & 144 & 1296 & 1245 & 51 & 761 \\
WebShop & 200 & 1800 & 1800 & 0 & 1502 \\
GAIA & 139 & 1251 & 1248 & 3 & 950 \\
Total & 783 & 7047 & 6991 & 56 & 4477 \\
\bottomrule
\end{tabular}
\end{table}

\begin{table}[!htbp]\TURFTableFont{tab:primary_vs_sgd}
\centering

\setlength{\tabcolsep}{4pt}
\caption{\sharedrev{Broader-coverage check (6,991 records).} \textbf{TURF-Fixed minus SGD on matched records.} Percentage-point differences with pointwise paired 95\% intervals.}
\label{tab:primary_vs_sgd}
\begin{tabular}{lrr}
\toprule
Budget & AUROC difference & AUPR difference \\
\midrule
8 & +5.60 [+3.67, +7.66] & +3.19 [+2.05, +4.45] \\
16 & +5.37 [+3.45, +7.44] & +2.88 [+1.72, +4.11] \\
\bottomrule
\end{tabular}
\end{table}

\begin{table}[!htbp]\TURFTableFont{tab:primary_matched_auroc}
\centering

\setlength{\tabcolsep}{4pt}
\caption{\sharedrev{Broader-coverage check (6,991 records).} \textbf{AUROC on matched records at every budget.} Equal-weight average over 36 settings (6,991 records). \sharedrev{For all 15 baselines on the shared records, see Table~\ref{tab:main-macro}.}}
\label{tab:primary_matched_auroc}
\begin{tabular}{lrrrrrrr}
\toprule
Method & $B=2$ & $B=3$ & $B=4$ & $B=6$ & $B=8$ & $B=12$ & $B=16$ \\
\midrule
TURF-Fixed & 0.7002 & 0.7287 & 0.7368 & 0.7461 & 0.7591 & 0.7725 & 0.7757 \\
TURF-Adaptive & 0.7002 & 0.7287 & 0.7368 & 0.7470 & 0.7572 & 0.7662 & 0.7691 \\
SGD & 0.6519 & 0.6735 & 0.6894 & 0.6946 & 0.7031 & 0.7150 & 0.7220 \\
SNNE & 0.6277 & 0.6613 & 0.6784 & 0.6902 & 0.7030 & 0.7208 & 0.7276 \\
EigV & 0.6465 & 0.6726 & 0.6770 & 0.6958 & 0.6911 & 0.7025 & 0.7000 \\
KLE & 0.5880 & 0.6233 & 0.6487 & 0.6661 & 0.6803 & 0.6962 & 0.7052 \\
PE & 0.6220 & 0.6281 & 0.6323 & 0.6446 & 0.6483 & 0.6559 & 0.6601 \\
PPL & 0.5925 & 0.6029 & 0.6033 & 0.6094 & 0.6101 & 0.6139 & 0.6170 \\
SentSAR & 0.6120 & 0.6185 & 0.6227 & 0.6366 & 0.6389 & 0.6464 & 0.6510 \\
CoCoA-MaxProb & 0.6557 & 0.6704 & 0.6805 & 0.6821 & 0.6861 & 0.6904 & 0.6935 \\
CoCoA-PPL & 0.6628 & 0.6756 & 0.6840 & 0.6834 & 0.6875 & 0.6915 & 0.6943 \\
SAUP & 0.6219 & 0.6286 & 0.6330 & 0.6451 & 0.6487 & 0.6574 & 0.6620 \\
\bottomrule
\end{tabular}
\end{table}

\begin{table}[!htbp]\TURFTableFont{tab:primary_matched_aupr}
\centering

\setlength{\tabcolsep}{4pt}
\caption{\sharedrev{Broader-coverage check (6,991 records).} \textbf{Failure AUPR on matched records at every budget.} Equal-weight average over 36 settings (6,991 records). \sharedrev{For all 15 baselines on the shared records, see Table~\ref{tab:main-macro}.}}
\label{tab:primary_matched_aupr}
\begin{tabular}{lrrrrrrr}
\toprule
Method & $B=2$ & $B=3$ & $B=4$ & $B=6$ & $B=8$ & $B=12$ & $B=16$ \\
\midrule
TURF-Fixed & 0.8052 & 0.8247 & 0.8329 & 0.8408 & 0.8489 & 0.8580 & 0.8600 \\
TURF-Adaptive & 0.8052 & 0.8247 & 0.8329 & 0.8408 & 0.8481 & 0.8553 & 0.8569 \\
SGD & 0.7738 & 0.7953 & 0.8099 & 0.8108 & 0.8170 & 0.8261 & 0.8311 \\
SNNE & 0.7286 & 0.7586 & 0.7732 & 0.7871 & 0.7975 & 0.8106 & 0.8158 \\
EigV & 0.7640 & 0.7871 & 0.7947 & 0.8019 & 0.8058 & 0.8139 & 0.8164 \\
KLE & 0.7148 & 0.7373 & 0.7579 & 0.7750 & 0.7863 & 0.8014 & 0.8083 \\
PE & 0.7492 & 0.7534 & 0.7580 & 0.7691 & 0.7693 & 0.7746 & 0.7773 \\
PPL & 0.7373 & 0.7448 & 0.7441 & 0.7499 & 0.7512 & 0.7515 & 0.7540 \\
SentSAR & 0.7498 & 0.7536 & 0.7570 & 0.7673 & 0.7662 & 0.7709 & 0.7746 \\
CoCoA-MaxProb & 0.7776 & 0.7879 & 0.7955 & 0.7959 & 0.7979 & 0.7996 & 0.8004 \\
CoCoA-PPL & 0.7849 & 0.7927 & 0.7987 & 0.7973 & 0.7994 & 0.8005 & 0.8015 \\
SAUP & 0.7483 & 0.7528 & 0.7580 & 0.7706 & 0.7712 & 0.7765 & 0.7805 \\
\bottomrule
\end{tabular}
\end{table}

\begin{table}[!htbp]\TURFTableFont{tab:primary_paired_auroc}
\centering

\setlength{\tabcolsep}{4pt}
\caption{\sharedrev{Broader-coverage check (6,991 records).} \textbf{TURF-Fixed minus each baseline on matched records: AUROC.} Entries are percentage points with pointwise paired 95\% task-ID bootstrap intervals.}
\label{tab:primary_paired_auroc}
\begin{tabular}{lrr}
\toprule
Baseline & $B=8$ & $B=16$ \\
\midrule
SGD & +5.60 [+3.67, +7.66] & +5.37 [+3.45, +7.44] \\
SNNE & +5.62 [+4.01, +7.17] & +4.81 [+3.32, +6.32] \\
EigV & +6.80 [+4.54, +9.17] & +7.57 [+5.36, +9.91] \\
KLE & +7.88 [+5.90, +9.88] & +7.05 [+5.16, +9.03] \\
PE & +11.08 [+8.52, +13.74] & +11.56 [+9.04, +14.14] \\
PPL & +14.91 [+11.96, +17.96] & +15.86 [+12.84, +18.95] \\
SentSAR & +12.02 [+9.47, +14.62] & +12.46 [+10.01, +14.94] \\
CoCoA-MaxProb & +7.31 [+5.38, +9.26] & +8.22 [+6.33, +10.18] \\
CoCoA-PPL & +7.17 [+5.45, +8.98] & +8.14 [+6.34, +10.04] \\
SAUP & +11.04 [+8.47, +13.66] & +11.37 [+8.84, +13.91] \\
\bottomrule
\end{tabular}
\end{table}

\begin{table}[!htbp]\TURFTableFont{tab:primary_paired_aupr}
\centering

\setlength{\tabcolsep}{4pt}
\caption{\sharedrev{Broader-coverage check (6,991 records).} \textbf{TURF-Fixed minus each baseline on matched records: failure AUPR.} Entries are percentage points with pointwise paired 95\% task-ID bootstrap intervals.}
\label{tab:primary_paired_aupr}
\begin{tabular}{lrr}
\toprule
Baseline & $B=8$ & $B=16$ \\
\midrule
SGD & +3.19 [+2.05, +4.45] & +2.88 [+1.72, +4.11] \\
SNNE & +5.14 [+3.96, +6.68] & +4.42 [+3.18, +5.98] \\
EigV & +4.31 [+3.04, +5.68] & +4.35 [+3.00, +5.87] \\
KLE & +6.26 [+4.88, +7.77] & +5.17 [+3.70, +6.66] \\
PE & +7.96 [+6.27, +10.17] & +8.27 [+6.44, +10.48] \\
PPL & +9.77 [+7.93, +12.03] & +10.60 [+8.61, +12.96] \\
SentSAR & +8.27 [+6.61, +10.43] & +8.54 [+6.78, +10.66] \\
CoCoA-MaxProb & +5.11 [+3.92, +6.59] & +5.96 [+4.69, +7.57] \\
CoCoA-PPL & +4.96 [+3.74, +6.40] & +5.85 [+4.47, +7.44] \\
SAUP & +7.77 [+6.08, +9.88] & +7.95 [+6.13, +10.09] \\
\bottomrule
\end{tabular}
\end{table}

\begin{table}[!htbp]\TURFTableFont{tab:primary_settings}
\centering

\setlength{\tabcolsep}{4pt}
\caption{\sharedrev{Broader-coverage check (6,991 records).} \textbf{Individual environment--backbone groups at $B=8$.} Each entry averages three seeds.}
\label{tab:primary_settings}
\begin{tabular}{llccr}
\toprule
Environment & Backbone & Fixed AUROC/AUPR & Adaptive AUROC/AUPR & \sharedrev{Adaptive mean rollouts inspected} \\
\midrule
AgentBench-DB & Qwen3.5-9B & 0.724 / 0.649 & 0.712 / 0.643 & 6.98 \\
AgentBench-DB & Gemma-3-12B & 0.766 / 0.847 & 0.760 / 0.845 & 7.09 \\
AgentBench-DB & GPT-OSS-20B & 0.752 / 0.681 & 0.747 / 0.680 & 7.33 \\
AgentBench-OS & Qwen3.5-9B & 0.745 / 0.761 & 0.735 / 0.757 & 6.82 \\
AgentBench-OS & Gemma-3-12B & 0.729 / 0.850 & 0.730 / 0.851 & 7.25 \\
AgentBench-OS & GPT-OSS-20B & 0.771 / 0.832 & 0.765 / 0.830 & 7.37 \\
WebShop & Qwen3.5-9B & 0.733 / 0.929 & 0.726 / 0.928 & 6.90 \\
WebShop & Gemma-3-12B & 0.659 / 0.929 & 0.692 / 0.938 & 6.18 \\
WebShop & GPT-OSS-20B & 0.699 / 0.921 & 0.687 / 0.917 & 6.47 \\
GAIA & Qwen3.5-9B & 0.842 / 0.883 & 0.842 / 0.883 & 7.79 \\
GAIA & Gemma-3-12B & 0.830 / 0.965 & 0.832 / 0.965 & 7.89 \\
GAIA & GPT-OSS-20B & 0.859 / 0.940 & 0.860 / 0.940 & 7.76 \\
\bottomrule
\end{tabular}
\end{table}

\begin{table}[!htbp]\TURFTableFont{tab:primary_repaired_n4}
\centering

\setlength{\tabcolsep}{4pt}
\caption{\textbf{Candidate-dependent baselines.} AUROC / AUPR on 6,854 matched records in 36 settings, including 1,663 WebShop records. The differences at $B=8$ are TURF-Fixed minus the baseline, in percentage points with pointwise paired 95\% intervals. For WebShop, four candidates per eligible decision are sampled in the executed context and leave the executed path unchanged. The other environments keep each method's own inputs, so matched records need not share executed rollouts with Degree and UProp.}
\label{tab:primary_repaired_n4}
\begin{tabular}{lrrrr}
\toprule
Method & $B=8$ & $B=12$ & $\Delta$AUROC at $B=8$ & $\Delta$AUPR at $B=8$ \\
\midrule
TURF-Fixed & 0.758 / 0.848 & 0.771 / 0.857 & -- & -- \\
TURF-Adaptive & 0.757 / 0.848 & 0.765 / 0.855 & -- & -- \\
LS & 0.610 / 0.749 & 0.613 / 0.750 & +14.81 [+12.11, +17.65] & +9.91 [+8.11, +12.10] \\
SE & 0.638 / 0.756 & 0.640 / 0.756 & +12.01 [+9.50, +14.59] & +9.20 [+7.55, +11.18] \\
SD & 0.591 / 0.722 & 0.592 / 0.722 & +16.78 [+14.20, +19.50] & +12.64 [+10.79, +15.00] \\
Degree & 0.643 / 0.778 & 0.650 / 0.785 & +11.55 [+8.88, +14.31] & +7.02 [+5.35, +9.12] \\
UProp & 0.658 / 0.779 & 0.666 / 0.786 & +10.03 [+7.30, +12.77] & +6.89 [+5.26, +8.91] \\
\bottomrule
\end{tabular}
\end{table}

\begin{figure}[!htbp]\centering
\includegraphics[width=\linewidth,trim=22bp 0bp 4bp 0bp,clip]{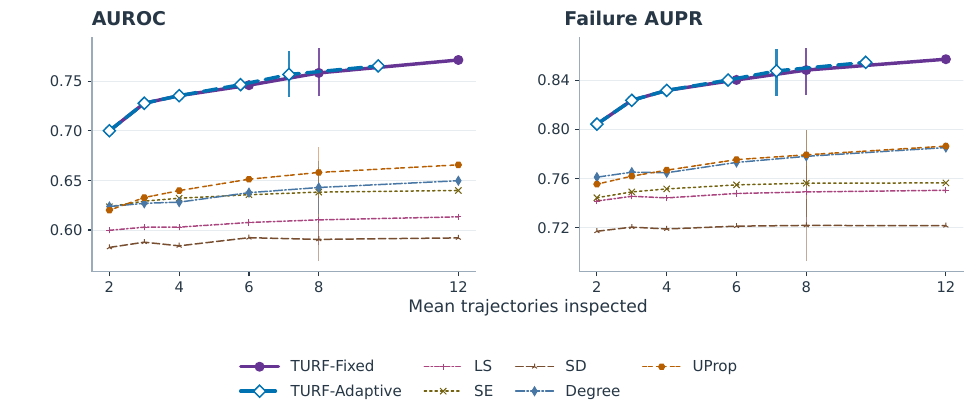}
\caption{Candidate-dependent baselines on 6,854 matched records up to $B=12$. WebShop candidates are sampled in the executed decision contexts; the other environments keep their own recorded inputs.}\label{fig:repaired-n4}\end{figure}

\clearpage
\section{The Optional WebShop Severity Term}\label{app:webshop-severity}

The main comparison uses no severity term. The optional variant (Eq.~\eqref{eq:turf-final}) adds the fraction of scored rollouts with no purchase, a coverage bin below \emph{high}, or a price check that did not pass. A missing price does not count as a pass, and a rollout that meets several conditions counts once. The term uses neither correctness nor reward. Buckets, count risk, and semantic inputs are the same with and without it.

\textbf{Effect of the term.} The severity variant averages, with equal weights, the percentile of the core score and the percentile of the adverse-outcome fraction, using midranks within each setting at the given budget and policy. We hold the scored prefix (including Adaptive's stops) and the full-pool label fixed for every record of the fixed-request WebShop pool. Adding the term improves Adaptive's AUROC at both budgets and Fixed's AUROC at $B=8$; the remaining intervals include zero (Table~\ref{tab:webshop-severity-ablation}).

\begin{table}[!htbp]\TURFTableFont{tab:webshop-severity-ablation}
\centering
\caption{WebShop scores with and without the severity term on the same 1,800 records, averaged over nine settings. AUPR is failure average precision. Gains are with minus without the term, in percentage points, with pointwise paired basic-bootstrap
95\% intervals from 5,000 shared task-ID resamples.}
\label{tab:webshop-severity-ablation}
\setlength{\tabcolsep}{4pt}
\begin{tabular}{@{}rllrrrr@{}}
\toprule
Budget & Policy & Metric & Mean rollouts & No severity & With severity & Gain [95\% CI] \\
\midrule
8 & Fixed & AUROC & 8.00 & 0.6973 & 0.7335 & $+3.62\;[+0.56, +6.73]$ \\
 &  & AUPR &  & 0.9264 & 0.9343 & $+0.79\;[-0.26, +1.81]$ \\
8 & Adaptive & AUROC & 6.52 & 0.7014 & 0.7430 & $+4.16\;[+0.97, +7.48]$ \\
 &  & AUPR &  & 0.9277 & 0.9369 & $+0.92\;[-0.13, +1.94]$ \\
\addlinespace
16 & Fixed & AUROC & 16.00 & 0.7040 & 0.7322 & $+2.82\;[-0.15, +5.73]$ \\
 &  & AUPR &  & 0.9305 & 0.9350 & $+0.45\;[-0.56, +1.46]$ \\
16 & Adaptive & AUROC & 9.67 & 0.7008 & 0.7420 & $+4.12\;[+0.89, +7.51]$ \\
 &  & AUPR &  & 0.9288 & 0.9367 & $+0.79\;[-0.30, +1.84]$ \\
\bottomrule
\end{tabular}
\end{table}

\begin{figure}[p]
\centering
\includegraphics[width=\linewidth]{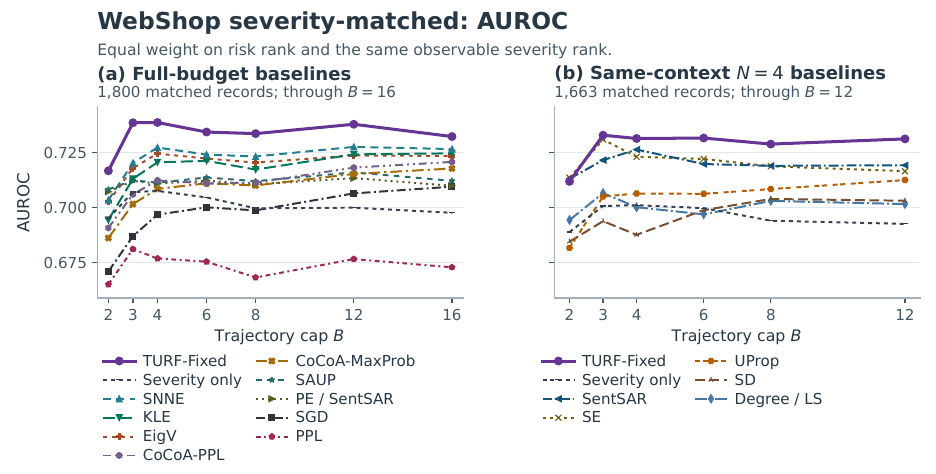}\par\smallskip
\includegraphics[width=\linewidth]{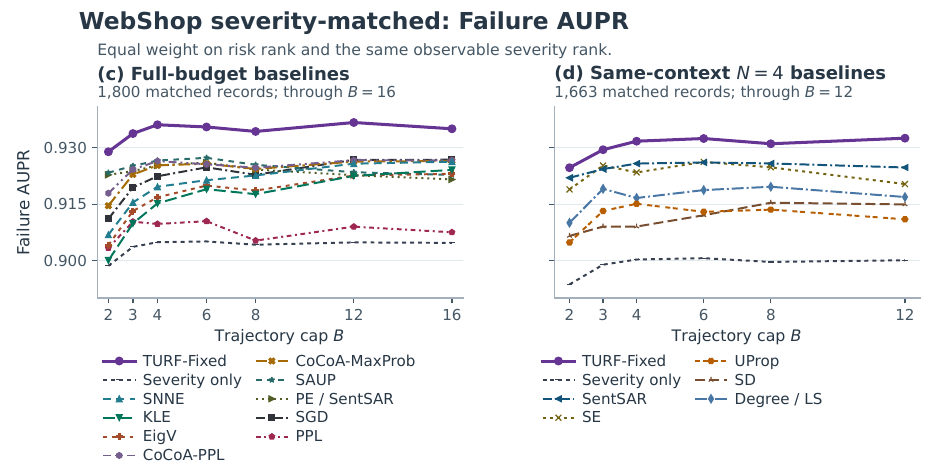}
\caption{Severity-matched WebShop comparisons with the baselines of the main comparison. One panel uses the 1,800 matched records up to $B=16$. The candidate-dependent panel uses its own 1,663 matched records up to $B=12$, with both ranks recomputed on those records for every method, including TURF-Fixed. Curves are equal-weight means over nine settings. Panels (a,b) show AUROC; panels (c,d) show failure AUPR.}
\label{fig:webshop-severity-matched-primary}
\end{figure}

\begin{figure}[p]
\centering
\includegraphics[width=\linewidth]{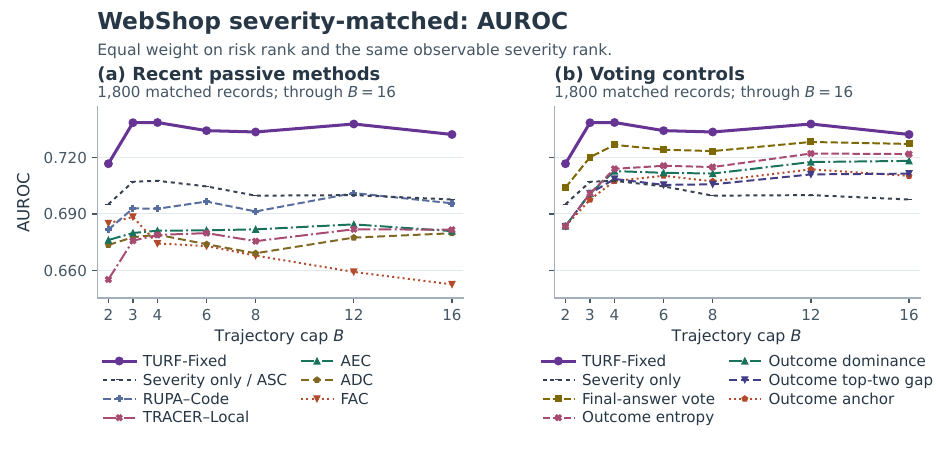}\par\smallskip
\includegraphics[width=\linewidth]{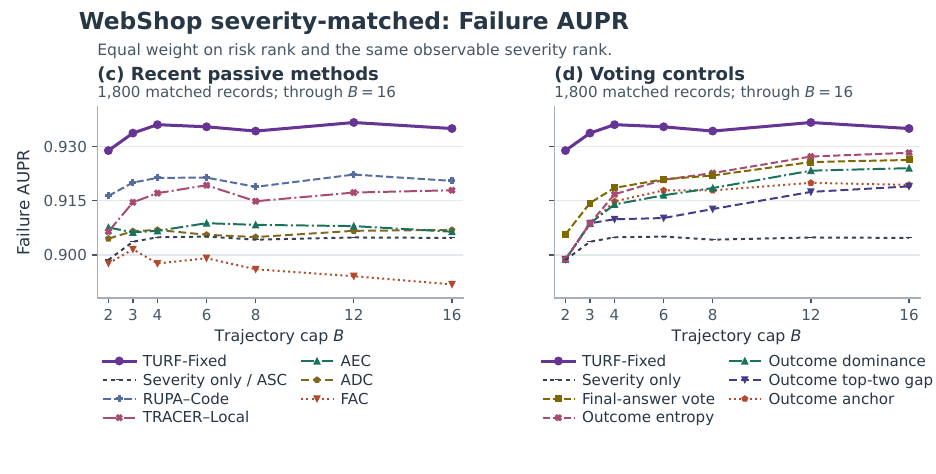}
\caption{Severity-matched additional baselines and voting controls on all 1,800 records of the fixed-request WebShop pool, weighted equally across nine settings. Each voting score receives the severity term once. \sharedrev{The panels show the selected additional methods and voting controls, not every method with a usable WebShop score.} Panels (a,b) show AUROC; panels (c,d) show failure AUPR.}
\label{fig:webshop-severity-matched-supp}
\end{figure}

\textbf{Giving baselines the same signal.} \sharedrev{We give each baseline in these panels} the same severity percentile and the same equal-weight rank rule as the severity variant of TURF-Fixed, with the baseline's own score supplying the other half. Every method in a panel uses the same tasks, the same first $B$ rollouts, and the same labels. Adaptive is excluded because its prefix lengths vary across tasks. The \emph{severity only} reference ranks tasks by the adverse-outcome fraction alone.
Figures~\ref{fig:webshop-severity-matched-primary}
and~\ref{fig:webshop-severity-matched-supp} show point estimates without intervals.

\clearpage
\section{Each Method on Its Own Supported Records}\label{app:turf-additional-comparisons}
\sharedrev{WebShop uses the fixed-request archive and full-16 labels. Other environments retain their native inputs and labels.}

Here each method is evaluated on every record it can score, with the labels of its own pool, instead of on matched records. \sharedrev{We show a four-environment mean only when all 36 settings are represented. LS, SE, SD, Degree, and UProp therefore end at $B=12$ in the macro curves; supported later endpoints outside WebShop are shown only in the setting-specific figures.} Table~\ref{tab:primary_target_harmonization} separates the effect of restricting a method to matched records from the effect of replacing its pool's labels by the common labels.
\begin{table}[!htbp]\TURFTableFont{tab:primary_target_harmonization}
\centering\setlength{\tabcolsep}{4pt}
\caption{\sharedrev{\textbf{Effect of the record set and labels for Degree and UProp ($B=12$).} Native uses each method\textquotesingle s supported records and labels; Restricted retains native labels on the 6,854 shared records; Harmonized uses the common full-16 labels on those records with identical scores. The labels disagree on 70 records for each method, all outside WebShop; none is discarded.}}
\label{tab:primary_target_harmonization}
\color{black}\begin{tabular}{llrrrr}
\toprule
Method & Metric & Native & Restricted & Harmonized & $\Delta$ target (pp) \\
\midrule
Degree & AUPR & 0.7942 & 0.7892 & 0.7852 & -0.40 \\
Degree & AUROC & 0.6555 & 0.6519 & 0.6497 & -0.22 \\
UProp & AUPR & 0.7959 & 0.7907 & 0.7863 & -0.44 \\
UProp & AUROC & 0.6709 & 0.6675 & 0.6657 & -0.18 \\
\bottomrule
\end{tabular}\end{table}

\begin{table}[!htbp]\TURFTableFont{tab:primary_native_coverage}
\centering\setlength{\tabcolsep}{4pt}
\caption{\sharedrev{\textbf{Records each method can score.} Counts are out of 7,047 task--setting records across four environments. Missing scores are not observed failures. A dash denotes no four-environment result: WebShop has no four-candidate inputs at $B=16$.}}
\label{tab:primary_native_coverage}
\color{black}\begin{tabular}{lrrrr}
\toprule
Method & $B=4$ & $B=8$ & $B=12$ & $B=16$ \\
\midrule
TURF-Fixed & 7,047 & 7,047 & 7,047 & 7,047 \\
TURF-Adaptive & 7,047 & 7,047 & 7,047 & 7,047 \\
PPL & 7,047 & 7,047 & 7,047 & 7,047 \\
LS & 7,001 & 6,952 & 6,910 & -- \\
PE & 7,047 & 7,047 & 7,047 & 7,047 \\
SE & 7,001 & 6,952 & 6,910 & -- \\
SNNE & 6,994 & 6,994 & 6,993 & 6,993 \\
SD & 7,001 & 6,952 & 6,910 & -- \\
SGD & 6,991 & 6,991 & 6,991 & 6,991 \\
KLE & 6,991 & 6,991 & 6,991 & 6,991 \\
SentSAR & 7,047 & 7,047 & 7,047 & 7,047 \\
Degree & 7,001 & 6,952 & 6,910 & -- \\
EigV & 6,991 & 6,991 & 6,991 & 6,991 \\
CoCoA-MaxProb & 6,991 & 6,991 & 6,991 & 6,991 \\
CoCoA-PPL & 6,991 & 6,991 & 6,991 & 6,991 \\
UProp & 7,001 & 6,952 & 6,910 & -- \\
SAUP & 7,047 & 7,047 & 7,047 & 7,047 \\
\bottomrule
\end{tabular}\end{table}

\begin{table}[!htbp]\TURFTableFont{tab:primary_native_auroc}
\centering\setlength{\tabcolsep}{4pt}
\caption{\sharedrev{\textbf{AUROC with each method on its own supported records.} Each mean equally weights 36 settings. WebShop uses fixed-request rollouts and full-16 labels, without explicit severity in TURF. Other environments retain the native inputs and labels of each method. A dash denotes incomplete four-environment support.}}
\label{tab:primary_native_auroc}
\color{black}\begin{tabular}{lrrrrrrr}
\toprule
Method & $B=2$ & $B=3$ & $B=4$ & $B=6$ & $B=8$ & $B=12$ & $B=16$ \\
\midrule
TURF-Fixed & 0.7036 & 0.7321 & 0.7403 & 0.7495 & 0.7622 & 0.7754 & 0.7785 \\
TURF-Adaptive & 0.7036 & 0.7321 & 0.7403 & 0.7504 & 0.7604 & 0.7694 & 0.7723 \\
PPL & 0.5959 & 0.6064 & 0.6068 & 0.6132 & 0.6134 & 0.6174 & 0.6206 \\
LS & 0.6030 & 0.6059 & 0.6065 & 0.6115 & 0.6139 & 0.6161 & -- \\
PE & 0.6247 & 0.6310 & 0.6353 & 0.6473 & 0.6513 & 0.6590 & 0.6632 \\
SE & 0.6248 & 0.6305 & 0.6340 & 0.6375 & 0.6410 & 0.6422 & -- \\
SNNE & 0.6280 & 0.6615 & 0.6785 & 0.6904 & 0.7032 & 0.7210 & 0.7278 \\
SD & 0.5849 & 0.5900 & 0.5864 & 0.5950 & 0.5936 & 0.5941 & -- \\
SGD & 0.6519 & 0.6735 & 0.6894 & 0.6946 & 0.7031 & 0.7150 & 0.7220 \\
KLE & 0.5880 & 0.6233 & 0.6487 & 0.6661 & 0.6803 & 0.6962 & 0.7052 \\
SentSAR & 0.6150 & 0.6217 & 0.6259 & 0.6393 & 0.6418 & 0.6493 & 0.6540 \\
Degree & 0.6274 & 0.6306 & 0.6324 & 0.6422 & 0.6473 & 0.6555 & -- \\
EigV & 0.6465 & 0.6726 & 0.6770 & 0.6958 & 0.6911 & 0.7025 & 0.7000 \\
CoCoA-MaxProb & 0.6557 & 0.6704 & 0.6805 & 0.6821 & 0.6861 & 0.6904 & 0.6935 \\
CoCoA-PPL & 0.6628 & 0.6756 & 0.6840 & 0.6834 & 0.6875 & 0.6915 & 0.6943 \\
UProp & 0.6247 & 0.6374 & 0.6448 & 0.6556 & 0.6623 & 0.6709 & -- \\
SAUP & 0.6245 & 0.6314 & 0.6360 & 0.6478 & 0.6518 & 0.6605 & 0.6652 \\
\bottomrule
\end{tabular}\end{table}

\begin{table}[!htbp]\TURFTableFont{tab:primary_native_aupr}
\centering\setlength{\tabcolsep}{4pt}
\caption{\sharedrev{\textbf{AUPR with each method on its own supported records.} Each mean equally weights 36 settings. WebShop uses fixed-request rollouts and full-16 labels, without explicit severity in TURF. Other environments retain the native inputs and labels of each method. A dash denotes incomplete four-environment support.}}
\label{tab:primary_native_aupr}
\color{black}\begin{tabular}{lrrrrrrr}
\toprule
Method & $B=2$ & $B=3$ & $B=4$ & $B=6$ & $B=8$ & $B=12$ & $B=16$ \\
\midrule
TURF-Fixed & 0.8112 & 0.8303 & 0.8392 & 0.8469 & 0.8534 & 0.8624 & 0.8647 \\
TURF-Adaptive & 0.8112 & 0.8303 & 0.8392 & 0.8465 & 0.8529 & 0.8599 & 0.8618 \\
PPL & 0.7428 & 0.7504 & 0.7500 & 0.7561 & 0.7562 & 0.7574 & 0.7595 \\
LS & 0.7476 & 0.7508 & 0.7496 & 0.7529 & 0.7542 & 0.7547 & -- \\
PE & 0.7539 & 0.7580 & 0.7628 & 0.7738 & 0.7744 & 0.7798 & 0.7826 \\
SE & 0.7492 & 0.7539 & 0.7563 & 0.7592 & 0.7609 & 0.7607 & -- \\
SNNE & 0.7287 & 0.7588 & 0.7733 & 0.7872 & 0.7976 & 0.8107 & 0.8159 \\
SD & 0.7220 & 0.7250 & 0.7234 & 0.7257 & 0.7262 & 0.7256 & -- \\
SGD & 0.7738 & 0.7953 & 0.8099 & 0.8108 & 0.8170 & 0.8261 & 0.8311 \\
KLE & 0.7148 & 0.7373 & 0.7579 & 0.7750 & 0.7863 & 0.8014 & 0.8083 \\
SentSAR & 0.7548 & 0.7585 & 0.7620 & 0.7717 & 0.7711 & 0.7763 & 0.7798 \\
Degree & 0.7671 & 0.7707 & 0.7705 & 0.7785 & 0.7837 & 0.7942 & -- \\
EigV & 0.7640 & 0.7871 & 0.7947 & 0.8019 & 0.8058 & 0.8139 & 0.8164 \\
CoCoA-MaxProb & 0.7776 & 0.7879 & 0.7955 & 0.7959 & 0.7979 & 0.7996 & 0.8004 \\
CoCoA-PPL & 0.7849 & 0.7927 & 0.7987 & 0.7973 & 0.7994 & 0.8005 & 0.8015 \\
UProp & 0.7617 & 0.7679 & 0.7728 & 0.7810 & 0.7848 & 0.7959 & -- \\
SAUP & 0.7526 & 0.7574 & 0.7628 & 0.7752 & 0.7760 & 0.7816 & 0.7857 \\
\bottomrule
\end{tabular}\end{table}

\begin{figure}[!htbp]\centering
\includegraphics[width=\linewidth,trim=22bp 0bp 4bp 0bp,clip]{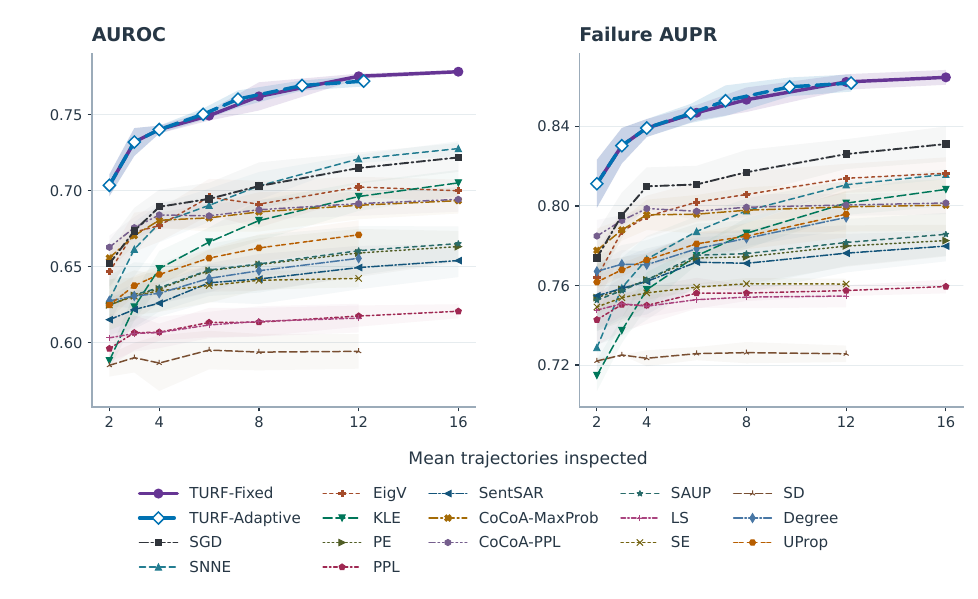}
\caption{\sharedrev{Macro-averaged curves on each method's own supported records. Both metrics equally weight 36 settings; the x-axis is realized mean rollout count, with a nominal-budget fallback when unavailable. Shading is one sample standard deviation over three seed means, not a paired confidence interval.}}\label{fig:fournative}\end{figure}
\begin{figure}[!htbp]\centering
\includegraphics[width=\linewidth]{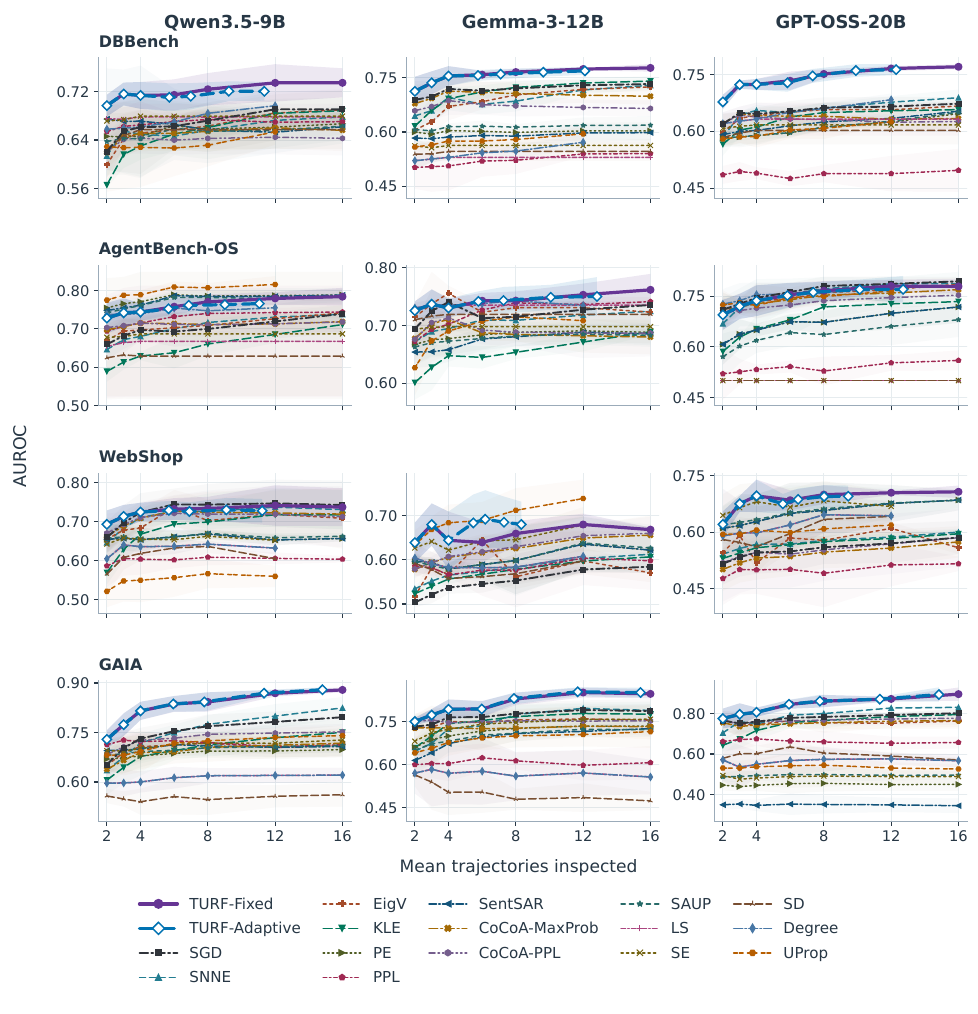}
\caption{\sharedrev{Native-support failure AUROC by environment and backbone, averaged across seeds. Shading is one sample standard deviation over three seeds. WebShop uses fixed-request inputs and has no four-candidate endpoint at $B=16$.}}\label{fig:fournativeroc}\end{figure}
\begin{figure}[!htbp]\centering
\includegraphics[width=\linewidth]{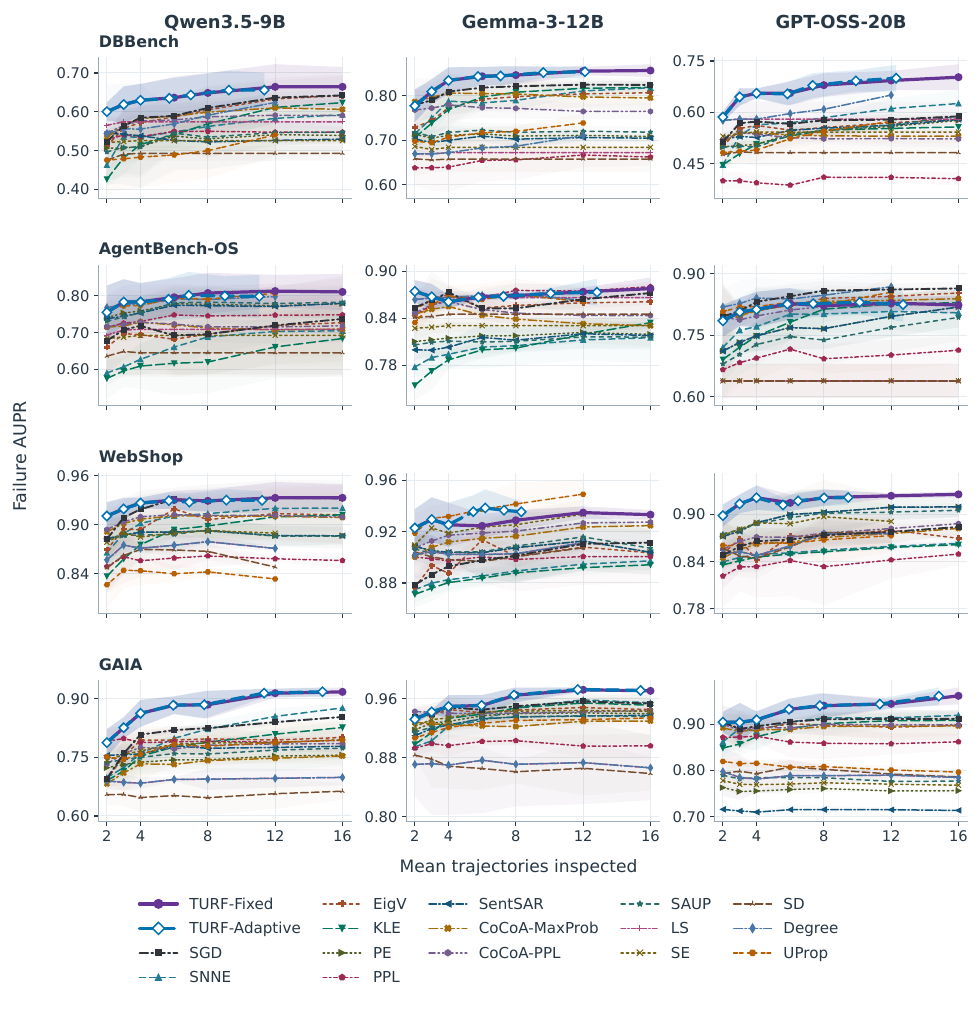}
\caption{\sharedrev{Native-support failure AUPR by environment and backbone, averaged across seeds. Shading is one sample standard deviation over three seeds. Methods may score different records or native targets; between-curve gaps are not paired effects.}}\label{fig:fournativeap}\end{figure}

\clearpage
\section{Components, Stopping, and Additional Controls}\label{app:turf-ablation}\label{app:turf-adaptive-efficiency}
\subsection{\texorpdfstring{\sharedrev{Broader 6,991-Record Cohort: Sampling, Components, and Sensitivity}}{Broader 6,991-Record Cohort: Sampling, Components, and Sensitivity}}\label{app:repaired-components}
\begin{table}[!htbp]\TURFTableFont{tab:repaired-fixed-components}
\centering
\caption{\sharedrev{Adding semantic risk on the broader 6,991-record cohort.} Entries are TURF-Fixed minus count-only TURF in percentage points, with pointwise paired 95\% intervals. Both scores use the same first $B$ rollouts, the same buckets, and the fixed full-pool labels, without a severity term. Intervals use 5,000 paired task-ID resamples with scores and ranks held fixed.}
\label{tab:repaired-fixed-components}
\begingroup
\setlength{\tabcolsep}{4pt}
\begin{tabular}{lrrrr}
\toprule
& \multicolumn{2}{c}{$B=8$} & \multicolumn{2}{c}{$B=16$} \\
\cmidrule(lr){2-3}\cmidrule(lr){4-5}
Scope & $\Delta$AUROC & $\Delta$AUPR & $\Delta$AUROC & $\Delta$AUPR \\
\midrule
Four-environment macro & $+0.62$ [$-0.25$, $1.49$] & $+0.79$ [$0.10$, $1.48$] & $+0.74$ [$-0.06$, $1.55$] & $+1.12$ [$0.38$, $1.85$] \\
DBBench & $-0.25$ [$-1.92$, $1.42$] & $+1.23$ [$-0.93$, $3.30$] & $+0.46$ [$-1.25$, $2.11$] & $+2.30$ [$0.04$, $4.65$] \\
AgentBench-OS & $+1.53$ [$0.30$, $2.69$] & $+1.50$ [$0.13$, $2.73$] & $+1.53$ [$0.38$, $2.61$] & $+1.95$ [$0.23$, $3.35$] \\
WebShop & $+1.84$ [$-0.50$, $4.26$] & $+0.44$ [$-0.11$, $1.00$] & $+2.18$ [$0.01$, $4.34$] & $+0.62$ [$0.08$, $1.15$] \\
GAIA & $-0.66$ [$-2.17$, $0.81$] & $-0.02$ [$-1.31$, $1.14$] & $-1.21$ [$-2.34$, $0.04$] & $-0.37$ [$-1.23$, $0.49$] \\
\bottomrule
\end{tabular}
\endgroup
\end{table}

All analyses in this subsection use \sharedrev{the broader 6,991 matched records} with fixed full-pool labels and no severity term. Reference ranks are recomputed within each setting on the prefixes selected by each policy or randomized schedule, and metrics are then restricted to the matched records. \sharedrev{Appendix~\ref{app:broad-diagnostics} retains the original composite figures on these records; main Figures~\ref{fig:main-allocation} and~\ref{fig:main-components} use the smaller shared cohort.}
\begin{figure}[!htbp]\centering
\includegraphics[width=\linewidth,trim=19bp 0bp 1bp 0bp,clip]{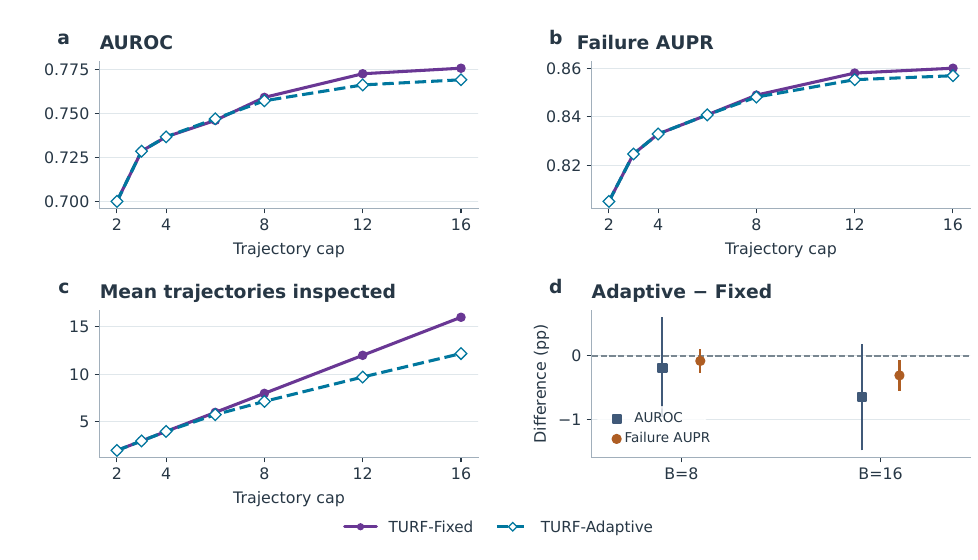}
\caption{\textbf{Adaptive against Fixed at the same budget.} \sharedrev{The broader-coverage stopping comparison at all seven budgets on 6,991 matched records} (36 equally weighted settings). Differences are Adaptive minus Fixed; paired pointwise 95\% task-bootstrap intervals are shown at $B=8,16$. Rollout use is counted in replay and is not elapsed time.}\label{fig:repaired-same-cap-detail}\end{figure}
\begin{figure}[!htbp]\centering
\includegraphics[width=\linewidth]{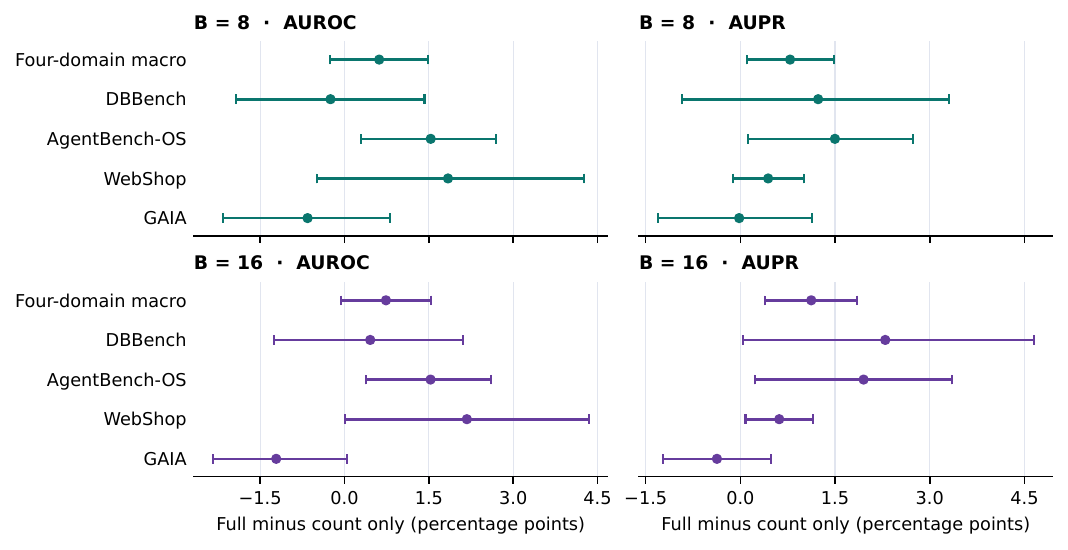}
\caption{\textbf{Adding semantic risk on identical prefixes.} TURF-Fixed minus count-only TURF in AUROC and failure AUPR on the matched records. Positive values favor fusion. Error bars are paired pointwise 95\% task-bootstrap intervals.}\label{fig:repaired-fixed-component-detail}\end{figure}

\begin{figure}[!htbp]\centering
\includegraphics[width=\linewidth,trim=49bp 0bp 5bp 0bp,clip]{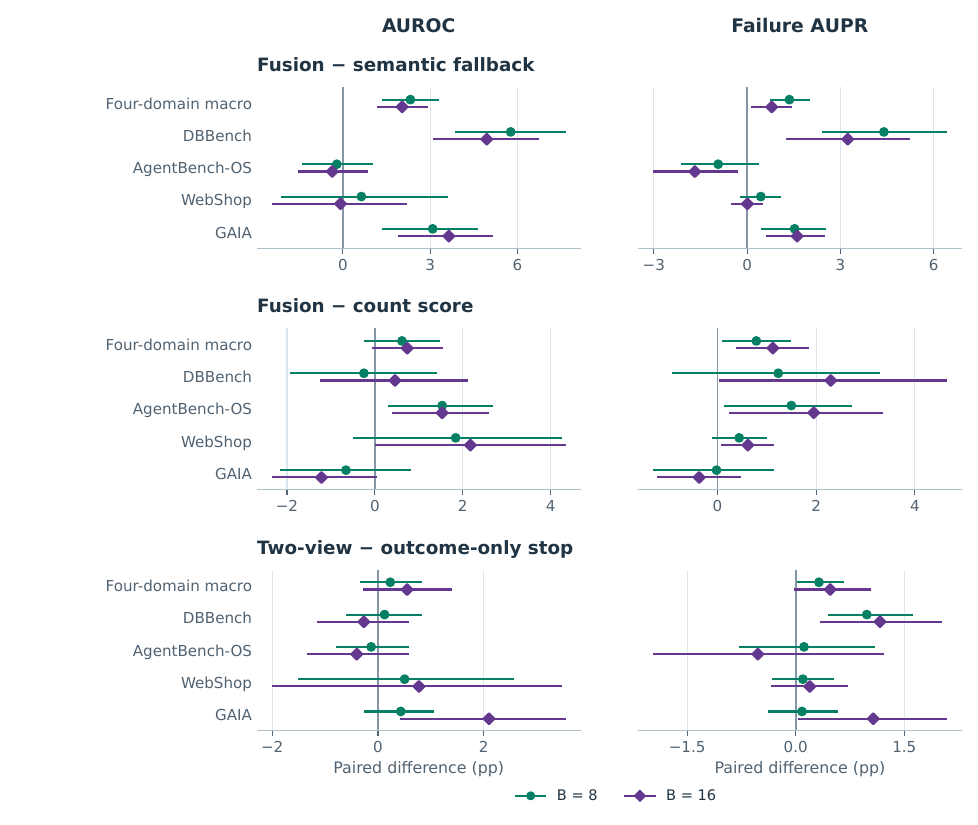}
\caption{\textbf{Scoring and stopping contrasts by environment.} The first two rows compare mean-rank fusion with each single-signal scorer on identical prefixes. The last row compares two-view stopping with outcome-only stopping at matched rollout totals, both scored by count risk alone. Positive values favor the first-named arm; bars are pointwise paired 95\% task-bootstrap intervals at $B=8,16$. Labels and records are shared within each contrast.}\label{fig:repaired-components-by-domain}\end{figure}

The controls in \sharedrev{Figure~\ref{fig:broad-allocation}} hold the full scorer fixed and vary which tasks receive more rollouts. A separate contrast isolates the semantic view of the stopping rule (Figure~\ref{fig:repaired-components-by-domain} and Table~\ref{tab:repaired-component-detail-3}). It scores every task by count risk alone and compares two-view stopping with outcome-only stopping. The outcome-only policy receives additional rollouts at random, without reference to labels, until its total on the matched records equals the two-view policy's in each setting; metrics are averaged over 20 such schedules. Two-view stopping adds 0.32 AUPR points at $B=8$ [0.02, 0.66] and is inconclusive at $B=16$. Equal rollout counts do not imply equal NLI cost.

For \sharedrev{Figure~\ref{fig:broad-allocation}(d) and its shared-cohort counterpart, Figure~\ref{fig:main-allocation}(d)}, we count the recorded decisions along each scored rollout, excluding forced terminal steps. A setting's step reduction is one minus the ratio of Adaptive's total steps to Fixed's on the same records. We average the reductions over settings and resample paired task IDs for the intervals.
\begin{table}[!htbp]\TURFTableFont{tab:repaired-allocation-contrasts}\centering
\caption{Sampling policies at matched rollout use: TURF-Adaptive minus each control in percentage points on the 6,991 matched records. The pointwise descriptive 95\% intervals resample the four environments, not individual tasks. \emph{Max cost error} is the largest absolute difference in mean rollouts within a setting.}
\label{tab:repaired-allocation-contrasts}
\begingroup
\setlength{\tabcolsep}{4pt}\begin{tabular}{rlrrr}
\toprule
Budget & Allocation control & AUROC & AUPR & Max cost error \\
\midrule
6 & Fixed mixture & +0.14 [-0.15, +0.33] & +0.19 [+0.06, +0.38] & 0.011 \\
 & Shuffled lengths & +0.16 [-0.13, +0.38] & +0.20 [+0.03, +0.43] & 0.000 \\
 & Outcome stability & +0.12 [-0.22, +0.41] & +0.02 [-0.11, +0.11] & 0.012 \\
 & Outcome dominance & +0.07 [-0.21, +0.32] & -0.01 [-0.11, +0.07] & 0.011 \\
\addlinespace[2pt]
8 & Fixed mixture & +0.26 [-0.28, +0.76] & +0.32 [+0.16, +0.49] & 0.008 \\
 & Shuffled lengths & +0.25 [-0.15, +0.49] & +0.30 [+0.20, +0.48] & 0.000 \\
 & Outcome stability & +0.38 [-0.00, +1.00] & +0.24 [+0.12, +0.35] & 0.010 \\
 & Outcome dominance & +0.38 [-0.09, +1.08] & +0.19 [+0.07, +0.28] & 0.018 \\
\addlinespace[2pt]
12 & Fixed mixture & -0.09 [-0.65, +0.39] & +0.18 [-0.14, +0.49] & 0.009 \\
 & Shuffled lengths & +0.25 [+0.01, +0.53] & +0.30 [+0.17, +0.46] & 0.000 \\
 & Outcome stability & +0.08 [-0.49, +0.68] & +0.10 [-0.14, +0.31] & 0.029 \\
 & Outcome dominance & +0.29 [-0.17, +0.96] & +0.08 [-0.08, +0.24] & 0.035 \\
\addlinespace[2pt]
16 & Fixed mixture & -0.05 [-0.68, +0.57] & +0.04 [-0.23, +0.24] & 0.006 \\
 & Shuffled lengths & +0.36 [-0.02, +0.74] & +0.32 [+0.06, +0.58] & 0.000 \\
 & Outcome stability & -0.34 [-0.75, +0.07] & -0.09 [-0.44, +0.10] & 0.011 \\
 & Outcome dominance & +0.10 [-0.29, +0.42] & +0.04 [-0.19, +0.23] & 0.024 \\
\bottomrule
\end{tabular}\endgroup
\end{table}

\sharedrev{Table~\ref{tab:repaired-fixed-components} reports the fusion-versus-count-only results.}
\begin{table}[!htbp]\TURFTableFont{tab:repaired-component-detail-1}
\centering
\setlength{\tabcolsep}{4pt}
\caption{Fusion minus the semantic-only scorer (with count fallback) on matched records. Differences in percentage points with pointwise paired 95\% intervals.}
\label{tab:repaired-component-detail-1}
\begingroup
\begin{tabular}{lrrrr}
\toprule
& \multicolumn{2}{c}{$B=8$} & \multicolumn{2}{c}{$B=16$} \\
\cmidrule(lr){2-3}\cmidrule(lr){4-5}
Environment & AUROC & AUPR & AUROC & AUPR \\
\midrule
Four-environment macro & +2.32 [+1.36, +3.29] & +1.36 [+0.73, +2.03] & +2.04 [+1.17, +2.94] & +0.79 [+0.13, +1.43] \\
DBBench & +5.77 [+3.87, +7.66] & +4.40 [+2.42, +6.42] & +4.95 [+3.10, +6.75] & +3.24 [+1.24, +5.22] \\
AgentBench-OS & -0.21 [-1.40, +1.03] & -0.93 [-2.12, +0.39] & -0.36 [-1.53, +0.88] & -1.68 [-3.03, -0.29] \\
WebShop & +0.64 [-2.14, +3.62] & +0.44 [-0.22, +1.09] & -0.08 [-2.44, +2.21] & +0.01 [-0.51, +0.50] \\
GAIA & +3.09 [+1.34, +4.65] & +1.53 [+0.45, +2.54] & +3.65 [+1.90, +5.16] & +1.61 [+0.62, +2.49] \\
\bottomrule
\end{tabular}\endgroup
\end{table}

\begin{table}[!htbp]\TURFTableFont{tab:repaired-component-detail-3}
\centering
\setlength{\tabcolsep}{4pt}
\caption{Two-view minus outcome-only stopping at matched rollout totals, both scored by count risk alone, on matched records. Differences in percentage points with pointwise paired 95\% intervals.}
\label{tab:repaired-component-detail-3}
\begingroup
\begin{tabular}{lrrrr}
\toprule
& \multicolumn{2}{c}{$B=8$} & \multicolumn{2}{c}{$B=16$} \\
\cmidrule(lr){2-3}\cmidrule(lr){4-5}
Environment & AUROC & AUPR & AUROC & AUPR \\
\midrule
Four-environment macro & +0.23 [-0.34, +0.84] & +0.32 [+0.02, +0.66] & +0.55 [-0.29, +1.41] & +0.48 [-0.03, +1.03] \\
DBBench & +0.12 [-0.61, +0.83] & +0.98 [+0.44, +1.63] & -0.27 [-1.15, +0.59] & +1.16 [+0.33, +2.02] \\
AgentBench-OS & -0.13 [-0.80, +0.58] & +0.11 [-0.79, +1.10] & -0.40 [-1.35, +0.59] & -0.52 [-1.97, +1.22] \\
WebShop & +0.50 [-1.51, +2.56] & +0.10 [-0.33, +0.53] & +0.77 [-2.01, +3.47] & +0.19 [-0.34, +0.72] \\
GAIA & +0.43 [-0.27, +1.07] & +0.09 [-0.38, +0.58] & +2.10 [+0.42, +3.55] & +1.07 [+0.04, +2.09] \\
\bottomrule
\end{tabular}\endgroup
\end{table}

\paragraph{One-factor sensitivity at the defaults.}
Each sweep varies one setting and keeps the others at their defaults; none was used to choose a new default. For the pseudo-count $\beta$ and the penalty $\kappa$, the 16 scored rollouts, the semantic risks, and the surprisal tie-breaker are held fixed. In the sweep over the entailment cutoff $\eta$ the selected prefixes can change; each control then uses the same scorer and the same total number of rollouts as Adaptive at that cutoff.
\begin{figure}[!htbp]\centering
\includegraphics[width=\linewidth,trim=17bp 0bp 2bp 0bp,clip]{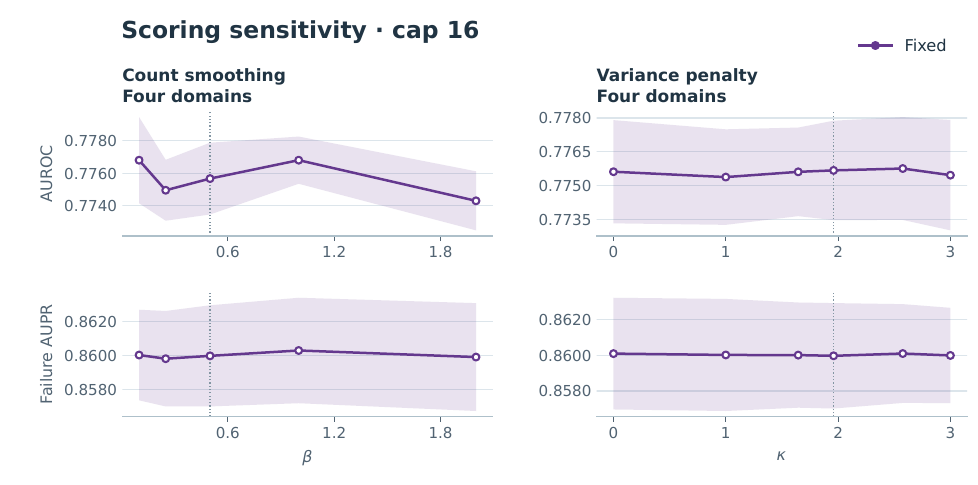}
\caption{\textbf{Sensitivity to the pseudo-count and the variance penalty at $B=16$.} AUROC and failure AUPR, macro-averaged over 36 settings on the matched records. Vertical markers show the defaults; shading is one standard deviation across the three seed-level macro means, not a confidence interval.}\label{fig:repaired-scoring-sensitivity}\end{figure}
\begin{figure}[!htbp]\centering
\includegraphics[width=\linewidth,trim=15bp 0bp 2bp 0bp,clip]{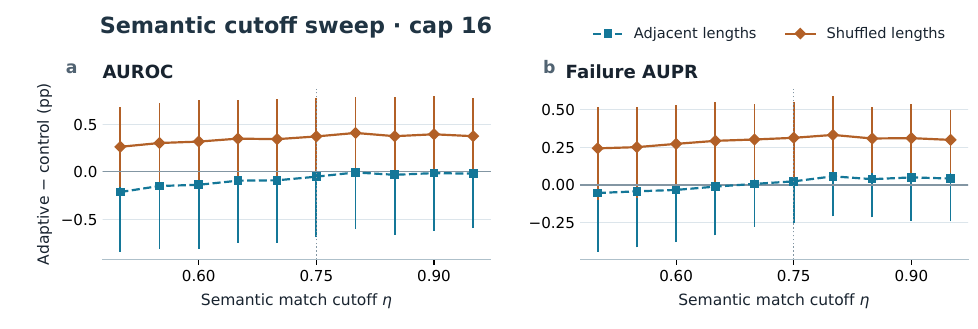}
\caption{\textbf{Sensitivity to the semantic-match cutoff at $B=16$.} \sharedrev{The broader repaired cohort comprises 6,991 matched records; the WebShop score has no explicit severity term.} Adaptive minus each control in AUROC and failure AUPR (percentage points), with the mean-rank scorer fixed. The adjacent-length control assigns adjacent fixed lengths that match Adaptive's total number of rollouts exactly; the shuffled-length control permutes Adaptive's lengths within evaluation strata. Results average 100 random schedules. Bars are pointwise descriptive 95\% intervals from resampling the four environments; the vertical line marks the default.}\label{fig:repaired-eta-sensitivity}\end{figure}

\subsection{\sharedrev{Fixed-Request WebShop: Separating Scoring from Stopping}}\label{app:turf-matched-controls}

\sharedrev{These contrasts use all 7,047 records (36 settings), rather than the 6,854-record main or 6,991-record broader matched comparison. WebShop uses the fixed-request archive and no explicit severity term. The scoring contrasts change the score on identical prefixes. The stopping contrast keeps count-only scoring fixed and reallocates rollouts: each of 20 label-blind random top-ups matches the two-view policy’s rollout total within every setting, not task by task. We average metrics over schedules. Equal rollout totals do not imply equal NLI cost (Table~\ref{tab:four-component-effects}).}
\begin{table}[!htbp]\TURFTableFont{tab:four-component-effects}\centering
\setlength{\tabcolsep}{5pt}

\caption{\sharedrev{\textbf{Semantic scoring versus semantic stopping on all 7,047 records.} Fusion minus count risk compares scores on the same Fixed or Adaptive prefix. The stopping row compares two-view stopping with outcome-only stopping plus random additional rollouts, with count-only scoring and identical rollout totals within each setting. No arm uses explicit WebShop severity. Entries are percentage points with paired pointwise basic 95\% intervals from 5,000 within-environment task-ID resamples; equal rollout totals do not equalize NLI cost.}}
\label{tab:four-component-effects}
\begin{tabular}{@{}lrcc@{}}\toprule
Contrast & $B$ & $\Delta$AUROC [95\% CI], pp & $\Delta$AUPR [95\% CI], pp \\\midrule
\sharedrev{Fusion, fixed prefix} & \sharedrev{8} & \sharedrev{\(+0.61\;[-0.27,\,+1.48]\)} & \sharedrev{\(+0.75\;[+0.07,\,+1.44]\)} \\
 & \sharedrev{16} & \sharedrev{\(+0.74\;[-0.06,\,+1.52]\)} & \sharedrev{\(+1.11\;[+0.43,\,+1.84]\)} \\
\sharedrev{Fusion, Adaptive prefix} & \sharedrev{8} & \sharedrev{\(+0.74\;[-0.23,\,+1.73]\)} & \sharedrev{\(+0.70\;[+0.03,\,+1.36]\)} \\
 & \sharedrev{16} & \sharedrev{\(+0.73\;[-0.21,\,+1.70]\)} & \sharedrev{\(+0.93\;[+0.31,\,+1.61]\)} \\
\sharedrev{Two-view stopping, count score} & \sharedrev{8} & \sharedrev{\(+0.24\;[-0.35,\,+0.82]\)} & \sharedrev{\(+0.29\;[-0.01,\,+0.62]\)} \\
 & \sharedrev{16} & \sharedrev{\(+0.51\;[-0.35,\,+1.33]\)} & \sharedrev{\(+0.44\;[-0.04,\,+0.98]\)} \\
\bottomrule\end{tabular}

\end{table}

\begin{figure}[!htbp]\centering
\includegraphics[width=\linewidth]{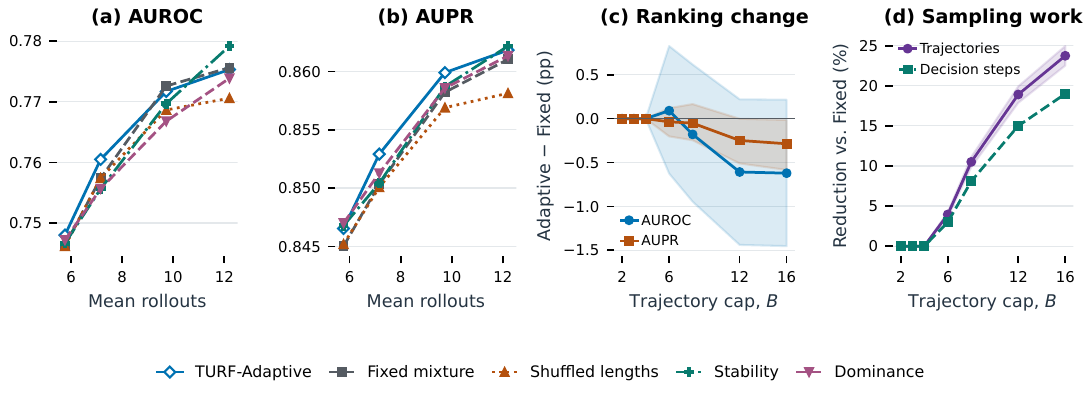}
\caption{\sharedrev{Allocation and sampling work on all 7,047 primary records (36 equally weighted settings). (a,b) AUROC/AUPR versus mean rollouts at caps 6, 8, 12, and 16 under the same scorer. Shuffling preserves the within-setting length distribution; the other controls match mean rollouts approximately. (c) Adaptive minus Fixed at the same cap, in percentage points. (d) Reductions in rollouts and recorded decision steps. Shading gives paired, pointwise 95\% task-ID bootstrap intervals (5,000 resamples); the step series has no interval. Costs are replayed prefix counts, not live timings.}}\label{fig:archival-allocation-panels}\end{figure}
\begin{figure}[!htbp]\centering
\includegraphics[width=\linewidth]{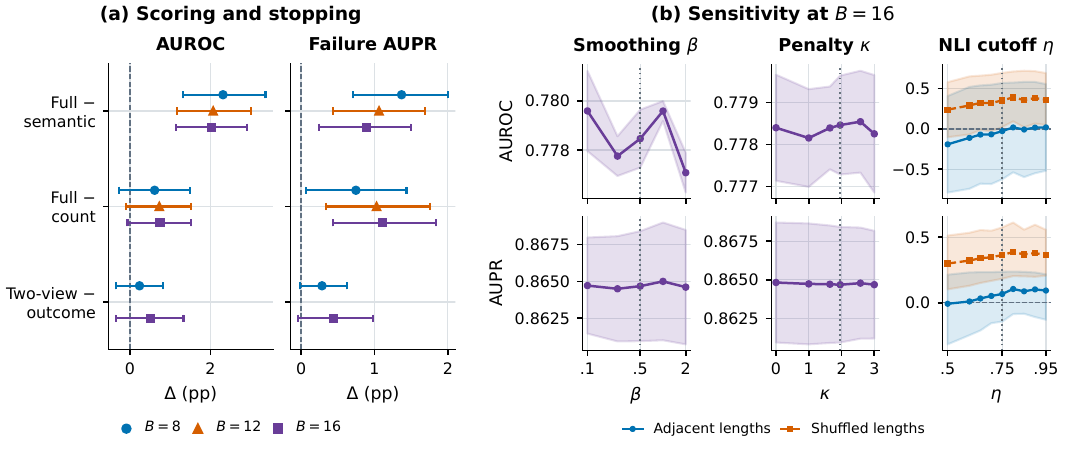}
\caption{\sharedrev{\textbf{Scoring, stopping and sensitivity on 7,047 records.} (a) Fixed mean rank minus each single-view score at $B=8,12,16$, or two-view minus outcome-only stopping at matched rollout totals at $B=8,16$, in points, with paired pointwise 95\% task-bootstrap intervals. (b) At $B=16$, Fixed under count smoothing and variance-penalty sweeps (shading: one SD across three seed means), and Adaptive minus adjacent-length or shuffled-length controls across NLI cutoffs (pp; pointwise descriptive 95\% four-environment bootstrap bands). Dotted lines mark defaults. No explicit WebShop severity.}}\label{fig:archival-component-sweeps}\end{figure}
\begin{figure}[!htbp]\centering
\includegraphics[width=\linewidth]{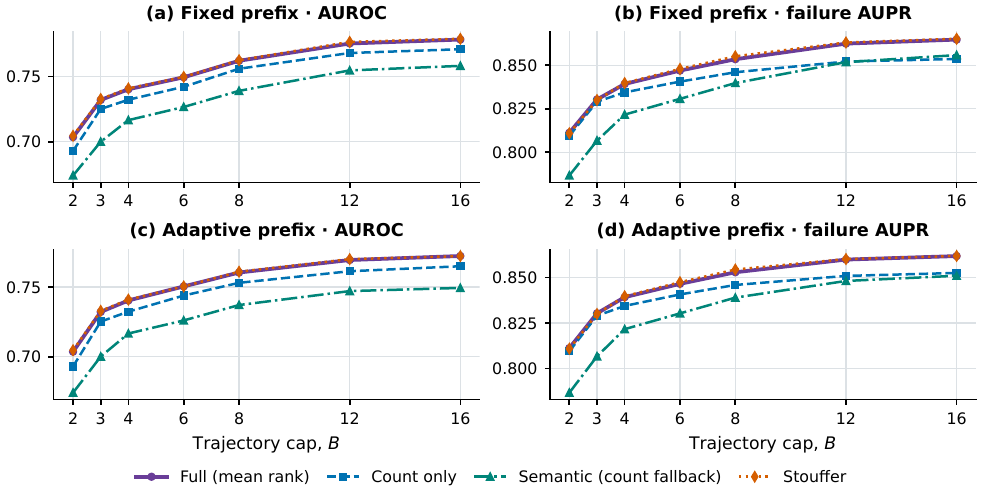}
\caption{\sharedrev{\textbf{Component scores across budgets on the fixed-request archive.} Mean-rank fusion, count only, semantic only with count fallback, and Stouffer are compared on identical Fixed or Adaptive prefixes. Each curve is an equal average over 36 settings; no score adds explicit WebShop severity. AUPR is failure average precision.}}\label{fig:fourcurves}\end{figure}
\par\noindent\begin{minipage}{\linewidth}\smallskip\paragraph{Does it matter which tasks get extra rollouts?}
\sharedrev{With the same TURF-Rank scorer in every arm, we compare Adaptive with the fixed-mixture, stability, dominance, and shuffled-length controls. Shuffling reassigns Adaptive's prefix lengths within each setting, preserving its total. At $B=16$, Adaptive minus shuffled lengths is +0.38 [+0.03, +0.73] AUROC points and +0.37 [+0.18, +0.61] AUPR points. The estimates depend on the control; intervals here describe variation across four environments, not individual task IDs.}
\par\end{minipage}\par
\begin{table}[!htbp]\TURFTableFont{tab:primary_allocation_controls}
\centering

\setlength{\tabcolsep}{4pt}
\caption{\sharedrev{\textbf{Allocation controls on the fixed-request primary archive.} TURF-Adaptive minus each control in percentage points, averaging 36 settings on 7,047 records. Every schedule applies the same no-severity TURF-Rank score at its selected prefixes. Brackets are descriptive pointwise 95\% intervals over 50,000 paired resamples of the four environments. Shuffling preserves total rollouts exactly within each setting; the other controls match the mean in expectation.}}
\label{tab:primary_allocation_controls}
\begin{tabular}{rlcc}
\toprule
Budget & Allocation control & $\Delta$AUROC [95\% interval] & $\Delta$AUPR [95\% interval] \\
\midrule
\sharedrev{6} & \sharedrev{Fixed mixture} & \sharedrev{+0.14 [-0.15, +0.32]} & \sharedrev{+0.15 [+0.06, +0.26]} \\
\sharedrev{6} & \sharedrev{Shuffled lengths} & \sharedrev{+0.15 [-0.15, +0.34]} & \sharedrev{+0.13 [+0.02, +0.24]} \\
\sharedrev{6} & \sharedrev{Outcome stability} & \sharedrev{+0.11 [-0.23, +0.41]} & \sharedrev{-0.02 [-0.12, +0.06]} \\
\sharedrev{6} & \sharedrev{Outcome dominance} & \sharedrev{+0.07 [-0.22, +0.31]} & \sharedrev{-0.05 [-0.12, +0.03]} \\
\sharedrev{8} & \sharedrev{Fixed mixture} & \sharedrev{+0.25 [-0.28, +0.75]} & \sharedrev{+0.26 [+0.15, +0.32]} \\
\sharedrev{8} & \sharedrev{Shuffled lengths} & \sharedrev{+0.25 [-0.14, +0.49]} & \sharedrev{+0.28 [+0.21, +0.43]} \\
\sharedrev{8} & \sharedrev{Outcome stability} & \sharedrev{+0.39 [+0.00, +1.00]} & \sharedrev{+0.25 [+0.12, +0.38]} \\
\sharedrev{8} & \sharedrev{Outcome dominance} & \sharedrev{+0.39 [-0.08, +1.08]} & \sharedrev{+0.16 [+0.05, +0.26]} \\
\sharedrev{12} & \sharedrev{Fixed mixture} & \sharedrev{-0.07 [-0.59, +0.38]} & \sharedrev{+0.17 [-0.14, +0.47]} \\
\sharedrev{12} & \sharedrev{Shuffled lengths} & \sharedrev{+0.24 [-0.00, +0.52]} & \sharedrev{+0.30 [+0.18, +0.44]} \\
\sharedrev{12} & \sharedrev{Outcome stability} & \sharedrev{+0.16 [-0.24, +0.68]} & \sharedrev{+0.12 [-0.06, +0.30]} \\
\sharedrev{12} & \sharedrev{Outcome dominance} & \sharedrev{+0.39 [+0.07, +0.97]} & \sharedrev{+0.13 [+0.02, +0.24]} \\
\sharedrev{16} & \sharedrev{Fixed mixture} & \sharedrev{-0.02 [-0.61, +0.56]} & \sharedrev{+0.08 [-0.12, +0.24]} \\
\sharedrev{16} & \sharedrev{Shuffled lengths} & \sharedrev{+0.38 [+0.03, +0.73]} & \sharedrev{+0.37 [+0.18, +0.61]} \\
\sharedrev{16} & \sharedrev{Outcome stability} & \sharedrev{-0.31 [-0.67, +0.06]} & \sharedrev{-0.03 [-0.28, +0.12]} \\
\sharedrev{16} & \sharedrev{Outcome dominance} & \sharedrev{+0.12 [-0.23, +0.42]} & \sharedrev{+0.05 [-0.15, +0.23]} \\
\bottomrule
\end{tabular}
\end{table}

\begin{figure}[!htbp]\centering
\includegraphics[width=\linewidth]{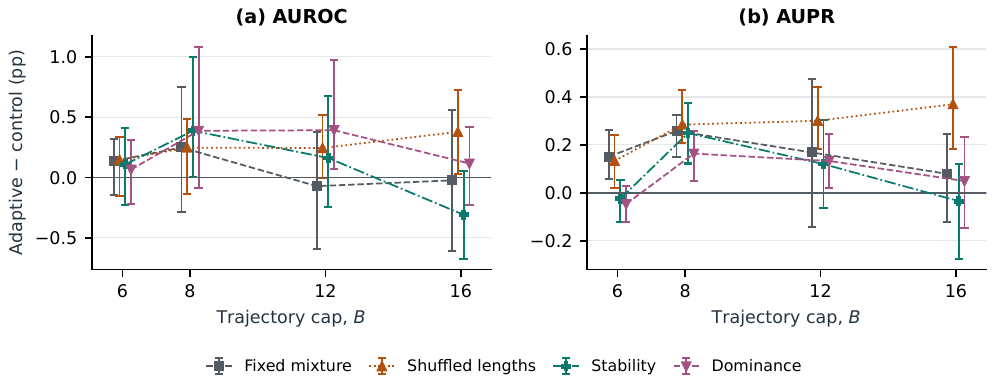}
\caption{\sharedrev{Adaptive minus each of four allocation controls in AUROC and AUPR percentage points on 7,047 fixed-request primary records, with the same mean-rank scorer at each policy's selected prefixes. Whiskers are descriptive pointwise 95\% intervals over 50,000 paired resamples of the four environments.}}\label{fig:fouralloc}\end{figure}

\subsection{\sharedrev{Fixed-Request WebShop: Where Semantic Scoring and Stopping Help}}\label{app:four-dataset-components}

\sharedrev{These comparisons use the fixed full-16 labels on all 7,047 task--setting records, including the fixed-request WebShop data without explicit severity. Each environment equally weights nine backbone--seed settings. Pointwise basic 95\% intervals use 5,000 paired within-environment task-ID resamples, sharing task multiplicities across settings and holding reference ranks fixed. They do not test differences between environments.}

\sharedrev{Tables~\ref{tab:four-dataset-fixed-scoring} and~\ref{tab:four-dataset-adaptive-scoring} change only the score on identical prefixes. AgentBench-OS shows gains on both metrics at both budgets under both policies. WebShop has positive point differences on both metrics: the Fixed intervals exclude zero at $B=16$, but not at $B=8$; the Adaptive intervals include zero at both budgets. DBBench AUPR point differences are positive but uncertain, and GAIA shows no clear benefit. WebShop shopping-progress summaries are used for scoring, not stopping.}
\begin{table}[!htbp]\TURFTableFont{tab:four-dataset-fixed-scoring}\centering
\setlength{\tabcolsep}{5pt}

\caption{\sharedrev{Fixed scoring: mean-rank fusion minus count-only risk on the identical first $B$ rollouts. WebShop uses fixed requests and no explicit severity. Differences are in percentage points (pp); brackets give paired, pointwise 95\% intervals.}}
\label{tab:four-dataset-fixed-scoring}
\begin{tabular}{@{}lrcc@{}}\toprule
Environment & $B$ & $\Delta$AUROC [95\% CI], pp & $\Delta$AUPR [95\% CI], pp \\\midrule
\sharedrev{DBBench} & \sharedrev{8} & \sharedrev{\(-0.25\;[-1.93,\,+1.40]\)} & \sharedrev{\(+1.18\;[-0.96,\,+3.23]\)} \\
 & \sharedrev{16} & \sharedrev{\(+0.46\;[-1.26,\,+2.13]\)} & \sharedrev{\(+2.26\;[-0.04,\,+4.60]\)} \\
\addlinespace[2pt]
\sharedrev{AgentBench-OS} & \sharedrev{8} & \sharedrev{\(+1.52\;[+0.30,\,+2.62]\)} & \sharedrev{\(+1.41\;[+0.28,\,+2.40]\)} \\
 & \sharedrev{16} & \sharedrev{\(+1.53\;[+0.41,\,+2.55]\)} & \sharedrev{\(+1.93\;[+0.55,\,+3.20]\)} \\
\addlinespace[2pt]
\sharedrev{WebShop} & \sharedrev{8} & \sharedrev{\(+1.84\;[-0.57,\,+4.20]\)} & \sharedrev{\(+0.44\;[-0.12,\,+0.99]\)} \\
 & \sharedrev{16} & \sharedrev{\(+2.18\;[+0.04,\,+4.27]\)} & \sharedrev{\(+0.62\;[+0.08,\,+1.14]\)} \\
\addlinespace[2pt]
\sharedrev{GAIA} & \sharedrev{8} & \sharedrev{\(-0.66\;[-2.23,\,+0.83]\)} & \sharedrev{\(-0.04\;[-1.35,\,+1.16]\)} \\
 & \sharedrev{16} & \sharedrev{\(-1.20\;[-2.33,\,+0.08]\)} & \sharedrev{\(-0.36\;[-1.19,\,+0.51]\)} \\

\bottomrule\end{tabular}
\end{table}
\begin{table}[!htbp]\TURFTableFont{tab:four-dataset-adaptive-scoring}\centering
\setlength{\tabcolsep}{5pt}

\caption{\sharedrev{Adaptive scoring: mean-rank fusion minus count-only risk at the identical two-view stop for each task. WebShop uses fixed requests and no explicit severity. Differences are in percentage points (pp); brackets give paired, pointwise 95\% intervals.}}
\label{tab:four-dataset-adaptive-scoring}
\begin{tabular}{@{}lrcc@{}}\toprule
Environment & $B$ & $\Delta$AUROC [95\% CI], pp & $\Delta$AUPR [95\% CI], pp \\\midrule
\sharedrev{DBBench} & \sharedrev{8} & \sharedrev{\(-0.42\;[-1.87,\,+1.04]\)} & \sharedrev{\(+0.69\;[-1.36,\,+2.63]\)} \\
 & \sharedrev{16} & \sharedrev{\(+0.20\;[-1.22,\,+1.62]\)} & \sharedrev{\(+1.28\;[-0.62,\,+3.25]\)} \\
\addlinespace[2pt]
\sharedrev{AgentBench-OS} & \sharedrev{8} & \sharedrev{\(+1.53\;[+0.29,\,+2.75]\)} & \sharedrev{\(+1.48\;[+0.31,\,+2.52]\)} \\
 & \sharedrev{16} & \sharedrev{\(+1.60\;[+0.36,\,+2.85]\)} & \sharedrev{\(+2.10\;[+0.59,\,+3.46]\)} \\
\addlinespace[2pt]
\sharedrev{WebShop} & \sharedrev{8} & \sharedrev{\(+2.45\;[-0.56,\,+5.49]\)} & \sharedrev{\(+0.65\;[-0.07,\,+1.36]\)} \\
 & \sharedrev{16} & \sharedrev{\(+2.28\;[-0.75,\,+5.32]\)} & \sharedrev{\(+0.68\;[-0.11,\,+1.41]\)} \\
\addlinespace[2pt]
\sharedrev{GAIA} & \sharedrev{8} & \sharedrev{\(-0.60\;[-2.15,\,+0.90]\)} & \sharedrev{\(-0.03\;[-1.35,\,+1.17]\)} \\
 & \sharedrev{16} & \sharedrev{\(-1.14\;[-2.27,\,+0.09]\)} & \sharedrev{\(-0.34\;[-1.17,\,+0.52]\)} \\

\bottomrule\end{tabular}
\end{table}
\par\noindent\begin{minipage}{\linewidth}
\sharedrev{Table~\ref{tab:four-dataset-stopping} changes only the stopping rule. Both policies score the selected prefix by count risk. For each of 20 label-blind schedules, we top up outcome-only prefixes at random to match the two-view policy’s total rollout count within every setting, then average the resulting metrics. DBBench AUPR favors two-view stopping at both caps, and GAIA favors it on both metrics at $B=16$. Neither WebShop interval excludes zero at either cap.}
\end{minipage}\par
\begin{table}[!htbp]\TURFTableFont{tab:four-dataset-stopping}\centering
\setlength{\tabcolsep}{5pt}

\caption{\sharedrev{Stopping only: two-view minus outcome-only stopping with random top-up to the same total rollout use within each setting. Both use the count-only final score. WebShop uses fixed requests and no explicit severity. Differences are in percentage points (pp); brackets give paired, pointwise 95\% intervals.}}
\label{tab:four-dataset-stopping}
\begin{tabular}{@{}lrcc@{}}\toprule
Environment & $B$ & $\Delta$AUROC [95\% CI], pp & $\Delta$AUPR [95\% CI], pp \\\midrule
\sharedrev{DBBench} & \sharedrev{8} & \sharedrev{\(+0.12\;[-0.61,\,+0.86]\)} & \sharedrev{\(+0.98\;[+0.40,\,+1.62]\)} \\
 & \sharedrev{16} & \sharedrev{\(-0.27\;[-1.11,\,+0.60]\)} & \sharedrev{\(+1.16\;[+0.35,\,+2.04]\)} \\
\addlinespace[2pt]
\sharedrev{AgentBench-OS} & \sharedrev{8} & \sharedrev{\(-0.13\;[-0.77,\,+0.56]\)} & \sharedrev{\(-0.03\;[-0.91,\,+0.96]\)} \\
 & \sharedrev{16} & \sharedrev{\(-0.50\;[-1.42,\,+0.47]\)} & \sharedrev{\(-0.64\;[-2.01,\,+0.92]\)} \\
\addlinespace[2pt]
\sharedrev{WebShop} & \sharedrev{8} & \sharedrev{\(+0.50\;[-1.49,\,+2.58]\)} & \sharedrev{\(+0.10\;[-0.34,\,+0.54]\)} \\
 & \sharedrev{16} & \sharedrev{\(+0.77\;[-1.94,\,+3.53]\)} & \sharedrev{\(+0.19\;[-0.34,\,+0.73]\)} \\
\addlinespace[2pt]
\sharedrev{GAIA} & \sharedrev{8} & \sharedrev{\(+0.45\;[-0.23,\,+1.07]\)} & \sharedrev{\(+0.10\;[-0.37,\,+0.58]\)} \\
 & \sharedrev{16} & \sharedrev{\(+2.01\;[+0.26,\,+3.44]\)} & \sharedrev{\(+1.04\;[+0.01,\,+2.02]\)} \\

\bottomrule\end{tabular}
\end{table}

\subsection{\sharedrev{Fixed-Request WebShop: Voting and Outcome-Based Controls}}\label{app:four-votes}
Appendix~\ref{app:webshop-severity} gives severity-matched comparisons on the fixed-request WebShop pool.

\sharedrev{We compare TURF-Fixed with scores computed from the same first $B$ rollouts and fixed full-16 labels. Final-answer vote risk is one minus the largest share of identical normalized terminal responses (terminal action text on WebShop). The four execution-bucket controls instead measure dominant share, entropy, top-two gap and agreement with the first bucket, oriented so greater disagreement means higher risk. The first bucket is an input, not the target. Default comparisons have no explicit WebShop severity. In the two named parity controls, the same severity signal is given to both WebShop arms (SGD is WebShop-only). Intervals are pointwise percentiles from 2,000 paired task-ID draws within each environment, shared across backbones, seeds and methods. These comparisons assess failure ranking, not the accuracy of a majority-selected answer.}
\begin{table}[htbp]\TURFTableFont{tab:votes4}\centering\setlength{\tabcolsep}{3pt}
\caption{\sharedrev{TURF-Fixed minus voting controls at $B=4$, in AUROC/AUPR percentage points with paired pointwise 95\% percentile intervals (2,000 task-ID resamples). Six rows average all 36 settings; SGD uses WebShop only. Explicit severity is off except in the two named parity rows, where both WebShop methods receive it.}}\label{tab:votes4}\begin{tabular}{lrr}\toprule
Control & $\Delta$AUROC & $\Delta$AUPR \\\midrule
\sharedrev{Final-answer vote} & \sharedrev{\(+4.34\;[+2.78,\,+5.86]\)} & \sharedrev{\(+5.98\;[+4.97,\,+7.09]\)} \\
\sharedrev{Final-answer vote + WS severity} & \sharedrev{\(+2.78\;[+1.58,\,+4.00]\)} & \sharedrev{\(+5.20\;[+4.23,\,+6.26]\)} \\
\sharedrev{Outcome dominance} & \sharedrev{\(+2.81\;[+1.47,\,+4.05]\)} & \sharedrev{\(+4.73\;[+3.91,\,+5.72]\)} \\
\sharedrev{Outcome entropy} & \sharedrev{\(+2.58\;[+1.29,\,+3.81]\)} & \sharedrev{\(+4.35\;[+3.55,\,+5.33]\)} \\
\sharedrev{Outcome top-two gap} & \sharedrev{\(+3.51\;[+2.09,\,+4.88]\)} & \sharedrev{\(+5.58\;[+4.67,\,+6.63]\)} \\
\sharedrev{Outcome anchor disagreement} & \sharedrev{\(+4.48\;[+2.93,\,+5.93]\)} & \sharedrev{\(+5.88\;[+4.93,\,+7.03]\)} \\
\sharedrev{SGD + severity (WebShop only)} & \sharedrev{\(+4.17\;[-0.80,\,+9.06]\)} & \sharedrev{\(+1.37\;[-0.05,\,+2.77]\)} \\
\bottomrule\end{tabular}\end{table}

\begin{table}[htbp]\TURFTableFont{tab:votes8}\centering\setlength{\tabcolsep}{3pt}
\caption{\sharedrev{TURF-Fixed minus voting controls at $B=8$, in AUROC/AUPR percentage points with paired pointwise 95\% percentile intervals (2,000 task-ID resamples). Six rows average all 36 settings; SGD uses WebShop only. Explicit severity is off except in the two named parity rows, where both WebShop methods receive it.}}\label{tab:votes8}\begin{tabular}{lrr}\toprule
Control & $\Delta$AUROC & $\Delta$AUPR \\\midrule
\sharedrev{Final-answer vote} & \sharedrev{\(+4.32\;[+2.79,\,+5.82]\)} & \sharedrev{\(+5.17\;[+4.13,\,+6.35]\)} \\
\sharedrev{Final-answer vote + WS severity} & \sharedrev{\(+2.88\;[+1.74,\,+4.04]\)} & \sharedrev{\(+4.43\;[+3.48,\,+5.56]\)} \\
\sharedrev{Outcome dominance} & \sharedrev{\(+2.02\;[+0.79,\,+3.15]\)} & \sharedrev{\(+3.52\;[+2.71,\,+4.43]\)} \\
\sharedrev{Outcome entropy} & \sharedrev{\(+1.51\;[+0.46,\,+2.54]\)} & \sharedrev{\(+2.81\;[+1.99,\,+3.67]\)} \\
\sharedrev{Outcome top-two gap} & \sharedrev{\(+4.09\;[+2.46,\,+5.60]\)} & \sharedrev{\(+5.78\;[+4.64,\,+6.99]\)} \\
\sharedrev{Outcome anchor disagreement} & \sharedrev{\(+5.04\;[+3.54,\,+6.37]\)} & \sharedrev{\(+5.97\;[+4.89,\,+7.14]\)} \\
\sharedrev{SGD + severity (WebShop only)} & \sharedrev{\(+3.47\;[-0.60,\,+7.48]\)} & \sharedrev{\(+1.15\;[-0.13,\,+2.37]\)} \\
\bottomrule\end{tabular}\end{table}

\begin{table}[htbp]\TURFTableFont{tab:votes16}\centering\setlength{\tabcolsep}{3pt}
\caption{\sharedrev{TURF-Fixed minus voting controls at $B=16$, in AUROC/AUPR percentage points with paired pointwise 95\% percentile intervals (2,000 task-ID resamples). Six rows average all 36 settings; SGD uses WebShop only. Explicit severity is off except in the two named parity rows, where both WebShop methods receive it.}}\label{tab:votes16}\begin{tabular}{lrr}\toprule
Control & $\Delta$AUROC & $\Delta$AUPR \\\midrule
\sharedrev{Final-answer vote} & \sharedrev{\(+3.39\;[+2.03,\,+4.72]\)} & \sharedrev{\(+3.94\;[+2.92,\,+5.05]\)} \\
\sharedrev{Final-answer vote + WS severity} & \sharedrev{\(+2.12\;[+1.11,\,+3.15]\)} & \sharedrev{\(+3.20\;[+2.23,\,+4.27]\)} \\
\sharedrev{Outcome dominance} & \sharedrev{\(+1.39\;[+0.27,\,+2.53]\)} & \sharedrev{\(+2.73\;[+1.88,\,+3.61]\)} \\
\sharedrev{Outcome entropy} & \sharedrev{\(+1.11\;[+0.08,\,+2.08]\)} & \sharedrev{\(+2.19\;[+1.40,\,+2.97]\)} \\
\sharedrev{Outcome top-two gap} & \sharedrev{\(+3.17\;[+1.79,\,+4.66]\)} & \sharedrev{\(+4.51\;[+3.42,\,+5.63]\)} \\
\sharedrev{Outcome anchor disagreement} & \sharedrev{\(+5.48\;[+4.00,\,+6.87]\)} & \sharedrev{\(+6.33\;[+5.19,\,+7.52]\)} \\
\sharedrev{SGD + severity (WebShop only)} & \sharedrev{\(+2.27\;[-1.63,\,+6.11]\)} & \sharedrev{\(+0.82\;[-0.35,\,+1.90]\)} \\
\bottomrule\end{tabular}\end{table}

\clearpage
\subsection{\sharedrev{Fixed-Request WebShop: Scoring Ablations and Fusion Rules}}\label{app:restored-components}\suppressfloats[t]

\sharedrev{On the same selected prefixes and full-16 labels, we remove each component in turn and compare mean-rank fusion with Gaussianized-rank Stouffer fusion. Both fusions use the same within-setting reference tasks and prefix-local semantic gate. At $B=8$, Stouffer has a small AUPR advantage; the AUROC interval there and both intervals at $B=16$ include zero. None of these results establishes equivalence.}

\begin{table}[htbp]\TURFTableFont{tab:restored-components}\centering
\caption{\sharedrev{Absolute scores at $B=16$ on all 7,047 records, averaged equally across 36 settings. Within each policy the four scores use identical prefixes. The fixed-request WebShop score has no explicit severity term. The semantic arm falls back to count risk when its selected prefix lacks semantic evidence.}}\label{tab:restored-components}
\begin{tabular}{lrrrr}\toprule & \multicolumn{2}{c}{Fixed} & \multicolumn{2}{c}{Adaptive}\\ \cmidrule(lr){2-3}\cmidrule(lr){4-5}Score & AUROC & AUPR & AUROC & AUPR\\\midrule
\sharedrev{Full (mean rank)} & \sharedrev{0.7785} & \sharedrev{0.8647} & \sharedrev{0.7723} & \sharedrev{0.8618} \\
\sharedrev{Count only} & \sharedrev{0.7710} & \sharedrev{0.8536} & \sharedrev{0.7649} & \sharedrev{0.8525} \\
\sharedrev{Semantic (count fallback)} & \sharedrev{0.7583} & \sharedrev{0.8558} & \sharedrev{0.7493} & \sharedrev{0.8510} \\
\sharedrev{Stouffer} & \sharedrev{0.7791} & \sharedrev{0.8652} & \sharedrev{0.7722} & \sharedrev{0.8619} \\
\bottomrule\end{tabular}\end{table}

\begin{figure}[htbp]\centering\includegraphics[width=\linewidth]{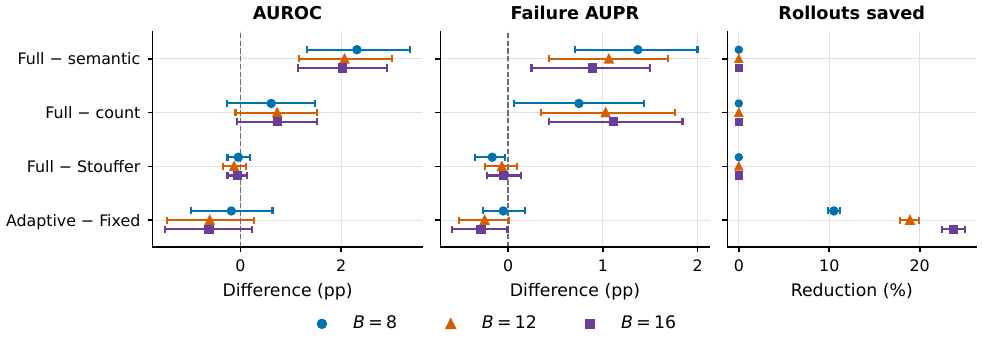}\caption{\sharedrev{At $B=8,12,16$, the first three rows compare mean-rank Fixed with the named alternative on identical prefixes. The last row compares Adaptive with Fixed at the same cap and shows the percentage reduction in inspected rollouts, not runtime. Fixed-score ablations save no rollouts. Whiskers are paired, pointwise basic 95\% intervals from 5,000 within-environment task-ID resamples (reference ranks held fixed).}}\label{fig:restored-components}\end{figure}

\sharedrev{Mean rank minus Stouffer, in AUROC and AUPR percentage points respectively, is \(-0.04\;[-0.26,\,+0.20]\) and \(-0.17\;[-0.35,\,-0.03]\) at $B=8$ and \(-0.06\;[-0.25,\,+0.14]\) and \(-0.05\;[-0.23,\,+0.14]\) at $B=16$.}

\clearpage

\noindent\textbf{Fusion on native, standardized, or percentile scales.}
We compare three ways of fusing the two risks under Fixed at all seven budgets. Raw averaging uses $(\widetilde C_B+H_B)/2$. Standardized averaging subtracts each component's unlabeled reference mean and divides by its reference standard deviation before averaging. Rank averaging, the TURF-Rank rule, averages the two reference percentiles. All three give the transformed inputs equal weight.

\begin{table}[!htbp]\TURFTableFont{tab:fusion-scaling-macro}\centering

\caption{\sharedrev{Fixed-prefix fusion on the fixed-request archive, without explicit severity, over all 7,047 records and 36 equally weighted settings. The table gives absolute scores. The plot shows the paired gain, in percentage points, from replacing raw or standardized averaging with mean ranks; whiskers are pointwise 95\% intervals.}}\label{tab:fusion-scaling-macro}
\begin{tabular}{crrrrrr}\toprule
 & \multicolumn{3}{c}{AUROC} & \multicolumn{3}{c}{AUPR}\\
\cmidrule(lr){2-4}\cmidrule(lr){5-7}
$B$ & Raw & Standardized & Rank & Raw & Standardized & Rank\\\midrule
\sharedrev{2} & \sharedrev{0.6942} & \sharedrev{0.6986} & \sharedrev{0.7036} & \sharedrev{0.8054} & \sharedrev{0.8094} & \sharedrev{0.8112} \\
\sharedrev{3} & \sharedrev{0.7228} & \sharedrev{0.7224} & \sharedrev{0.7321} & \sharedrev{0.8229} & \sharedrev{0.8229} & \sharedrev{0.8303} \\
\sharedrev{4} & \sharedrev{0.7341} & \sharedrev{0.7334} & \sharedrev{0.7403} & \sharedrev{0.8342} & \sharedrev{0.8336} & \sharedrev{0.8392} \\
\sharedrev{6} & \sharedrev{0.7475} & \sharedrev{0.7459} & \sharedrev{0.7495} & \sharedrev{0.8431} & \sharedrev{0.8435} & \sharedrev{0.8469} \\
\sharedrev{8} & \sharedrev{0.7596} & \sharedrev{0.7587} & \sharedrev{0.7622} & \sharedrev{0.8502} & \sharedrev{0.8522} & \sharedrev{0.8534} \\
\sharedrev{12} & \sharedrev{0.7739} & \sharedrev{0.7727} & \sharedrev{0.7754} & \sharedrev{0.8585} & \sharedrev{0.8612} & \sharedrev{0.8624} \\
\sharedrev{16} & \sharedrev{0.7759} & \sharedrev{0.7746} & \sharedrev{0.7785} & \sharedrev{0.8600} & \sharedrev{0.8629} & \sharedrev{0.8647} \\
\bottomrule\end{tabular}\par\medskip
\includegraphics[width=\linewidth]{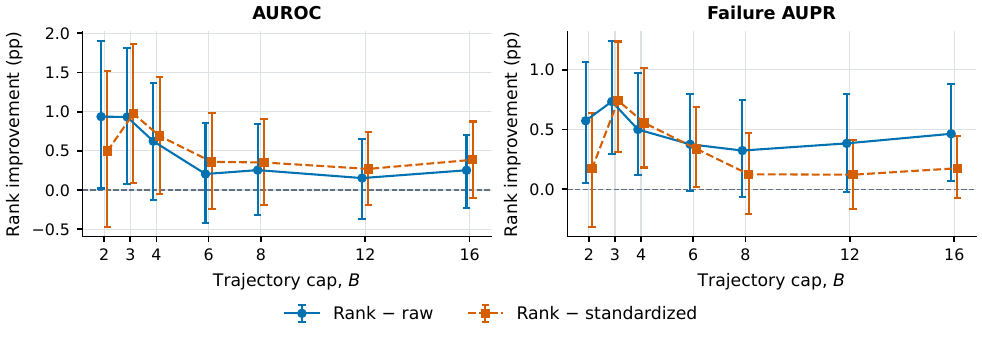}
\end{table}

\sharedrev{\noindent\textbf{What is held fixed.} All three rules use the same first $B$ rollouts, fixed full-16 labels and prefix-local count/semantic inputs. If the prefix lacks semantic evidence, each returns its count-only score in its own units. This affects 20 records at $B=2$ and 56 at $B=16$. Standardization and ranking use the same unlabeled reference records. With explicit WebShop severity off, raw averaging is entirely task-local and coincides with Fixed TURF-Raw.}

\clearpage
\noindent\textbf{How large are the paired differences?} Table~\ref{tab:fusion-scaling-paired} reports all three contrasts, including whether standardization alone improves on averaging native scores. An interval that includes zero does not establish equivalence.

\begin{table}[!htbp]\TURFTableFont{tab:fusion-scaling-paired}\centering\setlength{\tabcolsep}{5pt}

\caption{\sharedrev{Fixed scoring: paired differences in percentage points, positive for the first rule. Pointwise basic 95\% intervals use 5,000 task-ID resamples within each environment, shared across scores, budgets, backbones and seeds. The reference transformations are held fixed.}}\label{tab:fusion-scaling-paired}
\begin{tabular}{crrr}\toprule
$B$ & Rank $-$ raw & Rank $-$ standardized & Standardized $-$ raw\\
\midrule
\multicolumn{4}{l}{\sharedrev{\emph{AUROC difference (percentage points)}}}\\
\sharedrev{2} & \sharedrev{\(+0.94\;[+0.02,\,+1.90]\)} & \sharedrev{\(+0.50\;[-0.47,\,+1.52]\)} & \sharedrev{\(+0.44\;[+0.19,\,+0.69]\)} \\
\sharedrev{3} & \sharedrev{\(+0.93\;[+0.07,\,+1.81]\)} & \sharedrev{\(+0.97\;[+0.09,\,+1.87]\)} & \sharedrev{\(-0.04\;[-0.13,\,+0.05]\)} \\
\sharedrev{4} & \sharedrev{\(+0.62\;[-0.12,\,+1.37]\)} & \sharedrev{\(+0.69\;[-0.05,\,+1.44]\)} & \sharedrev{\(-0.07\;[-0.18,\,+0.05]\)} \\
\sharedrev{6} & \sharedrev{\(+0.20\;[-0.42,\,+0.85]\)} & \sharedrev{\(+0.36\;[-0.24,\,+0.98]\)} & \sharedrev{\(-0.15\;[-0.37,\,+0.06]\)} \\
\sharedrev{8} & \sharedrev{\(+0.25\;[-0.31,\,+0.84]\)} & \sharedrev{\(+0.35\;[-0.20,\,+0.91]\)} & \sharedrev{\(-0.10\;[-0.36,\,+0.16]\)} \\
\sharedrev{12} & \sharedrev{\(+0.15\;[-0.37,\,+0.65]\)} & \sharedrev{\(+0.27\;[-0.19,\,+0.74]\)} & \sharedrev{\(-0.12\;[-0.43,\,+0.20]\)} \\
\sharedrev{16} & \sharedrev{\(+0.25\;[-0.22,\,+0.70]\)} & \sharedrev{\(+0.39\;[-0.10,\,+0.87]\)} & \sharedrev{\(-0.13\;[-0.50,\,+0.23]\)} \\
\midrule\multicolumn{4}{l}{\sharedrev{\emph{AUPR difference (percentage points)}}}\\
\sharedrev{2} & \sharedrev{\(+0.57\;[+0.05,\,+1.06]\)} & \sharedrev{\(+0.17\;[-0.32,\,+0.64]\)} & \sharedrev{\(+0.40\;[+0.22,\,+0.57]\)} \\
\sharedrev{3} & \sharedrev{\(+0.74\;[+0.30,\,+1.24]\)} & \sharedrev{\(+0.74\;[+0.31,\,+1.24]\)} & \sharedrev{\(-0.01\;[-0.06,\,+0.04]\)} \\
\sharedrev{4} & \sharedrev{\(+0.50\;[+0.12,\,+0.97]\)} & \sharedrev{\(+0.56\;[+0.18,\,+1.02]\)} & \sharedrev{\(-0.06\;[-0.18,\,+0.07]\)} \\
\sharedrev{6} & \sharedrev{\(+0.38\;[-0.01,\,+0.80]\)} & \sharedrev{\(+0.34\;[+0.02,\,+0.69]\)} & \sharedrev{\(+0.04\;[-0.21,\,+0.29]\)} \\
\sharedrev{8} & \sharedrev{\(+0.32\;[-0.06,\,+0.75]\)} & \sharedrev{\(+0.13\;[-0.21,\,+0.47]\)} & \sharedrev{\(+0.20\;[-0.07,\,+0.51]\)} \\
\sharedrev{12} & \sharedrev{\(+0.38\;[-0.02,\,+0.80]\)} & \sharedrev{\(+0.12\;[-0.16,\,+0.41]\)} & \sharedrev{\(+0.26\;[-0.10,\,+0.62]\)} \\
\sharedrev{16} & \sharedrev{\(+0.46\;[+0.07,\,+0.88]\)} & \sharedrev{\(+0.18\;[-0.07,\,+0.45]\)} & \sharedrev{\(+0.29\;[-0.10,\,+0.67]\)} \\
\bottomrule\end{tabular}
\end{table}

\sharedrev{\noindent\textbf{Interpretation.} Mean ranks have higher macro AUPR point estimates than raw averaging at all seven budgets. The paired intervals exclude zero at $B=2,3,4,16$; the others include zero. Compared with standardized averaging, the macro AUPR intervals favor ranks at $B=3,4,6$. Restricted to prefixes with semantic evidence, the rank-minus-raw AUPR intervals favor ranks at $B=3,4,6,8,12,16$.}

\clearpage
\noindent\textbf{Differences by dataset and budget.} Table~\ref{tab:fusion-scaling-datasets} compares each alternative with percentile ranks within each dataset. Positive values favor rank averaging. Each dataset contributes nine settings (three backbones and three seeds).

\begin{table}[!htbp]\TURFTableFont{tab:fusion-scaling-datasets}\centering\setlength{\tabcolsep}{3pt}

\caption{\sharedrev{Paired Fixed-score differences by environment on all primary records, in percentage points with pointwise 95\% intervals. The three rules use the same prefix-local semantic gate and count fallback. No explicit WebShop severity term is applied.}}\label{tab:fusion-scaling-datasets}
\begin{tabular}{crrrr}\toprule
 & \multicolumn{2}{c}{Rank $-$ raw} & \multicolumn{2}{c}{Rank $-$ standardized}\\
\cmidrule(lr){2-3}\cmidrule(lr){4-5}
$B$ & $\Delta$AUROC & $\Delta$AUPR & $\Delta$AUROC & $\Delta$AUPR\\
\midrule
\multicolumn{5}{l}{\sharedrev{\emph{DBBench}}}\\
\sharedrev{2} & \sharedrev{\(+0.81\;[+0.10,\,+1.48]\)} & \sharedrev{\(+0.94\;[+0.08,\,+1.70]\)} & \sharedrev{\(-0.52\;[-1.10,\,+0.05]\)} & \sharedrev{\(-0.24\;[-1.00,\,+0.45]\)} \\
\sharedrev{3} & \sharedrev{\(-0.53\;[-1.26,\,+0.22]\)} & \sharedrev{\(-0.52\;[-1.29,\,+0.26]\)} & \sharedrev{\(-0.34\;[-1.05,\,+0.39]\)} & \sharedrev{\(-0.40\;[-1.15,\,+0.34]\)} \\
\sharedrev{4} & \sharedrev{\(-1.01\;[-1.75,\,-0.24]\)} & \sharedrev{\(-0.59\;[-1.30,\,+0.30]\)} & \sharedrev{\(-0.69\;[-1.30,\,-0.07]\)} & \sharedrev{\(-0.36\;[-0.91,\,+0.30]\)} \\
\sharedrev{6} & \sharedrev{\(-1.24\;[-2.09,\,-0.37]\)} & \sharedrev{\(-0.63\;[-1.60,\,+0.43]\)} & \sharedrev{\(-0.47\;[-0.98,\,+0.03]\)} & \sharedrev{\(-0.50\;[-0.99,\,+0.02]\)} \\
\sharedrev{8} & \sharedrev{\(-0.93\;[-1.82,\,-0.01]\)} & \sharedrev{\(-0.07\;[-1.12,\,+1.14]\)} & \sharedrev{\(-0.33\;[-0.82,\,+0.15]\)} & \sharedrev{\(-0.33\;[-0.73,\,+0.20]\)} \\
\sharedrev{12} & \sharedrev{\(-0.42\;[-1.37,\,+0.55]\)} & \sharedrev{\(+0.57\;[-0.77,\,+1.92]\)} & \sharedrev{\(-0.06\;[-0.55,\,+0.43]\)} & \sharedrev{\(-0.06\;[-0.51,\,+0.48]\)} \\
\sharedrev{16} & \sharedrev{\(-0.28\;[-1.26,\,+0.70]\)} & \sharedrev{\(+0.95\;[-0.48,\,+2.41]\)} & \sharedrev{\(-0.02\;[-0.54,\,+0.50]\)} & \sharedrev{\(+0.05\;[-0.44,\,+0.62]\)} \\
\midrule\multicolumn{5}{l}{\sharedrev{\emph{AgentBench-OS}}}\\
\sharedrev{2} & \sharedrev{\(+1.29\;[-0.10,\,+2.60]\)} & \sharedrev{\(+1.73\;[+0.51,\,+3.04]\)} & \sharedrev{\(+1.12\;[-0.26,\,+2.40]\)} & \sharedrev{\(+1.46\;[+0.39,\,+2.67]\)} \\
\sharedrev{3} & \sharedrev{\(+1.33\;[+0.24,\,+2.32]\)} & \sharedrev{\(+1.90\;[+0.91,\,+3.06]\)} & \sharedrev{\(+1.29\;[+0.19,\,+2.27]\)} & \sharedrev{\(+1.83\;[+0.88,\,+2.96]\)} \\
\sharedrev{4} & \sharedrev{\(+1.10\;[+0.19,\,+1.97]\)} & \sharedrev{\(+1.51\;[+0.77,\,+2.48]\)} & \sharedrev{\(+0.97\;[+0.07,\,+1.82]\)} & \sharedrev{\(+1.48\;[+0.64,\,+2.50]\)} \\
\sharedrev{6} & \sharedrev{\(+1.17\;[+0.42,\,+1.86]\)} & \sharedrev{\(+0.94\;[+0.25,\,+1.59]\)} & \sharedrev{\(+0.60\;[+0.02,\,+1.16]\)} & \sharedrev{\(+0.54\;[-0.04,\,+1.14]\)} \\
\sharedrev{8} & \sharedrev{\(+1.03\;[+0.36,\,+1.69]\)} & \sharedrev{\(+0.73\;[+0.01,\,+1.33]\)} & \sharedrev{\(+0.34\;[-0.17,\,+0.80]\)} & \sharedrev{\(+0.03\;[-0.87,\,+0.69]\)} \\
\sharedrev{12} & \sharedrev{\(+1.07\;[+0.46,\,+1.65]\)} & \sharedrev{\(+1.04\;[+0.31,\,+1.69]\)} & \sharedrev{\(+0.32\;[-0.03,\,+0.66]\)} & \sharedrev{\(+0.21\;[-0.61,\,+0.88]\)} \\
\sharedrev{16} & \sharedrev{\(+0.89\;[+0.25,\,+1.50]\)} & \sharedrev{\(+0.89\;[+0.19,\,+1.49]\)} & \sharedrev{\(+0.17\;[-0.18,\,+0.49]\)} & \sharedrev{\(+0.13\;[-0.55,\,+0.76]\)} \\
\midrule\multicolumn{5}{l}{\sharedrev{\emph{WebShop}}}\\
\sharedrev{2} & \sharedrev{\(+0.47\;[-2.25,\,+3.30]\)} & \sharedrev{\(+0.13\;[-0.56,\,+0.86]\)} & \sharedrev{\(+0.23\;[-2.87,\,+3.41]\)} & \sharedrev{\(+0.04\;[-0.68,\,+0.80]\)} \\
\sharedrev{3} & \sharedrev{\(+0.44\;[-2.02,\,+2.94]\)} & \sharedrev{\(+0.03\;[-0.61,\,+0.67]\)} & \sharedrev{\(+0.48\;[-2.04,\,+3.08]\)} & \sharedrev{\(+0.04\;[-0.59,\,+0.68]\)} \\
\sharedrev{4} & \sharedrev{\(+0.80\;[-1.35,\,+2.96]\)} & \sharedrev{\(+0.19\;[-0.30,\,+0.71]\)} & \sharedrev{\(+0.84\;[-1.38,\,+3.08]\)} & \sharedrev{\(+0.20\;[-0.30,\,+0.71]\)} \\
\sharedrev{6} & \sharedrev{\(-0.22\;[-2.15,\,+1.73]\)} & \sharedrev{\(-0.18\;[-0.63,\,+0.27]\)} & \sharedrev{\(+0.0003\;[-1.90,\,+1.95]\)} & \sharedrev{\(-0.10\;[-0.55,\,+0.36]\)} \\
\sharedrev{8} & \sharedrev{\(+0.0042\;[-1.76,\,+1.75]\)} & \sharedrev{\(-0.16\;[-0.56,\,+0.25]\)} & \sharedrev{\(+0.19\;[-1.62,\,+2.00]\)} & \sharedrev{\(-0.09\;[-0.50,\,+0.33]\)} \\
\sharedrev{12} & \sharedrev{\(-0.42\;[-1.87,\,+1.04]\)} & \sharedrev{\(-0.17\;[-0.49,\,+0.18]\)} & \sharedrev{\(-0.21\;[-1.73,\,+1.42]\)} & \sharedrev{\(-0.12\;[-0.46,\,+0.25]\)} \\
\sharedrev{16} & \sharedrev{\(-0.06\;[-1.33,\,+1.19]\)} & \sharedrev{\(-0.04\;[-0.31,\,+0.24]\)} & \sharedrev{\(-0.19\;[-1.78,\,+1.41]\)} & \sharedrev{\(-0.10\;[-0.45,\,+0.26]\)} \\
\midrule\multicolumn{5}{l}{\sharedrev{\emph{GAIA}}}\\
\sharedrev{2} & \sharedrev{\(+1.17\;[-0.92,\,+3.22]\)} & \sharedrev{\(-0.50\;[-1.74,\,+0.57]\)} & \sharedrev{\(+1.16\;[-0.89,\,+3.18]\)} & \sharedrev{\(-0.58\;[-1.85,\,+0.53]\)} \\
\sharedrev{3} & \sharedrev{\(+2.48\;[+0.46,\,+4.41]\)} & \sharedrev{\(+1.53\;[+0.34,\,+2.67]\)} & \sharedrev{\(+2.47\;[+0.51,\,+4.34]\)} & \sharedrev{\(+1.51\;[+0.36,\,+2.64]\)} \\
\sharedrev{4} & \sharedrev{\(+1.60\;[-0.18,\,+3.31]\)} & \sharedrev{\(+0.89\;[-0.29,\,+2.02]\)} & \sharedrev{\(+1.65\;[-0.12,\,+3.34]\)} & \sharedrev{\(+0.90\;[-0.28,\,+2.02]\)} \\
\sharedrev{6} & \sharedrev{\(+1.11\;[-0.13,\,+2.26]\)} & \sharedrev{\(+1.38\;[+0.45,\,+2.40]\)} & \sharedrev{\(+1.31\;[+0.0011,\,+2.52]\)} & \sharedrev{\(+1.41\;[+0.46,\,+2.43]\)} \\
\sharedrev{8} & \sharedrev{\(+0.91\;[-0.18,\,+1.91]\)} & \sharedrev{\(+0.79\;[-0.09,\,+1.67]\)} & \sharedrev{\(+1.21\;[-0.01,\,+2.30]\)} & \sharedrev{\(+0.90\;[-0.03,\,+1.80]\)} \\
\sharedrev{12} & \sharedrev{\(+0.37\;[-0.47,\,+1.13]\)} & \sharedrev{\(+0.10\;[-0.51,\,+0.72]\)} & \sharedrev{\(+1.02\;[+0.07,\,+1.79]\)} & \sharedrev{\(+0.45\;[-0.21,\,+1.07]\)} \\
\sharedrev{16} & \sharedrev{\(+0.47\;[-0.30,\,+1.13]\)} & \sharedrev{\(+0.06\;[-0.35,\,+0.48]\)} & \sharedrev{\(+1.58\;[+0.48,\,+2.44]\)} & \sharedrev{\(+0.63\;[+0.05,\,+1.14]\)} \\
\bottomrule\end{tabular}
\end{table}

\clearpage

\noindent\textbf{Can the same task be scored without a reference cohort?}
TURF-Raw uses only the scored rollouts of the task. TURF-Rank uses the same inputs and a reference cohort. We compare the two on the same fixed prefixes with the prefix-local availability check, under which a later invalid rollout cannot invalidate an earlier prefix. Reference ranks for TURF-Rank are recomputed under the same rule. The full-pool labels are used for evaluation only.

\begin{table}[!htbp]\TURFTableFont{tab:local-raw-macro}\centering\setlength{\tabcolsep}{4pt}

\caption{\sharedrev{Fixed TURF-Rank versus TURF-Raw on all 7,047 task--setting records, equally weighting 36 settings. Each arm sees identical prefixes and fixed full-16 labels. Basic 95\% intervals are pointwise and paired (5,000 within-environment task-ID resamples; reference maps held fixed).}}\label{tab:local-raw-macro}
\begin{tabular}{crrrr}\toprule
 & \multicolumn{2}{c}{AUROC / AUPR} & \multicolumn{2}{c}{Rank minus Raw (pp)}\\
\cmidrule(lr){2-3}\cmidrule(lr){4-5}
$B$ & TURF-Rank & TURF-Raw & $\Delta$AUROC [95\% CI] & $\Delta$AUPR [95\% CI]\\\midrule
\sharedrev{2} & \sharedrev{0.7036 / 0.8112} & \sharedrev{0.6942 / 0.8054} & \sharedrev{\(+0.94\;[+0.02,\,+1.90]\)} & \sharedrev{\(+0.57\;[+0.05,\,+1.06]\)} \\
\sharedrev{3} & \sharedrev{0.7321 / 0.8303} & \sharedrev{0.7228 / 0.8229} & \sharedrev{\(+0.93\;[+0.07,\,+1.81]\)} & \sharedrev{\(+0.74\;[+0.30,\,+1.24]\)} \\
\sharedrev{4} & \sharedrev{0.7403 / 0.8392} & \sharedrev{0.7341 / 0.8342} & \sharedrev{\(+0.62\;[-0.12,\,+1.37]\)} & \sharedrev{\(+0.50\;[+0.12,\,+0.97]\)} \\
\sharedrev{6} & \sharedrev{0.7495 / 0.8469} & \sharedrev{0.7475 / 0.8431} & \sharedrev{\(+0.20\;[-0.42,\,+0.85]\)} & \sharedrev{\(+0.38\;[-0.01,\,+0.80]\)} \\
\sharedrev{8} & \sharedrev{0.7622 / 0.8534} & \sharedrev{0.7596 / 0.8502} & \sharedrev{\(+0.25\;[-0.31,\,+0.84]\)} & \sharedrev{\(+0.32\;[-0.06,\,+0.75]\)} \\
\sharedrev{12} & \sharedrev{0.7754 / 0.8624} & \sharedrev{0.7739 / 0.8585} & \sharedrev{\(+0.15\;[-0.37,\,+0.65]\)} & \sharedrev{\(+0.38\;[-0.02,\,+0.80]\)} \\
\sharedrev{16} & \sharedrev{0.7785 / 0.8647} & \sharedrev{0.7759 / 0.8600} & \sharedrev{\(+0.25\;[-0.22,\,+0.70]\)} & \sharedrev{\(+0.46\;[+0.07,\,+0.88]\)} \\
\bottomrule\end{tabular}
\end{table}

\sharedrev{\noindent\textbf{What the comparison supports.} For Fixed, macro AUPR point estimates favor Rank at all seven budgets; the paired AUPR intervals exclude zero at $B=2,3,4,16$. Macro AUROC intervals favor Rank at $B=2,3$ and include zero at the other caps. Raw trades percentile normalization for scoring each task without a reference cohort.}

\noindent\textbf{Two separate properties.} TURF-Raw needs no other tasks. Both variants are also prefix-local: neither needs a future rollout of the current task to decide whether semantic evidence is available. TURF-Rank additionally needs a suitable reference cohort. That cohort can be fixed and disjoint from the scored tasks, so new tasks can be scored without recomputing ranks on their own batch.
\sharedrev{\noindent\textbf{WebShop without any reference cohort.} With no explicit severity term, Fixed TURF-Raw is precisely the raw-averaging rule in Table~\ref{tab:fusion-scaling-macro}: it averages native count and semantic risks before any reference transformation. All 1,800 repaired WebShop records pass the semantic gate at each tested budget.}

\begin{table}[!htbp]\TURFTableFont{tab:local-raw-webshop}\centering\setlength{\tabcolsep}{4pt}

\caption{\sharedrev{Fixed-request WebShop only: Fixed TURF-Rank versus task-local TURF-Raw, 200 task IDs under three backbones and three seeds. Neither arm uses explicit severity. All 14 paired 95\% intervals include zero; this does not establish equivalence.}}\label{tab:local-raw-webshop}
\begin{tabular}{crrrr}\toprule
 & \multicolumn{2}{c}{AUROC / AUPR} & \multicolumn{2}{c}{Rank minus Raw (pp)}\\
\cmidrule(lr){2-3}\cmidrule(lr){4-5}
$B$ & TURF-Rank & TURF-Raw & $\Delta$AUROC [95\% CI] & $\Delta$AUPR [95\% CI]\\\midrule
\sharedrev{2} & \sharedrev{0.6507 / 0.9106} & \sharedrev{0.6460 / 0.9092} & \sharedrev{\(+0.47\;[-2.25,\,+3.30]\)} & \sharedrev{\(+0.13\;[-0.56,\,+0.86]\)} \\
\sharedrev{3} & \sharedrev{0.6893 / 0.9207} & \sharedrev{0.6848 / 0.9204} & \sharedrev{\(+0.44\;[-2.02,\,+2.94]\)} & \sharedrev{\(+0.03\;[-0.61,\,+0.67]\)} \\
\sharedrev{4} & \sharedrev{0.6881 / 0.9243} & \sharedrev{0.6801 / 0.9224} & \sharedrev{\(+0.80\;[-1.35,\,+2.96]\)} & \sharedrev{\(+0.19\;[-0.30,\,+0.71]\)} \\
\sharedrev{6} & \sharedrev{0.6853 / 0.9231} & \sharedrev{0.6874 / 0.9249} & \sharedrev{\(-0.22\;[-2.15,\,+1.73]\)} & \sharedrev{\(-0.18\;[-0.63,\,+0.27]\)} \\
\sharedrev{8} & \sharedrev{0.6973 / 0.9264} & \sharedrev{0.6972 / 0.9280} & \sharedrev{\(+0.0042\;[-1.76,\,+1.75]\)} & \sharedrev{\(-0.16\;[-0.56,\,+0.25]\)} \\
\sharedrev{12} & \sharedrev{0.7084 / 0.9304} & \sharedrev{0.7125 / 0.9321} & \sharedrev{\(-0.42\;[-1.87,\,+1.04]\)} & \sharedrev{\(-0.17\;[-0.49,\,+0.18]\)} \\
\sharedrev{16} & \sharedrev{0.7040 / 0.9305} & \sharedrev{0.7046 / 0.9309} & \sharedrev{\(-0.06\;[-1.33,\,+1.19]\)} & \sharedrev{\(-0.04\;[-0.31,\,+0.24]\)} \\
\bottomrule\end{tabular}
\end{table}
\clearpage
\noindent\textbf{The label is never an input.} The label is the dataset-specific correctness of the full-pool result, held fixed across budgets, scoring rules, and stopping policies. The risk score and the decision to request another rollout depend only on the scored prefix; they depend neither on the full-pool result nor on the validity of rollouts not yet scored. Predicting a fixed full-pool result from a prefix is therefore a different task from producing that result without the remaining rollouts.

\begin{table}[!htbp]\TURFTableFont{tab:prefix-primary}\centering\setlength{\tabcolsep}{4pt}

\caption{\sharedrev{TURF-Rank and TURF-Raw, no explicit WebShop severity, on all 7,047 fixed-label records. Both scores use the same realized length under each policy. Semantic eligibility is prefix-local. Ranks use all setting-specific reference tasks at the corresponding policy and cap, not a stratum conditioned on the individual prefix length.}}\label{tab:prefix-primary}
\begin{tabular}{crrrr}\toprule & \multicolumn{2}{c}{TURF-Fixed} & \multicolumn{2}{c}{TURF-Adaptive}\\
\cmidrule(lr){2-3}\cmidrule(lr){4-5}
$B$ & Rank AUROC / AUPR & Raw AUROC / AUPR & Rank AUROC / AUPR & Raw AUROC / AUPR\\\midrule
\sharedrev{2} & \sharedrev{0.7036 / 0.8112} & \sharedrev{0.6942 / 0.8054} & \sharedrev{0.7036 / 0.8112} & \sharedrev{0.6942 / 0.8054} \\
\sharedrev{3} & \sharedrev{0.7321 / 0.8303} & \sharedrev{0.7228 / 0.8229} & \sharedrev{0.7321 / 0.8303} & \sharedrev{0.7228 / 0.8229} \\
\sharedrev{4} & \sharedrev{0.7403 / 0.8392} & \sharedrev{0.7341 / 0.8342} & \sharedrev{0.7403 / 0.8392} & \sharedrev{0.7341 / 0.8342} \\
\sharedrev{6} & \sharedrev{0.7495 / 0.8469} & \sharedrev{0.7475 / 0.8431} & \sharedrev{0.7504 / 0.8465} & \sharedrev{0.7483 / 0.8431} \\
\sharedrev{8} & \sharedrev{0.7622 / 0.8534} & \sharedrev{0.7596 / 0.8502} & \sharedrev{0.7604 / 0.8529} & \sharedrev{0.7581 / 0.8498} \\
\sharedrev{12} & \sharedrev{0.7754 / 0.8624} & \sharedrev{0.7739 / 0.8585} & \sharedrev{0.7694 / 0.8599} & \sharedrev{0.7672 / 0.8569} \\
\sharedrev{16} & \sharedrev{0.7785 / 0.8647} & \sharedrev{0.7759 / 0.8600} & \sharedrev{0.7723 / 0.8618} & \sharedrev{0.7700 / 0.8589} \\
\bottomrule\end{tabular}
\end{table}

\clearpage\subsection{\sharedrev{Fixed-Request WebShop: Allocation, Recorded Work, and Stopping Behavior}}
\label{app:res-allocation}\suppressfloats[t]

\sharedrev{These analyses use all 7,047 primary task--setting records (36 settings), including the fixed-request WebShop rollouts. We hold full-16 correctness labels fixed for evaluation. At each decision the policy checks semantic availability using only the prefix inspected; each schedule rebuilds its reference ranks on its own selected prefixes. All arms use TURF-Rank with the default shopping-progress text and no explicit WebShop severity term. The main all-baseline comparison instead uses 6,854 shared records.}

\begin{figure}[htbp]\centering
\includegraphics[width=\linewidth]{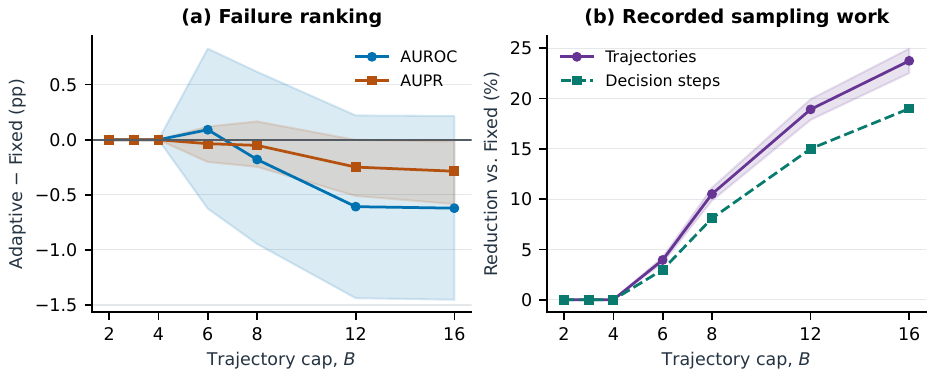}
\caption{\sharedrev{Fixed versus Adaptive at the same cap on 7,047 records. (a) Adaptive minus Fixed in AUROC and AUPR, in percentage points. (b) Percent reductions in rollouts and recorded decision steps. Shading gives paired, pointwise basic 95\% intervals from 5,000 task-ID resamples within each environment; the same IDs are resampled across backbones and seeds, with ranks and scores held fixed. Decision-step savings are descriptive, without an interval.}}
\label{fig:res-retention}\end{figure}

\paragraph{What changes at the same budget?} Table~\ref{tab:res-operating} reports ranking quality and rollout use, and Fig.~\ref{fig:res-retention} shows the paired differences. Each setting has equal weight. Up to $B=4$ the policies coincide, since five is the first prefix at which Adaptive can stop. The comparison counts rollouts scored from recorded pools and does not measure wall-clock savings. \sharedrev{At $B=16$, Adaptive inspects 12.20 rollouts on average instead of 16. Adaptive minus Fixed is -0.62 [-1.45, +0.22] percentage points in AUROC and -0.29 [-0.58, -0.01] in failure AUPR. These pointwise intervals characterize task variation with the scores held fixed.}

\begin{table}[htbp]\TURFTableFont{tab:res-operating}\centering

\caption{\sharedrev{Fixed and Adaptive on all 7,047 primary records. Entries equally weight 36 settings. Reductions are relative to Fixed at the same cap and averaged after computing the ratio within each setting. Decision steps exclude forced terminal actions.}}
\label{tab:res-operating}
\begin{tabular}{rccrrr}\toprule
Budget & Fixed & Adaptive & Mean rollouts & Rollouts saved & Steps saved\\
& AUROC/AUPR & AUROC/AUPR & Adaptive & (\%) & (\%)\\\midrule
\sharedrev{2} & \sharedrev{0.704/0.811} & \sharedrev{0.704/0.811} & \sharedrev{2.00} & \sharedrev{0.0} & \sharedrev{0.0} \\
\sharedrev{3} & \sharedrev{0.732/0.830} & \sharedrev{0.732/0.830} & \sharedrev{3.00} & \sharedrev{0.0} & \sharedrev{0.0} \\
\sharedrev{4} & \sharedrev{0.740/0.839} & \sharedrev{0.740/0.839} & \sharedrev{4.00} & \sharedrev{0.0} & \sharedrev{0.0} \\
\sharedrev{6} & \sharedrev{0.750/0.847} & \sharedrev{0.750/0.847} & \sharedrev{5.76} & \sharedrev{4.0} & \sharedrev{3.0} \\
\sharedrev{8} & \sharedrev{0.762/0.853} & \sharedrev{0.760/0.853} & \sharedrev{7.16} & \sharedrev{10.5} & \sharedrev{8.1} \\
\sharedrev{12} & \sharedrev{0.775/0.862} & \sharedrev{0.769/0.860} & \sharedrev{9.73} & \sharedrev{18.9} & \sharedrev{15.0} \\
\sharedrev{16} & \sharedrev{0.778/0.865} & \sharedrev{0.772/0.862} & \sharedrev{12.20} & \sharedrev{23.7} & \sharedrev{19.0} \\
\bottomrule\end{tabular}
\end{table}

\begin{figure}[htbp]\centering
\includegraphics[width=\linewidth]{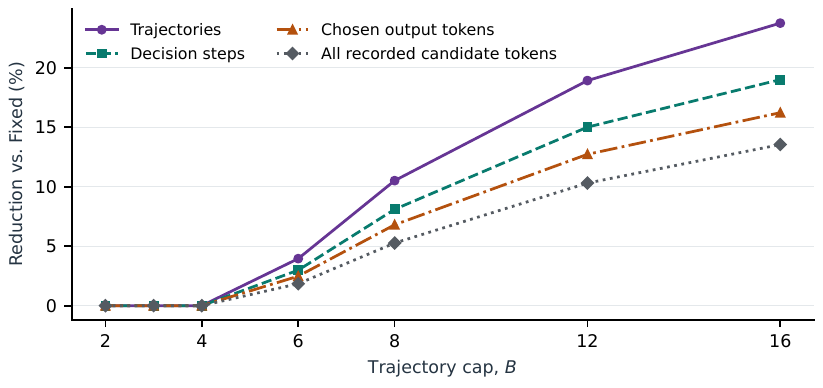}
\caption{\sharedrev{Reductions in recorded work, Adaptive relative to Fixed at the same cap, over all 7,047 records. Ratios are computed within settings before averaging. The chosen-token series counts the executed outputs; the candidate-token series counts all outputs stored inline in those executions, including the chosen one. The two coincide on repaired WebShop, where each primary decision logs one output; separately acquired candidate-only outputs, prompt tokens, NLI, and reference-bank work are excluded. No timing or end-to-end compute saving is inferred.}}
\label{fig:res-resource}\end{figure}

\sharedrev{At $B=16$, the reductions are 23.75\%, 19.00\%, 16.22\%, and 13.54\% for rollouts, recorded decision steps, chosen output tokens, and all output tokens logged for candidates, respectively. The shares reaching the cap are 57.3\%, 61.0\%, 37.8\%, and 89.0\% for DBBench, AgentBench-OS, WebShop, and GAIA. These are retrospective counts of prefix work, not measured deployment latency.}

\begin{figure}[htbp]\centering
\includegraphics[width=\linewidth]{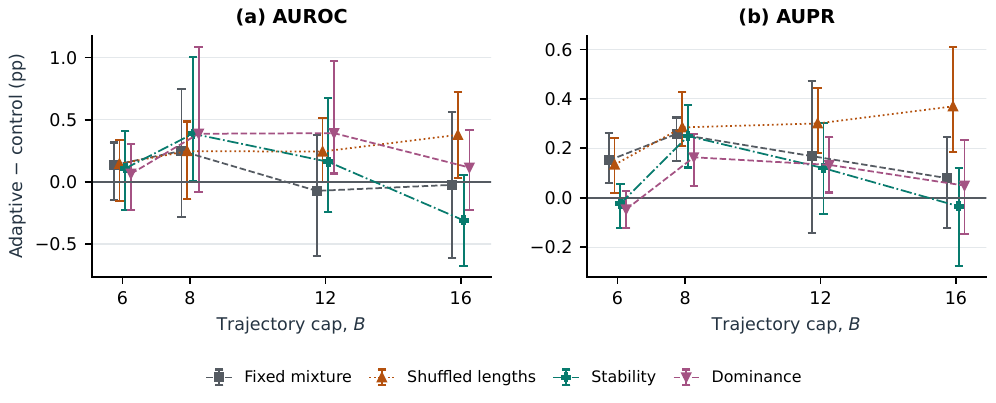}
\caption{\sharedrev{Adaptive minus four controls using the same TURF-Rank scorer, on all 7,047 records. The shuffled control preserves total rollouts exactly within each setting; the other controls approximately match mean rollouts. Points equally weight 36 settings. Bars are descriptive, pointwise 95\% percentile intervals from 50,000 paired resamples of the four environments, conditional on scores and schedules.}}
\label{fig:res-allocation-effects}\end{figure}

\begin{figure}[htbp]\centering
\includegraphics[width=\linewidth,height=.93\textheight,keepaspectratio]{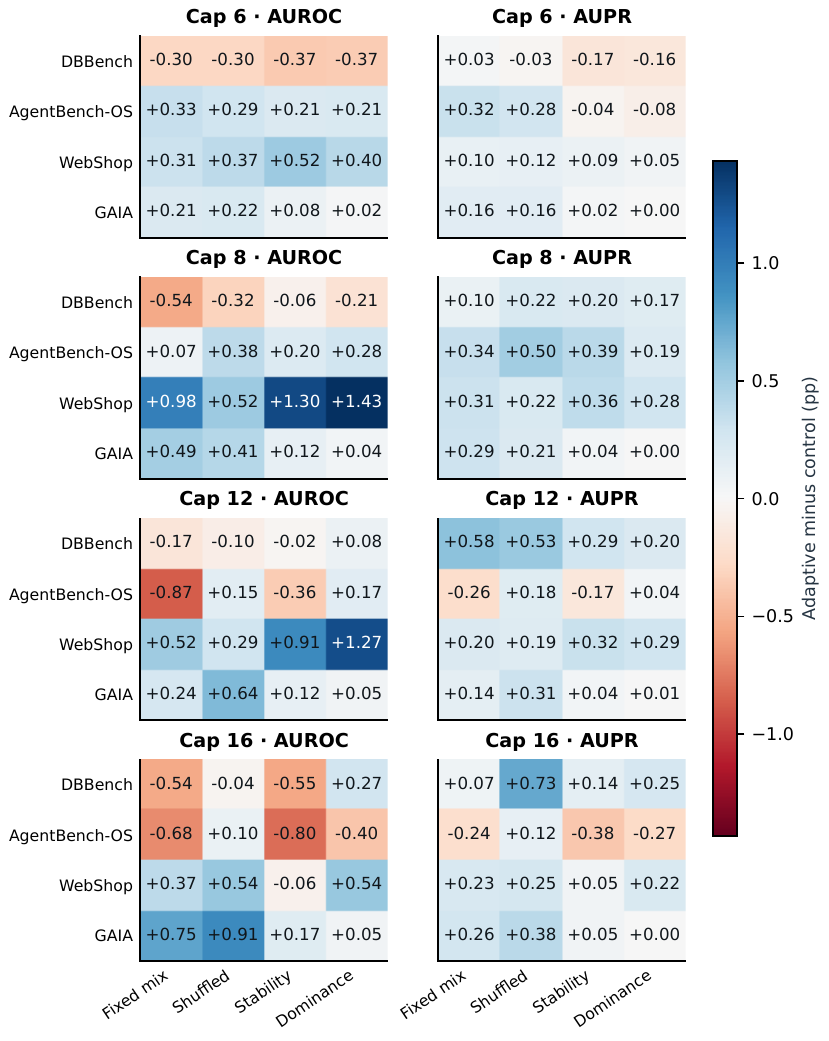}
\caption{\sharedrev{Allocation effects by environment on the fixed-request primary archive. Entries are Adaptive minus a rollout-matched control (percentage points), averaged over three backbones and three seeds within each environment; budgets are 6, 8, 12, and 16. All panels share a color scale. Positive values favor Adaptive.}}
\label{fig:res-alloc-domains}\end{figure}

\paragraph{Which tasks receive the extra rollouts?}
Figures~\ref{fig:res-allocation-effects} and~\ref{fig:res-alloc-domains}
compare Adaptive with the four allocation controls, with the same scorer in every arm. Shuffling the lengths within a setting preserves the total number of rollouts exactly. The fixed-mixture, stability, and dominance controls match the mean rollout use approximately; they do not equalize model compute or the lengths of individual tasks. Randomized controls are scored schedule by schedule before averaging. This experiment is distinct from the comparison of two-view and outcome-only stopping under count-only scores (Table~\ref{tab:four-dataset-stopping}). \sharedrev{At $B=16$, Adaptive minus shuffled lengths gives AUPR differences of +0.73, +0.12, +0.25, and +0.38 pp on DBBench, AgentBench-OS, WebShop, and GAIA, respectively. Against the stability control the differences are +0.14, -0.38, +0.05, and +0.05 pp. The allocation effect thus depends on both the environment and the control.}

\begin{figure}[htbp]\centering
\includegraphics[width=\linewidth]{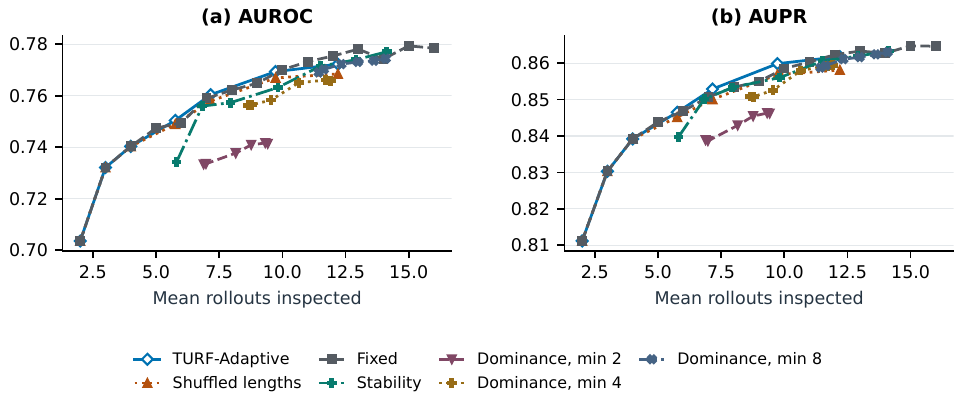}
\caption{\sharedrev{Each policy at its own operating points on the primary archive; rollout counts are not matched across policies. Fixed budgets 2--16, seven patience settings for stability, and three minimum prefixes for dominance use the $B=16$ count-score convention. Adaptive and shuffled lengths use the seven main budgets. Horizontal positions are the mean numbers of rollouts actually inspected.}}
\label{fig:res-native-frontier}\end{figure}

\begin{figure}[htbp]\centering
\includegraphics[width=\linewidth]{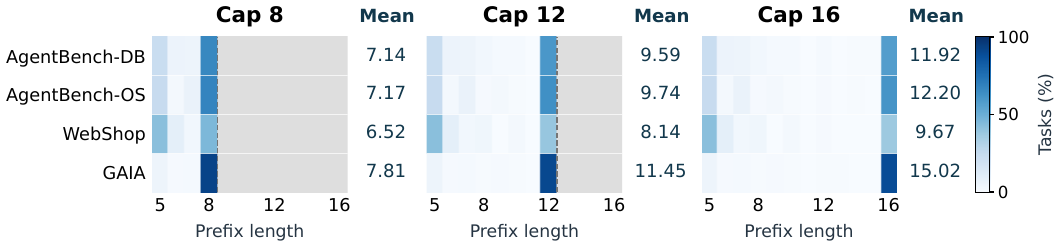}
\caption{\sharedrev{Distribution of Adaptive stopping lengths on the primary archive at caps 8, 12, and 16. Each row averages nine within-setting distributions; the number at the right gives mean rollouts. Gray bins exceed the cap. The $n^\star=B$ bin counts tasks reaching the cap without an earlier stop.}}
\label{fig:res-distribution}\end{figure}

\begin{figure}[htbp]\centering
\includegraphics[width=\linewidth]{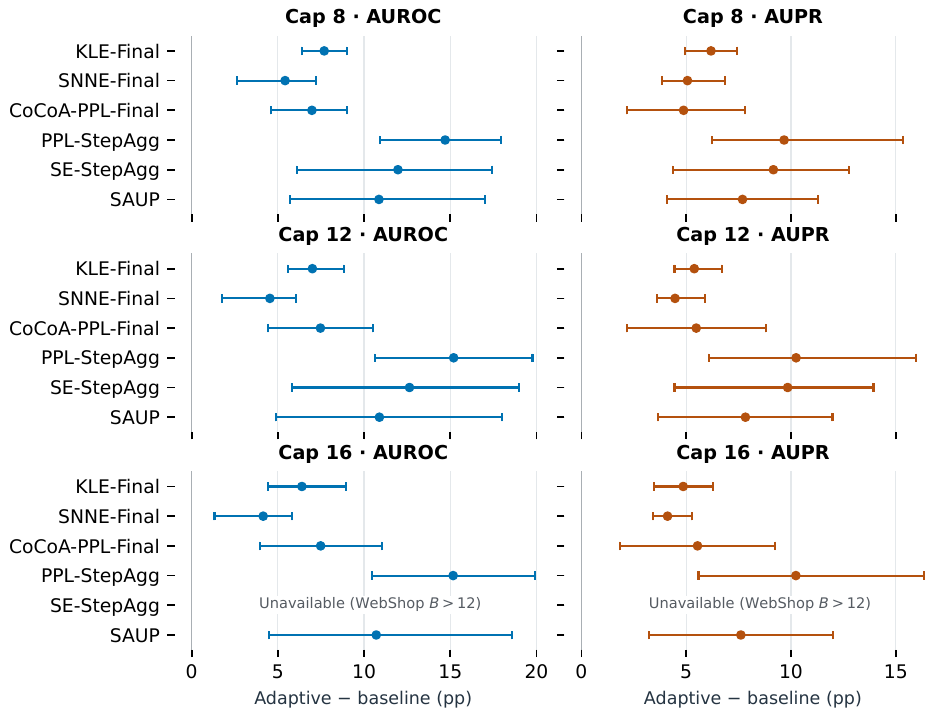}
\caption{\sharedrev{Adaptive minus full-budget baselines on the matched support for each comparator. Points average the four environments and nine settings per environment in AUROC and failure AUPR percentage points; bars are descriptive pointwise 95\% percentile intervals from 50,000 paired resamples of four environments. SE-StepAgg requires four candidates on repaired WebShop, available through $B=12$ only. The unplotted $B=16$ row is unavailable, not zero. Horizontal scales are shared within metric.}}
\label{fig:res-baseline}\end{figure}

\paragraph{Adaptive against baselines that use the full budget.} \sharedrev{Figure~\ref{fig:res-baseline} pairs Adaptive and each full-budget baseline on the task IDs with both scores and identical full-16 labels in each setting. This support can vary by baseline and budget. Adaptive uses fewer rollouts, so nominal caps do not equalize compute. For SE-StepAgg, the repaired WebShop comparison uses four candidates per eligible decision (1,705 paired WebShop records at $B=8$; 1,663 at $B=12$). No such WebShop inputs exist at $B=16$, so we omit its four-environment aggregate at that cap. Non-WebShop baseline scores retain their original implementations.}

\sharedrev{As a separate diagnostic, we also apply stepwise semantic entropy to the candidates stored directly in the primary executions. On repaired WebShop, every decision stores only the selected response: entropy over one candidate is zero, so all 1,800 WebShop records tie at each cap. With the original baseline inputs in the other three environments, all 7,047 records contribute. At $B=16$, Adaptive minus this recorded-candidate diagnostic is +17.06 [+13.26, +20.87] pp in AUROC and +11.83 [+9.95, +14.23] pp in AUPR (descriptive paired 95\% environment-resampling intervals). These are not estimates against four-candidate SE at $B=16$.}

\clearpage
\section{Sensitivity to Hyperparameters and the Reference Cohort}\label{app:turf-sensitivity}\label{app:turf-score-sensitivity}
\sharedrev{This appendix uses all 7,047 primary records in 36 settings, including the fixed-request WebShop pool. All default WebShop scores omit the optional explicit severity term. The full-16 evaluation label is held fixed.}

\subsection{Disjoint Reference Cohorts from the Same Environment}\label{app:turf-reference-sensitivity}
We call a fixed reference cohort a \emph{bank}, its tasks \emph{donors}, and the scored tasks \emph{queries}. The queries are the same at every bank size: 44 DBBench, 29 AgentBench-OS, 44 WebShop, and 24 GAIA tasks per backbone and seed. Donors are drawn from the remaining tasks of the same environment. We use twenty draws, nested across bank sizes, with the same donor order across policies and settings within an environment. \sharedrev{All rank transformations are fitted on the donors alone, including the WebShop percentile mapping of the fused core. No severity rank is added.} Each draw is evaluated on the fixed queries, and we average the metrics over draws. The study varies the bank size within an environment; it does not test a bank from a different environment. Queries and donors use prefix-local inputs here and in Appendix~\ref{app:restored-ref-grid}, which uses different splits and numbers of draws.
\begin{table}[htbp]\TURFTableFont{tab:fourbanks}\centering\setlength{\tabcolsep}{3pt}
\caption{Disjoint same-environment banks with fixed queries. Entries are AUROC / AUPR; results for finite banks average 20 nested donor draws. \emph{All eligible} uses every donor in the setting and excludes the queries.}\label{tab:fourbanks}\begin{tabular}{llrrrr}\toprule
Budget & Policy & 25 donors & 50 donors & 100 donors & All eligible \\\midrule
8 & Fixed & \sharedrev{0.762 / 0.853} & \sharedrev{0.764 / 0.856} & \sharedrev{0.764 / 0.857} & \sharedrev{0.764 / 0.857} \\
8 & Adaptive & \sharedrev{0.765 / 0.853} & \sharedrev{0.767 / 0.855} & \sharedrev{0.767 / 0.857} & \sharedrev{0.767 / 0.857} \\
16 & Fixed & \sharedrev{0.770 / 0.861} & \sharedrev{0.771 / 0.864} & \sharedrev{0.772 / 0.865} & \sharedrev{0.772 / 0.866} \\
16 & Adaptive & \sharedrev{0.769 / 0.858} & \sharedrev{0.770 / 0.862} & \sharedrev{0.771 / 0.863} & \sharedrev{0.771 / 0.864} \\
\bottomrule\end{tabular}\end{table}

\subsection{Stopping Parameters, Outcome Representation, and Scoring Hyperparameters}\label{app:turf-webshop-sensitivity}
The stopping-parameter studies replay the prefix-local stopping rule. The scoring sweeps use either the full 16-rollout prefix or, for Adaptive, WebShop prefixes, where semantic evidence is always available. Four stopping quantities are distinct: the recurrence threshold (one half by default; an anchor is \emph{persistent} when its match rate exceeds it), the entailment cutoff $\eta$, the tolerance $\delta_{\rm stop}$, and the prior mass per joint outcome. We vary one setting at a time, keep the scorer fixed, and recompute reference ranks at the resulting stops. The sweeps measure sensitivity in retrospect; they were not used to select a policy.
\begin{table}[htbp]\TURFTableFont{tab:fourstopparams}\centering\setlength{\tabcolsep}{3pt}
\caption{Sensitivity to one stopping parameter at a time, with reference ranks recomputed at the resulting stops. On WebShop the shopping-progress summaries are scored at the selected prefix, and the anchor comparisons are unchanged.}\label{tab:fourstopparams}\begin{tabular}{lrrrrrr}\toprule
Policy & \multicolumn{3}{c}{$B=8$: AUROC / AUPR / rollouts} & \multicolumn{3}{c}{$B=16$: AUROC / AUPR / rollouts} \\\midrule
Default & \sharedrev{0.760} & \sharedrev{0.853} & \sharedrev{7.159} & \sharedrev{0.772} & \sharedrev{0.862} & \sharedrev{12.200} \\
$\eta=0.50$ & \sharedrev{0.760} & \sharedrev{0.852} & \sharedrev{7.107} & \sharedrev{0.770} & \sharedrev{0.861} & \sharedrev{11.954} \\
$1-\delta_{\mathrm{stop}}=0.90$ & \sharedrev{0.760} & \sharedrev{0.853} & \sharedrev{7.258} & \sharedrev{0.772} & \sharedrev{0.862} & \sharedrev{12.597} \\
Joint prior mass $0.25$ per category & \sharedrev{0.760} & \sharedrev{0.852} & \sharedrev{6.986} & \sharedrev{0.771} & \sharedrev{0.861} & \sharedrev{11.863} \\
\bottomrule\end{tabular}\end{table}

\begin{figure}[!htbp]\centering
\includegraphics[width=\linewidth]{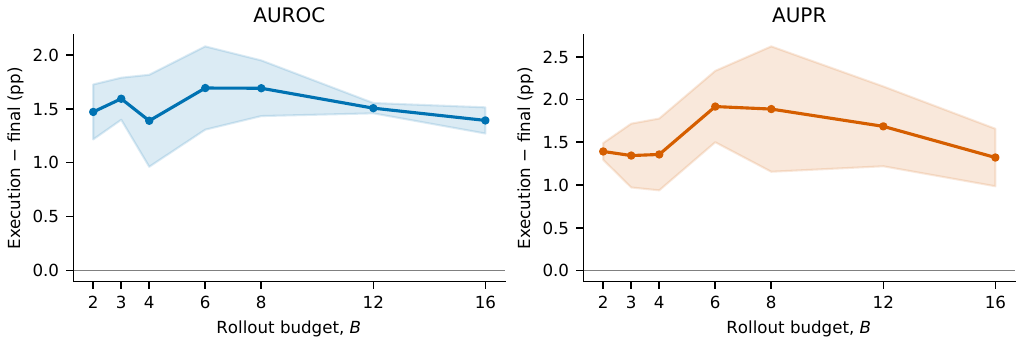}
\caption{\textbf{Execution-derived versus final-response-derived buckets} \sharedrev{(fixed-request WebShop pool)}. Positive differences favor execution-derived buckets. Each point averages 36 settings; bands show one standard deviation across the three seed means and are not confidence intervals. Both arms use the same handling of missing outputs, the same flat count score without hierarchy, severity, or surprisal, and the same semantic scorer.}\label{fig:main-execution}
\end{figure}

\paragraph{Does the source of the buckets matter?} We replace execution-derived buckets by buckets built from normalized final responses, holding the tasks, the prefixes, the handling of missing outputs, and the semantic scorer fixed. Both arms use the same flat count estimator, without the WebShop hierarchy, the surprisal tie-breaker, or the severity term, and the same WebShop shopping-progress summaries. The comparison therefore isolates the source of the \emph{counts}. \sharedrev{Across $B\in\{4,6,8,12,16\}$, the four-environment differences are +1.53 AUROC and +1.63 AUPR points (Figure~\ref{fig:main-execution}).} The differences vary by environment:

\begin{table}[!htbp]\TURFTableFont{tab:four-count-access}
\centering
\setlength{\tabcolsep}{8pt}
\renewcommand{\arraystretch}{1.15}

\caption{Execution-derived minus final-response-derived buckets,
averaged with equal weight over five budgets, three backbones,
and three seeds. The comparison concerns the information
available to the scorer; it does not measure task success.
The difference is zero on GAIA.}
\label{tab:four-count-access}
\vspace{5pt}

\begin{tabular}{@{}lrr@{}}
\toprule
Environment   & $\Delta$AUROC (pp) & $\Delta$AUPR (pp) \\
\midrule
DBBench & \sharedrev{+6.20} & \sharedrev{+6.63} \\
AgentBench-OS & \sharedrev{-0.35} & \sharedrev{-0.31} \\
WebShop & \sharedrev{+0.28} & \sharedrev{+0.21} \\
GAIA & \sharedrev{+0.00} & \sharedrev{+0.00} \\
\bottomrule
\end{tabular}
\end{table}

\par\begin{samepage}\paragraph{How much does TURF add over final-answer-only controls?}
TURF-Fixed uses execution evidence and checks semantic availability on the first $B$ rollouts. \sharedrev{The controls use submitted answers from the same prefix or, for WebShop’s stronger control, the terminal action.} The \emph{strict} control places all missing submissions in one bucket; the \emph{stronger} control distinguishes them. \sharedrev{WebShop has no separate user-facing answer channel: its stored terminal response is action text. The strict score is therefore constant, while the stronger control uses the fraction of rollouts without a verified model-issued final Buy Now action.}\par\end{samepage}

\begin{table}[!htbp]\TURFTableFont{tab:four-answer-controls}\centering\setlength{\tabcolsep}{4pt}

\caption{TURF-Fixed minus final-answer controls (percentage points). Task IDs, prefix lengths, and labels are paired. DBBench ranks are computed on all 300 tasks of a setting before the 100 read tasks are separated from the 200 write tasks. Brackets are pointwise 95\% basic intervals from 5,000 paired task-ID resamples within each displayed group, conditional on the reference ranks.}\label{tab:four-answer-controls}
\begin{tabular}{@{}lrrrr@{}}\toprule
Group & Budget & Strict: \sharedrev{AUROC}/AUPR & Stronger: \sharedrev{AUROC} [CI] & Stronger: AUPR [CI] \\\midrule
DB reads & 8 & \sharedrev{+2.56/+4.83} & \sharedrev{-0.34 [-3.14, +2.35]} & \sharedrev{+1.72 [-0.79, +4.13]} \\
DB reads & 16 & \sharedrev{+2.66/+4.81} & \sharedrev{+0.18 [-2.40, +2.68]} & \sharedrev{+1.12 [-1.35, +3.51]} \\
DB writes & 8 & \sharedrev{+13.84/+14.66} & \sharedrev{+8.14 [+5.52, +10.65]} & \sharedrev{+11.55 [+8.31, +14.81]} \\
DB writes & 16 & \sharedrev{+10.35/+10.76} & \sharedrev{+6.46 [+3.92, +8.80]} & \sharedrev{+8.55 [+5.19, +11.64]} \\
OS & 8 & \sharedrev{+3.38/+4.56} & \sharedrev{-0.20 [-1.52, +1.18]} & \sharedrev{+0.69 [-1.26, +2.29]} \\
OS & 16 & \sharedrev{+2.94/+4.15} & \sharedrev{+0.22 [-1.11, +1.59]} & \sharedrev{+0.72 [-1.31, +2.61]} \\
GAIA & 8 & \sharedrev{+22.01/+8.53} & \sharedrev{+1.11 [-0.49, +2.78]} & \sharedrev{+0.87 [-0.26, +1.93]} \\
GAIA & 16 & \sharedrev{+24.22/+9.82} & \sharedrev{+1.31 [-0.45, +3.08]} & \sharedrev{+0.52 [-0.43, +1.39]} \\
WebShop & 8 & \sharedrev{+19.73/+9.20} & \sharedrev{+6.72 [+2.37, +11.42]} & \sharedrev{+4.16 [+2.39, +5.71]} \\
WebShop & 16 & \sharedrev{+20.40/+9.60} & \sharedrev{+5.55 [+1.55, +9.72]} & \sharedrev{+3.79 [+2.20, +5.21]} \\
\bottomrule\end{tabular}
\end{table}

\sharedrev{At $B=16$ on WebShop, TURF-Fixed differs from the final-action control by +3.79 AUPR points [+2.20, +5.21]. The contrast tests access to execution evidence as a whole, not semantic fusion alone; the constant strict WebShop control is not an informative alternative to an action-aware score.}

\paragraph{Scoring hyperparameters.}
We vary one factor at a time with the rollouts, the reference cohorts, and the semantic availability held fixed. Here $\beta$ is the Dirichlet pseudo-count, $\kappa$ the variance penalty, and $w_C$ the weight of the count rank in the mean of the two ranks. On WebShop, $\gamma$ weights the within-purchase term of the hierarchy and $w_S$ the severity rank. Fixed scores all 16 rollouts. Adaptive is evaluated on WebShop only, where all 27,000 availability checks at prefixes $2$--$16$ pass and the stopping lengths do not change. On WebShop the 2,048 posterior samples are shared across hierarchy weights for each task and prefix. \sharedrev{The no-severity default is $w_S=0$; $w_S>0$ explicitly tests an optional severity adjustment. Each default reproduces the released score, and $w_S=0.5$ reproduces the corresponding optional severity variant.}

\begin{table}[!htbp]\TURFTableFont{tab:four-scoring-grid}\centering\setlength{\tabcolsep}{4pt}

\caption{Ranges of the macro-averaged point estimates at $B=16$ over each parameter grid (not confidence intervals). The first three grids use 36 settings; $\gamma$ and $w_S$ use the nine WebShop settings. $\kappa=1.960$ rounds the default $\Phi^{-1}(0.975)$.}\label{tab:four-scoring-grid}
\begin{tabular}{@{}lrrrr@{}}\toprule
Parameter & Policy & Tested values & AUROC range & AUPR range \\\midrule
$\beta$ & Fixed & 0.1, 0.25, 0.5, 1, 2 & \sharedrev{0.7771--0.7796} & \sharedrev{0.8645--0.8650} \\
$\kappa$ & Fixed & 0, 1, 1.645, 1.960, 2.576, 3 & \sharedrev{0.7782--0.7785} & \sharedrev{0.8647--0.8648} \\
$w_C$ & Fixed & 0, 0.25, 0.4, 0.5, 0.6, 0.75, 1 & \sharedrev{0.7583--0.7796} & \sharedrev{0.8536--0.8648} \\
$\gamma$ & Fixed & 0, 0.125, 0.25, 0.5, 1 & \sharedrev{0.6781--0.7047} & \sharedrev{0.9244--0.9311} \\
$\gamma$ & Adaptive & 0, 0.125, 0.25, 0.5, 1 & \sharedrev{0.6996--0.7019} & \sharedrev{0.9280--0.9293} \\
$w_S$ & Fixed & 0, 0.25, 0.5, 0.75, 1 & \sharedrev{0.6976--0.7322} & \sharedrev{0.9047--0.9350} \\
$w_S$ & Adaptive & 0, 0.25, 0.5, 0.75, 1 & \sharedrev{0.7008--0.7420} & \sharedrev{0.9036--0.9367} \\
\bottomrule\end{tabular}
\end{table}

\sharedrev{At $B=16$, both AUROC and AUPR peak at $w_C=0.6$ on the tested count-weight grid. We retain equal weights as the untuned default.}

\begin{figure}[!htbp]\centering
\includegraphics[width=\linewidth]{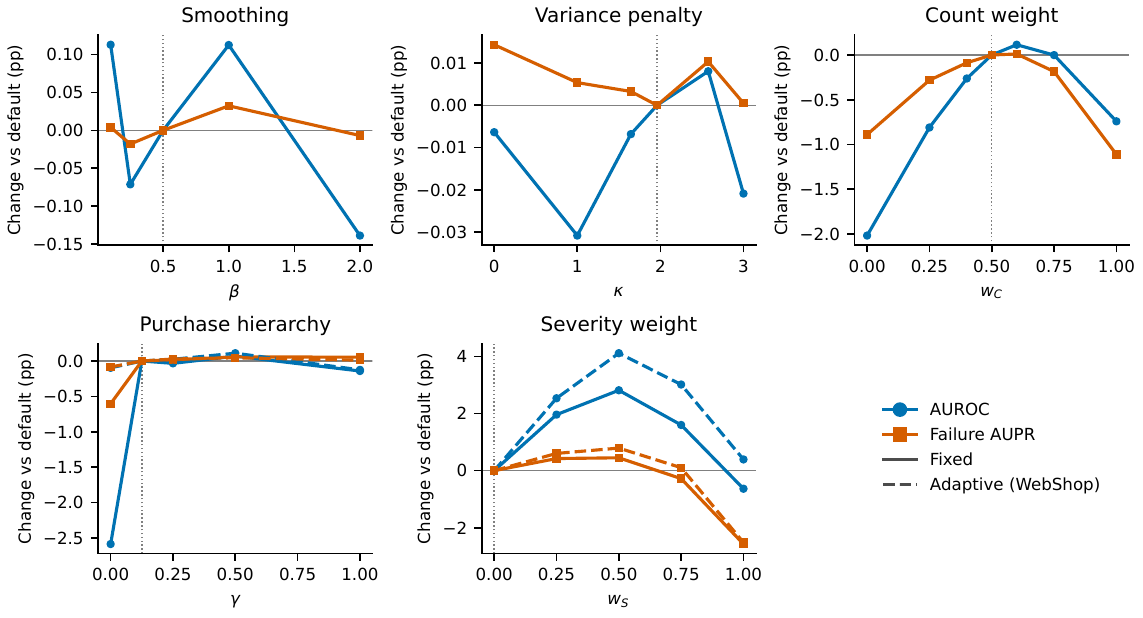}
\caption{Sensitivity to scoring hyperparameters at $B=16$. Fixed scores all 16 rollouts; Adaptive is shown for WebShop only, where every prefix has semantic evidence. The sweeps do not depend on which semantic-availability rule is used. Ranges are not confidence intervals.}\label{fig:four-score-sweeps}\end{figure}

\clearpage

\begin{figure}[htbp]\centering
\includegraphics[width=\linewidth]{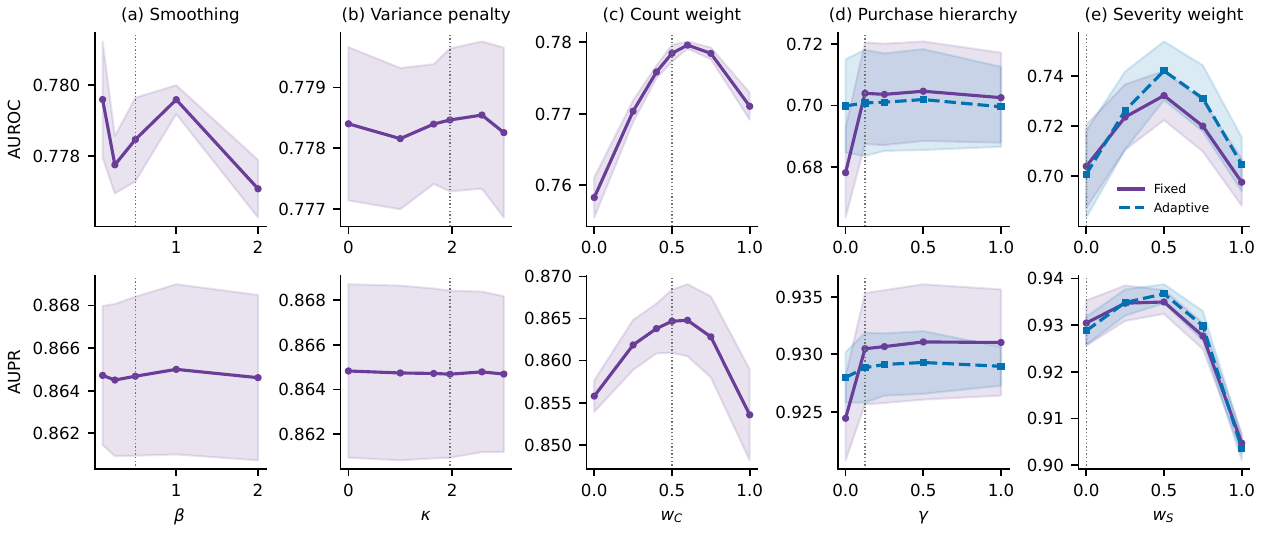}
\caption{Performance over the scoring-parameter grids at $B=16$. Bands are one sample standard deviation of three seed-specific macro means, not confidence intervals. Panels (a)--(c) show Fixed across four environments; panels (d)--(e) show both policies on WebShop only. Each parameter shows AUROC above failure AUPR. \sharedrev{Vertical lines mark defaults, including zero optional severity weight.} Prefixes are held fixed within each policy.}\label{fig:restored-score-seeds}\end{figure}

\clearpage
\subsection{\texorpdfstring{Stopping-Rule Sensitivity at $B=16$}{Stopping-Rule Sensitivity at B=16}}\label{app:restored-stop-grid}\suppressfloats[t]

We replay 97 prespecified variants of the stopping rule at $B=16$. At each candidate stop, semantic availability is tested using only the rollouts observed so far. Each variant or control is then scored with mean-rank fusion, with reference ranks recomputed at its own selected prefixes. The full-pool labels are held fixed. WebShop uses terminal text for the anchor comparisons and shopping-progress summaries for final scoring. The grids vary the semantic cutoff $\eta$, recurrence threshold $\theta_0$, prior mass $a_B$, posterior tolerance $\delta_{\rm stop}$, and earliest eligible prefix $n_{\min}$ around $(0.75,0.5,0.5,0.2,5)$. The comparisons are retrospective and were not used to select a policy.

\begin{table}[htbp]\TURFTableFont{tab:restored-stop-ranges}\centering
\caption{One-factor sensitivity of the stopping rule at $B=16$ (36 equally weighted settings). Each row spans the full grid of its parameter. The AUROC and failure AUPR columns give the range of differences from the default setting in percentage points; they are not confidence intervals.}\label{tab:restored-stop-ranges}
\begin{tabular}{lrrr}\toprule
Parameter & Rollouts saved (\%) & $\Delta$AUROC (pp) & $\Delta$AUPR (pp) \\\midrule
$\eta$ & \sharedrev{22.17--25.29} & \sharedrev{[-0.217, +0.077]} & \sharedrev{[-0.130, +0.055]} \\
$\theta_0$ & \sharedrev{16.21--30.02} & \sharedrev{[-0.332, +0.022]} & \sharedrev{[-0.240, +0.068]} \\
$a_B$ & \sharedrev{19.60--25.99} & \sharedrev{[-0.122, +0.000]} & \sharedrev{[-0.122, +0.000]} \\
$\delta_{\rm stop}$ & \sharedrev{17.39--29.57} & \sharedrev{[-0.319, +0.021]} & \sharedrev{[-0.236, +0.063]} \\
$n_{\min}$ & \sharedrev{18.04--27.89} & \sharedrev{[-0.522, +0.189]} & \sharedrev{[-0.228, +0.073]} \\
\bottomrule\end{tabular}\end{table}

For each setting and cutoff, we compare Adaptive with two controls that use the same total number of rollouts: adjacent integer lengths assigned independently of the task, and Adaptive's own lengths shuffled across tasks. Only shuffling also preserves the entire length distribution. We average the metrics over 100 prespecified assignments for each nonconstant schedule. At the default cutoff, Adaptive differs from adjacent lengths by \sharedrev{-0.03/+0.07 AUROC/AUPR points and from shuffled lengths by +0.35/+0.36 AUROC/AUPR points.} The measured benefit thus depends on the allocation that Adaptive replaces. Equal rollout counts do not imply equal NLI work, tokens, or elapsed time.

\begin{figure}[htbp]\centering
\includegraphics[width=\linewidth]{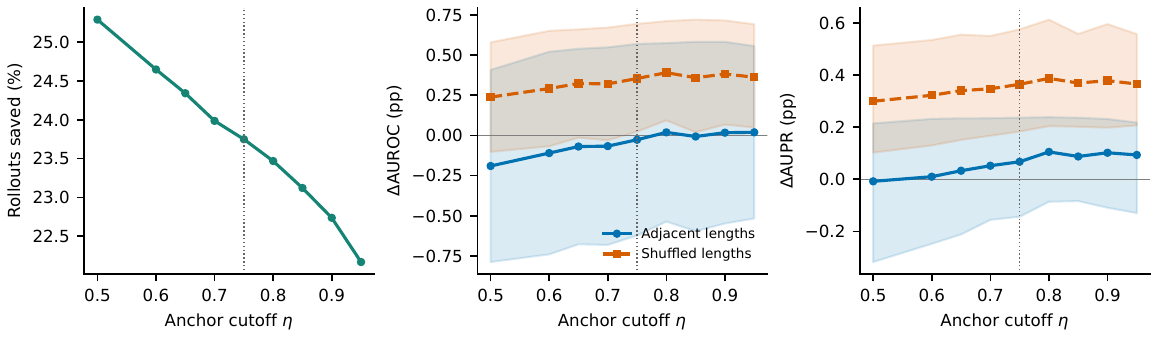}
\caption{Sensitivity to the semantic cutoff at $B=16$. Left: rollouts saved relative to Fixed. Center and right: Adaptive minus each control with the same total number of rollouts. Shading gives descriptive pointwise 95\% percentile intervals over all $4^4$ resamples of the four observed environments, retaining all nine settings per environment. These intervals omit uncertainty over tasks and schedules and are not adjusted for multiple comparisons. Dotted lines mark the default cutoff.}\label{fig:restored-cutoff}\end{figure}

\begin{figure}[htbp]\centering
\includegraphics[width=\linewidth]{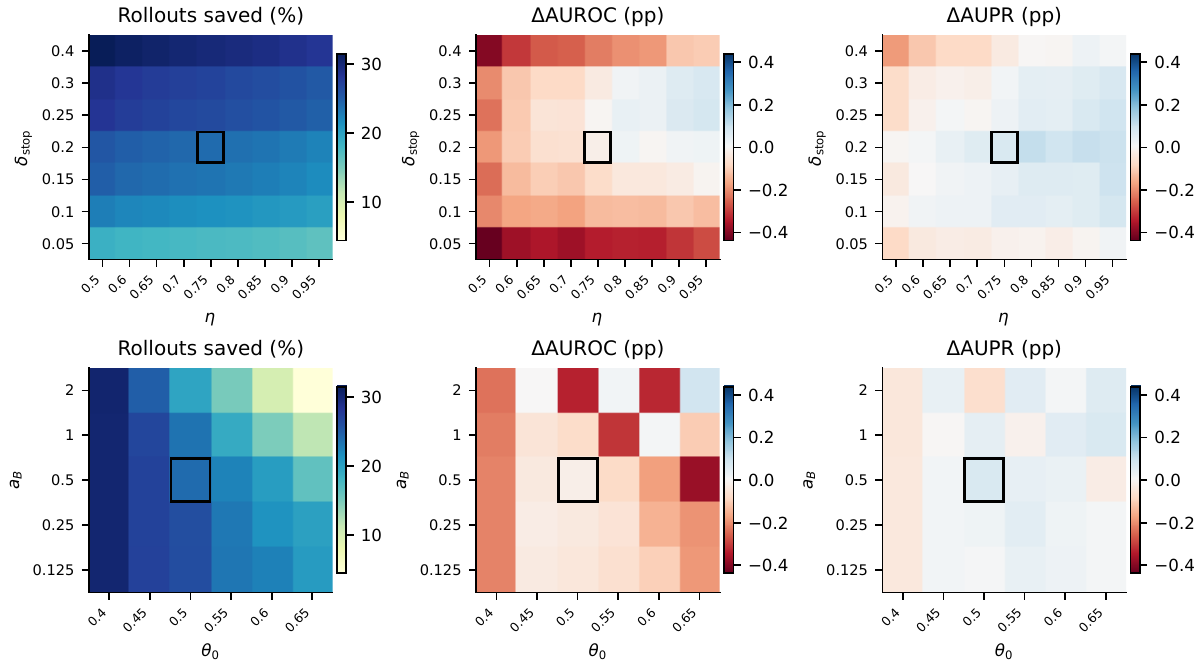}
\caption{Two interactions among stopping parameters at $B=16$. Left: rollouts saved relative to Fixed. Center and right: Adaptive minus the adjacent-length control at the same total number of rollouts. Other parameters retain their defaults. Scales are shared across grids and centered at zero for quality differences; outlines mark the defaults.}\label{fig:restored-stop-interactions}\end{figure}

\clearpage
\subsection{Rotating and Fixed-Query Reference-Bank Checks}\label{app:restored-ref-grid}\suppressfloats[t]

The full-pool labels are held fixed. Each query and donor contributes count and semantic inputs from its own scored prefix, where semantic availability is also checked. Fixed scores all 16 rollouts; Adaptive may stop earlier. Within a policy we hold these prefixes fixed across bank choices so that only the reference changes.

First, we divide each environment's task IDs into five balanced folds shared across backbones and seeds. We rank each held-out query using the other four folds and compute AUROC and AUPR after pooling all out-of-fold scores within the setting. We also sample 25, 50, or 100 donors from the four training folds, ten times per size. The rotating finite-bank draws for Fixed and Adaptive are seeded separately.

\begin{table}[htbp]\TURFTableFont{tab:restored-oof}\centering
\caption{At $B=16$, five-fold out-of-fold (OOF) ranks against ranks from the full setting, which include the query, on the same 7,047 records. Differences are OOF minus full in percentage points (pp); both use prefix-local inputs.}\label{tab:restored-oof}
\begin{tabular}{lrrrr}\toprule
Policy & Full AUROC / AUPR & OOF AUROC / AUPR & $\Delta$AUROC & $\Delta$AUPR \\\midrule
Fixed & \sharedrev{0.7785/0.8647} & \sharedrev{0.7779/0.8640} & \sharedrev{-0.056} & \sharedrev{-0.063} \\
Adaptive & \sharedrev{0.7723/0.8618} & \sharedrev{0.7716/0.8614} & \sharedrev{-0.063} & \sharedrev{-0.046} \\
\bottomrule\end{tabular}\end{table}

\sharedrev{The four-environment macro difference between OOF and query-including reference ranks is no more than 0.07 points for either metric or policy. With 25 rotating donors, Fixed AUROC/AUPR is 0.7725/0.8577 and Adaptive is 0.7660/0.8547; with 100 they are 0.7778/0.8633 and 0.7712/0.8606. These checks do not establish a minimum bank size.}

\begin{figure}[htbp]\centering
\includegraphics[width=\linewidth]{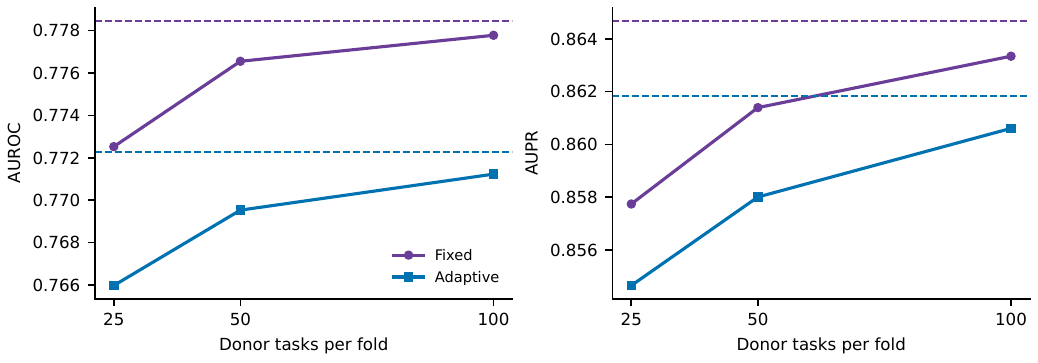}
\caption{Rotating banks that exclude the query, at $B=16$. Solid lines average ten bank draws; dashed lines use ranks from the full setting, including the query. Each donor and query uses the prefix selected by its policy. Bank size counts tasks, not rollouts.}\label{fig:restored-reference-rotating}\end{figure}

Second, we keep queries fixed to one held-out fold. Ten donor orderings from the remaining folds give nested banks, with the same donor IDs for both policies. The control ranks exactly the same held-out queries within the full setting, which includes them. Only DBBench supports 200 disjoint donors; we show that size separately on a fixed nine-setting panel. Neither study tests a shift of domain, and neither accounts for the cost of collecting donors.

\begin{figure}[htbp]\centering
\includegraphics[width=\linewidth]{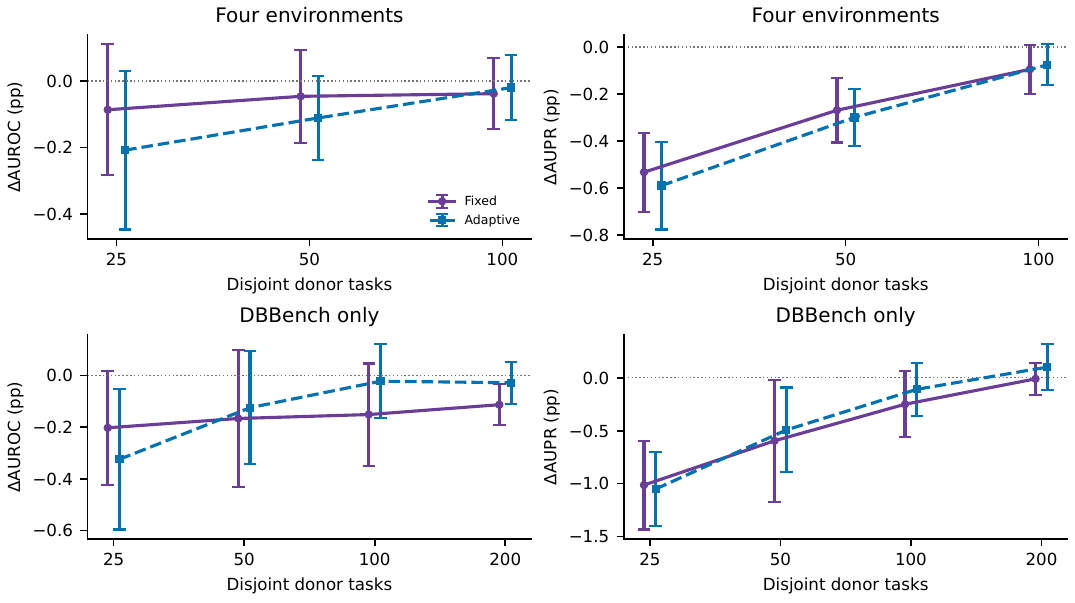}
\caption{Fixed held-out queries at $B=16$: performance with a disjoint bank minus performance with full-setting ranks on the same queries, with prefix-local availability in both arms. Points average ten donor draws; bars are one sample standard deviation across draws, not uncertainty over tasks. Top: the same 36 settings for three bank sizes. Bottom: the same nine DBBench settings for four sizes.}\label{fig:restored-reference-heldout}\end{figure}

\clearpage
\section{Final and StepAgg Baseline Adaptations on the Candidate-Enriched Pool}
\label{app:four-secondary}

We compare TURF-Fixed and TURF-Adaptive with 13 baseline families under
two adaptations, \emph{Final} and \emph{StepAgg}. All methods use the
same ordered rollout pool and its own correctness labels.
\sharedrev{Both TURF policies use prefix-local semantic availability
and mean-rank fusion, with no explicit WebShop severity term.
This change affects only the final WebShop risk scores; the labels,
Adaptive stopping decisions, and all 26 baseline score series are
unchanged.}

\emph{Final} scores the terminal responses of the sampled rollouts.
\emph{StepAgg} uses the four candidate responses at each eligible
decision to compute a step score, averages the step scores within each
rollout, and then averages across the scored rollouts. A missing
required step score makes the record ineligible for that method; it is
not treated as an incorrect prediction or omitted from the average.
We select the 6,828 records eligible for every method at $B=12$ without
using correctness labels, then evaluate the same records at every budget
$B\in\{2,3,4,6,8,12\}$.
\sharedrev{Table~\ref{tab:restore-secondary-leaders} summarizes
$B\in\{6,8,12\}$, the three budgets at which Adaptive can stop early.
This appendix reports all six budgets.}

DBBench, AgentBench-OS, and WebShop use separately collected
candidate-enriched rollouts; GAIA uses the first twelve rollouts of
its existing candidate-bearing pool. The same task ID can therefore
have different executions and outcomes in this pool and in the primary
comparison. At each inspected prefix, the validity check in
Appendix~\ref{app:turf-semantic} determines whether TURF uses the
semantic view. On WebShop, stopping uses the original terminal text;
final scoring uses a deterministic shopping-progress summary when the
terminal response is a generic checkout action. For each policy and
budget, we compute reference ranks on this pool's own tasks at their
policy-selected prefixes before restricting evaluation to the matched
records.

\begin{table}[tbp]\TURFTableFont{tab:four-secondary-coverage}\centering
\caption{Matched records of the candidate-enriched pool, the same at
every budget. Failure counts use this pool's labels on the included
records.}
\label{tab:four-secondary-coverage}
\begin{tabular}{lrrr}
\toprule
Dataset & Eligible & Available & Failure labels \\
\midrule
DBBench       & 2,642 & 2,700 & 1,246 \\
AgentBench-OS & 1,137 & 1,296 &   693 \\
WebShop       & 1,800 & 1,800 & 1,518 \\
GAIA          & 1,249 & 1,251 &   951 \\
Total         & 6,828 & 7,047 & 4,408 \\
\bottomrule
\end{tabular}
\end{table}

The response extractor uses the action or answer text when it can
identify one; otherwise, it retains the full observable response.
Chosen responses with no usable content remain missing. Stored
likelihoods retain their original token spans, so a full-response
fallback can be paired with a likelihood computed over the decision
span.

\begin{table}[tbp]\TURFTableFont{tab:four-stepagg-baselines}\centering
\caption{AUROC and failure AUPR at $B=12$ on the same 6,828 records
for every method. Values are averaged equally across four environments,
three backbones, and three seeds. \sharedrev{In this lexical adaptation,
Degree rescales LS by $B-1$ for Final and by $3$ for StepAgg, up to
roundoff; their displayed metrics coincide.}}
\label{tab:four-stepagg-baselines}
\begin{tabular}{lrrrr}
\toprule
Family & Final AUROC & StepAgg AUROC & Final AUPR & StepAgg AUPR \\
\midrule
SNNE          & 0.7183 & 0.6567 & 0.8161 & 0.8039 \\
EigV          & 0.6970 & 0.6818 & 0.8167 & 0.8078 \\
CoCoA-MaxProb & 0.6895 & 0.6849 & 0.8031 & 0.8163 \\
CoCoA-PPL     & 0.6917 & 0.6914 & 0.8044 & 0.8150 \\
KLE           & 0.6915 & 0.6661 & 0.8032 & 0.7980 \\
PE            & 0.6377 & 0.6629 & 0.7733 & 0.7861 \\
SentSAR       & 0.5908 & 0.6479 & 0.7354 & 0.7866 \\
Degree        & 0.6910 & 0.6327 & \sharedrev{0.7986} & \sharedrev{0.7873} \\
SE            & 0.6704 & 0.6709 & 0.7789 & 0.7948 \\
SD            & 0.6582 & 0.6070 & 0.7695 & 0.7558 \\
LS            & 0.6910 & 0.6327 & 0.7986 & 0.7873 \\
PPL           & 0.6134 & 0.6124 & 0.7533 & 0.7532 \\
SGD           & 0.7111 & 0.6868 & 0.8292 & 0.8177 \\
\bottomrule
\end{tabular}
\end{table}

Across all six budgets, SGD-Final has the highest mean AUROC (0.6840)
and AUPR (0.8074) among the Final adaptations.
\sharedrev{TURF-Fixed exceeds SGD-Final by 5.79 AUROC and 3.24 AUPR
percentage points; the corresponding gains for TURF-Adaptive are 5.67
and 3.18 points.}
At $B=12$, StepAgg has a higher point estimate than Final for 3 of the
13 families on AUROC and 5 of 13 on AUPR
(Table~\ref{tab:four-stepagg-baselines}). Scoring intermediate decisions
therefore does not consistently improve failure ranking over scoring
terminal responses.

\begin{figure}[tbp]\centering
\includegraphics[width=1\linewidth,trim=13bp 0bp 5bp 0bp,clip]{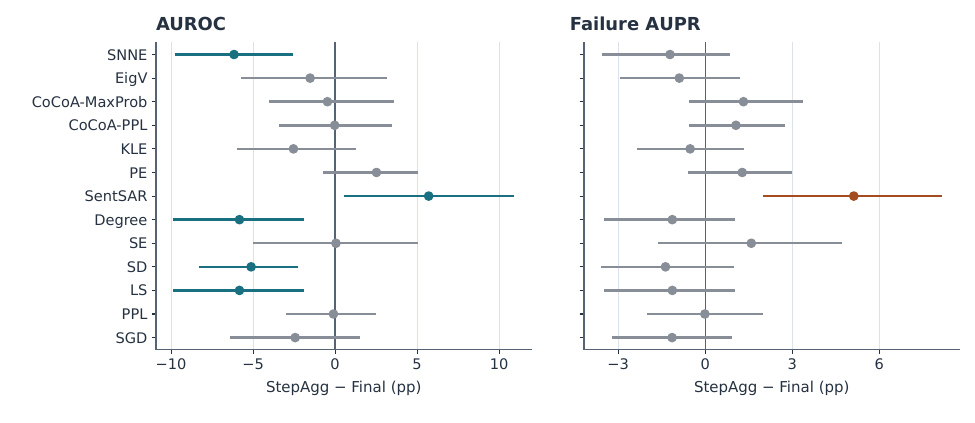}
\caption{Within-family changes at $B=12$. Bars are pointwise 95\% paired hierarchical bootstrap intervals (5,000 draws), resampling backbones and then seeds within each environment. These intervals describe sensitivity to settings; they do not reflect resampling of tasks or unseen environments. Positive values favor StepAgg; colors mark intervals excluding zero.}
\label{fig:four-stepagg-effects}
\end{figure}

\begin{figure}[tbp]\centering
\includegraphics[width=\linewidth,trim=14bp 0bp 5bp 0bp,clip]{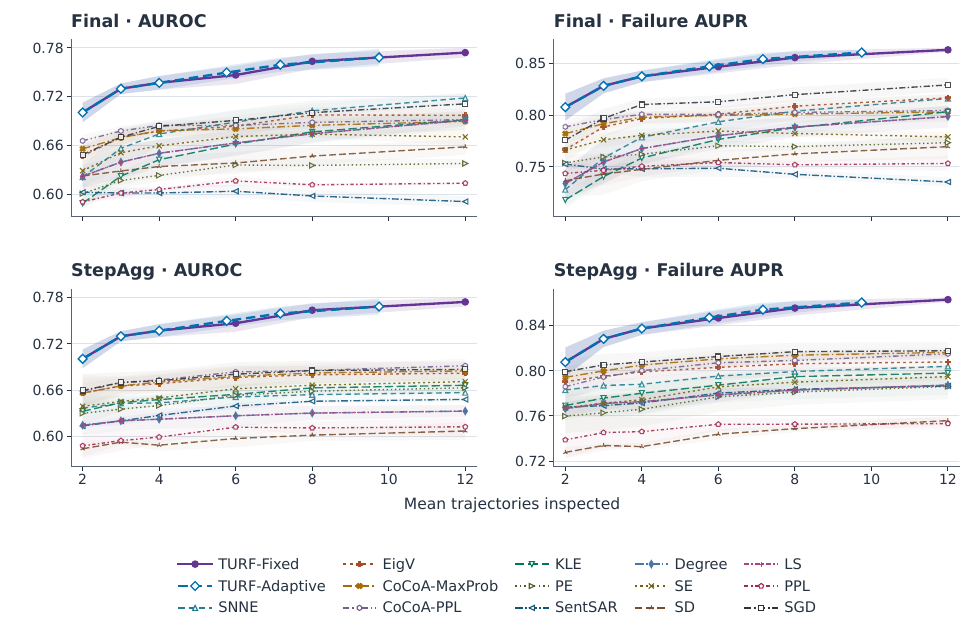}
\caption{Final (top) and StepAgg (bottom) adaptations against TURF on the candidate-enriched pool at $B=2,3,4,6,8,12$. Shading is $\pm1$ sample standard deviation across three seed means, each averaged over 12 environment--backbone groups; it is not a confidence interval. The horizontal axis counts rollouts scored and excludes within-step candidate sampling and other computation. \sharedrev{WebShop uses the default TURF score without an explicit severity term.}}
\label{fig:four-stepagg-curves}
\end{figure}

\begin{figure}[tbp]\centering
\includegraphics[width=\linewidth]{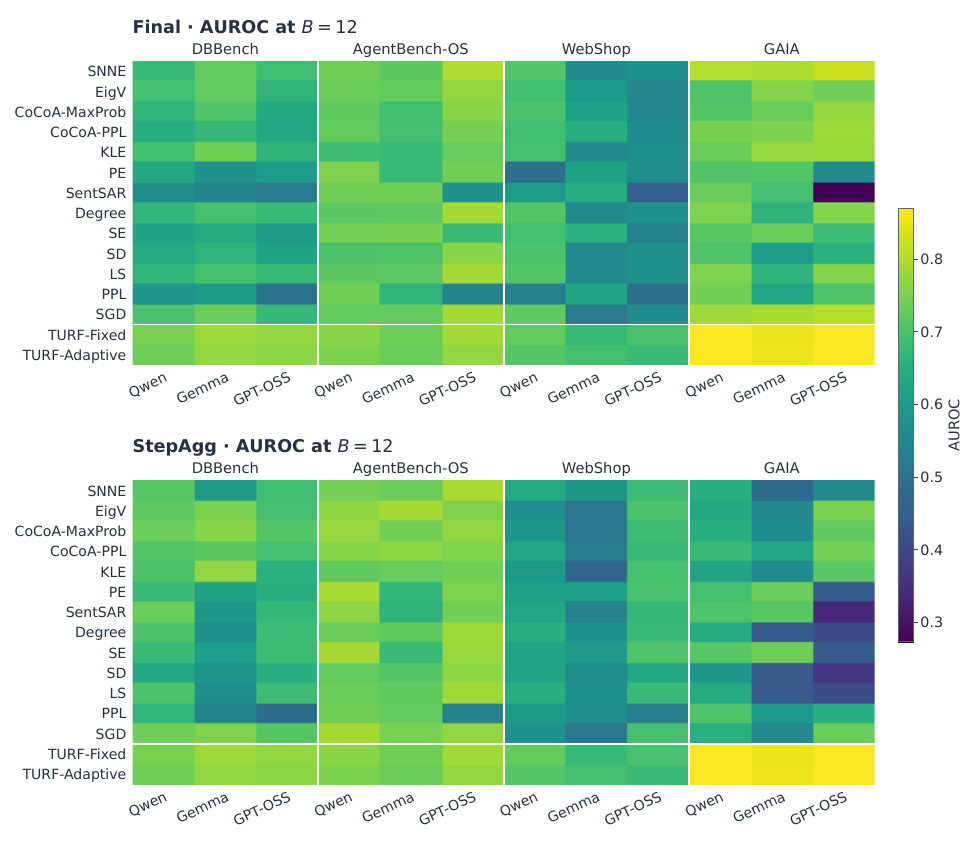}
\caption{AUROC by environment and backbone at $B=12$ on the candidate-enriched pool. Each tile is the mean of three seed metrics on the matched records. The final two rows show TURF-Fixed and TURF-Adaptive with mean-rank scoring. \sharedrev{WebShop uses the default TURF score without an explicit severity term.}}
\label{fig:four-stepagg-grid-roc}
\end{figure}

\begin{figure}[tbp]\centering
\includegraphics[width=\linewidth]{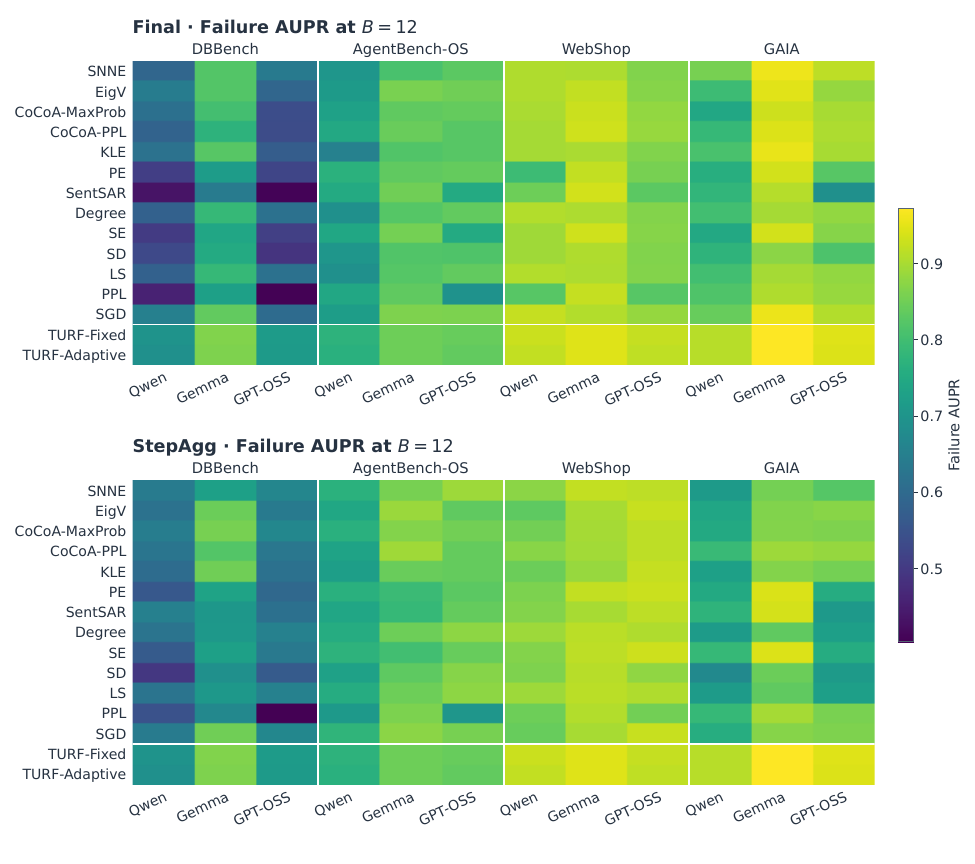}
\caption{Failure AUPR by environment and backbone at $B=12$ on the candidate-enriched pool, with the same records and averaging as Fig.~\ref{fig:four-stepagg-grid-roc}. The final two rows show the two TURF policies. Failure prevalence varies across environments. \sharedrev{WebShop uses the default TURF score without an explicit severity term.}}
\label{fig:four-stepagg-grid-pr}
\end{figure}

\clearpage\subsection{Budget Averages, Selection of Eligible Records, and per-Setting Curves}\label{app:restore-secondary}\suppressfloats[t]

On the candidate-enriched pool we give equal weight to each of the 36 settings and each of the six budgets $B\in\{2,3,4,6,8,12\}$. Each setting uses the same matched records and labels for every method and budget. \sharedrev{Both TURF policies use this pool's own rollouts and reference ranks, without an explicit WebShop severity term.}

\sharedrev{Table~\ref{tab:restore-secondary-leaders} summarizes the three budgets at which Adaptive can stop early, $B\in\{6,8,12\}$. The curves below include all six budgets; at $B=2,3,4$ the policies inspect identical prefixes.}

\sharedrev{Across all six budgets,} CoCoA-PPL-StepAgg has the highest mean AUROC and SGD-StepAgg the highest mean AUPR \sharedrev{among the StepAgg adaptations}. These comparisons are descriptive and do not equalize compute.

\begin{table}[htbp]\TURFTableFont{tab:restore-secondary-policies}\centering
\caption{Fixed and Adaptive on the candidate-enriched pool, with the same scorer and matched records. \sharedrev{WebShop uses the default TURF score without an explicit severity term.} The two policies coincide at $B=2,3,4$; savings at larger budgets count rollouts scored and do not measure total compute.}
\label{tab:restore-secondary-policies}
\begin{tabular}{rlrrrr}
\toprule
Budget & Policy & AUROC & AUPR & \sharedrev{Mean rollouts inspected} & Saved (\%) \\
\midrule
6 & TURF-Fixed & \sharedrev{0.7466} & \sharedrev{0.8467} & 6.000 & 0.00 \\
6 & TURF-Adaptive & \sharedrev{0.7496} & \sharedrev{0.8471} & 5.764 & 3.94 \\
8 & TURF-Fixed & \sharedrev{0.7634} & \sharedrev{0.8556} & 8.000 & 0.00 \\
8 & TURF-Adaptive & \sharedrev{0.7592} & \sharedrev{0.8542} & 7.166 & 10.43 \\
12 & TURF-Fixed & \sharedrev{0.7742} & \sharedrev{0.8631} & 12.000 & 0.00 \\
12 & TURF-Adaptive & \sharedrev{0.7682} & \sharedrev{0.8605} & 9.748 & 18.77 \\
\bottomrule\end{tabular}
\end{table}

\begin{table}[htbp]\TURFTableFont{tab:restore-secondary-prevalence}\centering
\caption{Coverage and failure prevalence on the candidate-enriched pool. Eligibility is determined without labels; the last two columns describe the resulting selection and played no part in it. A dash denotes no excluded records.}
\label{tab:restore-secondary-prevalence}
\begin{tabular}{lrrrr}
\toprule
Dataset & Included/available & Excluded & Failed, in (\%) & Failed, out (\%) \\
\midrule
DBBench & 2,642/2,700 & 58 & 47.2 & 62.1 \\
AgentBench-OS & 1,137/1,296 & 159 & 60.9 & 74.8 \\
WebShop & 1,800/1,800 & 0 & 84.3 & --- \\
GAIA & 1,249/1,251 & 2 & 76.1 & 50.0 \\
Total & 6,828/7,047 & 219 & 64.6 & 71.2 \\
\bottomrule\end{tabular}
\end{table}

Exclusions are concentrated in AgentBench-OS (159 of 1,296 records), where the excluded records fail more often (74.8\%) than the retained ones (60.9\%). WebShop has no exclusions and GAIA only two, too few for a meaningful rate.

The following figures show every budget and method, not only $B=12$. Each panel holds the dataset and backbone fixed. Within a dataset, the three panels use the same vertical scale; scales may differ across datasets. Ribbons show $\pm1$ sample standard deviation of the three seed metrics, not confidence intervals. TURF-Adaptive is plotted at its observed mean scoring-prefix length, so its horizontal coordinate need not equal the budget.

\begin{figure}[p]\centering
\includegraphics[width=\linewidth,height=.78\textheight,keepaspectratio]{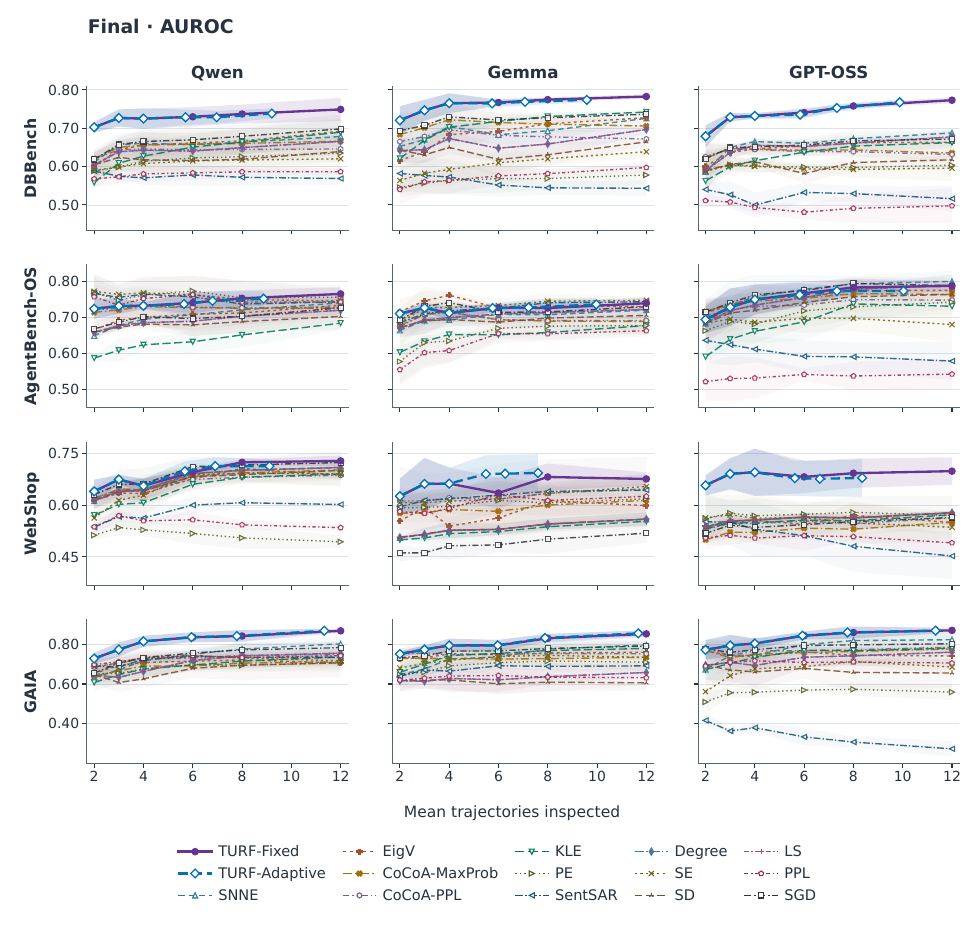}
\caption{AUROC by environment and backbone for all 13 Final adaptations and both TURF policies. \sharedrev{WebShop uses the default TURF score without an explicit severity term.} Each line shows the six budgets against the realized mean number of rollouts. Shading is descriptive seed variation.}
\label{fig:restore-secondary-final-auroc}
\end{figure}

\begin{figure}[p]\centering
\includegraphics[width=\linewidth,height=.78\textheight,keepaspectratio]{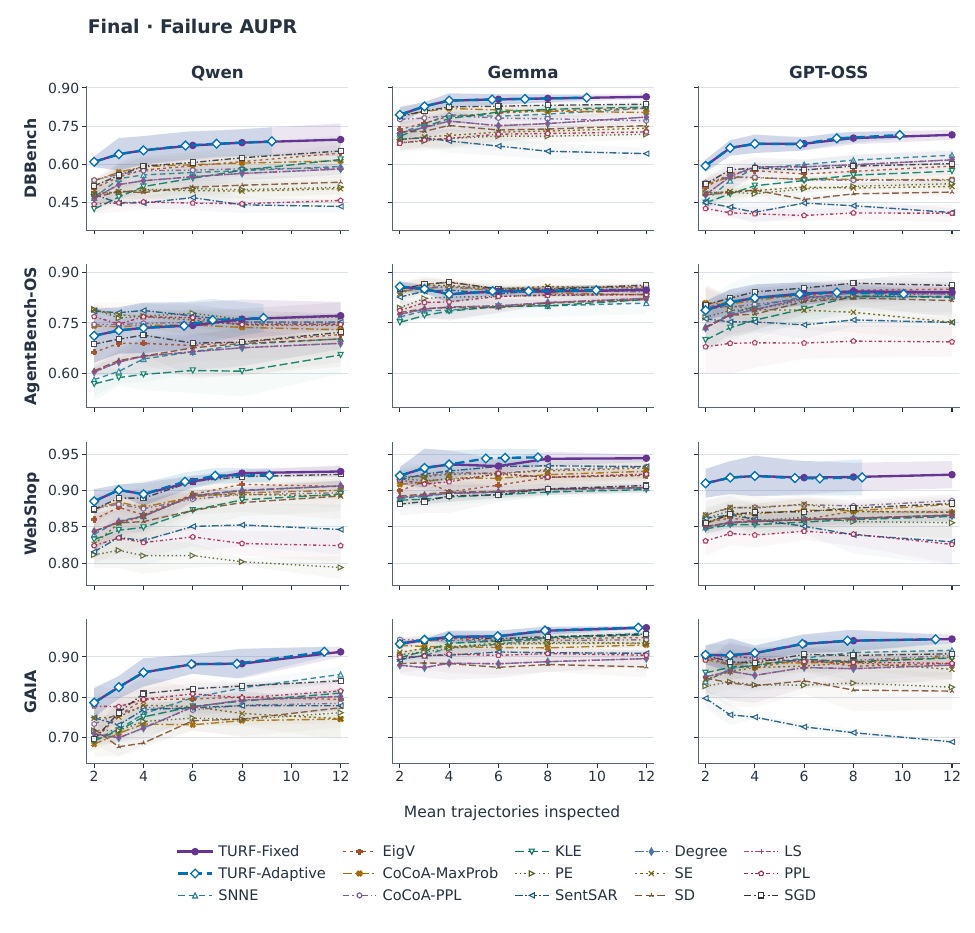}
\caption{AUPR by environment and backbone for all 13 Final adaptations and both TURF policies. \sharedrev{WebShop uses the default TURF score without an explicit severity term.} Each line shows the six budgets against the realized mean number of rollouts. Shading is descriptive seed variation.}
\label{fig:restore-secondary-final-aupr}
\end{figure}

\begin{figure}[p]\centering
\includegraphics[width=\linewidth,height=.78\textheight,keepaspectratio]{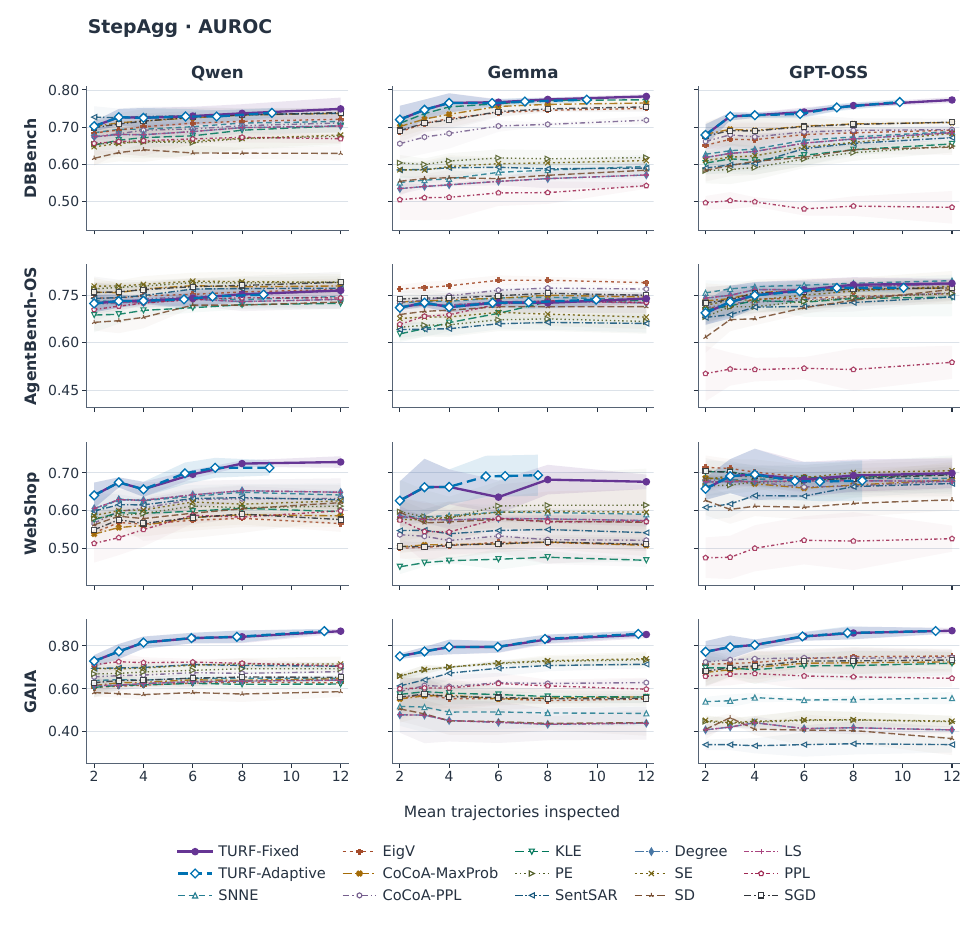}
\caption{AUROC by environment and backbone for all 13 StepAgg adaptations and both TURF policies. \sharedrev{WebShop uses the default TURF score without an explicit severity term.} Each line shows the six budgets against the realized mean number of rollouts. Shading is descriptive seed variation. The axis does not charge for the four local candidates per eligible decision.}
\label{fig:restore-secondary-stepagg-auroc}
\end{figure}

\begin{figure}[p]\centering
\includegraphics[width=\linewidth,height=.78\textheight,keepaspectratio]{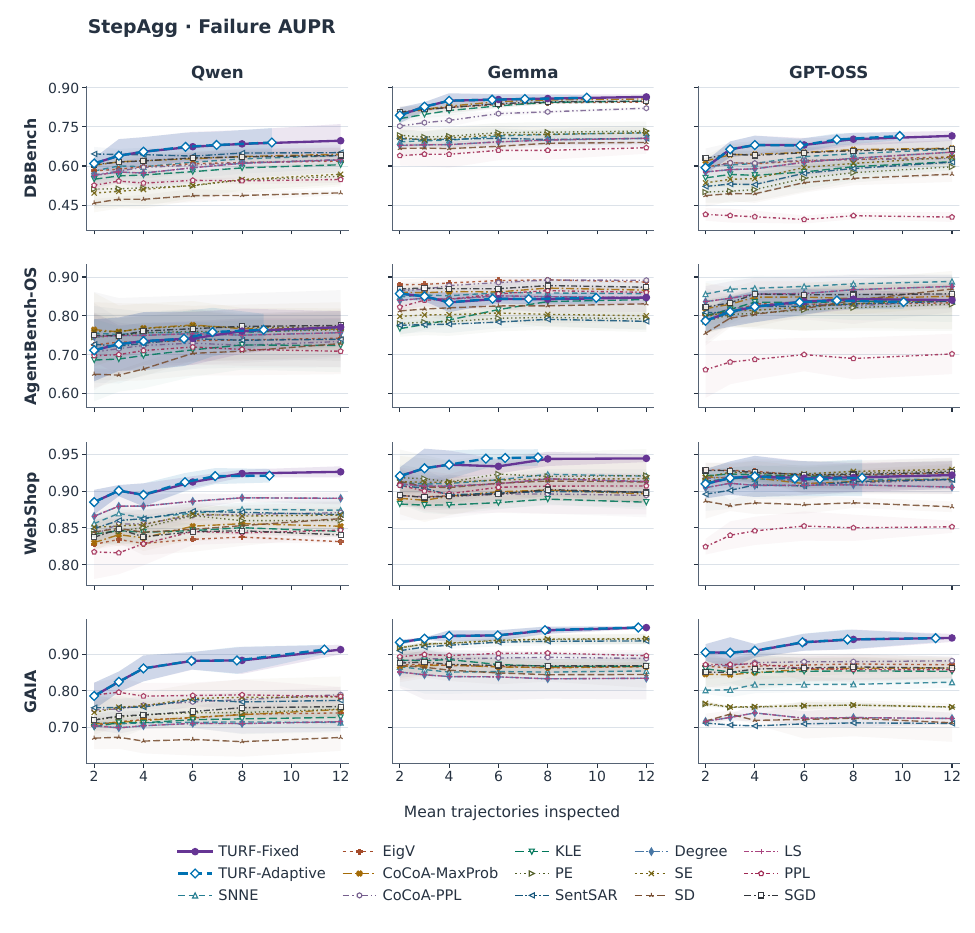}
\caption{AUPR by environment and backbone for all 13 StepAgg adaptations and both TURF policies. \sharedrev{WebShop uses the default TURF score without an explicit severity term.} Each line shows the six budgets against the realized mean number of rollouts. Shading is descriptive seed variation. The axis does not charge for the four local candidates per eligible decision.}
\label{fig:restore-secondary-stepagg-aupr}
\end{figure}

\clearpage

\section{Live Runs: Measured Costs and Failure Ranking}\label{app:four-historical-live}

\wsrevision{At $B=16$ and seed 101, Fixed and Adaptive share the first rollout of each live pair and generate their subsequent rollouts separately. DBBench includes 300 pairs per backbone (398 retained and 202 replacement pairs in total).}

\sharedrev{To align live-cost measurements, we reran both policy arms on the same task IDs for the initial 100 pairs per backbone and two additional Qwen pairs: one used a different MySQL I/O setting, and the other had incomplete timing after an interrupted run. Rerun selection did not use correctness labels or risk scores.}

\wsrevision{WebShop enrolled 200 tasks per backbone on the repaired, frozen store, holding the shopper request and price ceiling constant across rollouts. Both backbones used a 2,048-token output cap per decision and at most 20 decisions per WebShop rollout. Of these 400 pairs, 199 Qwen and 200 Gemma pairs completed.}

\dbrevision{For Table~\ref{tab:four-live-aligned}, both policies score prefixes of the same ordered Fixed pool. Later rollouts supply the full-16 label, not Adaptive's stop or score. DBBench selects the most frequent nonempty committed raw answer (ties: first occurrence). It is correct if any rollout giving that answer has an official true flag. All 600 labels were defined: 109 Qwen and 190 Gemma failures. The frozen, policy-specific DBBench banks contain 300 tasks each; evaluation task IDs overlap, but the live execution is not a donor.}

\wsrevision{WebShop uses the modal official correctness flag (ties: first occurrence), original terminal texts for stopping, and shopping-progress summaries for generic checkout actions in the final mean-rank score, without an explicit severity term. The frozen reference bank excludes the query task ID.} \dbrevision{Tables~\ref{tab:four-live-all}--\ref{tab:four-live-time} account for the acquired arms, not the common-pool quality replay.}

\begin{table}[htbp]\TURFTableFont{tab:four-live-aligned}\centering
\caption{\dbrevision{Failure ranking on completed DBBench and WebShop pairs: both policies are replayed on the same Fixed pool against its dataset-specific full-16 label.} Metric pairs are AUROC / failure AUPR. Differences are Adaptive minus Fixed in percentage points. \dbrevision{Pointwise 95\% intervals use 10,000 paired task-bootstrap draws per backbone: percentile intervals stratified by enrollment cohort and public route for DBBench, and basic intervals for WebShop. They are conditional on the seed and reference cohorts.}}
\label{tab:four-live-aligned}
\begin{tabular}{llrrrrr}
\toprule
Dataset & Model & $N$ & Fixed & Adaptive & $\Delta$AUROC [95\% CI] & $\Delta$AUPR [95\% CI] \\
\midrule
DBBench & Qwen & 300 & \dbrevision{0.721 / 0.623} & \dbrevision{0.697 / 0.609} & \dbrevision{$-2.44$ [$-5.05$, $-0.08$]} & \dbrevision{$-1.43$ [$-3.18$, $+0.09$]} \\
DBBench & Gemma & 300 & \dbrevision{0.732 / 0.830} & \dbrevision{0.728 / 0.831} & \dbrevision{$-0.39$ [$-2.45$, $+1.62$]} & \dbrevision{$+0.12$ [$-1.02$, $+1.29$]} \\
\wsrevision{WebShop} & \wsrevision{Qwen} & \wsrevision{199} & \wsrevision{0.722 / 0.939} & \wsrevision{0.728 / 0.939} & \wsrevision{$+0.58$ [$-4.03$, $+5.18$]} & \wsrevision{$0.00$ [$-1.05$, $+1.05$]} \\
\wsrevision{WebShop} & \wsrevision{Gemma} & \wsrevision{200} & \wsrevision{0.674 / 0.935} & \wsrevision{0.734 / 0.950} & \wsrevision{$+6.07$ [$-4.32$, $+15.76$]} & \wsrevision{$+1.47$ [$-0.96$, $+3.55$]} \\
\bottomrule\end{tabular}
\end{table}

\dbrevision{Only Qwen DBBench AUROC has a paired interval excluding zero, favoring Fixed. The other seven pointwise intervals do not establish equivalence or noninferiority.} \wsrevision{Qwen's WebShop AUPR difference rounds to zero; Gemma's WebShop AUROC interval spans a loss of 4.32 to a gain of 15.76 points.}

\begin{table}[htbp]\TURFTableFont{tab:four-live-all}\centering
\caption{Work measured during the live runs, \wsrevision{on completed pairs only; the WebShop counts come from actual execution, not the common-pool quality replay}. Entries are percentage savings for Adaptive, $100(1-\sum C_{\rm Adaptive}/\sum C_{\rm Fixed})$, with paired 95\% intervals. Tokens include input and output. Each policy is charged for the shared first execution, which was physically run once.}
\label{tab:four-live-all}
\begin{tabular}{llrrrr}
\toprule
Dataset & Model & $N$ & Trajectories & Generation tokens & Tool calls \\
\midrule
DBBench & Qwen & 300 & $29.29$ [$25.96$, $32.69$] & $18.78$ [$15.09$, $23.04$] & $23.23$ [$19.62$, $27.07$] \\
DBBench & Gemma & 300 & $27.00$ [$23.40$, $30.58$] & $19.83$ [$15.75$, $24.29$] & $22.19$ [$18.38$, $26.16$] \\
\wsrevision{WebShop} & \wsrevision{Qwen} & \wsrevision{199} & \wsrevision{$30.56$ [$26.04$, $35.14$]} & \wsrevision{$18.69$ [$14.15$, $22.81$]} & \wsrevision{$19.92$ [$15.35$, $24.14$]} \\
\wsrevision{WebShop} & \wsrevision{Gemma} & \wsrevision{200} & \wsrevision{$47.34$ [$43.38$, $51.53$]} & \wsrevision{$38.27$ [$31.83$, $44.56$]} & \wsrevision{$40.47$ [$34.53$, $46.43$]} \\
\bottomrule\end{tabular}
\end{table}

\wsrevision{\textbf{One incomplete WebShop pair.} For Qwen task 114, after 12 completed Fixed rollouts, the next rollout reached a request with at least 6,145 input tokens. Reserving 2,048 output tokens exceeded the 8,192-token serving window. A retry under unchanged settings was rejected on the identical request. Neither attempt yielded a complete Fixed scoring pool or a timed Adaptive arm; no score, cost, or substitute pair was imputed. The two attempts each used 581,603 recorded generation tokens, excluding unknown usage on the rejected call. This work is recorded separately, not charged to either completed-pair total in Table~\ref{tab:four-live-all}. The WebShop estimates are conditional on completion, not estimates for all 400 enrolled pairs.}

\begin{table}[htbp]\TURFTableFont{tab:four-live-time}\centering
\caption{\wsrevision{Directed NLI comparisons before deduplication (A) and instrumented live times (B) on completed pairs. DBBench counts required comparisons on saved prefixes; WebShop counts requests for directed comparisons in the actual live arms, including cache hits. WebShop NLI time measures model processing; policy-arm time is not end-to-end latency.} Savings use the ratio of totals, with pointwise paired 95\% intervals.}
\label{tab:four-live-time}
\textbf{\wsrevision{A. Directed comparisons before deduplication}}\par\smallskip
\begin{tabular}{llrrrr}
\toprule
Dataset & Model & $N$ & Fixed & Adaptive & Savings, \% [95\% CI] \\
\midrule
DBBench & Qwen & 300 & 72,000 & 42,644 & $40.77$ [$36.18$, $45.46$] \\
DBBench & Gemma & 300 & 72,000 & 45,168 & $37.27$ [$32.32$, $42.18$] \\
\wsrevision{WebShop} & \wsrevision{Qwen} & \wsrevision{199} & \wsrevision{47,760} & \wsrevision{31,580} & \wsrevision{$33.88$ [$27.15$, $40.64$]} \\
\wsrevision{WebShop} & \wsrevision{Gemma} & \wsrevision{200} & \wsrevision{48,000} & \wsrevision{19,788} & \wsrevision{$58.78$ [$52.96$, $64.90$]} \\
\bottomrule\end{tabular}
\par\medskip\textbf{B. Instrumented live times: percentage reductions}\par\smallskip
\begin{tabular}{llrrr}
\toprule
Dataset & Model & $N$ & NLI time [95\% CI] & Policy-arm time [95\% CI] \\
\midrule
DBBench & Qwen & 300 & $39.90$ [$35.26$, $44.62$] & $18.77$ [$15.20$, $22.74$] \\
DBBench & Gemma & 300 & $36.54$ [$31.59$, $41.44$] & $20.93$ [$16.98$, $25.01$] \\
\wsrevision{WebShop} & \wsrevision{Qwen} & \wsrevision{199} & \wsrevision{$-17.43$ [$-32.23$, $-0.76$]} & \wsrevision{$18.64$ [$14.09$, $22.81$]} \\
\wsrevision{WebShop} & \wsrevision{Gemma} & \wsrevision{200} & \wsrevision{$-43.25$ [$-68.17$, $-13.01$]} & \wsrevision{$38.58$ [$32.08$, $45.03$]} \\
\bottomrule\end{tabular}
\end{table}

\wsrevision{Panel A is not a count of NLI model calls. After cache reuse, the WebShop live arms processed 8,985 directed pairs under Fixed versus 8,340 under Adaptive for Qwen, and 1,328 versus 1,399 for Gemma. Adaptive issued more separate NLI requests on both backbones; fewer logical comparisons did not translate into less model time.}

\wsrevision{Panel B times the live implementation. WebShop NLI model time increased on both backbones (negative savings), whereas instrumented policy-arm time fell. DBBench instrumented policy time and WebShop logical arm time have different definitions and are not pooled. Neither is end-to-end deployment latency; setup, reference-bank construction, and offline quality replay are excluded.}

\clearpage
\section{Comparisons with Recent Agent-UQ Methods}
\label{app:four-recent}

We compare TURF-Fixed with nine adaptations of recent agent-UQ methods
that score recorded rollouts without modifying the agent. All comparisons
use the repaired fixed-request WebShop pool, with no explicit severity
term in TURF-Fixed. The other environments retain their archived baseline
scores and full-16 labels. TURF-Fixed uses mean-rank fusion and prefix-local
semantic availability. On WebShop, it uses shopping-progress summaries
for generic checkout endings. No new trajectories are generated.

Within each comparison, both methods use identical supported task--setting
records and full-16 labels, with the records held fixed across budgets.
TURF's reference ranks are computed before restricting evaluation to a
comparator's supported records. We average differences with equal weight
over the settings each comparator supports. Since the supported records
and settings differ by comparator, the rows do not form a common leaderboard.

Intervals use 5,000 paired task-ID bootstrap draws within environment,
with each task's multiplicity shared across methods, backbones, seeds,
and budgets. Scores and reference ranks are held fixed. The intervals
are pointwise and are not adjusted for multiple comparisons. We omit an
interval if fewer than 95\% of its bootstrap replicates are valid.

\begin{table}[tbp]
\TURFTableFont{tab:four-recent-auroc}
\centering
\caption{TURF-Fixed minus recent agent-UQ adaptations: AUROC differences
in percentage points [paired 95\% interval]. Every comparison uses
the repaired WebShop pool without explicit severity and is evaluated
on the comparator's own matched records, fixed across budgets.}
\label{tab:four-recent-auroc}
\setlength{\tabcolsep}{4pt}
\begin{tabular}{lrrrrr}
\toprule
Comparison & Settings & Records & $B=4$ & $B=8$ & $B=16$ \\
\midrule
AgentUQ--Obs-NLL & 36 & 6,737 & +12.98 [+10.28, +15.72] & +14.25 [+11.53, +17.06] & +15.51 [+12.89, +18.19] \\
TRACER--Local & 36 & 7,044 & +20.85 [+18.01, +23.61] & +22.51 [+19.60, +25.46] & +23.51 [+20.53, +26.51] \\
TER--NativeJudge & 36 & 5,743 & +13.40 [+10.74, +16.07] & +14.01 [+11.31, +16.66] & +15.15 [+12.66, +17.68] \\
ASC & 33 & 6,468 & +18.09 [+15.53, +20.58] & +18.40 [+15.70, +21.02] & +18.81 [+16.01, +21.42] \\
AEC & 33 & 6,468 & +16.07 [+13.68, +18.45] & +16.30 [+13.77, +18.76] & +17.42 [+14.84, +19.89] \\
ADC & 33 & 6,468 & +16.01 [+13.34, +18.64] & +16.84 [+14.02, +19.59] & +17.08 [+14.29, +19.78] \\
FAC & 33 & 6,468 & +22.60 [+19.77, +25.43] & +22.93 [+19.79, +25.93] & +23.76 [+20.51, +26.90] \\
Progress Advantage & 24 & 4,685 & +19.77 [+16.15, +23.52] & +21.44 [+17.83, +25.07] & +22.63 [+18.96, +26.23] \\
RUPA--Code & 36 & 7,044 & +11.82 [+9.31, +14.37] & +12.81 [+10.13, +15.49] & +13.80 [+11.15, +16.60] \\
\bottomrule
\end{tabular}
\end{table}

\begin{table}[tbp]
\TURFTableFont{tab:four-recent-aupr}
\centering
\caption{TURF-Fixed minus recent agent-UQ adaptations: failure AUPR differences
in percentage points [paired 95\% interval]. Every comparison uses
the repaired WebShop pool without explicit severity and is evaluated
on the comparator's own matched records, fixed across budgets.}
\label{tab:four-recent-aupr}
\setlength{\tabcolsep}{4pt}
\begin{tabular}{lrrrrr}
\toprule
Comparison & Settings & Records & $B=4$ & $B=8$ & $B=16$ \\
\midrule
AgentUQ--Obs-NLL & 36 & 6,737 & +7.85 [+5.97, +9.42] & +8.89 [+6.94, +10.52] & +9.99 [+7.94, +11.64] \\
TRACER--Local & 36 & 7,044 & +14.24 [+11.96, +15.95] & +15.28 [+12.93, +17.17] & +16.12 [+13.70, +18.10] \\
TER--NativeJudge & 36 & 5,743 & +11.60 [+9.77, +13.32] & +11.86 [+9.77, +13.62] & +12.64 [+10.29, +14.36] \\
ASC & 33 & 6,468 & +13.00 [+11.07, +14.62] & +13.06 [+11.03, +14.83] & +13.43 [+11.16, +15.20] \\
AEC & 33 & 6,468 & +11.46 [+9.50, +13.05] & +11.81 [+9.63, +13.44] & +12.73 [+10.51, +14.39] \\
ADC & 33 & 6,468 & +11.52 [+9.42, +13.16] & +12.11 [+9.90, +13.80] & +12.56 [+10.28, +14.31] \\
FAC & 33 & 6,468 & +15.99 [+13.96, +17.96] & +16.10 [+13.90, +18.07] & +16.54 [+14.17, +18.60] \\
Progress Advantage & 24 & 4,685 & +12.54 [+9.71, +14.68] & +13.15 [+10.38, +15.39] & +13.94 [+11.17, +16.22] \\
RUPA--Code & 36 & 7,044 & +7.53 [+5.84, +9.03] & +8.18 [+6.32, +9.82] & +8.77 [+6.86, +10.53] \\
\bottomrule
\end{tabular}
\end{table}

\paragraph{Adaptation boundaries.}
AgentUQ--Obs-NLL~\citep{oh2026uncertainty} reuses the authors' observation
prompt builder to score unlogged observation-token likelihoods under the
generating backbone. It sums negative log likelihood within each rollout
and averages across the first $B$ rollouts. This observable score is
distinct from the agent-modifying AUQ controller.
TRACER--Local~\citep{tayebati2026tracer} reuses the released scoring and
aggregation routines but replaces hosted Vertex embeddings with frozen
local MPNet embeddings.
TER--NativeJudge reimplements trajectory equivalence from
\citet{bouchard2026trajectory}, using the first recorded rollout in place
of a separate greedy reference and the generating backbone as judge.
The four action-consistency controls (ASC, AEC, ADC, and FAC) use the same
reference convention but lack GAIA--GPT-OSS settings.
\sharedrev{Progress Advantage~\citep{oh2026progress}} uses native Qwen and Gemma policy/base pairs to score
the same recorded actions. It averages the negative policy-minus-reference
log likelihood (mean over tokens within actions, then mean across actions)
across the first $B$ rollouts. It does not substitute for GPT-OSS or assume
that the Gemma base is the original training reference.
\sharedrev{RUPA--Code~\citep{ma2026rupa}} follows the released code with a selected-output surprisal fallback.

\paragraph{Interpretation.}
The comparisons evaluate the adaptations on their supported records,
not the authors' original end-to-end systems. Coverage may be nonrandom,
and the comparisons do not equalize tokens, tool calls, or the cost of
judging and embedding.

\clearpage
\section{Count Risk Against Empirical Entropy on the Same Buckets}
\label{app:same-bucket-entropy}
\newcommand{\SameBucketEntropyDomainRows}{%
\multicolumn{5}{l}{\textbf{AUROC}} \\
2 & \sharedrev{$-0.67$ [$-1.67$, $+0.30$]} & \sharedrev{$+2.00$ [$+0.25$, $+3.71$]} & \sharedrev{$+0.33$ [$-2.24$, $+2.79$]} & \sharedrev{$+2.97$ [$+0.16$, $+5.53$]} \\
3 & \sharedrev{$-0.40$ [$-1.20$, $+0.39$]} & \sharedrev{$+1.37$ [$+0.20$, $+2.52$]} & \sharedrev{$+1.89$ [$-0.82$, $+4.57$]} & \sharedrev{$+2.61$ [$+0.55$, $+4.55$]} \\
4 & \sharedrev{$-0.44$ [$-1.08$, $+0.20$]} & \sharedrev{$+1.08$ [$+0.05$, $+2.07$]} & \sharedrev{$-0.08$ [$-2.53$, $+2.46$]} & \sharedrev{$+1.53$ [$-0.27$, $+3.19$]} \\
6 & \sharedrev{$-0.19$ [$-0.64$, $+0.27$]} & \sharedrev{$+0.83$ [$+0.16$, $+1.48$]} & \sharedrev{$-0.55$ [$-2.67$, $+1.53$]} & \sharedrev{$+1.01$ [$-0.28$, $+2.20$]} \\
8 & \sharedrev{$-0.12$ [$-0.53$, $+0.30$]} & \sharedrev{$+0.48$ [$-0.12$, $+1.05$]} & \sharedrev{$+0.10$ [$-1.50$, $+1.70$]} & \sharedrev{$+0.83$ [$-0.27$, $+1.78$]} \\
12 & \sharedrev{$+0.02$ [$-0.34$, $+0.37$]} & \sharedrev{$+0.44$ [$+0.04$, $+0.82$]} & \sharedrev{$-0.12$ [$-1.54$, $+1.32$]} & \sharedrev{$+0.40$ [$-0.38$, $+1.09$]} \\
16 & \sharedrev{$+0.01$ [$-0.32$, $+0.33$]} & \sharedrev{$+0.27$ [$-0.10$, $+0.63$]} & \sharedrev{$-0.43$ [$-1.69$, $+0.86$]} & \sharedrev{$+0.23$ [$-0.38$, $+0.75$]} \\
\midrule
\multicolumn{5}{l}{\textbf{AUPR}} \\
2 & \sharedrev{$-0.43$ [$-1.53$, $+0.70$]} & \sharedrev{$+1.11$ [$-0.31$, $+2.53$]} & \sharedrev{$+0.43$ [$-0.25$, $+1.11$]} & \sharedrev{$+2.11$ [$+0.53$, $+3.79$]} \\
3 & \sharedrev{$-0.37$ [$-1.16$, $+0.41$]} & \sharedrev{$+1.40$ [$+0.50$, $+2.36$]} & \sharedrev{$+0.45$ [$-0.23$, $+1.10$]} & \sharedrev{$+2.28$ [$+0.90$, $+3.92$]} \\
4 & \sharedrev{$-0.03$ [$-0.54$, $+0.62$]} & \sharedrev{$+1.28$ [$+0.39$, $+2.15$]} & \sharedrev{$+0.07$ [$-0.45$, $+0.63$]} & \sharedrev{$+0.98$ [$-0.20$, $+2.14$]} \\
6 & \sharedrev{$+0.05$ [$-0.34$, $+0.45$]} & \sharedrev{$+0.98$ [$+0.33$, $+1.77$]} & \sharedrev{$-0.06$ [$-0.52$, $+0.42$]} & \sharedrev{$+1.27$ [$+0.30$, $+2.28$]} \\
8 & \sharedrev{$+0.09$ [$-0.18$, $+0.48$]} & \sharedrev{$+0.62$ [$+0.06$, $+1.26$]} & \sharedrev{$+0.03$ [$-0.32$, $+0.41$]} & \sharedrev{$+0.76$ [$-0.11$, $+1.59$]} \\
12 & \sharedrev{$+0.07$ [$-0.14$, $+0.28$]} & \sharedrev{$+0.60$ [$+0.26$, $+1.01$]} & \sharedrev{$-0.07$ [$-0.41$, $+0.29$]} & \sharedrev{$+0.06$ [$-0.49$, $+0.64$]} \\
16 & \sharedrev{$+0.03$ [$-0.15$, $+0.21$]} & \sharedrev{$+0.36$ [$+0.13$, $+0.65$]} & \sharedrev{$-0.10$ [$-0.43$, $+0.26$]} & \sharedrev{$+0.01$ [$-0.37$, $+0.41$]} \\%
}

\paragraph{What changes.} We replace the full TURF-Fixed count score with empirical Shannon entropy, \sharedrev{$-\sum_k (N_{Bk}/B)\log(N_{Bk}/B)$}, where \sharedrev{$N_{Bk}$} is the number of the first $B$ rollouts assigned to observed bucket $k$. This removes the pseudo-posterior smoothing, the variance penalty, and the surprisal tie-breaker. Both arms use the same buckets, prefixes, semantic risks and availability, and mean-rank fusion with count fallback. \sharedrev{We retain the original scores and full-setting reference ranks, and compute paired effects on the same 6,854 records as Table~\ref{tab:main-macro}.} Full-16 labels are fixed, and neither arm uses the severity term.

\paragraph{WebShop control.} Plain entropy also flattens WebShop's hierarchy. A second comparator retains the purchase/no-purchase hierarchy and its $1/8$ purchase weight (Eq.~\ref{eq:turf-webshop-hierarchy}), using observed bucket frequencies in place of posterior moments and omitting the penalty and the tie-breaker. The two entropy comparators differ only in this respect.

\paragraph{Results.} \sharedrev{\SharedEntropyMain{} \SharedEntropyHierarchy{} See Table~\ref{tab:same-bucket-entropy-macro}.}

\paragraph{Attribution.} Outside WebShop at $B=2,3,4$, the posterior-adjusted and empirical entropies order the distinct bucket-count patterns identically. Because both are converted to ranks, their differences come from the surprisal tie-breaker within each count pattern; the smoothing does not reorder the patterns. The ablation holds the outcome representation and the semantic fusion fixed and so tests neither.

\begin{table}[!htbp]\TURFTableFont{tab:same-bucket-entropy-macro}
\centering
\caption{\textbf{Count risk against empirical entropy at every budget.} TURF-Fixed minus each empirical-entropy comparator in AUROC and failure AUPR percentage points \sharedrev{on 6,854 shared records}. All arms use the same first $B$ rollouts, semantic risks, and fixed full-16 labels, without the severity term. Macro averages weight 36 settings equally. Brackets are pointwise basic 95\% intervals from 5,000 paired task-ID resamples, shared across backbones and seeds within each environment, with ranks held fixed during resampling.}
\label{tab:same-bucket-entropy-macro}

\begin{tabular}{crrrr}
\toprule
& \multicolumn{2}{c}{Plain entropy} & \multicolumn{2}{c}{WebShop hierarchy retained} \\
\cmidrule(lr){2-3}\cmidrule(lr){4-5}
$B$ & $\Delta$AUROC & $\Delta$AUPR & $\Delta$AUROC & $\Delta$AUPR \\
\midrule
\SameBucketEntropyMacroRows
\bottomrule
\end{tabular}
\end{table}

\clearpage
\paragraph{Environment breakdown.} \sharedrev{\SharedEntropyDomains{} See Table~\ref{tab:same-bucket-entropy-domain}.}

\begin{table}[!htbp]\TURFTableFont{tab:same-bucket-entropy-domain}
\centering
\setlength{\tabcolsep}{5pt}
\caption{\textbf{Count risk against empirical entropy by environment.} TURF-Fixed minus plain empirical entropy, both fused with the same semantic risks, in AUROC and failure AUPR percentage points. Both use the same first $B$ rollouts and fixed full-16 labels. \sharedrev{Each environment averages nine settings: DBBench (2,698 records), AgentBench-OS (1,245), WebShop (1,663), and GAIA (1,248).} Brackets give paired, pointwise 95\% intervals as in Table~\ref{tab:same-bucket-entropy-macro}; positive values favor TURF-Fixed.}
\label{tab:same-bucket-entropy-domain}

\begin{tabular}{crrrr}
\toprule
$B$ & DBBench & AgentBench-OS & WebShop & GAIA \\
\midrule
\SameBucketEntropyDomainRows
\bottomrule
\end{tabular}
\end{table}

\clearpage
\section{\texorpdfstring{\sharedrev{Matching WebShop Scoring Text for SGD and SNNE}}{Matching WebShop Scoring Text for SGD and SNNE}}
\label{app:webshop-sgd-same-input}

\paragraph{Substituting the text.} In the main comparison SGD reads terminal responses, which can be the same generic checkout action even when the shopping rollouts differ. Here we also run SGD on exactly the scoring text given to TURF-Fixed, including the deterministic shopping-progress summaries. \sharedrev{For the within-SGD contrast, both arms share the score formula, NLI checkpoint, numerical settings, and likelihood weights of the original terminal responses; these weights describe the responses, not the summaries. \sharedrev{The reported SGD configuration in
Table~\ref{tab:main-macro} is a separate comparator
and is not used as the terminal-text arm of the
controlled comparison in
Table~\ref{tab:webshop-sgd-same-input}.} All arms use the same 1,663 records as the main WebShop comparison, the same first $B$ rollouts, and fixed full-16 labels, without the severity term.}

\begin{table}[!htbp]\TURFTableFont{tab:webshop-sgd-same-input}
\centering
\caption{\textbf{SGD with TURF's scoring text on WebShop.} Paired AUROC and failure AUPR differences in percentage points \sharedrev{at all seven budgets}. The left block changes only the text that SGD reads, with the same NLI configuration. The right block compares TURF-Fixed and SGD on the same text; the two scorers differ in more than fusion, so it does not isolate fusion. \sharedrev{All arms share the 1,663 WebShop records in the main comparison and their fixed full-16 labels.} Averages weight the nine backbone--seed combinations equally. Brackets are pointwise basic 95\% intervals from 5,000 paired task-ID resamples, shared across settings.}
\label{tab:webshop-sgd-same-input}

\begin{tabular}{crrrr}
\toprule
& \multicolumn{2}{c}{SGD summaries $-$ SGD terminal} & \multicolumn{2}{c}{TURF-Fixed $-$ SGD summaries} \\
\cmidrule(lr){2-3}\cmidrule(lr){4-5}
$B$ & $\Delta$AUROC & $\Delta$AUPR & $\Delta$AUROC & $\Delta$AUPR \\
\midrule
\WebShopSameInputRows
\bottomrule
\end{tabular}
\end{table}

\paragraph{Small-budget results.} \sharedrev{\SharedSGDSmallBudgets{}}

\paragraph{Connection to the main comparison.} \sharedrev{At $B=8$, TURF-Fixed leads the reported terminal-text SGD baseline by \WebShopNativeEight{} AUROC/AUPR points, versus \WebShopMatchedEight{} against SGD reading the same summaries. At $B=12,16$ the same-input differences are also close to zero; both metrics' intervals include zero at all three budgets (Table~\ref{tab:webshop-sgd-same-input}). The within-SGD comparison isolates the effect of the text; the cross-method comparison does not isolate fusion or establish equivalence.}

\clearpage
\paragraph{\sharedrev{Four-environment sensitivity.}} \sharedrev{We replace only SGD's scores on the 1,663 shared WebShop records with its scores using TURF's scoring text. The other three environments retain their reported SGD scores, and TURF-Fixed, the 6,854 records, the prefixes, and the archived full-16 labels are unchanged. The macro lead narrows but remains positive on both metrics at every budget (Table~\ref{tab:webshop-sgd-macro}). This comparison matches WebShop scoring text; it does not isolate fusion or equalize compute.}

\begin{table}[!ht]\TURFTableFont{tab:webshop-sgd-macro}
\centering
\caption{\sharedrev{\textbf{Four-environment comparison with SGD's WebShop scoring text matched to TURF's.} Entries show TURF-Fixed minus SGD in AUROC and failure AUPR percentage points on the 6,854 shared records. The first results column reproduces the reported-configuration point estimates; the last two use matched scoring text on WebShop only. Each of the 36 settings has equal weight. Brackets are pointwise basic 95\% intervals from 5,000 paired task-ID resamples shared across settings within each environment. The mean weights the six budgets shared by all 15 baselines ($B=2,3,4,6,8,12$) equally.}}
\label{tab:webshop-sgd-macro}
\begin{tabular}{@{}lrrr@{}}
\toprule
& & \multicolumn{2}{c}{\sharedrev{SGD with matched text on WebShop only}} \\
\cmidrule(l){3-4}
\sharedrev{Budget $B$} & \sharedrev{Reported SGD: $\Delta$AUROC / $\Delta$AUPR} & \sharedrev{$\Delta$AUROC [95\% CI]} & \sharedrev{$\Delta$AUPR [95\% CI]} \\
\midrule
\sharedrev{2}  & \sharedrev{+4.76 / +3.11} & \sharedrev{+2.72 [1.39, 4.01]} & \sharedrev{+2.23 [1.43, 3.10]} \\
\sharedrev{3}  & \sharedrev{+5.38 / +2.91} & \sharedrev{+3.49 [2.15, 4.81]} & \sharedrev{+2.23 [1.36, 3.16]} \\
\sharedrev{4}  & \sharedrev{+4.57 / +2.27} & \sharedrev{+2.65 [1.25, 4.06]} & \sharedrev{+1.58 [0.67, 2.48]} \\
\sharedrev{6}  & \sharedrev{+5.05 / +2.99} & \sharedrev{+3.28 [1.89, 4.64]} & \sharedrev{+2.44 [1.39, 3.51]} \\
\sharedrev{8}  & \sharedrev{+5.47 / +3.19} & \sharedrev{+3.71 [2.33, 5.10]} & \sharedrev{+2.65 [1.55, 3.81]} \\
\sharedrev{12} & \sharedrev{+5.64 / +3.19} & \sharedrev{+3.85 [2.50, 5.23]} & \sharedrev{+2.65 [1.55, 3.83]} \\
\sharedrev{16} & \sharedrev{+5.18 / +2.86} & \sharedrev{+3.72 [2.39, 5.09]} & \sharedrev{+2.39 [1.28, 3.53]} \\
\midrule
\sharedrev{Six-budget mean} & \sharedrev{+5.14 / +2.94} & \sharedrev{+3.28 [2.14, 4.41]} & \sharedrev{+2.30 [1.48, 3.17]} \\
\bottomrule
\end{tabular}
\end{table}

\clearpage
\paragraph{\sharedrev{SNNE with TURF's WebShop scoring text.}} \sharedrev{We give SNNE the exact rollout texts used by TURF-Fixed, including shopping-progress summaries for generic checkout actions. SNNE retains its ROUGE-L F1 scoring rule and its original settings; only the input text changes. The prefixes, archived full-16 labels, and TURF-Fixed scores are unchanged. We compare the two SNNE inputs and then compare TURF-Fixed with matched-text SNNE on WebShop (Table~\ref{tab:webshop-snne-input}). In the four-environment comparison, only WebShop's SNNE scores are substituted (Table~\ref{tab:webshop-snne-macro}).}

\begin{table}[!ht]\TURFTableFont{tab:webshop-snne-input}
\centering
\caption{\sharedrev{\textbf{SNNE with matched scoring text on WebShop.} Paired AUROC and failure AUPR differences in percentage points on the same 1,663 task--setting records. The left block measures the change from giving SNNE TURF's scoring text. The right block compares TURF-Fixed with SNNE using that same text. The nine settings have equal weight. Brackets are pointwise basic 95\% intervals from 5,000 paired task-ID resamples shared across settings. The mean averages $B=2,3,4,6,8,12$.}}
\label{tab:webshop-snne-input}
\begin{tabular}{@{}lrrrr@{}}
\toprule
& \multicolumn{2}{c}{\sharedrev{Matched text $-$ reported SNNE}} & \multicolumn{2}{c}{\sharedrev{TURF-Fixed $-$ matched-text SNNE}} \\
\cmidrule(lr){2-3}\cmidrule(l){4-5}
\sharedrev{$B$} & \sharedrev{$\Delta$AUROC} & \sharedrev{$\Delta$AUPR} & \sharedrev{$\Delta$AUROC} & \sharedrev{$\Delta$AUPR} \\
\midrule
\sharedrev{2} & \sharedrev{+5.47 [3.52, 7.64]} & \sharedrev{+2.42 [1.38, 3.35]} & \sharedrev{+2.22 [\ensuremath{-}2.27, 6.66]} & \sharedrev{+2.70 [1.23, 4.07]} \\
\sharedrev{3} & \sharedrev{+5.94 [3.55, 8.57]} & \sharedrev{+3.02 [1.91, 4.00]} & \sharedrev{+3.09 [\ensuremath{-}1.19, 7.62]} & \sharedrev{+1.95 [0.51, 3.25]} \\
\sharedrev{4} & \sharedrev{+5.72 [3.26, 8.43]} & \sharedrev{+3.21 [2.01, 4.26]} & \sharedrev{+1.36 [\ensuremath{-}2.75, 5.37]} & \sharedrev{+1.44 [0.23, 2.52]} \\
\sharedrev{6} & \sharedrev{+5.81 [3.13, 8.84]} & \sharedrev{+3.32 [2.05, 4.45]} & \sharedrev{+0.41 [\ensuremath{-}3.56, 4.38]} & \sharedrev{+1.00 [\ensuremath{-}0.07, 1.96]} \\
\sharedrev{8} & \sharedrev{+6.01 [3.20, 9.09]} & \sharedrev{+3.45 [2.15, 4.65]} & \sharedrev{+0.62 [\ensuremath{-}2.95, 4.35]} & \sharedrev{+0.85 [\ensuremath{-}0.10, 1.74]} \\
\sharedrev{12} & \sharedrev{+6.18 [3.33, 9.40]} & \sharedrev{+3.43 [2.10, 4.65]} & \sharedrev{+0.29 [\ensuremath{-}2.78, 3.52]} & \sharedrev{+0.65 [\ensuremath{-}0.16, 1.44]} \\
\sharedrev{16} & \sharedrev{+5.39 [2.33, 8.85]} & \sharedrev{+3.37 [2.05, 4.58]} & \sharedrev{\ensuremath{-}0.17 [\ensuremath{-}2.80, 2.59]} & \sharedrev{+0.41 [\ensuremath{-}0.27, 1.07]} \\
\midrule
\sharedrev{Six-budget mean} & \sharedrev{+5.85 [3.58, 8.42]} & \sharedrev{+3.14 [1.99, 4.17]} & \sharedrev{+1.33 [\ensuremath{-}2.06, 4.74]} & \sharedrev{+1.43 [0.41, 2.38]} \\
\bottomrule
\end{tabular}
\end{table}

\begin{table}[!ht]\TURFTableFont{tab:webshop-snne-macro}
\centering
\caption{\sharedrev{\textbf{Four-environment comparison with SNNE scoring text matched on WebShop only.} Entries show TURF-Fixed minus SNNE on the 6,854 shared records in percentage points. The reported SNNE configuration is on the left; only WebShop scores change in the configuration on the right. The 36 settings have equal weight. Brackets are pointwise basic 95\% intervals from 5,000 paired task-ID resamples shared across settings within each environment. The mean averages $B=2,3,4,6,8,12$.}}
\label{tab:webshop-snne-macro}
\begin{tabular}{@{}lrrrr@{}}
\toprule
& \multicolumn{2}{c}{\sharedrev{TURF-Fixed $-$ reported SNNE}} & \multicolumn{2}{c}{\sharedrev{TURF-Fixed $-$ SNNE, WebShop text matched}} \\
\cmidrule(lr){2-3}\cmidrule(l){4-5}
\sharedrev{$B$} & \sharedrev{$\Delta$AUROC} & \sharedrev{$\Delta$AUPR} & \sharedrev{$\Delta$AUROC} & \sharedrev{$\Delta$AUPR} \\
\midrule
\sharedrev{2} & \sharedrev{+7.26 [5.38, 9.06]} & \sharedrev{+7.68 [6.08, 8.89]} & \sharedrev{+5.89 [4.03, 7.68]} & \sharedrev{+7.07 [5.52, 8.24]} \\
\sharedrev{3} & \sharedrev{+6.69 [4.98, 8.36]} & \sharedrev{+6.62 [5.29, 7.96]} & \sharedrev{+5.21 [3.57, 6.79]} & \sharedrev{+5.86 [4.59, 7.16]} \\
\sharedrev{4} & \sharedrev{+5.77 [4.11, 7.43]} & \sharedrev{+5.97 [4.82, 7.39]} & \sharedrev{+4.34 [2.78, 5.83]} & \sharedrev{+5.17 [4.05, 6.54]} \\
\sharedrev{6} & \sharedrev{+5.58 [3.93, 7.22]} & \sharedrev{+5.43 [4.27, 6.95]} & \sharedrev{+4.13 [2.60, 5.59]} & \sharedrev{+4.60 [3.47, 6.07]} \\
\sharedrev{8} & \sharedrev{+5.58 [3.99, 7.16]} & \sharedrev{+5.20 [4.01, 6.76]} & \sharedrev{+4.07 [2.64, 5.47]} & \sharedrev{+4.34 [3.20, 5.81]} \\
\sharedrev{12} & \sharedrev{+5.14 [3.57, 6.72]} & \sharedrev{+4.78 [3.51, 6.39]} & \sharedrev{+3.59 [2.19, 4.95]} & \sharedrev{+3.93 [2.70, 5.49]} \\
\sharedrev{16} & \sharedrev{+4.71 [3.20, 6.22]} & \sharedrev{+4.44 [3.19, 6.00]} & \sharedrev{+3.36 [2.05, 4.63]} & \sharedrev{+3.60 [2.37, 5.10]} \\
\midrule
\sharedrev{Six-budget mean} & \sharedrev{+6.00 [4.53, 7.45]} & \sharedrev{+5.95 [4.84, 7.25]} & \sharedrev{+4.54 [3.15, 5.83]} & \sharedrev{+5.16 [4.09, 6.39]} \\
\bottomrule
\end{tabular}
\end{table}

\paragraph{\sharedrev{What the comparison shows.}} \sharedrev{Matched text improves SNNE on WebShop at every budget on both metrics. Against matched-text SNNE on WebShop, TURF-Fixed's AUROC intervals include zero at all budgets; its AUPR intervals favor TURF at $B=2,3,4$ and include zero at larger budgets. The four-environment gaps narrow but both pointwise intervals remain positive at every budget. This check matches WebShop scoring text for one comparator; it does not control the other differences between scorers or match compute.}

\clearpage
\clearpage
\section{\texorpdfstring{\sharedrev{Paired Baseline Comparisons on the Shared Records}}{Paired Baseline Comparisons on the Shared Records}}\label{app:shared-results}
\sharedrev{Tables~\ref{tab:shared-auroc-small}--\ref{tab:shared-ap-large} compare TURF-Fixed with every supported baseline on exactly the records in Figures~\ref{fig:four-main} and~\ref{fig:fourmatchedap} and Table~\ref{tab:main-macro}. The 6,854 records comprise 2,698 DBBench, 1,245 AgentBench-OS, 1,663 WebShop and 1,248 GAIA task--setting records. Scores and archived full-16 labels are held fixed. Positive differences favor TURF-Fixed. Basic 95\% intervals use 5,000 task-ID resamples within environment; both methods, all backbones, seeds and budgets use the same draws. We compute metrics within each setting and then weight the 36 settings equally. Intervals are pointwise, not simultaneous, and do not account for selecting methods or environments.}
\begin{table}[!htbp]\TURFTableFont{tab:shared-auroc-small}
\centering
\caption{\sharedrev{\textbf{TURF-Fixed minus each baseline: AUROC.} Percentage-point differences with pointwise paired 95\% task-ID bootstrap intervals on the same 6,854 records. All 15 baselines are supported.}}\label{tab:shared-auroc-small}
{\color{black}\setlength{\tabcolsep}{2.3pt}
\begin{tabular*}{\linewidth}{@{\extracolsep{\fill}}lcccc@{}}\toprule
Baseline & $B=2$ & $B=3$ & $B=4$ & $B=6$ \\
\midrule
SGD & $+4.76\,[+2.92,+6.72]$ & $+5.38\,[+3.41,+7.50]$ & $+4.57\,[+2.63,+6.61]$ & $+5.05\,[+3.18,+7.08]$ \\
EigV & $+5.56\,[+3.20,+7.88]$ & $+5.58\,[+2.95,+8.17]$ & $+5.79\,[+3.70,+7.99]$ & $+5.03\,[+2.71,+7.35]$ \\
CoCoA-PPL & $+3.80\,[+2.12,+5.52]$ & $+5.28\,[+3.57,+7.05]$ & $+5.20\,[+3.41,+6.97]$ & $+6.22\,[+4.42,+8.05]$ \\
SNNE & $+7.26\,[+5.38,+9.06]$ & $+6.69\,[+4.98,+8.36]$ & $+5.77\,[+4.11,+7.43]$ & $+5.58\,[+3.93,+7.22]$ \\
CoCoA-MaxProb & $+4.40\,[+2.63,+6.18]$ & $+5.70\,[+3.82,+7.63]$ & $+5.47\,[+3.53,+7.38]$ & $+6.32\,[+4.49,+8.21]$ \\
KLE & $+11.20\,[+9.18,+13.23]$ & $+10.48\,[+8.45,+12.45]$ & $+8.75\,[+6.68,+10.76]$ & $+8.03\,[+6.03,+10.04]$ \\
UProp & $+8.00\,[+5.29,+10.71]$ & $+9.51\,[+6.74,+12.25]$ & $+9.57\,[+6.82,+12.25]$ & $+9.48\,[+6.61,+12.35]$ \\
SAUP & $+7.97\,[+5.34,+10.57]$ & $+10.16\,[+7.49,+12.80]$ & $+10.45\,[+7.85,+13.05]$ & $+10.35\,[+7.62,+13.11]$ \\
PE & $+7.96\,[+5.37,+10.53]$ & $+10.20\,[+7.56,+12.85]$ & $+10.54\,[+8.00,+13.18]$ & $+10.40\,[+7.69,+13.17]$ \\
Degree & $+7.63\,[+4.80,+10.59]$ & $+10.08\,[+7.11,+13.06]$ & $+10.73\,[+7.86,+13.66]$ & $+10.83\,[+8.07,+13.64]$ \\
SE & $+7.65\,[+5.14,+10.31]$ & $+9.87\,[+7.21,+12.54]$ & $+10.34\,[+7.69,+12.96]$ & $+11.04\,[+8.38,+13.80]$ \\
SentSAR & $+8.96\,[+6.37,+11.56]$ & $+11.16\,[+8.52,+13.84]$ & $+11.50\,[+8.91,+14.07]$ & $+11.19\,[+8.57,+13.83]$ \\
LS & $+10.03\,[+7.19,+12.92]$ & $+12.49\,[+9.56,+15.48]$ & $+13.25\,[+10.33,+16.16]$ & $+13.84\,[+11.01,+16.75]$ \\
PPL & $+10.79\,[+8.29,+13.31]$ & $+12.61\,[+9.89,+15.42]$ & $+13.33\,[+10.55,+16.12]$ & $+13.78\,[+10.71,+16.89]$ \\
SD & $+11.76\,[+9.17,+14.34]$ & $+14.00\,[+11.44,+16.64]$ & $+15.14\,[+12.50,+17.86]$ & $+15.37\,[+12.77,+18.11]$ \\
\bottomrule
\end{tabular*}}
\end{table}

\begin{table}[!htbp]\TURFTableFont{tab:shared-auroc-large}
\centering
\caption{\sharedrev{\textbf{TURF-Fixed minus each baseline: AUROC.} Percentage-point differences with pointwise paired 95\% task-ID bootstrap intervals on the same 6,854 records. Five baselines are reported only through $B=12$.}}\label{tab:shared-auroc-large}
{\color{black}\setlength{\tabcolsep}{2.3pt}
\begin{tabular*}{\linewidth}{@{\extracolsep{\fill}}lccc@{}}\toprule
Baseline & $B=8$ & $B=12$ & $B=16$ \\
\midrule
SGD & $+5.47\,[+3.57,+7.51]$ & $+5.64\,[+3.70,+7.69]$ & $+5.18\,[+3.29,+7.23]$ \\
EigV & $+6.55\,[+4.32,+8.87]$ & $+7.05\,[+4.81,+9.34]$ & $+7.44\,[+5.21,+9.83]$ \\
CoCoA-PPL & $+7.09\,[+5.35,+8.89]$ & $+8.04\,[+6.20,+9.92]$ & $+8.00\,[+6.17,+9.88]$ \\
SNNE & $+5.58\,[+3.99,+7.16]$ & $+5.14\,[+3.57,+6.72]$ & $+4.71\,[+3.20,+6.22]$ \\
CoCoA-MaxProb & $+7.19\,[+5.27,+9.16]$ & $+8.12\,[+6.15,+10.10]$ & $+8.05\,[+6.19,+10.02]$ \\
KLE & $+7.87\,[+5.88,+9.91]$ & $+7.64\,[+5.72,+9.64]$ & $+6.99\,[+5.08,+8.96]$ \\
UProp & $+10.03\,[+7.30,+12.77]$ & $+10.57\,[+7.90,+13.26]$ & --- \\
SAUP & $+11.17\,[+8.60,+13.83]$ & $+11.56\,[+9.04,+14.18]$ & $+11.26\,[+8.73,+13.81]$ \\
PE & $+11.21\,[+8.64,+13.88]$ & $+11.72\,[+9.22,+14.31]$ & $+11.47\,[+8.96,+14.05]$ \\
Degree & $+11.55\,[+8.88,+14.31]$ & $+12.17\,[+9.59,+14.86]$ & --- \\
SE & $+12.01\,[+9.50,+14.59]$ & $+13.15\,[+10.65,+15.72]$ & --- \\
SentSAR & $+12.15\,[+9.62,+14.76]$ & $+12.67\,[+10.22,+15.17]$ & $+12.37\,[+9.90,+14.82]$ \\
LS & $+14.81\,[+12.11,+17.65]$ & $+15.81\,[+13.18,+18.52]$ & --- \\
PPL & $+14.92\,[+11.97,+17.91]$ & $+15.91\,[+12.84,+18.93]$ & $+15.82\,[+12.77,+18.87]$ \\
SD & $+16.78\,[+14.20,+19.50]$ & $+17.93\,[+15.46,+20.60]$ & --- \\
\bottomrule
\end{tabular*}}
\end{table}

\clearpage
\begin{table}[!htbp]\TURFTableFont{tab:shared-ap-small}
\centering
\caption{\sharedrev{\textbf{TURF-Fixed minus each baseline: AUPR.} Percentage-point differences with pointwise paired 95\% task-ID bootstrap intervals on the same 6,854 records. All 15 baselines are supported.}}\label{tab:shared-ap-small}
{\color{black}\setlength{\tabcolsep}{2.3pt}
\begin{tabular*}{\linewidth}{@{\extracolsep{\fill}}lcccc@{}}\toprule
Baseline & $B=2$ & $B=3$ & $B=4$ & $B=6$ \\
\midrule
SGD & $+3.11\,[+2.14,+4.19]$ & $+2.91\,[+1.91,+3.99]$ & $+2.27\,[+1.23,+3.30]$ & $+2.99\,[+1.90,+4.20]$ \\
EigV & $+4.18\,[+3.12,+5.28]$ & $+3.77\,[+2.67,+4.96]$ & $+3.80\,[+2.65,+4.99]$ & $+3.93\,[+2.68,+5.28]$ \\
CoCoA-PPL & $+2.05\,[+1.05,+3.08]$ & $+3.20\,[+2.07,+4.34]$ & $+3.41\,[+2.27,+4.65]$ & $+4.35\,[+3.21,+5.76]$ \\
SNNE & $+7.68\,[+6.08,+8.89]$ & $+6.62\,[+5.29,+7.96]$ & $+5.97\,[+4.82,+7.39]$ & $+5.43\,[+4.27,+6.95]$ \\
CoCoA-MaxProb & $+2.74\,[+1.74,+3.81]$ & $+3.65\,[+2.53,+4.85]$ & $+3.70\,[+2.57,+4.98]$ & $+4.49\,[+3.39,+5.88]$ \\
KLE & $+9.05\,[+7.36,+10.20]$ & $+8.75\,[+7.18,+9.98]$ & $+7.51\,[+6.01,+8.81]$ & $+6.65\,[+5.23,+8.09]$ \\
UProp & $+4.88\,[+3.28,+6.68]$ & $+6.17\,[+4.56,+8.03]$ & $+6.49\,[+4.90,+8.37]$ & $+6.48\,[+4.85,+8.39]$ \\
SAUP & $+5.76\,[+4.16,+7.63]$ & $+7.24\,[+5.68,+9.22]$ & $+7.49\,[+5.91,+9.50]$ & $+7.11\,[+5.47,+9.18]$ \\
PE & $+5.67\,[+4.05,+7.62]$ & $+7.21\,[+5.59,+9.24]$ & $+7.53\,[+5.92,+9.57]$ & $+7.27\,[+5.59,+9.38]$ \\
Degree & $+4.32\,[+2.53,+6.38]$ & $+5.85\,[+4.13,+7.85]$ & $+6.70\,[+4.98,+8.81]$ & $+6.71\,[+5.06,+8.77]$ \\
SE & $+5.99\,[+4.36,+7.82]$ & $+7.45\,[+5.82,+9.32]$ & $+8.01\,[+6.42,+9.84]$ & $+8.54\,[+6.90,+10.49]$ \\
SentSAR & $+5.61\,[+4.02,+7.55]$ & $+7.18\,[+5.63,+9.19]$ & $+7.63\,[+6.05,+9.66]$ & $+7.46\,[+5.83,+9.49]$ \\
LS & $+6.25\,[+4.46,+8.25]$ & $+7.81\,[+6.06,+9.82]$ & $+8.74\,[+6.97,+10.86]$ & $+9.24\,[+7.43,+11.37]$ \\
PPL & $+6.80\,[+5.37,+8.40]$ & $+8.04\,[+6.45,+9.91]$ & $+8.93\,[+7.31,+10.93]$ & $+9.20\,[+7.41,+11.38]$ \\
SD & $+8.72\,[+7.02,+10.61]$ & $+10.32\,[+8.65,+12.35]$ & $+11.27\,[+9.53,+13.39]$ & $+11.90\,[+10.14,+14.14]$ \\
\bottomrule
\end{tabular*}}
\end{table}

\begin{table}[!htbp]\TURFTableFont{tab:shared-ap-large}
\centering
\caption{\sharedrev{\textbf{TURF-Fixed minus each baseline: AUPR.} Percentage-point differences with pointwise paired 95\% task-ID bootstrap intervals on the same 6,854 records. Five baselines are reported only through $B=12$.}}\label{tab:shared-ap-large}
{\color{black}\setlength{\tabcolsep}{2.3pt}
\begin{tabular*}{\linewidth}{@{\extracolsep{\fill}}lccc@{}}\toprule
Baseline & $B=8$ & $B=12$ & $B=16$ \\
\midrule
SGD & $+3.19\,[+2.06,+4.47]$ & $+3.19\,[+2.00,+4.46]$ & $+2.86\,[+1.70,+4.08]$ \\
EigV & $+4.28\,[+3.03,+5.65]$ & $+4.47\,[+3.13,+5.94]$ & $+4.39\,[+3.01,+5.91]$ \\
CoCoA-PPL & $+4.97\,[+3.74,+6.43]$ & $+5.76\,[+4.42,+7.34]$ & $+5.84\,[+4.47,+7.43]$ \\
SNNE & $+5.20\,[+4.01,+6.76]$ & $+4.78\,[+3.51,+6.39]$ & $+4.44\,[+3.19,+6.00]$ \\
CoCoA-MaxProb & $+5.11\,[+3.93,+6.62]$ & $+5.85\,[+4.58,+7.45]$ & $+5.94\,[+4.67,+7.57]$ \\
KLE & $+6.33\,[+4.93,+7.84]$ & $+5.71\,[+4.23,+7.21]$ & $+5.20\,[+3.73,+6.71]$ \\
UProp & $+6.89\,[+5.26,+8.91]$ & $+7.07\,[+5.39,+9.09]$ & --- \\
SAUP & $+7.83\,[+6.15,+9.96]$ & $+8.12\,[+6.34,+10.26]$ & $+7.91\,[+6.08,+10.04]$ \\
PE & $+8.03\,[+6.32,+10.24]$ & $+8.35\,[+6.59,+10.57]$ & $+8.25\,[+6.42,+10.46]$ \\
Degree & $+7.02\,[+5.35,+9.12]$ & $+7.19\,[+5.39,+9.32]$ & --- \\
SE & $+9.20\,[+7.55,+11.18]$ & $+10.06\,[+8.29,+12.09]$ & --- \\
SentSAR & $+8.34\,[+6.70,+10.50]$ & $+8.72\,[+6.99,+10.89]$ & $+8.51\,[+6.75,+10.64]$ \\
LS & $+9.91\,[+8.11,+12.10]$ & $+10.66\,[+8.81,+12.89]$ & --- \\
PPL & $+9.83\,[+7.99,+12.10]$ & $+10.71\,[+8.73,+13.03]$ & $+10.60\,[+8.60,+12.96]$ \\
SD & $+12.64\,[+10.79,+15.00]$ & $+13.55\,[+11.64,+16.00]$ & --- \\
\bottomrule
\end{tabular*}}
\end{table}

\sharedrev{Averaged over the six budgets shared by all methods, TURF-Fixed minus SGD is +5.14 AUROC points [3.42, 7.01] and +2.94 AUPR points [2.04, 3.97]. Over $B=4,6,8,12,16$ (ten supported baselines), the corresponding differences on the same records are +5.18 [3.37, 7.13] and +2.90 [1.85, 4.04]. These are intervals on the averages, not averages of interval endpoints.}
\clearpage
\subsection{\texorpdfstring{\sharedrev{Broader-Coverage Comparison on 6,991 Records}}{Broader-Coverage Comparison on 6,991 Records}}\label{app:broad-original}
\sharedrev{The ten baselines reported at all budgets can score 137 additional
WebShop task--setting records, bringing the broader comparison to
6,991 records. To show whether restricting all methods to common inputs changes the conclusions, we retain the original compact table and both per-setting plots on these 6,991 records below. Their numeric values are unchanged. Tables~\ref{tab:primary_matched_auroc}--\ref{tab:primary_paired_aupr} give all budgets and paired intervals for this broader comparison. Do not read across the two cohorts as if they were paired.}
\begin{table}[t]\TURFTableFont{tab:original-broad-macro}
\centering
\setlength{\tabcolsep}{6pt}
\caption{\sharedrev{\textbf{Broader-coverage check on 6,991 records.}} Failure ranking, macro-averaged over 36 settings. Baselines are ordered by their mean AUROC over $B=4,6,8,12,16$. Tables~\ref{tab:primary_matched_auroc} and~\ref{tab:primary_matched_aupr} give all seven budgets.}
\label{tab:original-broad-macro}
\begin{tabular}{@{}lcccccc@{}}
\toprule
& \multicolumn{3}{c}{AUROC} & \multicolumn{3}{c}{AUPR}\\
\cmidrule(lr){2-4}\cmidrule(l){5-7}
Method & $B=4$ & $B=8$ & $B=16$ & $B=4$ & $B=8$ & $B=16$\\
\midrule
TURF-Fixed & \textbf{0.737} & \textbf{0.759} & \textbf{0.776} & \textbf{0.833} & \textbf{0.849} & \textbf{0.860} \\
TURF-Adaptive & \textbf{0.737} & 0.757 & 0.769 & \textbf{0.833} & 0.848 & 0.857 \\
\midrule
SGD & 0.689 & 0.703 & 0.722 & 0.810 & 0.817 & 0.831 \\
SNNE & 0.678 & 0.703 & 0.728 & 0.773 & 0.798 & 0.816 \\
EigV & 0.677 & 0.691 & 0.700 & 0.795 & 0.806 & 0.816 \\
CoCoA-PPL & 0.684 & 0.688 & 0.694 & 0.799 & 0.799 & 0.802 \\
CoCoA-MaxProb & 0.681 & 0.686 & 0.694 & 0.796 & 0.798 & 0.800 \\
KLE & 0.649 & 0.680 & 0.705 & 0.758 & 0.786 & 0.808 \\
SAUP & 0.633 & 0.649 & 0.662 & 0.758 & 0.771 & 0.781 \\
PE & 0.632 & 0.648 & 0.660 & 0.758 & 0.769 & 0.777 \\
SentSAR & 0.623 & 0.639 & 0.651 & 0.757 & 0.766 & 0.775 \\
PPL & 0.603 & 0.610 & 0.617 & 0.744 & 0.751 & 0.754 \\
\bottomrule
\end{tabular}
\end{table}

\begin{figure}[!htbp]\centering
\includegraphics[width=\linewidth]{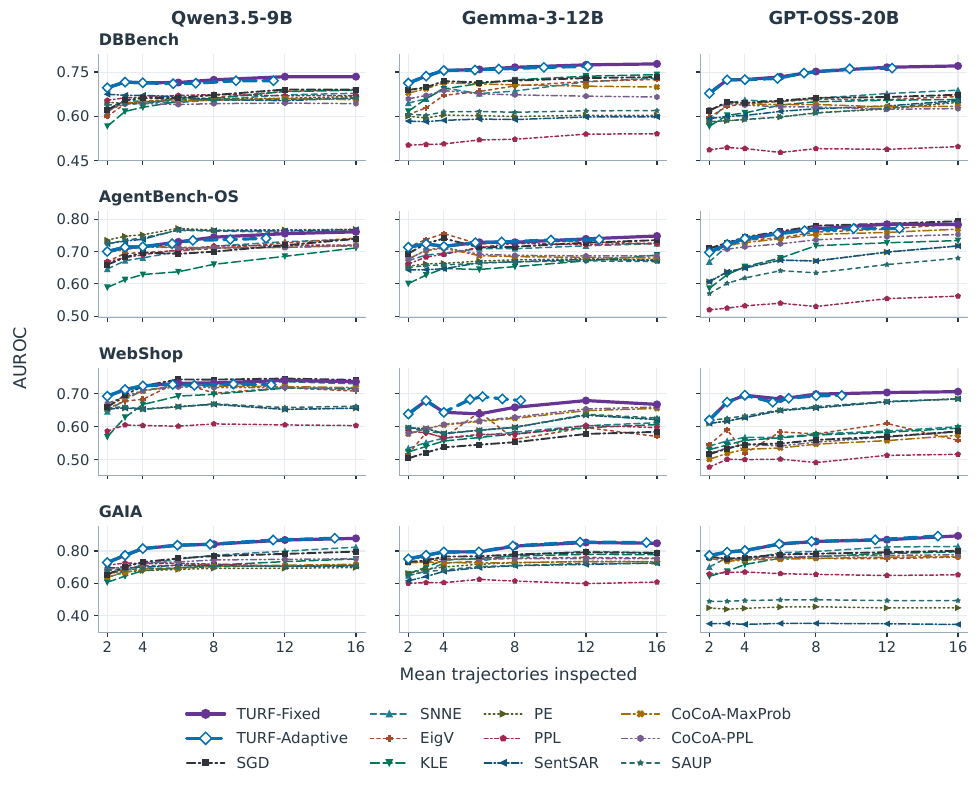}
\caption{\sharedrev{\textbf{Broader-coverage check: failure AUROC on 6,991 records.} TURF and the ten full-budget baselines are plotted by environment and backbone with equal weight on three seeds. The horizontal axis is mean rollouts inspected, using the nominal budget when counts are unavailable; it does not measure total compute. The corresponding comparison on 6,854 records, including the five candidate-dependent methods, is Figure~\ref{fig:four-main}.}}\label{fig:broad-original-roc}\end{figure}
\begin{figure}[!htbp]\centering
\includegraphics[width=\linewidth]{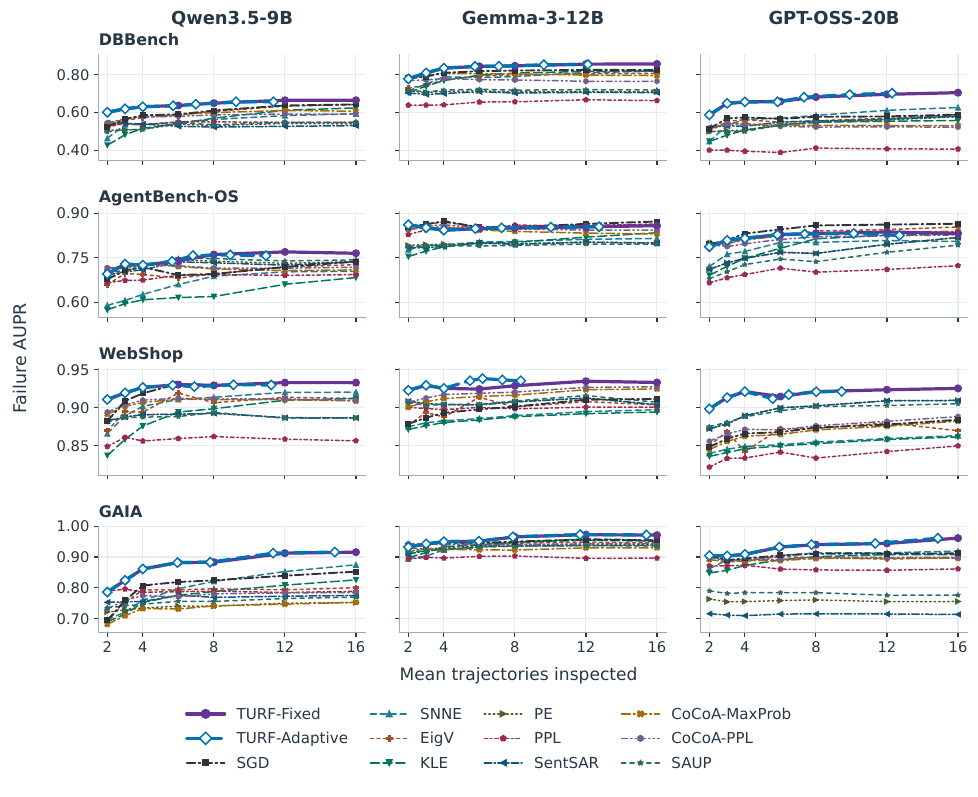}
\caption{\sharedrev{\textbf{Broader-coverage check: failure AUPR on 6,991 records.} Curves correspond to the same ten baselines and two TURF policies as the preceding AUROC plot. Failure is the positive class. Results are averaged over three seeds per environment--backbone group, against mean rollouts inspected (or nominal budget where unrecorded). Figure~\ref{fig:fourmatchedap} shows the corresponding all-method comparison on 6,854 records.}}\label{fig:broad-original-ap}\end{figure}

\clearpage
\subsection{\texorpdfstring{\sharedrev{Broader-Coverage Stopping and Scoring on 6,991 Records}}{Broader-Coverage Stopping and Scoring on 6,991 Records}}\label{app:broad-diagnostics}
\sharedrev{These are the original stopping and scoring figures on the broader cohort, including the 137 additional WebShop records. Their plotted values and intervals are unchanged. The main-text Figures~\ref{fig:main-allocation} and~\ref{fig:main-components} instead use the 6,854 records in Table~\ref{tab:main-macro} and rematch the controls there. The conclusions are unchanged. Appendix~\ref{app:repaired-components} gives the detailed broader-cohort results. The cohorts overlap; this check is not an independent replication.}

\begin{figure}[!htbp]\centering
\includegraphics[width=\linewidth]{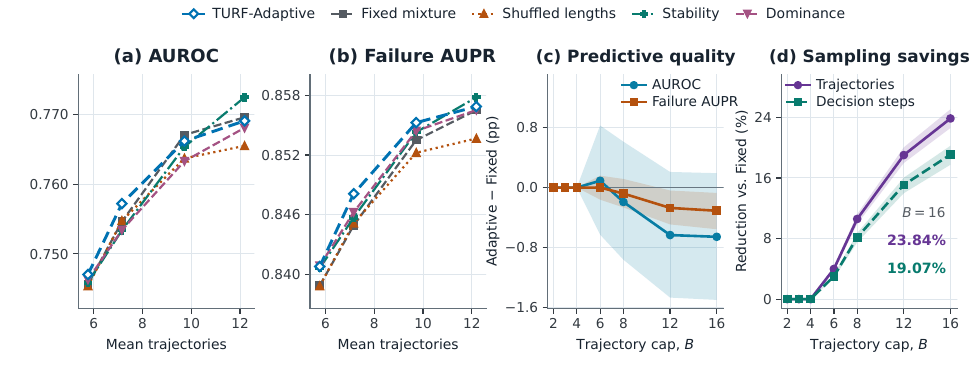}
\caption{\sharedrev{\textbf{Broader-coverage check: sampling policies and the savings--quality tradeoff on 6,991 records.} All policies use the same TURF-Rank scorer. \textbf{(a,b)}~AUROC and AUPR against mean rollouts scored at $B=6,8,12,16$. The fixed-mixture, stability, and dominance controls match Adaptive's rollout use in expectation; the shuffled control permutes stopping lengths within each setting. \textbf{(c)}~Adaptive minus Fixed at the same budget, in percentage points. \textbf{(d)}~Reduction relative to Fixed in rollouts and recorded decision steps, excluding forced terminal steps. Bands in (c,d) are paired, pointwise 95\% task-bootstrap intervals. The counts do not measure elapsed time or NLI cost.}}\label{fig:broad-allocation}\end{figure}

\begin{figure}[!htbp]\centering
\includegraphics[width=\linewidth,trim=9bp 0bp 7bp 0bp,clip]{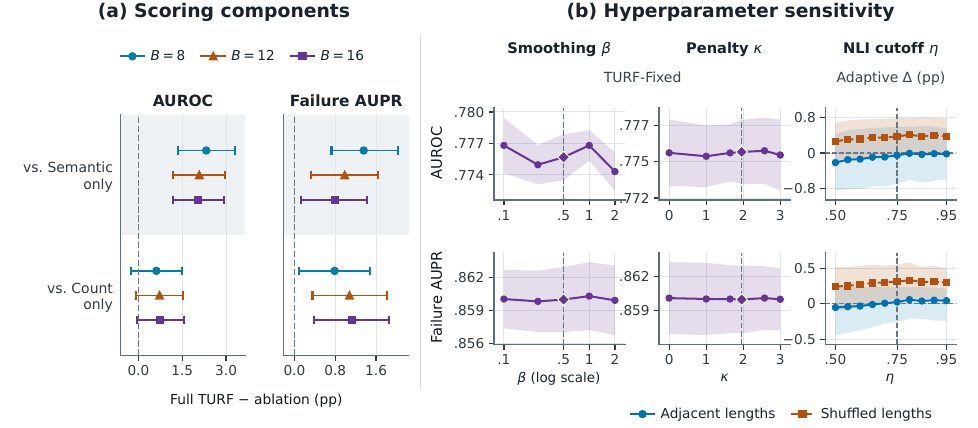}
\caption{\sharedrev{\textbf{Broader-coverage check: scoring components and hyperparameter sensitivity on 6,991 records.} \textbf{(a)}~TURF-Fixed minus each single-signal scorer on identical rollouts at $B=8,12,16$, in AUROC and AUPR percentage points. The semantic-only scorer falls back to count risk when semantic evidence is missing. Whiskers are paired, pointwise 95\% task-bootstrap intervals. \textbf{(b)}~One-factor sweeps at $B=16$: TURF-Fixed as $\beta$ or $\kappa$ varies (bands: one SD across three seed-level macro means); Adaptive minus adjacent fixed lengths and shuffled lengths at matched rollout totals as the NLI cutoff $\eta$ varies (bands: descriptive pointwise 95\% intervals from resampling the four environments). Dashed vertical lines mark defaults.}}\label{fig:broad-components}\end{figure}

\clearpage
\section{\texorpdfstring{\sharedrev{Execution-Derived Buckets on the Shared Records}}{Execution-Derived Buckets on the Shared Records}}
\label{app:shared-execution-buckets}

\sharedrev{We compare execution-derived buckets with buckets based only on normalized final responses. The two arms use the same ordered rollouts, fixed full-16 correctness labels, prefix-local gate, and cached semantic scores. They also share the same censoring of missing outputs and the same flat posterior count score, without a hierarchy, severity term, or surprisal tie-breaker. We compute percentile ranks within the full source setting for each arm and evaluate both on the 6,854 shared records.}

\sharedrev{The WebShop execution arm uses the repaired fixed-request runs and their observable shopping outcomes. The alternative normalizes each recorded final response with Unicode normalization, whitespace collapse, and case folding. An absent final response remains missing; the terminal tool command is not substituted for the answer. \SharedExecutionWebShop{} The comparison changes the information used to define the buckets, not the semantic inputs, labels, or sampling budget.}

\begin{table}[!htbp]\TURFTableFont{tab:shared-execution-buckets}
\centering
\caption{\sharedrev{\textbf{Execution-derived minus final-response-derived buckets on 6,854 shared records.} Differences in percentage points, averaged over $B=4,6,8,12,16$, weighting settings equally. Brackets are paired, pointwise 95\% task-ID bootstrap intervals; the same resamples are used for both arms and all five caps. Positive values favor execution-derived buckets.}}\label{tab:shared-execution-buckets}
\begin{tabular}{@{}lrrr@{}}
\toprule
Environment & Records & $\Delta$AUROC & $\Delta$AUPR \\
\midrule
\SharedExecutionRows
\bottomrule
\end{tabular}
\end{table}

\begin{figure}[!htbp]\centering
\includegraphics[width=\linewidth]{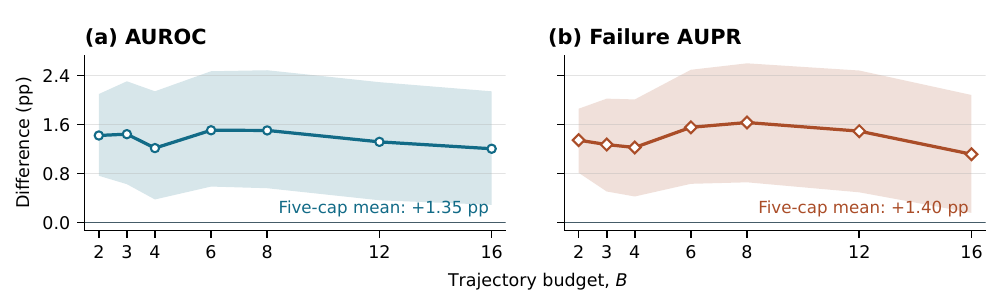}
\caption{\sharedrev{\textbf{Execution-derived versus final-response-derived buckets by budget.} Both scorers use identical cached semantic inputs and the same flat count score on the 6,854 shared records. Values are mean AUROC and AUPR differences in percentage points over the 36 settings; shaded bands are paired, pointwise 95\% task-ID bootstrap intervals. Figure~\ref{fig:main-execution} and Table~\ref{tab:four-count-access} compare the same bucket definitions on all 7,047 primary records, using the same fixed-request WebShop archive.}}\label{fig:shared-execution-buckets}\end{figure}

\clearpage
\section{\texorpdfstring{\sharedrev{TURF-Rank and TURF-Raw on the Shared Records}}{TURF-Rank and TURF-Raw on the Shared Records}}
\label{app:shared-rank-raw}

\sharedrev{We replay both scores on the same 6,854 task--setting records with fixed full-16 labels. At each budget and for each policy, the two scores use the same selected prefix, count risk, cached semantic risk, and prefix-local availability check. Raw averages the two native risks when semantics are available and otherwise uses native count risk alone. All evaluated prefixes pass the semantic gate. Raw applies no cohort-dependent transform. Rank uses the primary benchmark's full-setting references before evaluation is restricted to the shared records, so this is not a disjoint-bank comparison. Neither score uses the explicit WebShop severity term.}

\begin{table}[!htbp]\TURFTableFont{tab:shared-rank-raw}\centering
\caption{\sharedrev{\textbf{Rank versus Raw on 6,854 shared records.} AUROC and failure AUPR are averaged equally over 36 settings. Differences are Rank minus Raw in percentage points. Brackets give pointwise paired 95\% basic intervals from 5,000 task-ID resamples within each environment, shared across settings, scores, policies, and budgets. The mean rows weight all seven budgets equally. Scores, reference maps, prefixes, and labels are fixed during resampling.}}\label{tab:shared-rank-raw}
{\color{black}\setlength{\tabcolsep}{5pt}
\begin{tabular*}{\linewidth}{@{\extracolsep{\fill}}crrrr@{}}
\toprule
 & \multicolumn{2}{c}{AUROC / AUPR} & \multicolumn{2}{c}{Rank $-$ Raw (pp)}\\
\cmidrule(lr){2-3}\cmidrule(l){4-5}
$B$ & Rank & Raw & $\Delta$AUROC [95\% interval] & $\Delta$AUPR [95\% interval]\\
\midrule
\SharedRankRawRows
\bottomrule
\end{tabular*}}
\end{table}

\sharedrev{\SharedRankRawDomains{}}

\sharedrev{This comparison tests how normalization affects failure ranking on the recorded prefixes. Raw avoids the cohort requirement but still uses the semantic signal when available. It does not change stopping decisions or measure wall time, and these results do not test robustness to shifted cohorts. Table~\ref{tab:local-raw-macro} compares Rank and Raw on fixed prefixes for all 7,047 primary records, also without an explicit WebShop severity term.}

\clearpage
\section{\texorpdfstring{\sharedrev{Outcome Entropy and Final-Answer Voting on the Shared Records}}{Outcome Entropy and Final-Answer Voting on the Shared Records}}
\label{app:shared-voting-controls}

\sharedrev{We compare TURF-Fixed against two standalone risk scores on the 6,854 shared records in Table~\ref{tab:main-macro}. All three methods use the same first $B$ rollouts and fixed full-16 aggregate correctness labels. WebShop uses the fixed-request pool without an explicit severity term. Outcome entropy is the empirical Shannon entropy of the frequencies in TURF's execution-outcome buckets. Final-answer vote risk is one minus the largest normalized final-answer count divided by $B$; missing answers cast no vote but remain in the denominator. The vote uses the archived final answers, not WebShop progress summaries. Neither control uses semantic comparisons or a reference cohort.}

\begin{table}[!htbp]\TURFTableFont{tab:shared-voting-controls}\centering
\caption{\sharedrev{\textbf{TURF-Fixed versus outcome entropy and final-answer voting.} Entries are TURF-Fixed minus the named control in AUROC and failure AUPR percentage points, averaging 36 settings equally. All methods use identical prefixes and fixed full-16 labels on 6,854 shared records, with no explicit WebShop severity. Brackets give pointwise paired 95\% basic intervals from 5,000 task-ID resamples within each environment, shared across methods, backbones, and seeds.}}
\label{tab:shared-voting-controls}
{\color{black}\setlength{\tabcolsep}{5pt}
\begin{tabular*}{\linewidth}{@{\extracolsep{\fill}}crrrr@{}}
\toprule
 & \multicolumn{2}{c}{Outcome entropy} & \multicolumn{2}{c}{Final-answer voting} \\
\cmidrule(lr){2-3}\cmidrule(l){4-5}
$B$ & $\Delta$AUROC & $\Delta$AUPR & $\Delta$AUROC & $\Delta$AUPR \\
\midrule
2  & $+5.16$ [$+3.56$, $+6.77$] & $+5.80$ [$+4.33$, $+6.73$] & $+6.03$ [$+4.08$, $+7.92$] & $+6.56$ [$+4.92$, $+7.76$] \\
3  & $+3.97$ [$+2.58$, $+5.36$] & $+5.11$ [$+3.91$, $+5.95$] & $+5.50$ [$+3.84$, $+7.24$] & $+6.45$ [$+5.07$, $+7.54$] \\
4  & $+2.67$ [$+1.45$, $+3.88$] & $+4.39$ [$+3.41$, $+5.13$] & $+4.24$ [$+2.68$, $+5.86$] & $+5.93$ [$+4.75$, $+6.96$] \\
6  & $+1.79$ [$+0.62$, $+2.92$] & $+3.43$ [$+2.52$, $+4.21$] & $+4.21$ [$+2.64$, $+5.79$] & $+5.51$ [$+4.37$, $+6.56$] \\
8  & $+1.61$ [$+0.55$, $+2.64$] & $+2.99$ [$+2.12$, $+3.79$] & $+4.29$ [$+2.77$, $+5.86$] & $+5.33$ [$+4.19$, $+6.39$] \\
12 & $+1.52$ [$+0.49$, $+2.55$] & $+2.72$ [$+1.88$, $+3.56$] & $+3.82$ [$+2.36$, $+5.31$] & $+4.71$ [$+3.61$, $+5.79$] \\
16 & $+1.16$ [$+0.14$, $+2.13$] & $+2.31$ [$+1.52$, $+3.12$] & $+3.27$ [$+1.89$, $+4.70$] & $+3.99$ [$+2.90$, $+5.03$] \\
\bottomrule
\end{tabular*}}
\end{table}

\sharedrev{TURF-Fixed leads both controls on both metrics at all seven budgets, with pointwise paired intervals excluding zero. The gap over outcome entropy is largest at the smallest budgets and narrows as $B$ increases. This comparison tests the full scorer; unlike Appendix~\ref{app:same-bucket-entropy}, it does not hold semantic fusion fixed. It tests failure ranking, not whether the majority-selected answer is correct. Appendix~\ref{app:four-votes} reports voting controls on all 7,047 primary records, using the same fixed-request WebShop archive.}

\clearpage
\section{\texorpdfstring{\sharedrev{DBBench Sensitivity to Majority Correctness}}{DBBench Sensitivity to Majority Correctness}}
\label{app:db-majority-sensitivity}

\sharedrev{We retain the archived DBBench target in Table~\ref{tab:turf-targets} for the primary evaluation. In this sensitivity check, the majority of the 16 official correctness flags defines the label; an 8--8 tie uses the first rollout's flag. All flags are available for the same 2,698 records (898 reads and 1,800 writes). Of these records, 33 tie and 141 change labels (53 reads and 88 writes). Only evaluation labels change: rollouts, prefixes, scores, and reference ranks stay fixed across label rules. No new rollouts or NLI calls were needed.}

\sharedrev{Differences are in percentage points, averaged equally over nine settings. Pointwise paired 95\% basic intervals use the original 5,000 DBBench task-ID resamples, shared across settings, arms, label rules, and budgets. Read and write results restrict those draws by task type.}

\paragraph{\sharedrev{Execution-derived versus final-response-derived buckets.}}
\sharedrev{We reuse the two scorers from Table~\ref{tab:shared-execution-buckets}. The execution-bucket advantage persists on DBBench overall and is concentrated on writes. Under majority correctness, every write interval excludes zero, whereas all read intervals include zero (Tables~\ref{tab:db-majority-bucket-average} and~\ref{tab:db-majority-bucket-budgets}).}

\begin{table}[!htbp]\TURFTableFont{tab:db-majority-bucket-average}\centering
\caption{\sharedrev{\textbf{Execution-derived minus final-response-derived buckets under both DBBench label rules.} Effects average $B=4,6,8,12,16$, as in Table~\ref{tab:shared-execution-buckets}. Positive differences favor execution-derived buckets.}}
\label{tab:db-majority-bucket-average}
{\color{black}\setlength{\tabcolsep}{4pt}
\begin{tabular*}{\linewidth}{@{\extracolsep{\fill}}lrrrr@{}}
\toprule
 & \multicolumn{2}{c}{Archived target} & \multicolumn{2}{c}{Majority correctness} \\
\cmidrule(lr){2-3}\cmidrule(l){4-5}
Records & $\Delta$AUROC & $\Delta$AUPR & $\Delta$AUROC & $\Delta$AUPR \\
\midrule
All & $+6.22$ [$+3.99$, $+8.37$] & $+6.69$ [$+4.09$, $+9.44$] & $+7.71$ [$+5.51$, $+9.75$] & $+10.03$ [$+7.78$, $+12.50$] \\
Reads & $+0.45$ [$-0.70$, $+1.57$] & $+1.63$ [$-0.03$, $+3.46$] & $-0.16$ [$-1.15$, $+0.87$] & $+0.11$ [$-0.62$, $+0.87$] \\
Writes & $+7.40$ [$+5.25$, $+9.57$] & $+8.18$ [$+5.25$, $+11.25$] & $+8.99$ [$+6.96$, $+11.05$] & $+11.03$ [$+8.37$, $+13.88$] \\
\bottomrule
\end{tabular*}}
\end{table}

\begin{table}[!htbp]\TURFTableFont{tab:db-majority-bucket-budgets}\centering
\caption{\sharedrev{\textbf{Execution-derived minus final-response-derived buckets under majority correctness, by budget.} Both scores are the unchanged DBBench scores from Table~\ref{tab:shared-execution-buckets}; only the evaluation label changes.}}
\label{tab:db-majority-bucket-budgets}
{\color{black}\setlength{\tabcolsep}{4pt}
\begin{tabular*}{\linewidth}{@{\extracolsep{\fill}}crrrr@{}}
\toprule
 & \multicolumn{2}{c}{Reads (898 records)} & \multicolumn{2}{c}{Writes (1,800 records)} \\
\cmidrule(lr){2-3}\cmidrule(l){4-5}
$B$ & $\Delta$AUROC & $\Delta$AUPR & $\Delta$AUROC & $\Delta$AUPR \\
\midrule
2 & $+0.50$ [$-0.54$, $+1.50$] & $+0.46$ [$-0.21$, $+1.02$] & $+10.14$ [$+7.98$, $+12.34$] & $+10.89$ [$+7.97$, $+13.87$] \\
3 & $+0.25$ [$-0.80$, $+1.34$] & $+0.20$ [$-0.49$, $+0.92$] & $+10.32$ [$+8.18$, $+12.41$] & $+11.69$ [$+8.77$, $+14.79$] \\
4 & $+0.44$ [$-0.67$, $+1.51$] & $+0.31$ [$-0.53$, $+1.07$] & $+9.04$ [$+7.01$, $+11.07$] & $+10.37$ [$+7.63$, $+13.20$] \\
6 & $-0.40$ [$-1.40$, $+0.69$] & $+0.14$ [$-0.76$, $+1.17$] & $+10.67$ [$+8.34$, $+13.01$] & $+12.26$ [$+9.19$, $+15.55$] \\
8 & $-0.43$ [$-1.51$, $+0.66$] & $-0.18$ [$-1.00$, $+0.62$] & $+10.38$ [$+8.07$, $+12.82$] & $+12.38$ [$+9.37$, $+15.64$] \\
12 & $-0.21$ [$-1.31$, $+0.88$] & $+0.07$ [$-0.74$, $+0.86$] & $+8.05$ [$+5.93$, $+10.17$] & $+10.93$ [$+8.18$, $+13.96$] \\
16 & $-0.19$ [$-1.30$, $+0.91$] & $+0.23$ [$-0.62$, $+1.09$] & $+6.80$ [$+4.75$, $+8.82$] & $+9.20$ [$+6.56$, $+12.18$] \\
\bottomrule
\end{tabular*}}
\end{table}

\paragraph{\sharedrev{TURF-Fixed versus SGD.}}
\sharedrev{This comparison reuses the reported method configurations in Table~\ref{tab:main-macro}, rather than changing only the bucket representation. At both budgets, TURF-Fixed's advantage over SGD remains clear overall and on writes under either label rule (Table~\ref{tab:db-majority-turf-sgd}).}

\begin{table}[!htbp]\TURFTableFont{tab:db-majority-turf-sgd}\centering
\caption{\sharedrev{\textbf{TURF-Fixed minus SGD under both DBBench label rules.} The method scores and matched record set are unchanged. Positive differences favor TURF-Fixed.}}
\label{tab:db-majority-turf-sgd}
{\color{black}\setlength{\tabcolsep}{4pt}
\begin{tabular*}{\linewidth}{@{\extracolsep{\fill}}lcrrrr@{}}
\toprule
 & & \multicolumn{2}{c}{Archived target} & \multicolumn{2}{c}{Majority correctness} \\
\cmidrule(lr){3-4}\cmidrule(l){5-6}
Records & $B$ & $\Delta$AUROC & $\Delta$AUPR & $\Delta$AUROC & $\Delta$AUPR \\
\midrule
All & 8 & $+6.22$ [$+4.07$, $+8.29$] & $+5.63$ [$+3.27$, $+8.02$] & $+7.89$ [$+5.77$, $+9.88$] & $+8.01$ [$+5.82$, $+10.23$] \\
 & 16 & $+6.22$ [$+3.99$, $+8.39$] & $+5.70$ [$+3.32$, $+8.19$] & $+7.56$ [$+5.36$, $+9.62$] & $+7.47$ [$+5.21$, $+9.75$] \\
Reads & 8 & $+1.34$ [$-1.51$, $+4.25$] & $+1.17$ [$-1.52$, $+3.95$] & $+2.29$ [$-0.56$, $+5.11$] & $+3.28$ [$+0.85$, $+5.57$] \\
 & 16 & $+1.73$ [$-1.27$, $+4.53$] & $+1.55$ [$-1.15$, $+4.59$] & $+1.64$ [$-0.98$, $+4.17$] & $+2.15$ [$-0.01$, $+4.14$] \\
Writes & 8 & $+9.96$ [$+6.83$, $+13.08$] & $+8.83$ [$+5.03$, $+12.35$] & $+12.07$ [$+9.02$, $+15.06$] & $+11.32$ [$+7.87$, $+14.65$] \\
 & 16 & $+10.38$ [$+7.13$, $+13.61$] & $+8.82$ [$+4.72$, $+12.71$] & $+12.35$ [$+9.16$, $+15.48$] & $+11.86$ [$+8.19$, $+15.44$] \\
\bottomrule
\end{tabular*}}
\end{table}

\clearpage

\end{document}